%% file: main_arxiv.tex
\documentclass[10pt,twocolumn,letterpaper]{article}

\usepackage[pagenumbers]{cvpr} % arXiv
\usepackage{graphicx}
\input{preamble}

\input{tables/numbers}
\input{tables/review_numbers}
\input{tables/final_numbers}

\definecolor{cvprblue}{rgb}{0.21,0.49,0.74}
\usepackage[pagebackref,breaklinks,colorlinks,allcolors=cvprblue]{hyperref}

\input{submission}

\title{GSteeR: Steering Feed-Forward Gaussian Splatting \\ with Ray-Space Gradient Feedback}

\author{
Minh-Quan Viet Bui\footnotemark[1] \quad
Jaeho Moon\footnotemark[1] \quad 
Jeonghwan Yun\footnotemark[1] \quad
Munchurl Kim \\[1.5ex]
KAIST \quad \\
{\tt\small \{bvmquan, jaeho.moon, jeonghwan.yun, mkimee\}@kaist.ac.kr} \\
\small{\url{https://kaist-viclab.github.io/gsteer-site/}}
}

\begin{document}
\maketitle
{
  \renewcommand{\thefootnote}%
    {\fnsymbol{footnote}}
  \footnotetext[1]{Co-first authors (equal contribution).}
}
\input{fig/teaser}
\input{sec/0_abstract}
\input{sec/1_intro}

\input{sec/2_related}

\input{sec/3_method}

\input{sec/4_experiments}

\input{sec/5_analysis_arxiv}
\input{sec/6_conclusion}

\section{Acknowledgement}
This work was supported by Institute of Information \& communications Technology Planning \& Evaluation (IITP) grant funded by the Korean Government [Ministry of Science and ICT (Information and Communications Technology)] (Project Number: RS-2022-00144444, Project Title: Deep Learning Based Visual Representational Learning and Rendering of Static and Dynamic Scenes) and IITP (AI Computing Support Project for R\&D) grant funded by the Korea government(MSIT) (Project Number: RS-2026-25505492, Project Title: High-Performance Research AI Computing Infrastructure Support at the 2 PFLOPS Scale).

% \section*{LLM Usage Statement}
% We used ChatGPT for manuscript editing and improving text clarity, and Claude to assist with code implementation.
% All AI-assisted outputs were reviewed and verified by the authors, who take full responsibility for the manuscript and implementation.

{
    \small
    \bibliographystyle{ieeenat_fullname}
    \bibliography{main}
}

\input{sec/X_suppl}
\clearpage

\end{document}

%% file: preamble.tex
\usepackage[T1]{fontenc} %< real Times bold/italic under XeTeX/tectonic; harmless under pdfLaTeX (Overleaf)
\usepackage{cuted} %< for strip environment

\usepackage{currfile} %< for \currfilebase macro

\usepackage{caption} %< for "\captionof" commands (teaser)
\usepackage{booktabs}
\usepackage{multirow}
\usepackage{makecell}
\usepackage{xspace}
\usepackage{bm}
\usepackage{amsmath,amssymb}
\usepackage{tikz}
\usetikzlibrary{arrows.meta,positioning,calc,fit,backgrounds,shapes.geometric}
\usepackage{pifont}
\usepackage{siunitx}
\newcommand{\ours}{GSteeR\xspace}
\newcommand{\oursx}{GSteeR-X\xspace}   % GSteeR with multi-source training (not zero-shot)
\newcommand{\pending}[1]{{\color{orange}#1}}      % number still being measured (ablation running)
\newcommand{\TBD}[1]{{\color{red}[#1]}}           % text to be written / decided
\newcommand{\up}{$\uparrow$}
\newcommand{\down}{$\downarrow$}

\newcommand{\best}[1]{\textbf{#1}}

%% file: tables/numbers.tex
\providecommand{\rfNum}[1]{\ifcsname rfn@#1\endcsname\csname rfn@#1\endcsname\else\TBD{#1}\fi}
\providecommand{\rfDef}[2]{\expandafter\def\csname rfn@#1\endcsname{#2}}
\providecommand{\sigdn}{\ensuremath{^{\scriptscriptstyle\blacktriangledown}}}
\providecommand{\sigup}{\ensuremath{^{\scriptscriptstyle\blacktriangle}}}
\providecommand{\sigeq}{\ensuremath{^{\scriptscriptstyle\approx}}}
\providecommand{\signa}{\ensuremath{^{\scriptscriptstyle ?}}}
\providecommand{\partialmark}{\ensuremath{^{\scriptscriptstyle\dagger}}}
\providecommand{\refmark}{\ensuremath{^{\scriptscriptstyle\mathrm{r}}}}
\ifdefined\rfbox\else\newsavebox{\rfbox}\fi
\providecommand{\rffit}[1]{\sbox{\rfbox}{#1}\ifdim\wd\rfbox>\linewidth\resizebox{\linewidth}{!}{\usebox{\rfbox}}\else\usebox{\rfbox}\fi}
\rfDef{m16.A0.m}{3}
\rfDef{m64.A0.m}{1}
\rfDef{m16.G0.psnr}{19.69}
\rfDef{m16.G0.psnr3}{19.695}
\rfDef{m16.G0.ssim}{0.570}
\rfDef{m16.G0.ssim3}{0.5697}
\rfDef{m16.G0.lpips}{0.387}
\rfDef{m16.G0.lpips3}{0.3873}
\rfDef{m16.A0.psnr}{22.03}
\rfDef{m16.A0.psnr3}{22.027}
\rfDef{m16.A0.ssim}{0.692}
\rfDef{m16.A0.ssim3}{0.6919}
\rfDef{m16.A0.lpips}{0.264}
\rfDef{m16.A0.lpips3}{0.2639}
\rfDef{m16.ep79.psnr}{22.72}
\rfDef{m16.ep79.psnr3}{22.722}
\rfDef{m16.ep79.ssim}{0.730}
\rfDef{m16.ep79.ssim3}{0.7303}
\rfDef{m16.ep79.lpips}{0.221}
\rfDef{m16.ep79.lpips3}{0.2212}
\rfDef{m16.gain.psnr}{+3.03}
\rfDef{m16.gain.psnr.r1}{3.0}
\rfDef{m16.gain.hw}{0.21}
\rfDef{m16.gain.wins}{127/127}
\rfDef{m16.gain.worst}{+0.54}
\rfDef{m16.gain.best}{+6.50}
\rfDef{m16.gain.median}{+2.83}
\rfDef{m16.gain.lpips}{\ensuremath{-}0.166}
\rfDef{m16.gain.lpwins}{127/127}
\rfDef{m16.gain.ssim}{+0.161}
\rfDef{m64.G0.psnr}{19.72}
\rfDef{m64.G0.psnr3}{19.715}
\rfDef{m64.G0.ssim}{0.563}
\rfDef{m64.G0.ssim3}{0.5625}
\rfDef{m64.G0.lpips}{0.389}
\rfDef{m64.G0.lpips3}{0.3888}
\rfDef{m64.A0.psnr}{23.22}
\rfDef{m64.A0.psnr3}{23.224}
\rfDef{m64.A0.ssim}{0.726}
\rfDef{m64.A0.ssim3}{0.7256}
\rfDef{m64.A0.lpips}{0.223}
\rfDef{m64.A0.lpips3}{0.2234}
\rfDef{m64.ep79.psnr}{24.63}
\rfDef{m64.ep79.psnr3}{24.629}
\rfDef{m64.ep79.ssim}{0.782}
\rfDef{m64.ep79.ssim3}{0.7818}
\rfDef{m64.ep79.lpips}{0.171}
\rfDef{m64.ep79.lpips3}{0.1712}
\rfDef{m64.gain.psnr}{+4.91}
\rfDef{m64.gain.psnr.r1}{4.9}
\rfDef{m64.gain.hw}{0.22}
\rfDef{m64.gain.wins}{127/127}
\rfDef{m64.gain.worst}{+1.23}
\rfDef{m64.gain.best}{+8.03}
\rfDef{m64.gain.median}{+4.84}
\rfDef{m64.gain.lpips}{\ensuremath{-}0.218}
\rfDef{m64.gain.lpwins}{127/127}
\rfDef{m64.gain.ssim}{+0.219}
\rfDef{m16.ep79.k24ref}{22.77}
\rfDef{m16.ep79.k12ref}{22.72}
\rfDef{m16.ep79.k24gain}{+0.04}
\rfDef{m16.ep79.k24finite}{True}
\rfDef{m16.G0.selfminusref}{+0.24}
\rfDef{m16.ep79.selfminusref}{+0.00}
\rfDef{m16.A0.selfminusref}{+0.08}
\rfDef{m64.G0.selfminusref}{+0.28}
\rfDef{m64.ep79.selfminusref}{+0.01}
\rfDef{m64.A0.selfminusref}{+0.08}
\rfDef{qs4.n}{140}
\rfDef{qs4.init.psnr}{24.22}
\rfDef{qs4.init.ssim}{0.792}
\rfDef{qs4.init.lpips}{0.184}
\rfDef{qs4.ours.psnr}{26.01}
\rfDef{qs4.ours.ssim}{0.836}
\rfDef{qs4.ours.lpips}{0.129}
\rfDef{qs4.post50.psnr}{25.85}
\rfDef{qs4.post50.ssim}{0.830}
\rfDef{qs4.post50.lpips}{0.136}
\rfDef{qs4.post1000.psnr}{25.58}
\rfDef{qs4.post1000.ssim}{0.818}
\rfDef{qs4.post1000.lpips}{0.147}
\rfDef{qs4.gain}{+1.79}
\rfDef{qs4.vs.post50.delta}{+0.166}
\rfDef{qs4.vs.post50.wins}{117}
\rfDef{qs4.vs.post1000.delta}{+0.434}
\rfDef{qs4.vs.post1000.wins}{134}
\rfDef{rs.init.psnr}{26.96}
\rfDef{rs.init.psnr3}{26.957}
\rfDef{rs.init.n}{140}
\rfDef{rs.init.ssim}{0.869}
\rfDef{rs.init.ssim3}{0.8688}
\rfDef{rs.init.lpips}{0.134}
\rfDef{rs.init.lpips3}{0.1344}
\rfDef{rs.own.psnr}{29.02}
\rfDef{rs.own.psnr3}{29.016}
\rfDef{rs.own.n}{140}
\rfDef{rs.own.ssim}{0.901}
\rfDef{rs.own.ssim3}{0.9010}
\rfDef{rs.own.lpips}{0.105}
\rfDef{rs.own.lpips3}{0.1052}
\rfDef{rs.ours.psnr}{29.45}
\rfDef{rs.ours.psnr3}{29.452}
\rfDef{rs.ours.n}{140}
\rfDef{rs.ours.ssim}{0.906}
\rfDef{rs.ours.ssim3}{0.9056}
\rfDef{rs.ours.lpips}{0.092}
\rfDef{rs.ours.lpips3}{0.0919}
\rfDef{rs.gain.psnr}{+0.45}
\rfDef{rs.gain.psnr.hw}{0.08}
\rfDef{rs.gain.psnr.wins}{112/128}
\rfDef{rs.gain.psnr.losses}{16}
\rfDef{rs.gain.psnr.n}{128}
\rfDef{rs.gain.psnr.ci}{[+0.37, +0.52]}
\rfDef{rs.gain.worst}{\ensuremath{-}0.95}
\rfDef{rs.gain.best}{+1.79}
\rfDef{rs.gain.median}{+0.46}
\rfDef{rs.gain.ssim}{+0.005}
\rfDef{rs.gain.ssim.hw}{0.001}
\rfDef{rs.gain.ssim.wins}{91/128}
\rfDef{rs.gain.ssim.losses}{37}
\rfDef{rs.gain.ssim.n}{128}
\rfDef{rs.gain.ssim.ci}{[+0.004, +0.006]}
\rfDef{rs.gain.lpips}{\ensuremath{-}0.014}
\rfDef{rs.gain.lpips.hw}{0.001}
\rfDef{rs.gain.lpips.wins}{128/128}
\rfDef{rs.gain.lpips.losses}{0}
\rfDef{rs.gain.lpips.n}{128}
\rfDef{rs.gain.lpips.ci}{[\ensuremath{-}0.015, \ensuremath{-}0.012]}
\rfDef{rs.gainall.psnr}{+0.44}
\rfDef{rs.gainall.psnr.r1}{0.4}
\rfDef{rs.gainall.psnr.hw}{0.07}
\rfDef{rs.gainall.psnr.wins}{122/140}
\rfDef{rs.gainall.psnr.losses}{18}
\rfDef{rs.gainall.psnr.n}{140}
\rfDef{rs.gainall.psnr.ci}{[+0.36, +0.51]}
\rfDef{rs.gainall.worst}{\ensuremath{-}0.95}
\rfDef{rs.gainall.lpips}{\ensuremath{-}0.013}
\rfDef{rs.gainall.lpips.r1}{0.0}
\rfDef{rs.gainall.lpips.hw}{0.001}
\rfDef{rs.gainall.lpips.wins}{140/140}
\rfDef{rs.gainall.lpips.losses}{0}
\rfDef{rs.gainall.lpips.n}{140}
\rfDef{rs.gainall.lpips.ci}{[\ensuremath{-}0.014, \ensuremath{-}0.012]}
\rfDef{rs.ours-init.psnr}{+2.50}
\rfDef{rs.ours-init.psnr.r1}{2.5}
\rfDef{rs.ours-init.wins}{140/140}
\rfDef{rs.own-init.psnr}{+2.06}
\rfDef{rs.own-init.psnr.r1}{2.1}
\rfDef{rs.own-init.wins}{140/140}
\rfDef{rs.ours.pass4}{28.32}
\rfDef{rs.ours.pass1}{26.18}
\rfDef{rs.ours.overtake}{8}
\rfDef{yo.postoptfixed.psnr}{27.71}
\rfDef{yo.postoptfixed.n}{140}
\rfDef{yo.ourspostopt.psnr}{28.31}
\rfDef{yo.ourspostopt.n}{140}
\rfDef{yo.base.psnr}{24.74}
\rfDef{yo.base.psnr3}{24.739}
\rfDef{yo.base.n}{140}
\rfDef{yo.base.ssim}{0.818}
\rfDef{yo.base.ssim3}{0.8179}
\rfDef{yo.base.lpips}{0.139}
\rfDef{yo.base.lpips3}{0.1388}
\rfDef{yo.ours.psnr}{27.98}
\rfDef{yo.ours.psnr3}{27.982}
\rfDef{yo.ours.n}{140}
\rfDef{yo.ours.ssim}{0.880}
\rfDef{yo.ours.ssim3}{0.8798}
\rfDef{yo.ours.lpips}{0.103}
\rfDef{yo.ours.lpips3}{0.1035}
\rfDef{yo.gain.psnr}{+3.21}
\rfDef{yo.gain.psnr.hw}{0.29}
\rfDef{yo.gain.psnr.wins}{124/128}
\rfDef{yo.gain.psnr.losses}{4}
\rfDef{yo.gain.psnr.n}{128}
\rfDef{yo.gain.psnr.ci}{[+2.93, +3.50]}
\rfDef{yo.gain.worst}{\ensuremath{-}3.06}
\rfDef{yo.gain.best}{+6.99}
\rfDef{yo.gain.median}{+3.15}
\rfDef{yo.gain.ssim}{+0.062}
\rfDef{yo.gain.ssim.hw}{0.006}
\rfDef{yo.gain.ssim.wins}{126/128}
\rfDef{yo.gain.ssim.losses}{2}
\rfDef{yo.gain.ssim.n}{128}
\rfDef{yo.gain.ssim.ci}{[+0.055, +0.068]}
\rfDef{yo.gain.lpips}{\ensuremath{-}0.035}
\rfDef{yo.gain.lpips.hw}{0.004}
\rfDef{yo.gain.lpips.wins}{123/128}
\rfDef{yo.gain.lpips.losses}{5}
\rfDef{yo.gain.lpips.n}{128}
\rfDef{yo.gain.lpips.ci}{[\ensuremath{-}0.039, \ensuremath{-}0.031]}
\rfDef{yo.gainall.psnr}{+3.24}
\rfDef{yo.gainall.psnr.r1}{3.2}
\rfDef{yo.gainall.psnr.hw}{0.27}
\rfDef{yo.gainall.psnr.wins}{136/140}
\rfDef{yo.gainall.psnr.losses}{4}
\rfDef{yo.gainall.psnr.n}{140}
\rfDef{yo.gainall.psnr.ci}{[+2.97, +3.51]}
\rfDef{yo.gainall.worst}{\ensuremath{-}3.06}
\rfDef{yo.gainall.lpips}{\ensuremath{-}0.035}
\rfDef{yo.gainall.lpips.r1}{0.0}
\rfDef{yo.gainall.lpips.hw}{0.004}
\rfDef{yo.gainall.lpips.wins}{135/140}
\rfDef{yo.gainall.lpips.losses}{5}
\rfDef{yo.gainall.lpips.n}{140}
\rfDef{yo.gainall.lpips.ci}{[\ensuremath{-}0.039, \ensuremath{-}0.032]}
\rfDef{yo.ours.pass1}{24.48}
\rfDef{yo.ours.overtake}{2}
\rfDef{ds.init.psnr}{24.17}
\rfDef{ds.ours.psnr}{27.69}
\rfDef{ds.gain.psnr}{+3.52}
\rfDef{ds.gain.psnr.r1}{3.5}
\rfDef{ds.gain.psnr.hw}{0.17}
\rfDef{ds.gain.psnr.wins}{140/140}
\rfDef{ds.n}{140}
\rfDef{re.rs.n}{\pending{2872}}
\rfDef{re.rs.init}{\pending{29.34}}
\rfDef{re.rs.ours}{\pending{28.60}}
\rfDef{re.rs.own}{\pending{29.68}}
\rfDef{re.rs.vsinit}{\pending{\ensuremath{-}0.74}}
\rfDef{re.rs.vsinit.wins}{\pending{412/2872}}
\rfDef{re.rs.worse}{\pending{2460/2872}}
\rfDef{re.rs.vsown}{\pending{\ensuremath{-}1.08}}
\rfDef{re.ds.n}{\pending{648}}
\rfDef{re.ds.init}{\pending{27.51}}
\rfDef{re.ds.ours}{\pending{27.03}}
\rfDef{re.ds.vsinit}{\pending{\ensuremath{-}0.49}}
\rfDef{re.ds.vsinit.wins}{\pending{225/648}}
\rfDef{re.ds.worse}{\pending{423/648}}
\rfDef{tg.gain}{+3.59}
\rfDef{tg.vs.l2s}{+0.94}
\rfDef{tto.adamcanon.12.lr}{0.1}
\rfDef{tto.adamcanon.12.psnr}{21.87}
\rfDef{tto.adamcanon.12.lpips}{0.280}
\rfDef{tto.adamcanon.12.gap}{+0.85}
\rfDef{tto.adamcanon.12.gap.r1}{0.9}
\rfDef{tto.adamcanon.12.gapwins}{126/127}
\rfDef{tto.bestlpips.name}{Bounded step, no net + cos., 200}
\rfDef{tto.bestlpips.lpips}{\pending{0.246}}
\rfDef{tto.adamcanon.48.lr}{0.03}
\rfDef{tto.adamcanon.48.psnr}{22.33}
\rfDef{tto.adamcanon.48.lpips}{0.252}
\rfDef{tto.adamcanon.48.gap}{+0.39}
\rfDef{tto.adamcanon.48.gap.r1}{0.4}
\rfDef{tto.adamcanon.48.gapwins}{121/127}
\rfDef{tto.adamcanon.200.lr}{\pending{0.01 (cosine)}}
\rfDef{tto.adamcanon.200.psnr}{\pending{22.30}}
\rfDef{tto.adamcanon.200.lpips}{\pending{0.255}}
\rfDef{tto.adamcanon.200.gap}{\pending{+0.42}}
\rfDef{tto.adamcanon.200.gap.r1}{\pending{0.4}}
\rfDef{tto.adamcanon.200.gapwins}{124/127}
\rfDef{tto.adamraw.12.lr}{10}
\rfDef{tto.adamraw.12.psnr}{21.73}
\rfDef{tto.adamraw.12.lpips}{0.282}
\rfDef{tto.adamraw.12.gap}{+0.99}
\rfDef{tto.adamraw.12.gap.r1}{1.0}
\rfDef{tto.adamraw.12.gapwins}{126/127}
\rfDef{tto.adamraw.48.lr}{3}
\rfDef{tto.adamraw.48.psnr}{22.12}
\rfDef{tto.adamraw.48.lpips}{0.256}
\rfDef{tto.adamraw.48.gap}{+0.60}
\rfDef{tto.adamraw.48.gap.r1}{0.6}
\rfDef{tto.adamraw.48.gapwins}{124/127}
\rfDef{tto.adamraw.200.lr}{1 (cosine)}
\rfDef{tto.adamraw.200.psnr}{22.12}
\rfDef{tto.adamraw.200.lpips}{0.258}
\rfDef{tto.adamraw.200.gap}{+0.60}
\rfDef{tto.adamraw.200.gap.r1}{0.6}
\rfDef{tto.adamraw.200.gapwins}{126/127}
\rfDef{tto.bgd.12.lr}{0.05}
\rfDef{tto.bgd.12.psnr}{21.24}
\rfDef{tto.bgd.12.lpips}{0.303}
\rfDef{tto.bgd.12.gap}{+1.48}
\rfDef{tto.bgd.12.gap.r1}{1.5}
\rfDef{tto.bgd.12.gapwins}{126/127}
\rfDef{tto.bgd.48.lr}{0.05}
\rfDef{tto.bgd.48.psnr}{21.88}
\rfDef{tto.bgd.48.lpips}{0.267}
\rfDef{tto.bgd.48.gap}{+0.84}
\rfDef{tto.bgd.48.gap.r1}{0.8}
\rfDef{tto.bgd.48.gapwins}{126/127}
\rfDef{tto.bgd.200.lr}{\pending{0.05 (cosine)}}
\rfDef{tto.bgd.200.psnr}{\pending{22.37}}
\rfDef{tto.bgd.200.lpips}{\pending{0.246}}
\rfDef{tto.bgd.200.gap}{\pending{+0.35}}
\rfDef{tto.bgd.200.gap.r1}{\pending{0.4}}
\rfDef{tto.bgd.200.gapwins}{122/127}
\rfDef{tto.cont.adamcanon.0p01}{+0.71}
\rfDef{tto.cont.adamcanon.0p01.ci}{[+0.58, +0.83]}
\rfDef{tto.cont.adamcanon.0p01.worse}{20/127}
\rfDef{tto.cont.adamcanon.0p01.lr}{0.01}
\rfDef{tto.cont.adamcanon.0p03}{\ensuremath{-}0.19}
\rfDef{tto.cont.adamcanon.0p03.ci}{[\ensuremath{-}0.28, \ensuremath{-}0.10]}
\rfDef{tto.cont.adamcanon.0p03.worse}{91/127}
\rfDef{tto.cont.adamcanon.0p03.lr}{0.03}
\rfDef{tto.A0vs.adamcanon.12}{+0.16}
\rfDef{tto.A0vs.adamcanon.12.hw}{0.10}
\rfDef{tto.A0vs.adamraw.12}{+0.29}
\rfDef{tto.A0vs.adamraw.12.hw}{0.11}
\rfDef{tto.A0vs.bgd.12}{+0.78}
\rfDef{tto.A0vs.bgd.12.hw}{0.09}
\rfDef{cost.m16.ep79.s}{\pending{1.7}}
\rfDef{cost.m64.ep79.s}{\pending{8.1}}
\rfDef{cost.rs.ep79.s}{\pending{4.6}}
\rfDef{cost.yo.ep79.s}{\pending{6.7}}
\rfDef{cost.tto.adamcanon.s12}{\pending{2.3}}
\rfDef{cost.tto.adamraw.s12}{\pending{0.7}}
\rfDef{cost.tto.bgd.s12}{\pending{2.3}}
\rfDef{tto.best.name}{\pending{Bounded step, no net, 200 evaluations}}
\rfDef{tto.best.family}{\pending{the bounded normalized step with cosine decay}}
\rfDef{tto.best.T}{\pending{200}}
\rfDef{tto.best.psnr}{\pending{22.37}}
\rfDef{tto.best.gap}{\pending{+0.35}}
\rfDef{tto.best.gaphw}{\pending{0.03}}
\rfDef{tto.best.gapwins}{\pending{122/127}}
\rfDef{tto.bestTmax.psnr}{\pending{22.37}}
\rfDef{tto.Tmax}{200}
\rfDef{tto.bestTmax.family}{\pending{the bounded normalized step}}
\rfDef{tto.anyreaches}{no}
\rfDef{abl.A1.b16.psnr}{\ensuremath{-}1.96}
\rfDef{abl.A1.b16.psnr.r1abs}{2.0}
\rfDef{abl.A1.b16.psnr.hw}{0.15}
\rfDef{abl.A1.b16.psnr.ci}{[\ensuremath{-}2.11, \ensuremath{-}1.81]}
\rfDef{abl.A1.b16.psnr.lo}{\ensuremath{-}2.11}
\rfDef{abl.A1.b16.psnr.hi}{\ensuremath{-}1.81}
\rfDef{abl.A1.b16.psnr.neglo}{2.11}
\rfDef{abl.A1.b16.psnr.verdict}{worse}
\rfDef{abl.A1.b16.psnr.n}{127}
\rfDef{abl.A1.b16.psnr.m}{1}
\rfDef{abl.A1.b16.psnr.abs}{20.01}
\rfDef{abl.A1.b16.ssim}{\ensuremath{-}0.092}
\rfDef{abl.A1.b16.ssim.r1abs}{0.1}
\rfDef{abl.A1.b16.ssim.hw}{0.007}
\rfDef{abl.A1.b16.ssim.ci}{[\ensuremath{-}0.099, \ensuremath{-}0.085]}
\rfDef{abl.A1.b16.ssim.lo}{\ensuremath{-}0.099}
\rfDef{abl.A1.b16.ssim.hi}{\ensuremath{-}0.085}
\rfDef{abl.A1.b16.ssim.neglo}{0.099}
\rfDef{abl.A1.b16.ssim.verdict}{worse}
\rfDef{abl.A1.b16.ssim.n}{127}
\rfDef{abl.A1.b16.ssim.m}{1}
\rfDef{abl.A1.b16.ssim.abs}{0.596}
\rfDef{abl.A1.b16.lpips}{+0.112}
\rfDef{abl.A1.b16.lpips.r1abs}{0.1}
\rfDef{abl.A1.b16.lpips.hw}{0.005}
\rfDef{abl.A1.b16.lpips.ci}{[+0.107, +0.117]}
\rfDef{abl.A1.b16.lpips.lo}{+0.107}
\rfDef{abl.A1.b16.lpips.hi}{+0.117}
\rfDef{abl.A1.b16.lpips.neglo}{\ensuremath{-}0.107}
\rfDef{abl.A1.b16.lpips.verdict}{worse}
\rfDef{abl.A1.b16.lpips.n}{127}
\rfDef{abl.A1.b16.lpips.m}{1}
\rfDef{abl.A1.b16.lpips.abs}{0.378}
\rfDef{abl.A1.b16ref.psnr}{\ensuremath{-}2.09}
\rfDef{abl.A1.b16ref.psnr.r1abs}{2.1}
\rfDef{abl.A1.b16ref.psnr.hw}{0.15}
\rfDef{abl.A1.b16ref.psnr.ci}{[\ensuremath{-}2.25, \ensuremath{-}1.94]}
\rfDef{abl.A1.b16ref.psnr.lo}{\ensuremath{-}2.25}
\rfDef{abl.A1.b16ref.psnr.hi}{\ensuremath{-}1.94}
\rfDef{abl.A1.b16ref.psnr.neglo}{2.25}
\rfDef{abl.A1.b16ref.psnr.verdict}{worse}
\rfDef{abl.A1.b16ref.psnr.n}{127}
\rfDef{abl.A1.b16ref.psnr.m}{1}
\rfDef{abl.A1.b16ref.psnr.abs}{19.80}
\rfDef{abl.A1.b16ref.ssim}{\ensuremath{-}0.096}
\rfDef{abl.A1.b16ref.ssim.r1abs}{0.1}
\rfDef{abl.A1.b16ref.ssim.hw}{0.007}
\rfDef{abl.A1.b16ref.ssim.ci}{[\ensuremath{-}0.103, \ensuremath{-}0.089]}
\rfDef{abl.A1.b16ref.ssim.lo}{\ensuremath{-}0.103}
\rfDef{abl.A1.b16ref.ssim.hi}{\ensuremath{-}0.089}
\rfDef{abl.A1.b16ref.ssim.neglo}{0.103}
\rfDef{abl.A1.b16ref.ssim.verdict}{worse}
\rfDef{abl.A1.b16ref.ssim.n}{127}
\rfDef{abl.A1.b16ref.ssim.m}{1}
\rfDef{abl.A1.b16ref.ssim.abs}{0.589}
\rfDef{abl.A1.b16ref.lpips}{+0.114}
\rfDef{abl.A1.b16ref.lpips.r1abs}{0.1}
\rfDef{abl.A1.b16ref.lpips.hw}{0.005}
\rfDef{abl.A1.b16ref.lpips.ci}{[+0.108, +0.119]}
\rfDef{abl.A1.b16ref.lpips.lo}{+0.108}
\rfDef{abl.A1.b16ref.lpips.hi}{+0.119}
\rfDef{abl.A1.b16ref.lpips.neglo}{\ensuremath{-}0.108}
\rfDef{abl.A1.b16ref.lpips.verdict}{worse}
\rfDef{abl.A1.b16ref.lpips.n}{127}
\rfDef{abl.A1.b16ref.lpips.m}{1}
\rfDef{abl.A1.b16ref.lpips.abs}{0.381}
\rfDef{abl.A1.b64.psnr}{\ensuremath{-}3.27}
\rfDef{abl.A1.b64.psnr.r1abs}{3.3}
\rfDef{abl.A1.b64.psnr.hw}{0.18}
\rfDef{abl.A1.b64.psnr.ci}{[\ensuremath{-}3.45, \ensuremath{-}3.09]}
\rfDef{abl.A1.b64.psnr.lo}{\ensuremath{-}3.45}
\rfDef{abl.A1.b64.psnr.hi}{\ensuremath{-}3.09}
\rfDef{abl.A1.b64.psnr.neglo}{3.45}
\rfDef{abl.A1.b64.psnr.verdict}{worse}
\rfDef{abl.A1.b64.psnr.n}{127}
\rfDef{abl.A1.b64.psnr.m}{1}
\rfDef{abl.A1.b64.psnr.abs}{19.87}
\rfDef{abl.A1.b64.ssim}{\ensuremath{-}0.137}
\rfDef{abl.A1.b64.ssim.r1abs}{0.1}
\rfDef{abl.A1.b64.ssim.hw}{0.009}
\rfDef{abl.A1.b64.ssim.ci}{[\ensuremath{-}0.146, \ensuremath{-}0.129]}
\rfDef{abl.A1.b64.ssim.lo}{\ensuremath{-}0.146}
\rfDef{abl.A1.b64.ssim.hi}{\ensuremath{-}0.129}
\rfDef{abl.A1.b64.ssim.neglo}{0.146}
\rfDef{abl.A1.b64.ssim.verdict}{worse}
\rfDef{abl.A1.b64.ssim.n}{127}
\rfDef{abl.A1.b64.ssim.m}{1}
\rfDef{abl.A1.b64.ssim.abs}{0.586}
\rfDef{abl.A1.b64.lpips}{+0.157}
\rfDef{abl.A1.b64.lpips.r1abs}{0.2}
\rfDef{abl.A1.b64.lpips.hw}{0.006}
\rfDef{abl.A1.b64.lpips.ci}{[+0.151, +0.163]}
\rfDef{abl.A1.b64.lpips.lo}{+0.151}
\rfDef{abl.A1.b64.lpips.hi}{+0.163}
\rfDef{abl.A1.b64.lpips.neglo}{\ensuremath{-}0.151}
\rfDef{abl.A1.b64.lpips.verdict}{worse}
\rfDef{abl.A1.b64.lpips.n}{127}
\rfDef{abl.A1.b64.lpips.m}{1}
\rfDef{abl.A1.b64.lpips.abs}{0.382}
\rfDef{abl.A1.rs.psnr}{\ensuremath{-}2.42}
\rfDef{abl.A1.rs.psnr.r1abs}{2.4}
\rfDef{abl.A1.rs.psnr.hw}{0.36}
\rfDef{abl.A1.rs.psnr.ci}{[\ensuremath{-}2.78, \ensuremath{-}2.07]}
\rfDef{abl.A1.rs.psnr.lo}{\ensuremath{-}2.78}
\rfDef{abl.A1.rs.psnr.hi}{\ensuremath{-}2.07}
\rfDef{abl.A1.rs.psnr.neglo}{2.78}
\rfDef{abl.A1.rs.psnr.verdict}{worse}
\rfDef{abl.A1.rs.psnr.n}{64}
\rfDef{abl.A1.rs.psnr.m}{1}
\rfDef{abl.A1.rs.psnr.abs}{25.86}
\rfDef{abl.A1.rs.ssim}{\ensuremath{-}0.040}
\rfDef{abl.A1.rs.ssim.r1abs}{0.0}
\rfDef{abl.A1.rs.ssim.hw}{0.008}
\rfDef{abl.A1.rs.ssim.ci}{[\ensuremath{-}0.048, \ensuremath{-}0.032]}
\rfDef{abl.A1.rs.ssim.lo}{\ensuremath{-}0.048}
\rfDef{abl.A1.rs.ssim.hi}{\ensuremath{-}0.032}
\rfDef{abl.A1.rs.ssim.neglo}{0.048}
\rfDef{abl.A1.rs.ssim.verdict}{worse}
\rfDef{abl.A1.rs.ssim.n}{64}
\rfDef{abl.A1.rs.ssim.m}{1}
\rfDef{abl.A1.rs.ssim.abs}{0.847}
\rfDef{abl.A1.rs.lpips}{+0.050}
\rfDef{abl.A1.rs.lpips.r1abs}{0.1}
\rfDef{abl.A1.rs.lpips.hw}{0.005}
\rfDef{abl.A1.rs.lpips.ci}{[+0.045, +0.055]}
\rfDef{abl.A1.rs.lpips.lo}{+0.045}
\rfDef{abl.A1.rs.lpips.hi}{+0.055}
\rfDef{abl.A1.rs.lpips.neglo}{\ensuremath{-}0.045}
\rfDef{abl.A1.rs.lpips.verdict}{worse}
\rfDef{abl.A1.rs.lpips.n}{64}
\rfDef{abl.A1.rs.lpips.m}{1}
\rfDef{abl.A1.rs.lpips.abs}{0.150}
\rfDef{abl.A1.yo.psnr}{\ensuremath{-}2.75}
\rfDef{abl.A1.yo.psnr.r1abs}{2.7}
\rfDef{abl.A1.yo.psnr.hw}{0.30}
\rfDef{abl.A1.yo.psnr.ci}{[\ensuremath{-}3.05, \ensuremath{-}2.45]}
\rfDef{abl.A1.yo.psnr.lo}{\ensuremath{-}3.05}
\rfDef{abl.A1.yo.psnr.hi}{\ensuremath{-}2.45}
\rfDef{abl.A1.yo.psnr.neglo}{3.05}
\rfDef{abl.A1.yo.psnr.verdict}{worse}
\rfDef{abl.A1.yo.psnr.n}{64}
\rfDef{abl.A1.yo.psnr.m}{1}
\rfDef{abl.A1.yo.psnr.abs}{24.12}
\rfDef{abl.A1.yo.ssim}{\ensuremath{-}0.062}
\rfDef{abl.A1.yo.ssim.r1abs}{0.1}
\rfDef{abl.A1.yo.ssim.hw}{0.007}
\rfDef{abl.A1.yo.ssim.ci}{[\ensuremath{-}0.069, \ensuremath{-}0.055]}
\rfDef{abl.A1.yo.ssim.lo}{\ensuremath{-}0.069}
\rfDef{abl.A1.yo.ssim.hi}{\ensuremath{-}0.055}
\rfDef{abl.A1.yo.ssim.neglo}{0.069}
\rfDef{abl.A1.yo.ssim.verdict}{worse}
\rfDef{abl.A1.yo.ssim.n}{64}
\rfDef{abl.A1.yo.ssim.m}{1}
\rfDef{abl.A1.yo.ssim.abs}{0.801}
\rfDef{abl.A1.yo.lpips}{+0.044}
\rfDef{abl.A1.yo.lpips.r1abs}{0.0}
\rfDef{abl.A1.yo.lpips.hw}{0.004}
\rfDef{abl.A1.yo.lpips.ci}{[+0.040, +0.048]}
\rfDef{abl.A1.yo.lpips.lo}{+0.040}
\rfDef{abl.A1.yo.lpips.hi}{+0.048}
\rfDef{abl.A1.yo.lpips.neglo}{\ensuremath{-}0.040}
\rfDef{abl.A1.yo.lpips.verdict}{worse}
\rfDef{abl.A1.yo.lpips.n}{64}
\rfDef{abl.A1.yo.lpips.m}{1}
\rfDef{abl.A1.yo.lpips.abs}{0.153}
\rfDef{abl.F6.b16.psnr}{\ensuremath{-}1.46}
\rfDef{abl.F6.b16.psnr.r1abs}{1.5}
\rfDef{abl.F6.b16.psnr.hw}{0.13}
\rfDef{abl.F6.b16.psnr.ci}{[\ensuremath{-}1.60, \ensuremath{-}1.33]}
\rfDef{abl.F6.b16.psnr.lo}{\ensuremath{-}1.60}
\rfDef{abl.F6.b16.psnr.hi}{\ensuremath{-}1.33}
\rfDef{abl.F6.b16.psnr.neglo}{1.60}
\rfDef{abl.F6.b16.psnr.verdict}{worse}
\rfDef{abl.F6.b16.psnr.n}{127}
\rfDef{abl.F6.b16.psnr.m}{1}
\rfDef{abl.F6.b16.psnr.abs}{20.51}
\rfDef{abl.F6.b16.ssim}{\ensuremath{-}0.076}
\rfDef{abl.F6.b16.ssim.r1abs}{0.1}
\rfDef{abl.F6.b16.ssim.hw}{0.007}
\rfDef{abl.F6.b16.ssim.ci}{[\ensuremath{-}0.083, \ensuremath{-}0.069]}
\rfDef{abl.F6.b16.ssim.lo}{\ensuremath{-}0.083}
\rfDef{abl.F6.b16.ssim.hi}{\ensuremath{-}0.069}
\rfDef{abl.F6.b16.ssim.neglo}{0.083}
\rfDef{abl.F6.b16.ssim.verdict}{worse}
\rfDef{abl.F6.b16.ssim.n}{127}
\rfDef{abl.F6.b16.ssim.m}{1}
\rfDef{abl.F6.b16.ssim.abs}{0.612}
\rfDef{abl.F6.b16.lpips}{+0.084}
\rfDef{abl.F6.b16.lpips.r1abs}{0.1}
\rfDef{abl.F6.b16.lpips.hw}{0.005}
\rfDef{abl.F6.b16.lpips.ci}{[+0.080, +0.089]}
\rfDef{abl.F6.b16.lpips.lo}{+0.080}
\rfDef{abl.F6.b16.lpips.hi}{+0.089}
\rfDef{abl.F6.b16.lpips.neglo}{\ensuremath{-}0.080}
\rfDef{abl.F6.b16.lpips.verdict}{worse}
\rfDef{abl.F6.b16.lpips.n}{127}
\rfDef{abl.F6.b16.lpips.m}{1}
\rfDef{abl.F6.b16.lpips.abs}{0.350}
\rfDef{abl.F6.b16ref.psnr}{\ensuremath{-}1.56}
\rfDef{abl.F6.b16ref.psnr.r1abs}{1.6}
\rfDef{abl.F6.b16ref.psnr.hw}{0.14}
\rfDef{abl.F6.b16ref.psnr.ci}{[\ensuremath{-}1.69, \ensuremath{-}1.42]}
\rfDef{abl.F6.b16ref.psnr.lo}{\ensuremath{-}1.69}
\rfDef{abl.F6.b16ref.psnr.hi}{\ensuremath{-}1.42}
\rfDef{abl.F6.b16ref.psnr.neglo}{1.69}
\rfDef{abl.F6.b16ref.psnr.verdict}{worse}
\rfDef{abl.F6.b16ref.psnr.n}{127}
\rfDef{abl.F6.b16ref.psnr.m}{1}
\rfDef{abl.F6.b16ref.psnr.abs}{20.33}
\rfDef{abl.F6.b16ref.ssim}{\ensuremath{-}0.080}
\rfDef{abl.F6.b16ref.ssim.r1abs}{0.1}
\rfDef{abl.F6.b16ref.ssim.hw}{0.007}
\rfDef{abl.F6.b16ref.ssim.ci}{[\ensuremath{-}0.086, \ensuremath{-}0.073]}
\rfDef{abl.F6.b16ref.ssim.lo}{\ensuremath{-}0.086}
\rfDef{abl.F6.b16ref.ssim.hi}{\ensuremath{-}0.073}
\rfDef{abl.F6.b16ref.ssim.neglo}{0.086}
\rfDef{abl.F6.b16ref.ssim.verdict}{worse}
\rfDef{abl.F6.b16ref.ssim.n}{127}
\rfDef{abl.F6.b16ref.ssim.m}{1}
\rfDef{abl.F6.b16ref.ssim.abs}{0.606}
\rfDef{abl.F6.b16ref.lpips}{+0.085}
\rfDef{abl.F6.b16ref.lpips.r1abs}{0.1}
\rfDef{abl.F6.b16ref.lpips.hw}{0.005}
\rfDef{abl.F6.b16ref.lpips.ci}{[+0.081, +0.090]}
\rfDef{abl.F6.b16ref.lpips.lo}{+0.081}
\rfDef{abl.F6.b16ref.lpips.hi}{+0.090}
\rfDef{abl.F6.b16ref.lpips.neglo}{\ensuremath{-}0.081}
\rfDef{abl.F6.b16ref.lpips.verdict}{worse}
\rfDef{abl.F6.b16ref.lpips.n}{127}
\rfDef{abl.F6.b16ref.lpips.m}{1}
\rfDef{abl.F6.b16ref.lpips.abs}{0.353}
\rfDef{abl.F6.b64.psnr}{\ensuremath{-}2.49}
\rfDef{abl.F6.b64.psnr.r1abs}{2.5}
\rfDef{abl.F6.b64.psnr.hw}{0.17}
\rfDef{abl.F6.b64.psnr.ci}{[\ensuremath{-}2.66, \ensuremath{-}2.33]}
\rfDef{abl.F6.b64.psnr.lo}{\ensuremath{-}2.66}
\rfDef{abl.F6.b64.psnr.hi}{\ensuremath{-}2.33}
\rfDef{abl.F6.b64.psnr.neglo}{2.66}
\rfDef{abl.F6.b64.psnr.verdict}{worse}
\rfDef{abl.F6.b64.psnr.n}{127}
\rfDef{abl.F6.b64.psnr.m}{1}
\rfDef{abl.F6.b64.psnr.abs}{20.65}
\rfDef{abl.F6.b64.ssim}{\ensuremath{-}0.112}
\rfDef{abl.F6.b64.ssim.r1abs}{0.1}
\rfDef{abl.F6.b64.ssim.hw}{0.008}
\rfDef{abl.F6.b64.ssim.ci}{[\ensuremath{-}0.120, \ensuremath{-}0.104]}
\rfDef{abl.F6.b64.ssim.lo}{\ensuremath{-}0.120}
\rfDef{abl.F6.b64.ssim.hi}{\ensuremath{-}0.104}
\rfDef{abl.F6.b64.ssim.neglo}{0.120}
\rfDef{abl.F6.b64.ssim.verdict}{worse}
\rfDef{abl.F6.b64.ssim.n}{127}
\rfDef{abl.F6.b64.ssim.m}{1}
\rfDef{abl.F6.b64.ssim.abs}{0.611}
\rfDef{abl.F6.b64.lpips}{+0.120}
\rfDef{abl.F6.b64.lpips.r1abs}{0.1}
\rfDef{abl.F6.b64.lpips.hw}{0.006}
\rfDef{abl.F6.b64.lpips.ci}{[+0.114, +0.125]}
\rfDef{abl.F6.b64.lpips.lo}{+0.114}
\rfDef{abl.F6.b64.lpips.hi}{+0.125}
\rfDef{abl.F6.b64.lpips.neglo}{\ensuremath{-}0.114}
\rfDef{abl.F6.b64.lpips.verdict}{worse}
\rfDef{abl.F6.b64.lpips.n}{127}
\rfDef{abl.F6.b64.lpips.m}{1}
\rfDef{abl.F6.b64.lpips.abs}{0.345}
\rfDef{abl.F6.rs.psnr}{\ensuremath{-}1.88}
\rfDef{abl.F6.rs.psnr.r1abs}{1.9}
\rfDef{abl.F6.rs.psnr.hw}{0.35}
\rfDef{abl.F6.rs.psnr.ci}{[\ensuremath{-}2.24, \ensuremath{-}1.53]}
\rfDef{abl.F6.rs.psnr.lo}{\ensuremath{-}2.24}
\rfDef{abl.F6.rs.psnr.hi}{\ensuremath{-}1.53}
\rfDef{abl.F6.rs.psnr.neglo}{2.24}
\rfDef{abl.F6.rs.psnr.verdict}{worse}
\rfDef{abl.F6.rs.psnr.n}{64}
\rfDef{abl.F6.rs.psnr.m}{1}
\rfDef{abl.F6.rs.psnr.abs}{26.40}
\rfDef{abl.F6.rs.ssim}{\ensuremath{-}0.028}
\rfDef{abl.F6.rs.ssim.r1abs}{0.0}
\rfDef{abl.F6.rs.ssim.hw}{0.008}
\rfDef{abl.F6.rs.ssim.ci}{[\ensuremath{-}0.036, \ensuremath{-}0.020]}
\rfDef{abl.F6.rs.ssim.lo}{\ensuremath{-}0.036}
\rfDef{abl.F6.rs.ssim.hi}{\ensuremath{-}0.020}
\rfDef{abl.F6.rs.ssim.neglo}{0.036}
\rfDef{abl.F6.rs.ssim.verdict}{worse}
\rfDef{abl.F6.rs.ssim.n}{64}
\rfDef{abl.F6.rs.ssim.m}{1}
\rfDef{abl.F6.rs.ssim.abs}{0.858}
\rfDef{abl.F6.rs.lpips}{+0.032}
\rfDef{abl.F6.rs.lpips.r1abs}{0.0}
\rfDef{abl.F6.rs.lpips.hw}{0.004}
\rfDef{abl.F6.rs.lpips.ci}{[+0.027, +0.036]}
\rfDef{abl.F6.rs.lpips.lo}{+0.027}
\rfDef{abl.F6.rs.lpips.hi}{+0.036}
\rfDef{abl.F6.rs.lpips.neglo}{\ensuremath{-}0.027}
\rfDef{abl.F6.rs.lpips.verdict}{worse}
\rfDef{abl.F6.rs.lpips.n}{64}
\rfDef{abl.F6.rs.lpips.m}{1}
\rfDef{abl.F6.rs.lpips.abs}{0.132}
\rfDef{abl.F6.yo.psnr}{\ensuremath{-}2.41}
\rfDef{abl.F6.yo.psnr.r1abs}{2.4}
\rfDef{abl.F6.yo.psnr.hw}{0.32}
\rfDef{abl.F6.yo.psnr.ci}{[\ensuremath{-}2.74, \ensuremath{-}2.09]}
\rfDef{abl.F6.yo.psnr.lo}{\ensuremath{-}2.74}
\rfDef{abl.F6.yo.psnr.hi}{\ensuremath{-}2.09}
\rfDef{abl.F6.yo.psnr.neglo}{2.74}
\rfDef{abl.F6.yo.psnr.verdict}{worse}
\rfDef{abl.F6.yo.psnr.n}{64}
\rfDef{abl.F6.yo.psnr.m}{1}
\rfDef{abl.F6.yo.psnr.abs}{24.46}
\rfDef{abl.F6.yo.ssim}{\ensuremath{-}0.046}
\rfDef{abl.F6.yo.ssim.r1abs}{0.0}
\rfDef{abl.F6.yo.ssim.hw}{0.006}
\rfDef{abl.F6.yo.ssim.ci}{[\ensuremath{-}0.052, \ensuremath{-}0.040]}
\rfDef{abl.F6.yo.ssim.lo}{\ensuremath{-}0.052}
\rfDef{abl.F6.yo.ssim.hi}{\ensuremath{-}0.040}
\rfDef{abl.F6.yo.ssim.neglo}{0.052}
\rfDef{abl.F6.yo.ssim.verdict}{worse}
\rfDef{abl.F6.yo.ssim.n}{64}
\rfDef{abl.F6.yo.ssim.m}{1}
\rfDef{abl.F6.yo.ssim.abs}{0.818}
\rfDef{abl.F6.yo.lpips}{+0.041}
\rfDef{abl.F6.yo.lpips.r1abs}{0.0}
\rfDef{abl.F6.yo.lpips.hw}{0.004}
\rfDef{abl.F6.yo.lpips.ci}{[+0.037, +0.045]}
\rfDef{abl.F6.yo.lpips.lo}{+0.037}
\rfDef{abl.F6.yo.lpips.hi}{+0.045}
\rfDef{abl.F6.yo.lpips.neglo}{\ensuremath{-}0.037}
\rfDef{abl.F6.yo.lpips.verdict}{worse}
\rfDef{abl.F6.yo.lpips.n}{64}
\rfDef{abl.F6.yo.lpips.m}{1}
\rfDef{abl.F6.yo.lpips.abs}{0.150}
\rfDef{abl.A3.b16.psnr}{\ensuremath{-}2.04}
\rfDef{abl.A3.b16.psnr.r1abs}{2.0}
\rfDef{abl.A3.b16.psnr.hw}{0.15}
\rfDef{abl.A3.b16.psnr.ci}{[\ensuremath{-}2.20, \ensuremath{-}1.89]}
\rfDef{abl.A3.b16.psnr.lo}{\ensuremath{-}2.20}
\rfDef{abl.A3.b16.psnr.hi}{\ensuremath{-}1.89}
\rfDef{abl.A3.b16.psnr.neglo}{2.20}
\rfDef{abl.A3.b16.psnr.verdict}{worse}
\rfDef{abl.A3.b16.psnr.n}{127}
\rfDef{abl.A3.b16.psnr.m}{1}
\rfDef{abl.A3.b16.psnr.abs}{19.93}
\rfDef{abl.A3.b16.ssim}{\ensuremath{-}0.099}
\rfDef{abl.A3.b16.ssim.r1abs}{0.1}
\rfDef{abl.A3.b16.ssim.hw}{0.008}
\rfDef{abl.A3.b16.ssim.ci}{[\ensuremath{-}0.106, \ensuremath{-}0.091]}
\rfDef{abl.A3.b16.ssim.lo}{\ensuremath{-}0.106}
\rfDef{abl.A3.b16.ssim.hi}{\ensuremath{-}0.091}
\rfDef{abl.A3.b16.ssim.neglo}{0.106}
\rfDef{abl.A3.b16.ssim.verdict}{worse}
\rfDef{abl.A3.b16.ssim.n}{127}
\rfDef{abl.A3.b16.ssim.m}{1}
\rfDef{abl.A3.b16.ssim.abs}{0.589}
\rfDef{abl.A3.b16.lpips}{+0.118}
\rfDef{abl.A3.b16.lpips.r1abs}{0.1}
\rfDef{abl.A3.b16.lpips.hw}{0.005}
\rfDef{abl.A3.b16.lpips.ci}{[+0.112, +0.123]}
\rfDef{abl.A3.b16.lpips.lo}{+0.112}
\rfDef{abl.A3.b16.lpips.hi}{+0.123}
\rfDef{abl.A3.b16.lpips.neglo}{\ensuremath{-}0.112}
\rfDef{abl.A3.b16.lpips.verdict}{worse}
\rfDef{abl.A3.b16.lpips.n}{127}
\rfDef{abl.A3.b16.lpips.m}{1}
\rfDef{abl.A3.b16.lpips.abs}{0.384}
\rfDef{abl.A3.b16ref.psnr}{\ensuremath{-}2.18}
\rfDef{abl.A3.b16ref.psnr.r1abs}{2.2}
\rfDef{abl.A3.b16ref.psnr.hw}{0.16}
\rfDef{abl.A3.b16ref.psnr.ci}{[\ensuremath{-}2.34, \ensuremath{-}2.03]}
\rfDef{abl.A3.b16ref.psnr.lo}{\ensuremath{-}2.34}
\rfDef{abl.A3.b16ref.psnr.hi}{\ensuremath{-}2.03}
\rfDef{abl.A3.b16ref.psnr.neglo}{2.34}
\rfDef{abl.A3.b16ref.psnr.verdict}{worse}
\rfDef{abl.A3.b16ref.psnr.n}{127}
\rfDef{abl.A3.b16ref.psnr.m}{1}
\rfDef{abl.A3.b16ref.psnr.abs}{19.71}
\rfDef{abl.A3.b16ref.ssim}{\ensuremath{-}0.104}
\rfDef{abl.A3.b16ref.ssim.r1abs}{0.1}
\rfDef{abl.A3.b16ref.ssim.hw}{0.007}
\rfDef{abl.A3.b16ref.ssim.ci}{[\ensuremath{-}0.111, \ensuremath{-}0.096]}
\rfDef{abl.A3.b16ref.ssim.lo}{\ensuremath{-}0.111}
\rfDef{abl.A3.b16ref.ssim.hi}{\ensuremath{-}0.096}
\rfDef{abl.A3.b16ref.ssim.neglo}{0.111}
\rfDef{abl.A3.b16ref.ssim.verdict}{worse}
\rfDef{abl.A3.b16ref.ssim.n}{127}
\rfDef{abl.A3.b16ref.ssim.m}{1}
\rfDef{abl.A3.b16ref.ssim.abs}{0.582}
\rfDef{abl.A3.b16ref.lpips}{+0.119}
\rfDef{abl.A3.b16ref.lpips.r1abs}{0.1}
\rfDef{abl.A3.b16ref.lpips.hw}{0.005}
\rfDef{abl.A3.b16ref.lpips.ci}{[+0.114, +0.125]}
\rfDef{abl.A3.b16ref.lpips.lo}{+0.114}
\rfDef{abl.A3.b16ref.lpips.hi}{+0.125}
\rfDef{abl.A3.b16ref.lpips.neglo}{\ensuremath{-}0.114}
\rfDef{abl.A3.b16ref.lpips.verdict}{worse}
\rfDef{abl.A3.b16ref.lpips.n}{127}
\rfDef{abl.A3.b16ref.lpips.m}{1}
\rfDef{abl.A3.b16ref.lpips.abs}{0.387}
\rfDef{abl.A3.b64.psnr}{\ensuremath{-}3.40}
\rfDef{abl.A3.b64.psnr.r1abs}{3.4}
\rfDef{abl.A3.b64.psnr.hw}{0.18}
\rfDef{abl.A3.b64.psnr.ci}{[\ensuremath{-}3.58, \ensuremath{-}3.21]}
\rfDef{abl.A3.b64.psnr.lo}{\ensuremath{-}3.58}
\rfDef{abl.A3.b64.psnr.hi}{\ensuremath{-}3.21}
\rfDef{abl.A3.b64.psnr.neglo}{3.58}
\rfDef{abl.A3.b64.psnr.verdict}{worse}
\rfDef{abl.A3.b64.psnr.n}{127}
\rfDef{abl.A3.b64.psnr.m}{1}
\rfDef{abl.A3.b64.psnr.abs}{19.75}
\rfDef{abl.A3.b64.ssim}{\ensuremath{-}0.147}
\rfDef{abl.A3.b64.ssim.r1abs}{0.1}
\rfDef{abl.A3.b64.ssim.hw}{0.009}
\rfDef{abl.A3.b64.ssim.ci}{[\ensuremath{-}0.156, \ensuremath{-}0.138]}
\rfDef{abl.A3.b64.ssim.lo}{\ensuremath{-}0.156}
\rfDef{abl.A3.b64.ssim.hi}{\ensuremath{-}0.138}
\rfDef{abl.A3.b64.ssim.neglo}{0.156}
\rfDef{abl.A3.b64.ssim.verdict}{worse}
\rfDef{abl.A3.b64.ssim.n}{127}
\rfDef{abl.A3.b64.ssim.m}{1}
\rfDef{abl.A3.b64.ssim.abs}{0.576}
\rfDef{abl.A3.b64.lpips}{+0.164}
\rfDef{abl.A3.b64.lpips.r1abs}{0.2}
\rfDef{abl.A3.b64.lpips.hw}{0.006}
\rfDef{abl.A3.b64.lpips.ci}{[+0.158, +0.170]}
\rfDef{abl.A3.b64.lpips.lo}{+0.158}
\rfDef{abl.A3.b64.lpips.hi}{+0.170}
\rfDef{abl.A3.b64.lpips.neglo}{\ensuremath{-}0.158}
\rfDef{abl.A3.b64.lpips.verdict}{worse}
\rfDef{abl.A3.b64.lpips.n}{127}
\rfDef{abl.A3.b64.lpips.m}{1}
\rfDef{abl.A3.b64.lpips.abs}{0.389}
\rfDef{abl.A3.rs.psnr}{\ensuremath{-}2.30}
\rfDef{abl.A3.rs.psnr.r1abs}{2.3}
\rfDef{abl.A3.rs.psnr.hw}{0.36}
\rfDef{abl.A3.rs.psnr.ci}{[\ensuremath{-}2.65, \ensuremath{-}1.94]}
\rfDef{abl.A3.rs.psnr.lo}{\ensuremath{-}2.65}
\rfDef{abl.A3.rs.psnr.hi}{\ensuremath{-}1.94}
\rfDef{abl.A3.rs.psnr.neglo}{2.65}
\rfDef{abl.A3.rs.psnr.verdict}{worse}
\rfDef{abl.A3.rs.psnr.n}{64}
\rfDef{abl.A3.rs.psnr.m}{1}
\rfDef{abl.A3.rs.psnr.abs}{25.99}
\rfDef{abl.A3.rs.ssim}{\ensuremath{-}0.033}
\rfDef{abl.A3.rs.ssim.r1abs}{0.0}
\rfDef{abl.A3.rs.ssim.hw}{0.008}
\rfDef{abl.A3.rs.ssim.ci}{[\ensuremath{-}0.041, \ensuremath{-}0.026]}
\rfDef{abl.A3.rs.ssim.lo}{\ensuremath{-}0.041}
\rfDef{abl.A3.rs.ssim.hi}{\ensuremath{-}0.026}
\rfDef{abl.A3.rs.ssim.neglo}{0.041}
\rfDef{abl.A3.rs.ssim.verdict}{worse}
\rfDef{abl.A3.rs.ssim.n}{64}
\rfDef{abl.A3.rs.ssim.m}{1}
\rfDef{abl.A3.rs.ssim.abs}{0.853}
\rfDef{abl.A3.rs.lpips}{+0.046}
\rfDef{abl.A3.rs.lpips.r1abs}{0.0}
\rfDef{abl.A3.rs.lpips.hw}{0.005}
\rfDef{abl.A3.rs.lpips.ci}{[+0.041, +0.051]}
\rfDef{abl.A3.rs.lpips.lo}{+0.041}
\rfDef{abl.A3.rs.lpips.hi}{+0.051}
\rfDef{abl.A3.rs.lpips.neglo}{\ensuremath{-}0.041}
\rfDef{abl.A3.rs.lpips.verdict}{worse}
\rfDef{abl.A3.rs.lpips.n}{64}
\rfDef{abl.A3.rs.lpips.m}{1}
\rfDef{abl.A3.rs.lpips.abs}{0.146}
\rfDef{abl.A3.yo.psnr}{\ensuremath{-}2.66}
\rfDef{abl.A3.yo.psnr.r1abs}{2.7}
\rfDef{abl.A3.yo.psnr.hw}{0.29}
\rfDef{abl.A3.yo.psnr.ci}{[\ensuremath{-}2.95, \ensuremath{-}2.37]}
\rfDef{abl.A3.yo.psnr.lo}{\ensuremath{-}2.95}
\rfDef{abl.A3.yo.psnr.hi}{\ensuremath{-}2.37}
\rfDef{abl.A3.yo.psnr.neglo}{2.95}
\rfDef{abl.A3.yo.psnr.verdict}{worse}
\rfDef{abl.A3.yo.psnr.n}{64}
\rfDef{abl.A3.yo.psnr.m}{1}
\rfDef{abl.A3.yo.psnr.abs}{24.21}
\rfDef{abl.A3.yo.ssim}{\ensuremath{-}0.058}
\rfDef{abl.A3.yo.ssim.r1abs}{0.1}
\rfDef{abl.A3.yo.ssim.hw}{0.007}
\rfDef{abl.A3.yo.ssim.ci}{[\ensuremath{-}0.065, \ensuremath{-}0.051]}
\rfDef{abl.A3.yo.ssim.lo}{\ensuremath{-}0.065}
\rfDef{abl.A3.yo.ssim.hi}{\ensuremath{-}0.051}
\rfDef{abl.A3.yo.ssim.neglo}{0.065}
\rfDef{abl.A3.yo.ssim.verdict}{worse}
\rfDef{abl.A3.yo.ssim.n}{64}
\rfDef{abl.A3.yo.ssim.m}{1}
\rfDef{abl.A3.yo.ssim.abs}{0.805}
\rfDef{abl.A3.yo.lpips}{+0.041}
\rfDef{abl.A3.yo.lpips.r1abs}{0.0}
\rfDef{abl.A3.yo.lpips.hw}{0.004}
\rfDef{abl.A3.yo.lpips.ci}{[+0.037, +0.045]}
\rfDef{abl.A3.yo.lpips.lo}{+0.037}
\rfDef{abl.A3.yo.lpips.hi}{+0.045}
\rfDef{abl.A3.yo.lpips.neglo}{\ensuremath{-}0.037}
\rfDef{abl.A3.yo.lpips.verdict}{worse}
\rfDef{abl.A3.yo.lpips.n}{64}
\rfDef{abl.A3.yo.lpips.m}{1}
\rfDef{abl.A3.yo.lpips.abs}{0.149}
\rfDef{abl.A2.b16.psnr}{\ensuremath{-}0.04}
\rfDef{abl.A2.b16.psnr.r1abs}{0.0}
\rfDef{abl.A2.b16.psnr.hw}{0.09}
\rfDef{abl.A2.b16.psnr.ci}{[\ensuremath{-}0.14, +0.05]}
\rfDef{abl.A2.b16.psnr.lo}{\ensuremath{-}0.14}
\rfDef{abl.A2.b16.psnr.hi}{+0.05}
\rfDef{abl.A2.b16.psnr.neglo}{0.14}
\rfDef{abl.A2.b16.psnr.verdict}{inconclusive}
\rfDef{abl.A2.b16.psnr.n}{127}
\rfDef{abl.A2.b16.psnr.m}{3}
\rfDef{abl.A2.b16.psnr.abs}{21.98}
\rfDef{abl.A2.b16.ssim}{\ensuremath{-}0.003}
\rfDef{abl.A2.b16.ssim.r1abs}{0.0}
\rfDef{abl.A2.b16.ssim.hw}{0.005}
\rfDef{abl.A2.b16.ssim.ci}{[\ensuremath{-}0.008, +0.003]}
\rfDef{abl.A2.b16.ssim.lo}{\ensuremath{-}0.008}
\rfDef{abl.A2.b16.ssim.hi}{+0.003}
\rfDef{abl.A2.b16.ssim.neglo}{0.008}
\rfDef{abl.A2.b16.ssim.verdict}{inconclusive}
\rfDef{abl.A2.b16.ssim.n}{127}
\rfDef{abl.A2.b16.ssim.m}{3}
\rfDef{abl.A2.b16.ssim.abs}{0.689}
\rfDef{abl.A2.b16.lpips}{+0.002}
\rfDef{abl.A2.b16.lpips.r1abs}{0.0}
\rfDef{abl.A2.b16.lpips.hw}{0.003}
\rfDef{abl.A2.b16.lpips.ci}{[\ensuremath{-}0.001, +0.005]}
\rfDef{abl.A2.b16.lpips.lo}{\ensuremath{-}0.001}
\rfDef{abl.A2.b16.lpips.hi}{+0.005}
\rfDef{abl.A2.b16.lpips.neglo}{0.001}
\rfDef{abl.A2.b16.lpips.verdict}{inconclusive}
\rfDef{abl.A2.b16.lpips.n}{127}
\rfDef{abl.A2.b16.lpips.m}{3}
\rfDef{abl.A2.b16.lpips.abs}{0.266}
\rfDef{abl.A2.b16ref.psnr}{\ensuremath{-}0.04}
\rfDef{abl.A2.b16ref.psnr.r1abs}{0.0}
\rfDef{abl.A2.b16ref.psnr.hw}{0.10}
\rfDef{abl.A2.b16ref.psnr.ci}{[\ensuremath{-}0.14, +0.05]}
\rfDef{abl.A2.b16ref.psnr.lo}{\ensuremath{-}0.14}
\rfDef{abl.A2.b16ref.psnr.hi}{+0.05}
\rfDef{abl.A2.b16ref.psnr.neglo}{0.14}
\rfDef{abl.A2.b16ref.psnr.verdict}{inconclusive}
\rfDef{abl.A2.b16ref.psnr.n}{127}
\rfDef{abl.A2.b16ref.psnr.m}{3}
\rfDef{abl.A2.b16ref.psnr.abs}{21.92}
\rfDef{abl.A2.b16ref.ssim}{\ensuremath{-}0.002}
\rfDef{abl.A2.b16ref.ssim.r1abs}{0.0}
\rfDef{abl.A2.b16ref.ssim.hw}{0.005}
\rfDef{abl.A2.b16ref.ssim.ci}{[\ensuremath{-}0.007, +0.002]}
\rfDef{abl.A2.b16ref.ssim.lo}{\ensuremath{-}0.007}
\rfDef{abl.A2.b16ref.ssim.hi}{+0.002}
\rfDef{abl.A2.b16ref.ssim.neglo}{0.007}
\rfDef{abl.A2.b16ref.ssim.verdict}{inconclusive}
\rfDef{abl.A2.b16ref.ssim.n}{127}
\rfDef{abl.A2.b16ref.ssim.m}{3}
\rfDef{abl.A2.b16ref.ssim.abs}{0.687}
\rfDef{abl.A2.b16ref.lpips}{+0.002}
\rfDef{abl.A2.b16ref.lpips.r1abs}{0.0}
\rfDef{abl.A2.b16ref.lpips.hw}{0.004}
\rfDef{abl.A2.b16ref.lpips.ci}{[\ensuremath{-}0.001, +0.006]}
\rfDef{abl.A2.b16ref.lpips.lo}{\ensuremath{-}0.001}
\rfDef{abl.A2.b16ref.lpips.hi}{+0.006}
\rfDef{abl.A2.b16ref.lpips.neglo}{0.001}
\rfDef{abl.A2.b16ref.lpips.verdict}{inconclusive}
\rfDef{abl.A2.b16ref.lpips.n}{127}
\rfDef{abl.A2.b16ref.lpips.m}{3}
\rfDef{abl.A2.b16ref.lpips.abs}{0.268}
\rfDef{abl.A2.b64.psnr}{\ensuremath{-}0.05}
\rfDef{abl.A2.b64.psnr.r1abs}{0.1}
\rfDef{abl.A2.b64.psnr.hw}{0.15}
\rfDef{abl.A2.b64.psnr.ci}{[\ensuremath{-}0.20, +0.10]}
\rfDef{abl.A2.b64.psnr.lo}{\ensuremath{-}0.20}
\rfDef{abl.A2.b64.psnr.hi}{+0.10}
\rfDef{abl.A2.b64.psnr.neglo}{0.20}
\rfDef{abl.A2.b64.psnr.verdict}{inconclusive}
\rfDef{abl.A2.b64.psnr.n}{127}
\rfDef{abl.A2.b64.psnr.m}{3}
\rfDef{abl.A2.b64.psnr.abs}{23.19}
\rfDef{abl.A2.b64.ssim}{\ensuremath{-}0.003}
\rfDef{abl.A2.b64.ssim.r1abs}{0.0}
\rfDef{abl.A2.b64.ssim.hw}{0.006}
\rfDef{abl.A2.b64.ssim.ci}{[\ensuremath{-}0.009, +0.003]}
\rfDef{abl.A2.b64.ssim.lo}{\ensuremath{-}0.009}
\rfDef{abl.A2.b64.ssim.hi}{+0.003}
\rfDef{abl.A2.b64.ssim.neglo}{0.009}
\rfDef{abl.A2.b64.ssim.verdict}{inconclusive}
\rfDef{abl.A2.b64.ssim.n}{127}
\rfDef{abl.A2.b64.ssim.m}{3}
\rfDef{abl.A2.b64.ssim.abs}{0.725}
\rfDef{abl.A2.b64.lpips}{+0.002}
\rfDef{abl.A2.b64.lpips.r1abs}{0.0}
\rfDef{abl.A2.b64.lpips.hw}{0.004}
\rfDef{abl.A2.b64.lpips.ci}{[\ensuremath{-}0.002, +0.007]}
\rfDef{abl.A2.b64.lpips.lo}{\ensuremath{-}0.002}
\rfDef{abl.A2.b64.lpips.hi}{+0.007}
\rfDef{abl.A2.b64.lpips.neglo}{0.002}
\rfDef{abl.A2.b64.lpips.verdict}{inconclusive}
\rfDef{abl.A2.b64.lpips.n}{127}
\rfDef{abl.A2.b64.lpips.m}{3}
\rfDef{abl.A2.b64.lpips.abs}{0.225}
\rfDef{abl.A2.rs.psnr}{+0.08}
\rfDef{abl.A2.rs.psnr.r1abs}{0.1}
\rfDef{abl.A2.rs.psnr.hw}{0.21}
\rfDef{abl.A2.rs.psnr.ci}{[\ensuremath{-}0.14, +0.29]}
\rfDef{abl.A2.rs.psnr.lo}{\ensuremath{-}0.14}
\rfDef{abl.A2.rs.psnr.hi}{+0.29}
\rfDef{abl.A2.rs.psnr.neglo}{0.14}
\rfDef{abl.A2.rs.psnr.verdict}{inconclusive}
\rfDef{abl.A2.rs.psnr.n}{64}
\rfDef{abl.A2.rs.psnr.m}{3}
\rfDef{abl.A2.rs.psnr.abs}{28.59}
\rfDef{abl.A2.rs.ssim}{+0.001}
\rfDef{abl.A2.rs.ssim.r1abs}{0.0}
\rfDef{abl.A2.rs.ssim.hw}{0.005}
\rfDef{abl.A2.rs.ssim.ci}{[\ensuremath{-}0.003, +0.006]}
\rfDef{abl.A2.rs.ssim.lo}{\ensuremath{-}0.003}
\rfDef{abl.A2.rs.ssim.hi}{+0.006}
\rfDef{abl.A2.rs.ssim.neglo}{0.003}
\rfDef{abl.A2.rs.ssim.verdict}{inconclusive}
\rfDef{abl.A2.rs.ssim.n}{64}
\rfDef{abl.A2.rs.ssim.m}{3}
\rfDef{abl.A2.rs.ssim.abs}{0.893}
\rfDef{abl.A2.rs.lpips}{\ensuremath{-}0.001}
\rfDef{abl.A2.rs.lpips.r1abs}{0.0}
\rfDef{abl.A2.rs.lpips.hw}{0.002}
\rfDef{abl.A2.rs.lpips.ci}{[\ensuremath{-}0.003, +0.001]}
\rfDef{abl.A2.rs.lpips.lo}{\ensuremath{-}0.003}
\rfDef{abl.A2.rs.lpips.hi}{+0.001}
\rfDef{abl.A2.rs.lpips.neglo}{0.003}
\rfDef{abl.A2.rs.lpips.verdict}{inconclusive}
\rfDef{abl.A2.rs.lpips.n}{64}
\rfDef{abl.A2.rs.lpips.m}{3}
\rfDef{abl.A2.rs.lpips.abs}{0.097}
\rfDef{abl.A2.yo.psnr}{+0.06}
\rfDef{abl.A2.yo.psnr.r1abs}{0.1}
\rfDef{abl.A2.yo.psnr.hw}{0.11}
\rfDef{abl.A2.yo.psnr.ci}{[\ensuremath{-}0.05, +0.17]}
\rfDef{abl.A2.yo.psnr.lo}{\ensuremath{-}0.05}
\rfDef{abl.A2.yo.psnr.hi}{+0.17}
\rfDef{abl.A2.yo.psnr.neglo}{0.05}
\rfDef{abl.A2.yo.psnr.verdict}{inconclusive}
\rfDef{abl.A2.yo.psnr.n}{64}
\rfDef{abl.A2.yo.psnr.m}{3}
\rfDef{abl.A2.yo.psnr.abs}{27.02}
\rfDef{abl.A2.yo.ssim}{+0.001}
\rfDef{abl.A2.yo.ssim.r1abs}{0.0}
\rfDef{abl.A2.yo.ssim.hw}{0.003}
\rfDef{abl.A2.yo.ssim.ci}{[\ensuremath{-}0.002, +0.004]}
\rfDef{abl.A2.yo.ssim.lo}{\ensuremath{-}0.002}
\rfDef{abl.A2.yo.ssim.hi}{+0.004}
\rfDef{abl.A2.yo.ssim.neglo}{0.002}
\rfDef{abl.A2.yo.ssim.verdict}{inconclusive}
\rfDef{abl.A2.yo.ssim.n}{64}
\rfDef{abl.A2.yo.ssim.m}{3}
\rfDef{abl.A2.yo.ssim.abs}{0.867}
\rfDef{abl.A2.yo.lpips}{\ensuremath{-}0.001}
\rfDef{abl.A2.yo.lpips.r1abs}{0.0}
\rfDef{abl.A2.yo.lpips.hw}{0.002}
\rfDef{abl.A2.yo.lpips.ci}{[\ensuremath{-}0.003, +0.002]}
\rfDef{abl.A2.yo.lpips.lo}{\ensuremath{-}0.003}
\rfDef{abl.A2.yo.lpips.hi}{+0.002}
\rfDef{abl.A2.yo.lpips.neglo}{0.003}
\rfDef{abl.A2.yo.lpips.verdict}{inconclusive}
\rfDef{abl.A2.yo.lpips.n}{64}
\rfDef{abl.A2.yo.lpips.m}{3}
\rfDef{abl.A2.yo.lpips.abs}{0.107}
\rfDef{abl.A2b.b16.psnr}{\ensuremath{-}0.03}
\rfDef{abl.A2b.b16.psnr.r1abs}{0.0}
\rfDef{abl.A2b.b16.psnr.hw}{0.09}
\rfDef{abl.A2b.b16.psnr.ci}{[\ensuremath{-}0.12, +0.07]}
\rfDef{abl.A2b.b16.psnr.lo}{\ensuremath{-}0.12}
\rfDef{abl.A2b.b16.psnr.hi}{+0.07}
\rfDef{abl.A2b.b16.psnr.neglo}{0.12}
\rfDef{abl.A2b.b16.psnr.verdict}{inconclusive}
\rfDef{abl.A2b.b16.psnr.n}{127}
\rfDef{abl.A2b.b16.psnr.m}{1}
\rfDef{abl.A2b.b16.psnr.abs}{21.94}
\rfDef{abl.A2b.b16.ssim}{\ensuremath{-}0.002}
\rfDef{abl.A2b.b16.ssim.r1abs}{0.0}
\rfDef{abl.A2b.b16.ssim.hw}{0.006}
\rfDef{abl.A2b.b16.ssim.ci}{[\ensuremath{-}0.008, +0.004]}
\rfDef{abl.A2b.b16.ssim.lo}{\ensuremath{-}0.008}
\rfDef{abl.A2b.b16.ssim.hi}{+0.004}
\rfDef{abl.A2b.b16.ssim.neglo}{0.008}
\rfDef{abl.A2b.b16.ssim.verdict}{inconclusive}
\rfDef{abl.A2b.b16.ssim.n}{127}
\rfDef{abl.A2b.b16.ssim.m}{1}
\rfDef{abl.A2b.b16.ssim.abs}{0.686}
\rfDef{abl.A2b.b16.lpips}{+0.001}
\rfDef{abl.A2b.b16.lpips.r1abs}{0.0}
\rfDef{abl.A2b.b16.lpips.hw}{0.004}
\rfDef{abl.A2b.b16.lpips.ci}{[\ensuremath{-}0.002, +0.005]}
\rfDef{abl.A2b.b16.lpips.lo}{\ensuremath{-}0.002}
\rfDef{abl.A2b.b16.lpips.hi}{+0.005}
\rfDef{abl.A2b.b16.lpips.neglo}{0.002}
\rfDef{abl.A2b.b16.lpips.verdict}{inconclusive}
\rfDef{abl.A2b.b16.lpips.n}{127}
\rfDef{abl.A2b.b16.lpips.m}{1}
\rfDef{abl.A2b.b16.lpips.abs}{0.267}
\rfDef{abl.A2b.b16ref.psnr}{\ensuremath{-}0.03}
\rfDef{abl.A2b.b16ref.psnr.r1abs}{0.0}
\rfDef{abl.A2b.b16ref.psnr.hw}{0.10}
\rfDef{abl.A2b.b16ref.psnr.ci}{[\ensuremath{-}0.12, +0.07]}
\rfDef{abl.A2b.b16ref.psnr.lo}{\ensuremath{-}0.12}
\rfDef{abl.A2b.b16ref.psnr.hi}{+0.07}
\rfDef{abl.A2b.b16ref.psnr.neglo}{0.12}
\rfDef{abl.A2b.b16ref.psnr.verdict}{inconclusive}
\rfDef{abl.A2b.b16ref.psnr.n}{127}
\rfDef{abl.A2b.b16ref.psnr.m}{1}
\rfDef{abl.A2b.b16ref.psnr.abs}{21.86}
\rfDef{abl.A2b.b16ref.ssim}{\ensuremath{-}0.002}
\rfDef{abl.A2b.b16ref.ssim.r1abs}{0.0}
\rfDef{abl.A2b.b16ref.ssim.hw}{0.006}
\rfDef{abl.A2b.b16ref.ssim.ci}{[\ensuremath{-}0.007, +0.004]}
\rfDef{abl.A2b.b16ref.ssim.lo}{\ensuremath{-}0.007}
\rfDef{abl.A2b.b16ref.ssim.hi}{+0.004}
\rfDef{abl.A2b.b16ref.ssim.neglo}{0.007}
\rfDef{abl.A2b.b16ref.ssim.verdict}{inconclusive}
\rfDef{abl.A2b.b16ref.ssim.n}{127}
\rfDef{abl.A2b.b16ref.ssim.m}{1}
\rfDef{abl.A2b.b16ref.ssim.abs}{0.684}
\rfDef{abl.A2b.b16ref.lpips}{+0.001}
\rfDef{abl.A2b.b16ref.lpips.r1abs}{0.0}
\rfDef{abl.A2b.b16ref.lpips.hw}{0.004}
\rfDef{abl.A2b.b16ref.lpips.ci}{[\ensuremath{-}0.002, +0.005]}
\rfDef{abl.A2b.b16ref.lpips.lo}{\ensuremath{-}0.002}
\rfDef{abl.A2b.b16ref.lpips.hi}{+0.005}
\rfDef{abl.A2b.b16ref.lpips.neglo}{0.002}
\rfDef{abl.A2b.b16ref.lpips.verdict}{inconclusive}
\rfDef{abl.A2b.b16ref.lpips.n}{127}
\rfDef{abl.A2b.b16ref.lpips.m}{1}
\rfDef{abl.A2b.b16ref.lpips.abs}{0.269}
\rfDef{abl.A2b.b64.psnr}{\ensuremath{-}0.02}
\rfDef{abl.A2b.b64.psnr.r1abs}{0.0}
\rfDef{abl.A2b.b64.psnr.hw}{0.14}
\rfDef{abl.A2b.b64.psnr.ci}{[\ensuremath{-}0.16, +0.13]}
\rfDef{abl.A2b.b64.psnr.lo}{\ensuremath{-}0.16}
\rfDef{abl.A2b.b64.psnr.hi}{+0.13}
\rfDef{abl.A2b.b64.psnr.neglo}{0.16}
\rfDef{abl.A2b.b64.psnr.verdict}{inconclusive}
\rfDef{abl.A2b.b64.psnr.n}{127}
\rfDef{abl.A2b.b64.psnr.m}{1}
\rfDef{abl.A2b.b64.psnr.abs}{23.13}
\rfDef{abl.A2b.b64.ssim}{\ensuremath{-}0.001}
\rfDef{abl.A2b.b64.ssim.r1abs}{0.0}
\rfDef{abl.A2b.b64.ssim.hw}{0.007}
\rfDef{abl.A2b.b64.ssim.ci}{[\ensuremath{-}0.008, +0.006]}
\rfDef{abl.A2b.b64.ssim.lo}{\ensuremath{-}0.008}
\rfDef{abl.A2b.b64.ssim.hi}{+0.006}
\rfDef{abl.A2b.b64.ssim.neglo}{0.008}
\rfDef{abl.A2b.b64.ssim.verdict}{inconclusive}
\rfDef{abl.A2b.b64.ssim.n}{127}
\rfDef{abl.A2b.b64.ssim.m}{1}
\rfDef{abl.A2b.b64.ssim.abs}{0.721}
\rfDef{abl.A2b.b64.lpips}{+0.002}
\rfDef{abl.A2b.b64.lpips.r1abs}{0.0}
\rfDef{abl.A2b.b64.lpips.hw}{0.005}
\rfDef{abl.A2b.b64.lpips.ci}{[\ensuremath{-}0.003, +0.006]}
\rfDef{abl.A2b.b64.lpips.lo}{\ensuremath{-}0.003}
\rfDef{abl.A2b.b64.lpips.hi}{+0.006}
\rfDef{abl.A2b.b64.lpips.neglo}{0.003}
\rfDef{abl.A2b.b64.lpips.verdict}{inconclusive}
\rfDef{abl.A2b.b64.lpips.n}{127}
\rfDef{abl.A2b.b64.lpips.m}{1}
\rfDef{abl.A2b.b64.lpips.abs}{0.227}
\rfDef{abl.A2b.rs.psnr}{+0.31}
\rfDef{abl.A2b.rs.psnr.r1abs}{0.3}
\rfDef{abl.A2b.rs.psnr.hw}{0.35}
\rfDef{abl.A2b.rs.psnr.ci}{[\ensuremath{-}0.04, +0.66]}
\rfDef{abl.A2b.rs.psnr.lo}{\ensuremath{-}0.04}
\rfDef{abl.A2b.rs.psnr.hi}{+0.66}
\rfDef{abl.A2b.rs.psnr.neglo}{0.04}
\rfDef{abl.A2b.rs.psnr.verdict}{inconclusive}
\rfDef{abl.A2b.rs.psnr.n}{64}
\rfDef{abl.A2b.rs.psnr.m}{1}
\rfDef{abl.A2b.rs.psnr.abs}{28.59}
\rfDef{abl.A2b.rs.ssim}{+0.007}
\rfDef{abl.A2b.rs.ssim.r1abs}{0.0}
\rfDef{abl.A2b.rs.ssim.hw}{0.008}
\rfDef{abl.A2b.rs.ssim.ci}{[\ensuremath{-}0.001, +0.014]}
\rfDef{abl.A2b.rs.ssim.lo}{\ensuremath{-}0.001}
\rfDef{abl.A2b.rs.ssim.hi}{+0.014}
\rfDef{abl.A2b.rs.ssim.neglo}{0.001}
\rfDef{abl.A2b.rs.ssim.verdict}{inconclusive}
\rfDef{abl.A2b.rs.ssim.n}{64}
\rfDef{abl.A2b.rs.ssim.m}{1}
\rfDef{abl.A2b.rs.ssim.abs}{0.893}
\rfDef{abl.A2b.rs.lpips}{\ensuremath{-}0.004}
\rfDef{abl.A2b.rs.lpips.r1abs}{0.0}
\rfDef{abl.A2b.rs.lpips.hw}{0.004}
\rfDef{abl.A2b.rs.lpips.ci}{[\ensuremath{-}0.008, +0.000]}
\rfDef{abl.A2b.rs.lpips.lo}{\ensuremath{-}0.008}
\rfDef{abl.A2b.rs.lpips.hi}{+0.000}
\rfDef{abl.A2b.rs.lpips.neglo}{0.008}
\rfDef{abl.A2b.rs.lpips.verdict}{inconclusive}
\rfDef{abl.A2b.rs.lpips.n}{64}
\rfDef{abl.A2b.rs.lpips.m}{1}
\rfDef{abl.A2b.rs.lpips.abs}{0.096}
\rfDef{abl.A2b.yo.psnr}{+0.13}
\rfDef{abl.A2b.yo.psnr.r1abs}{0.1}
\rfDef{abl.A2b.yo.psnr.hw}{0.19}
\rfDef{abl.A2b.yo.psnr.ci}{[\ensuremath{-}0.06, +0.32]}
\rfDef{abl.A2b.yo.psnr.lo}{\ensuremath{-}0.06}
\rfDef{abl.A2b.yo.psnr.hi}{+0.32}
\rfDef{abl.A2b.yo.psnr.neglo}{0.06}
\rfDef{abl.A2b.yo.psnr.verdict}{inconclusive}
\rfDef{abl.A2b.yo.psnr.n}{64}
\rfDef{abl.A2b.yo.psnr.m}{1}
\rfDef{abl.A2b.yo.psnr.abs}{27.00}
\rfDef{abl.A2b.yo.ssim}{+0.003}
\rfDef{abl.A2b.yo.ssim.r1abs}{0.0}
\rfDef{abl.A2b.yo.ssim.hw}{0.005}
\rfDef{abl.A2b.yo.ssim.ci}{[\ensuremath{-}0.003, +0.008]}
\rfDef{abl.A2b.yo.ssim.lo}{\ensuremath{-}0.003}
\rfDef{abl.A2b.yo.ssim.hi}{+0.008}
\rfDef{abl.A2b.yo.ssim.neglo}{0.003}
\rfDef{abl.A2b.yo.ssim.verdict}{inconclusive}
\rfDef{abl.A2b.yo.ssim.n}{64}
\rfDef{abl.A2b.yo.ssim.m}{1}
\rfDef{abl.A2b.yo.ssim.abs}{0.866}
\rfDef{abl.A2b.yo.lpips}{\ensuremath{-}0.002}
\rfDef{abl.A2b.yo.lpips.r1abs}{0.0}
\rfDef{abl.A2b.yo.lpips.hw}{0.003}
\rfDef{abl.A2b.yo.lpips.ci}{[\ensuremath{-}0.005, +0.001]}
\rfDef{abl.A2b.yo.lpips.lo}{\ensuremath{-}0.005}
\rfDef{abl.A2b.yo.lpips.hi}{+0.001}
\rfDef{abl.A2b.yo.lpips.neglo}{0.005}
\rfDef{abl.A2b.yo.lpips.verdict}{inconclusive}
\rfDef{abl.A2b.yo.lpips.n}{64}
\rfDef{abl.A2b.yo.lpips.m}{1}
\rfDef{abl.A2b.yo.lpips.abs}{0.107}
\rfDef{abl.A9.b16.psnr}{\ensuremath{-}0.02}
\rfDef{abl.A9.b16.ssim}{\ensuremath{-}0.001}
\rfDef{abl.A9.b16.lpips}{+0.001}
\rfDef{abl.A9.b16ref.psnr}{\ensuremath{-}0.02}
\rfDef{abl.A9.b16ref.psnr.r1abs}{0.0}
\rfDef{abl.A9.b16ref.psnr.hw}{0.10}
\rfDef{abl.A9.b16ref.psnr.ci}{[\ensuremath{-}0.12, +0.07]}
\rfDef{abl.A9.b16ref.psnr.lo}{\ensuremath{-}0.12}
\rfDef{abl.A9.b16ref.psnr.hi}{+0.07}
\rfDef{abl.A9.b16ref.psnr.neglo}{0.12}
\rfDef{abl.A9.b16ref.psnr.verdict}{inconclusive}
\rfDef{abl.A9.b16ref.psnr.n}{127}
\rfDef{abl.A9.b16ref.psnr.m}{1}
\rfDef{abl.A9.b16ref.psnr.abs}{21.87}
\rfDef{abl.A9.b16ref.ssim}{\ensuremath{-}0.001}
\rfDef{abl.A9.b16ref.ssim.r1abs}{0.0}
\rfDef{abl.A9.b16ref.ssim.hw}{0.006}
\rfDef{abl.A9.b16ref.ssim.ci}{[\ensuremath{-}0.007, +0.004]}
\rfDef{abl.A9.b16ref.ssim.lo}{\ensuremath{-}0.007}
\rfDef{abl.A9.b16ref.ssim.hi}{+0.004}
\rfDef{abl.A9.b16ref.ssim.neglo}{0.007}
\rfDef{abl.A9.b16ref.ssim.verdict}{inconclusive}
\rfDef{abl.A9.b16ref.ssim.n}{127}
\rfDef{abl.A9.b16ref.ssim.m}{1}
\rfDef{abl.A9.b16ref.ssim.abs}{0.684}
\rfDef{abl.A9.b16ref.lpips}{+0.001}
\rfDef{abl.A9.b16ref.lpips.r1abs}{0.0}
\rfDef{abl.A9.b16ref.lpips.hw}{0.004}
\rfDef{abl.A9.b16ref.lpips.ci}{[\ensuremath{-}0.003, +0.005]}
\rfDef{abl.A9.b16ref.lpips.lo}{\ensuremath{-}0.003}
\rfDef{abl.A9.b16ref.lpips.hi}{+0.005}
\rfDef{abl.A9.b16ref.lpips.neglo}{0.003}
\rfDef{abl.A9.b16ref.lpips.verdict}{inconclusive}
\rfDef{abl.A9.b16ref.lpips.n}{127}
\rfDef{abl.A9.b16ref.lpips.m}{1}
\rfDef{abl.A9.b16ref.lpips.abs}{0.269}
\rfDef{abl.A9.b64.psnr}{\pending{--}}
\rfDef{abl.A9.b64.ssim}{\pending{--}}
\rfDef{abl.A9.b64.lpips}{\pending{--}}
\rfDef{abl.A9.rs.psnr}{+0.14}
\rfDef{abl.A9.rs.psnr.r1abs}{0.1}
\rfDef{abl.A9.rs.psnr.hw}{0.35}
\rfDef{abl.A9.rs.psnr.ci}{[\ensuremath{-}0.20, +0.49]}
\rfDef{abl.A9.rs.psnr.lo}{\ensuremath{-}0.20}
\rfDef{abl.A9.rs.psnr.hi}{+0.49}
\rfDef{abl.A9.rs.psnr.neglo}{0.20}
\rfDef{abl.A9.rs.psnr.verdict}{inconclusive}
\rfDef{abl.A9.rs.psnr.n}{64}
\rfDef{abl.A9.rs.psnr.m}{1}
\rfDef{abl.A9.rs.psnr.abs}{28.43}
\rfDef{abl.A9.rs.ssim}{+0.003}
\rfDef{abl.A9.rs.ssim.r1abs}{0.0}
\rfDef{abl.A9.rs.ssim.hw}{0.008}
\rfDef{abl.A9.rs.ssim.ci}{[\ensuremath{-}0.004, +0.011]}
\rfDef{abl.A9.rs.ssim.lo}{\ensuremath{-}0.004}
\rfDef{abl.A9.rs.ssim.hi}{+0.011}
\rfDef{abl.A9.rs.ssim.neglo}{0.004}
\rfDef{abl.A9.rs.ssim.verdict}{inconclusive}
\rfDef{abl.A9.rs.ssim.n}{64}
\rfDef{abl.A9.rs.ssim.m}{1}
\rfDef{abl.A9.rs.ssim.abs}{0.890}
\rfDef{abl.A9.rs.lpips}{\ensuremath{-}0.002}
\rfDef{abl.A9.rs.lpips.r1abs}{0.0}
\rfDef{abl.A9.rs.lpips.hw}{0.004}
\rfDef{abl.A9.rs.lpips.ci}{[\ensuremath{-}0.006, +0.002]}
\rfDef{abl.A9.rs.lpips.lo}{\ensuremath{-}0.006}
\rfDef{abl.A9.rs.lpips.hi}{+0.002}
\rfDef{abl.A9.rs.lpips.neglo}{0.006}
\rfDef{abl.A9.rs.lpips.verdict}{inconclusive}
\rfDef{abl.A9.rs.lpips.n}{64}
\rfDef{abl.A9.rs.lpips.m}{1}
\rfDef{abl.A9.rs.lpips.abs}{0.098}
\rfDef{abl.A9.yo.psnr}{\ensuremath{-}0.07}
\rfDef{abl.A9.yo.psnr.r1abs}{0.1}
\rfDef{abl.A9.yo.psnr.hw}{0.19}
\rfDef{abl.A9.yo.psnr.ci}{[\ensuremath{-}0.26, +0.12]}
\rfDef{abl.A9.yo.psnr.lo}{\ensuremath{-}0.26}
\rfDef{abl.A9.yo.psnr.hi}{+0.12}
\rfDef{abl.A9.yo.psnr.neglo}{0.26}
\rfDef{abl.A9.yo.psnr.verdict}{inconclusive}
\rfDef{abl.A9.yo.psnr.n}{64}
\rfDef{abl.A9.yo.psnr.m}{1}
\rfDef{abl.A9.yo.psnr.abs}{26.80}
\rfDef{abl.A9.yo.ssim}{\ensuremath{-}0.001}
\rfDef{abl.A9.yo.ssim.r1abs}{0.0}
\rfDef{abl.A9.yo.ssim.hw}{0.005}
\rfDef{abl.A9.yo.ssim.ci}{[\ensuremath{-}0.006, +0.004]}
\rfDef{abl.A9.yo.ssim.lo}{\ensuremath{-}0.006}
\rfDef{abl.A9.yo.ssim.hi}{+0.004}
\rfDef{abl.A9.yo.ssim.neglo}{0.006}
\rfDef{abl.A9.yo.ssim.verdict}{inconclusive}
\rfDef{abl.A9.yo.ssim.n}{64}
\rfDef{abl.A9.yo.ssim.m}{1}
\rfDef{abl.A9.yo.ssim.abs}{0.863}
\rfDef{abl.A9.yo.lpips}{+0.002}
\rfDef{abl.A9.yo.lpips.r1abs}{0.0}
\rfDef{abl.A9.yo.lpips.hw}{0.003}
\rfDef{abl.A9.yo.lpips.ci}{[\ensuremath{-}0.001, +0.005]}
\rfDef{abl.A9.yo.lpips.lo}{\ensuremath{-}0.001}
\rfDef{abl.A9.yo.lpips.hi}{+0.005}
\rfDef{abl.A9.yo.lpips.neglo}{0.001}
\rfDef{abl.A9.yo.lpips.verdict}{inconclusive}
\rfDef{abl.A9.yo.lpips.n}{64}
\rfDef{abl.A9.yo.lpips.m}{1}
\rfDef{abl.A9.yo.lpips.abs}{0.111}
\rfDef{abl.A5.b16.psnr}{\ensuremath{-}0.02}
\rfDef{abl.A5.b16.ssim}{\ensuremath{-}0.001}
\rfDef{abl.A5.b16.lpips}{+0.001}
\rfDef{abl.A5.b16ref.psnr}{\ensuremath{-}0.02}
\rfDef{abl.A5.b16ref.ssim}{\ensuremath{-}0.001}
\rfDef{abl.A5.b16ref.lpips}{+0.001}
\rfDef{abl.A5.b64.psnr}{\pending{--}}
\rfDef{abl.A5.b64.ssim}{\pending{--}}
\rfDef{abl.A5.b64.lpips}{\pending{--}}
\rfDef{abl.A5.rs.psnr}{+0.19}
\rfDef{abl.A5.rs.ssim}{+0.004}
\rfDef{abl.A5.rs.lpips}{\ensuremath{-}0.002}
\rfDef{abl.A5.yo.psnr}{\ensuremath{-}0.09}
\rfDef{abl.A5.yo.ssim}{\ensuremath{-}0.001}
\rfDef{abl.A5.yo.lpips}{+0.001}
\rfDef{abl.F5.b16.psnr}{\ensuremath{-}0.39}
\rfDef{abl.F5.b16.psnr.r1abs}{0.4}
\rfDef{abl.F5.b16.psnr.hw}{0.06}
\rfDef{abl.F5.b16.psnr.ci}{[\ensuremath{-}0.45, \ensuremath{-}0.33]}
\rfDef{abl.F5.b16.psnr.lo}{\ensuremath{-}0.45}
\rfDef{abl.F5.b16.psnr.hi}{\ensuremath{-}0.33}
\rfDef{abl.F5.b16.psnr.neglo}{0.45}
\rfDef{abl.F5.b16.psnr.verdict}{worse}
\rfDef{abl.F5.b16.psnr.n}{127}
\rfDef{abl.F5.b16.psnr.m}{3}
\rfDef{abl.F5.b16.psnr.abs}{21.64}
\rfDef{abl.F5.b16.ssim}{\ensuremath{-}0.022}
\rfDef{abl.F5.b16.ssim.r1abs}{0.0}
\rfDef{abl.F5.b16.ssim.hw}{0.004}
\rfDef{abl.F5.b16.ssim.ci}{[\ensuremath{-}0.026, \ensuremath{-}0.018]}
\rfDef{abl.F5.b16.ssim.lo}{\ensuremath{-}0.026}
\rfDef{abl.F5.b16.ssim.hi}{\ensuremath{-}0.018}
\rfDef{abl.F5.b16.ssim.neglo}{0.026}
\rfDef{abl.F5.b16.ssim.verdict}{worse}
\rfDef{abl.F5.b16.ssim.n}{127}
\rfDef{abl.F5.b16.ssim.m}{3}
\rfDef{abl.F5.b16.ssim.abs}{0.670}
\rfDef{abl.F5.b16.lpips}{+0.020}
\rfDef{abl.F5.b16.lpips.r1abs}{0.0}
\rfDef{abl.F5.b16.lpips.hw}{0.003}
\rfDef{abl.F5.b16.lpips.ci}{[+0.017, +0.023]}
\rfDef{abl.F5.b16.lpips.lo}{+0.017}
\rfDef{abl.F5.b16.lpips.hi}{+0.023}
\rfDef{abl.F5.b16.lpips.neglo}{\ensuremath{-}0.017}
\rfDef{abl.F5.b16.lpips.verdict}{worse}
\rfDef{abl.F5.b16.lpips.n}{127}
\rfDef{abl.F5.b16.lpips.m}{3}
\rfDef{abl.F5.b16.lpips.abs}{0.284}
\rfDef{abl.F5.b16ref.psnr}{\ensuremath{-}0.42}
\rfDef{abl.F5.b16ref.psnr.r1abs}{0.4}
\rfDef{abl.F5.b16ref.psnr.hw}{0.07}
\rfDef{abl.F5.b16ref.psnr.ci}{[\ensuremath{-}0.48, \ensuremath{-}0.35]}
\rfDef{abl.F5.b16ref.psnr.lo}{\ensuremath{-}0.48}
\rfDef{abl.F5.b16ref.psnr.hi}{\ensuremath{-}0.35}
\rfDef{abl.F5.b16ref.psnr.neglo}{0.48}
\rfDef{abl.F5.b16ref.psnr.verdict}{worse}
\rfDef{abl.F5.b16ref.psnr.n}{127}
\rfDef{abl.F5.b16ref.psnr.m}{3}
\rfDef{abl.F5.b16ref.psnr.abs}{21.54}
\rfDef{abl.F5.b16ref.ssim}{\ensuremath{-}0.023}
\rfDef{abl.F5.b16ref.ssim.r1abs}{0.0}
\rfDef{abl.F5.b16ref.ssim.hw}{0.004}
\rfDef{abl.F5.b16ref.ssim.ci}{[\ensuremath{-}0.027, \ensuremath{-}0.019]}
\rfDef{abl.F5.b16ref.ssim.lo}{\ensuremath{-}0.027}
\rfDef{abl.F5.b16ref.ssim.hi}{\ensuremath{-}0.019}
\rfDef{abl.F5.b16ref.ssim.neglo}{0.027}
\rfDef{abl.F5.b16ref.ssim.verdict}{worse}
\rfDef{abl.F5.b16ref.ssim.n}{127}
\rfDef{abl.F5.b16ref.ssim.m}{3}
\rfDef{abl.F5.b16ref.ssim.abs}{0.667}
\rfDef{abl.F5.b16ref.lpips}{+0.021}
\rfDef{abl.F5.b16ref.lpips.r1abs}{0.0}
\rfDef{abl.F5.b16ref.lpips.hw}{0.003}
\rfDef{abl.F5.b16ref.lpips.ci}{[+0.018, +0.024]}
\rfDef{abl.F5.b16ref.lpips.lo}{+0.018}
\rfDef{abl.F5.b16ref.lpips.hi}{+0.024}
\rfDef{abl.F5.b16ref.lpips.neglo}{\ensuremath{-}0.018}
\rfDef{abl.F5.b16ref.lpips.verdict}{worse}
\rfDef{abl.F5.b16ref.lpips.n}{127}
\rfDef{abl.F5.b16ref.lpips.m}{3}
\rfDef{abl.F5.b16ref.lpips.abs}{0.286}
\rfDef{abl.F5.b64.psnr}{\ensuremath{-}0.71}
\rfDef{abl.F5.b64.psnr.r1abs}{0.7}
\rfDef{abl.F5.b64.psnr.hw}{0.10}
\rfDef{abl.F5.b64.psnr.ci}{[\ensuremath{-}0.81, \ensuremath{-}0.61]}
\rfDef{abl.F5.b64.psnr.lo}{\ensuremath{-}0.81}
\rfDef{abl.F5.b64.psnr.hi}{\ensuremath{-}0.61}
\rfDef{abl.F5.b64.psnr.neglo}{0.81}
\rfDef{abl.F5.b64.psnr.verdict}{worse}
\rfDef{abl.F5.b64.psnr.n}{127}
\rfDef{abl.F5.b64.psnr.m}{3}
\rfDef{abl.F5.b64.psnr.abs}{22.54}
\rfDef{abl.F5.b64.ssim}{\ensuremath{-}0.033}
\rfDef{abl.F5.b64.ssim.r1abs}{0.0}
\rfDef{abl.F5.b64.ssim.hw}{0.006}
\rfDef{abl.F5.b64.ssim.ci}{[\ensuremath{-}0.038, \ensuremath{-}0.027]}
\rfDef{abl.F5.b64.ssim.lo}{\ensuremath{-}0.038}
\rfDef{abl.F5.b64.ssim.hi}{\ensuremath{-}0.027}
\rfDef{abl.F5.b64.ssim.neglo}{0.038}
\rfDef{abl.F5.b64.ssim.verdict}{worse}
\rfDef{abl.F5.b64.ssim.n}{127}
\rfDef{abl.F5.b64.ssim.m}{3}
\rfDef{abl.F5.b64.ssim.abs}{0.695}
\rfDef{abl.F5.b64.lpips}{+0.028}
\rfDef{abl.F5.b64.lpips.r1abs}{0.0}
\rfDef{abl.F5.b64.lpips.hw}{0.004}
\rfDef{abl.F5.b64.lpips.ci}{[+0.023, +0.032]}
\rfDef{abl.F5.b64.lpips.lo}{+0.023}
\rfDef{abl.F5.b64.lpips.hi}{+0.032}
\rfDef{abl.F5.b64.lpips.neglo}{\ensuremath{-}0.023}
\rfDef{abl.F5.b64.lpips.verdict}{worse}
\rfDef{abl.F5.b64.lpips.n}{127}
\rfDef{abl.F5.b64.lpips.m}{3}
\rfDef{abl.F5.b64.lpips.abs}{0.250}
\rfDef{abl.F5.rs.psnr}{\ensuremath{-}0.47}
\rfDef{abl.F5.rs.psnr.r1abs}{0.5}
\rfDef{abl.F5.rs.psnr.hw}{0.24}
\rfDef{abl.F5.rs.psnr.ci}{[\ensuremath{-}0.71, \ensuremath{-}0.23]}
\rfDef{abl.F5.rs.psnr.lo}{\ensuremath{-}0.71}
\rfDef{abl.F5.rs.psnr.hi}{\ensuremath{-}0.23}
\rfDef{abl.F5.rs.psnr.neglo}{0.71}
\rfDef{abl.F5.rs.psnr.verdict}{worse}
\rfDef{abl.F5.rs.psnr.n}{64}
\rfDef{abl.F5.rs.psnr.m}{3}
\rfDef{abl.F5.rs.psnr.abs}{28.04}
\rfDef{abl.F5.rs.ssim}{\ensuremath{-}0.010}
\rfDef{abl.F5.rs.ssim.r1abs}{0.0}
\rfDef{abl.F5.rs.ssim.hw}{0.005}
\rfDef{abl.F5.rs.ssim.ci}{[\ensuremath{-}0.015, \ensuremath{-}0.006]}
\rfDef{abl.F5.rs.ssim.lo}{\ensuremath{-}0.015}
\rfDef{abl.F5.rs.ssim.hi}{\ensuremath{-}0.006}
\rfDef{abl.F5.rs.ssim.neglo}{0.015}
\rfDef{abl.F5.rs.ssim.verdict}{worse}
\rfDef{abl.F5.rs.ssim.n}{64}
\rfDef{abl.F5.rs.ssim.m}{3}
\rfDef{abl.F5.rs.ssim.abs}{0.882}
\rfDef{abl.F5.rs.lpips}{+0.007}
\rfDef{abl.F5.rs.lpips.r1abs}{0.0}
\rfDef{abl.F5.rs.lpips.hw}{0.003}
\rfDef{abl.F5.rs.lpips.ci}{[+0.004, +0.010]}
\rfDef{abl.F5.rs.lpips.lo}{+0.004}
\rfDef{abl.F5.rs.lpips.hi}{+0.010}
\rfDef{abl.F5.rs.lpips.neglo}{\ensuremath{-}0.004}
\rfDef{abl.F5.rs.lpips.verdict}{worse}
\rfDef{abl.F5.rs.lpips.n}{64}
\rfDef{abl.F5.rs.lpips.m}{3}
\rfDef{abl.F5.rs.lpips.abs}{0.105}
\rfDef{abl.F5.yo.psnr}{\ensuremath{-}0.36}
\rfDef{abl.F5.yo.psnr.r1abs}{0.4}
\rfDef{abl.F5.yo.psnr.hw}{0.15}
\rfDef{abl.F5.yo.psnr.ci}{[\ensuremath{-}0.50, \ensuremath{-}0.21]}
\rfDef{abl.F5.yo.psnr.lo}{\ensuremath{-}0.50}
\rfDef{abl.F5.yo.psnr.hi}{\ensuremath{-}0.21}
\rfDef{abl.F5.yo.psnr.neglo}{0.50}
\rfDef{abl.F5.yo.psnr.verdict}{worse}
\rfDef{abl.F5.yo.psnr.n}{64}
\rfDef{abl.F5.yo.psnr.m}{3}
\rfDef{abl.F5.yo.psnr.abs}{26.61}
\rfDef{abl.F5.yo.ssim}{\ensuremath{-}0.007}
\rfDef{abl.F5.yo.ssim.r1abs}{0.0}
\rfDef{abl.F5.yo.ssim.hw}{0.004}
\rfDef{abl.F5.yo.ssim.ci}{[\ensuremath{-}0.010, \ensuremath{-}0.003]}
\rfDef{abl.F5.yo.ssim.lo}{\ensuremath{-}0.010}
\rfDef{abl.F5.yo.ssim.hi}{\ensuremath{-}0.003}
\rfDef{abl.F5.yo.ssim.neglo}{0.010}
\rfDef{abl.F5.yo.ssim.verdict}{worse}
\rfDef{abl.F5.yo.ssim.n}{64}
\rfDef{abl.F5.yo.ssim.m}{3}
\rfDef{abl.F5.yo.ssim.abs}{0.860}
\rfDef{abl.F5.yo.lpips}{+0.003}
\rfDef{abl.F5.yo.lpips.r1abs}{0.0}
\rfDef{abl.F5.yo.lpips.hw}{0.002}
\rfDef{abl.F5.yo.lpips.ci}{[+0.001, +0.005]}
\rfDef{abl.F5.yo.lpips.lo}{+0.001}
\rfDef{abl.F5.yo.lpips.hi}{+0.005}
\rfDef{abl.F5.yo.lpips.neglo}{\ensuremath{-}0.001}
\rfDef{abl.F5.yo.lpips.verdict}{worse}
\rfDef{abl.F5.yo.lpips.n}{64}
\rfDef{abl.F5.yo.lpips.m}{3}
\rfDef{abl.F5.yo.lpips.abs}{0.111}
\rfDef{abl.F3.b16.psnr}{\ensuremath{-}0.04}
\rfDef{abl.F3.b16.psnr.r1abs}{0.0}
\rfDef{abl.F3.b16.psnr.hw}{0.09}
\rfDef{abl.F3.b16.psnr.ci}{[\ensuremath{-}0.14, +0.05]}
\rfDef{abl.F3.b16.psnr.lo}{\ensuremath{-}0.14}
\rfDef{abl.F3.b16.psnr.hi}{+0.05}
\rfDef{abl.F3.b16.psnr.neglo}{0.14}
\rfDef{abl.F3.b16.psnr.verdict}{inconclusive}
\rfDef{abl.F3.b16.psnr.n}{127}
\rfDef{abl.F3.b16.psnr.m}{1}
\rfDef{abl.F3.b16.psnr.abs}{21.93}
\rfDef{abl.F3.b16.ssim}{\ensuremath{-}0.002}
\rfDef{abl.F3.b16.ssim.r1abs}{0.0}
\rfDef{abl.F3.b16.ssim.hw}{0.006}
\rfDef{abl.F3.b16.ssim.ci}{[\ensuremath{-}0.008, +0.004]}
\rfDef{abl.F3.b16.ssim.lo}{\ensuremath{-}0.008}
\rfDef{abl.F3.b16.ssim.hi}{+0.004}
\rfDef{abl.F3.b16.ssim.neglo}{0.008}
\rfDef{abl.F3.b16.ssim.verdict}{inconclusive}
\rfDef{abl.F3.b16.ssim.n}{127}
\rfDef{abl.F3.b16.ssim.m}{1}
\rfDef{abl.F3.b16.ssim.abs}{0.686}
\rfDef{abl.F3.b16.lpips}{+0.003}
\rfDef{abl.F3.b16.lpips.r1abs}{0.0}
\rfDef{abl.F3.b16.lpips.hw}{0.004}
\rfDef{abl.F3.b16.lpips.ci}{[\ensuremath{-}0.001, +0.006]}
\rfDef{abl.F3.b16.lpips.lo}{\ensuremath{-}0.001}
\rfDef{abl.F3.b16.lpips.hi}{+0.006}
\rfDef{abl.F3.b16.lpips.neglo}{0.001}
\rfDef{abl.F3.b16.lpips.verdict}{inconclusive}
\rfDef{abl.F3.b16.lpips.n}{127}
\rfDef{abl.F3.b16.lpips.m}{1}
\rfDef{abl.F3.b16.lpips.abs}{0.269}
\rfDef{abl.F3.b16ref.psnr}{\ensuremath{-}0.04}
\rfDef{abl.F3.b16ref.psnr.r1abs}{0.0}
\rfDef{abl.F3.b16ref.psnr.hw}{0.10}
\rfDef{abl.F3.b16ref.psnr.ci}{[\ensuremath{-}0.14, +0.05]}
\rfDef{abl.F3.b16ref.psnr.lo}{\ensuremath{-}0.14}
\rfDef{abl.F3.b16ref.psnr.hi}{+0.05}
\rfDef{abl.F3.b16ref.psnr.neglo}{0.14}
\rfDef{abl.F3.b16ref.psnr.verdict}{inconclusive}
\rfDef{abl.F3.b16ref.psnr.n}{127}
\rfDef{abl.F3.b16ref.psnr.m}{1}
\rfDef{abl.F3.b16ref.psnr.abs}{21.85}
\rfDef{abl.F3.b16ref.ssim}{\ensuremath{-}0.002}
\rfDef{abl.F3.b16ref.ssim.r1abs}{0.0}
\rfDef{abl.F3.b16ref.ssim.hw}{0.006}
\rfDef{abl.F3.b16ref.ssim.ci}{[\ensuremath{-}0.008, +0.004]}
\rfDef{abl.F3.b16ref.ssim.lo}{\ensuremath{-}0.008}
\rfDef{abl.F3.b16ref.ssim.hi}{+0.004}
\rfDef{abl.F3.b16ref.ssim.neglo}{0.008}
\rfDef{abl.F3.b16ref.ssim.verdict}{inconclusive}
\rfDef{abl.F3.b16ref.ssim.n}{127}
\rfDef{abl.F3.b16ref.ssim.m}{1}
\rfDef{abl.F3.b16ref.ssim.abs}{0.684}
\rfDef{abl.F3.b16ref.lpips}{+0.003}
\rfDef{abl.F3.b16ref.lpips.r1abs}{0.0}
\rfDef{abl.F3.b16ref.lpips.hw}{0.004}
\rfDef{abl.F3.b16ref.lpips.ci}{[\ensuremath{-}0.001, +0.007]}
\rfDef{abl.F3.b16ref.lpips.lo}{\ensuremath{-}0.001}
\rfDef{abl.F3.b16ref.lpips.hi}{+0.007}
\rfDef{abl.F3.b16ref.lpips.neglo}{0.001}
\rfDef{abl.F3.b16ref.lpips.verdict}{inconclusive}
\rfDef{abl.F3.b16ref.lpips.n}{127}
\rfDef{abl.F3.b16ref.lpips.m}{1}
\rfDef{abl.F3.b16ref.lpips.abs}{0.271}
\rfDef{abl.F3.b64.psnr}{\ensuremath{-}0.15}
\rfDef{abl.F3.b64.psnr.r1abs}{0.1}
\rfDef{abl.F3.b64.psnr.hw}{0.14}
\rfDef{abl.F3.b64.psnr.ci}{[\ensuremath{-}0.29, \ensuremath{-}0.01]}
\rfDef{abl.F3.b64.psnr.lo}{\ensuremath{-}0.29}
\rfDef{abl.F3.b64.psnr.hi}{\ensuremath{-}0.01}
\rfDef{abl.F3.b64.psnr.neglo}{0.29}
\rfDef{abl.F3.b64.psnr.verdict}{worse}
\rfDef{abl.F3.b64.psnr.n}{127}
\rfDef{abl.F3.b64.psnr.m}{1}
\rfDef{abl.F3.b64.psnr.abs}{23.00}
\rfDef{abl.F3.b64.ssim}{\ensuremath{-}0.007}
\rfDef{abl.F3.b64.ssim.r1abs}{0.0}
\rfDef{abl.F3.b64.ssim.hw}{0.007}
\rfDef{abl.F3.b64.ssim.ci}{[\ensuremath{-}0.014, +0.000]}
\rfDef{abl.F3.b64.ssim.lo}{\ensuremath{-}0.014}
\rfDef{abl.F3.b64.ssim.hi}{+0.000}
\rfDef{abl.F3.b64.ssim.neglo}{0.014}
\rfDef{abl.F3.b64.ssim.verdict}{inconclusive}
\rfDef{abl.F3.b64.ssim.n}{127}
\rfDef{abl.F3.b64.ssim.m}{1}
\rfDef{abl.F3.b64.ssim.abs}{0.716}
\rfDef{abl.F3.b64.lpips}{+0.007}
\rfDef{abl.F3.b64.lpips.r1abs}{0.0}
\rfDef{abl.F3.b64.lpips.hw}{0.005}
\rfDef{abl.F3.b64.lpips.ci}{[+0.002, +0.012]}
\rfDef{abl.F3.b64.lpips.lo}{+0.002}
\rfDef{abl.F3.b64.lpips.hi}{+0.012}
\rfDef{abl.F3.b64.lpips.neglo}{\ensuremath{-}0.002}
\rfDef{abl.F3.b64.lpips.verdict}{worse}
\rfDef{abl.F3.b64.lpips.n}{127}
\rfDef{abl.F3.b64.lpips.m}{1}
\rfDef{abl.F3.b64.lpips.abs}{0.232}
\rfDef{abl.F3.rs.psnr}{\ensuremath{-}0.09}
\rfDef{abl.F3.rs.psnr.r1abs}{0.1}
\rfDef{abl.F3.rs.psnr.hw}{0.35}
\rfDef{abl.F3.rs.psnr.ci}{[\ensuremath{-}0.44, +0.25]}
\rfDef{abl.F3.rs.psnr.lo}{\ensuremath{-}0.44}
\rfDef{abl.F3.rs.psnr.hi}{+0.25}
\rfDef{abl.F3.rs.psnr.neglo}{0.44}
\rfDef{abl.F3.rs.psnr.verdict}{inconclusive}
\rfDef{abl.F3.rs.psnr.n}{64}
\rfDef{abl.F3.rs.psnr.m}{1}
\rfDef{abl.F3.rs.psnr.abs}{28.19}
\rfDef{abl.F3.rs.ssim}{\ensuremath{-}0.001}
\rfDef{abl.F3.rs.ssim.r1abs}{0.0}
\rfDef{abl.F3.rs.ssim.hw}{0.008}
\rfDef{abl.F3.rs.ssim.ci}{[\ensuremath{-}0.009, +0.006]}
\rfDef{abl.F3.rs.ssim.lo}{\ensuremath{-}0.009}
\rfDef{abl.F3.rs.ssim.hi}{+0.006}
\rfDef{abl.F3.rs.ssim.neglo}{0.009}
\rfDef{abl.F3.rs.ssim.verdict}{inconclusive}
\rfDef{abl.F3.rs.ssim.n}{64}
\rfDef{abl.F3.rs.ssim.m}{1}
\rfDef{abl.F3.rs.ssim.abs}{0.885}
\rfDef{abl.F3.rs.lpips}{+0.003}
\rfDef{abl.F3.rs.lpips.r1abs}{0.0}
\rfDef{abl.F3.rs.lpips.hw}{0.004}
\rfDef{abl.F3.rs.lpips.ci}{[\ensuremath{-}0.001, +0.007]}
\rfDef{abl.F3.rs.lpips.lo}{\ensuremath{-}0.001}
\rfDef{abl.F3.rs.lpips.hi}{+0.007}
\rfDef{abl.F3.rs.lpips.neglo}{0.001}
\rfDef{abl.F3.rs.lpips.verdict}{inconclusive}
\rfDef{abl.F3.rs.lpips.n}{64}
\rfDef{abl.F3.rs.lpips.m}{1}
\rfDef{abl.F3.rs.lpips.abs}{0.103}
\rfDef{abl.F3.yo.psnr}{\ensuremath{-}0.10}
\rfDef{abl.F3.yo.psnr.r1abs}{0.1}
\rfDef{abl.F3.yo.psnr.hw}{0.21}
\rfDef{abl.F3.yo.psnr.ci}{[\ensuremath{-}0.30, +0.11]}
\rfDef{abl.F3.yo.psnr.lo}{\ensuremath{-}0.30}
\rfDef{abl.F3.yo.psnr.hi}{+0.11}
\rfDef{abl.F3.yo.psnr.neglo}{0.30}
\rfDef{abl.F3.yo.psnr.verdict}{inconclusive}
\rfDef{abl.F3.yo.psnr.n}{64}
\rfDef{abl.F3.yo.psnr.m}{1}
\rfDef{abl.F3.yo.psnr.abs}{26.78}
\rfDef{abl.F3.yo.ssim}{+0.001}
\rfDef{abl.F3.yo.ssim.r1abs}{0.0}
\rfDef{abl.F3.yo.ssim.hw}{0.005}
\rfDef{abl.F3.yo.ssim.ci}{[\ensuremath{-}0.005, +0.006]}
\rfDef{abl.F3.yo.ssim.lo}{\ensuremath{-}0.005}
\rfDef{abl.F3.yo.ssim.hi}{+0.006}
\rfDef{abl.F3.yo.ssim.neglo}{0.005}
\rfDef{abl.F3.yo.ssim.verdict}{inconclusive}
\rfDef{abl.F3.yo.ssim.n}{64}
\rfDef{abl.F3.yo.ssim.m}{1}
\rfDef{abl.F3.yo.ssim.abs}{0.864}
\rfDef{abl.F3.yo.lpips}{+0.001}
\rfDef{abl.F3.yo.lpips.r1abs}{0.0}
\rfDef{abl.F3.yo.lpips.hw}{0.003}
\rfDef{abl.F3.yo.lpips.ci}{[\ensuremath{-}0.003, +0.004]}
\rfDef{abl.F3.yo.lpips.lo}{\ensuremath{-}0.003}
\rfDef{abl.F3.yo.lpips.hi}{+0.004}
\rfDef{abl.F3.yo.lpips.neglo}{0.003}
\rfDef{abl.F3.yo.lpips.verdict}{inconclusive}
\rfDef{abl.F3.yo.lpips.n}{64}
\rfDef{abl.F3.yo.lpips.m}{1}
\rfDef{abl.F3.yo.lpips.abs}{0.109}
\rfDef{abl.F2.b16.psnr}{+0.01}
\rfDef{abl.F2.b16.psnr.r1abs}{0.0}
\rfDef{abl.F2.b16.psnr.hw}{0.09}
\rfDef{abl.F2.b16.psnr.ci}{[\ensuremath{-}0.08, +0.11]}
\rfDef{abl.F2.b16.psnr.lo}{\ensuremath{-}0.08}
\rfDef{abl.F2.b16.psnr.hi}{+0.11}
\rfDef{abl.F2.b16.psnr.neglo}{0.08}
\rfDef{abl.F2.b16.psnr.verdict}{inconclusive}
\rfDef{abl.F2.b16.psnr.n}{127}
\rfDef{abl.F2.b16.psnr.m}{1}
\rfDef{abl.F2.b16.psnr.abs}{21.98}
\rfDef{abl.F2.b16.ssim}{+0.001}
\rfDef{abl.F2.b16.ssim.r1abs}{0.0}
\rfDef{abl.F2.b16.ssim.hw}{0.006}
\rfDef{abl.F2.b16.ssim.ci}{[\ensuremath{-}0.005, +0.007]}
\rfDef{abl.F2.b16.ssim.lo}{\ensuremath{-}0.005}
\rfDef{abl.F2.b16.ssim.hi}{+0.007}
\rfDef{abl.F2.b16.ssim.neglo}{0.005}
\rfDef{abl.F2.b16.ssim.verdict}{inconclusive}
\rfDef{abl.F2.b16.ssim.n}{127}
\rfDef{abl.F2.b16.ssim.m}{1}
\rfDef{abl.F2.b16.ssim.abs}{0.689}
\rfDef{abl.F2.b16.lpips}{+0.000}
\rfDef{abl.F2.b16.lpips.r1abs}{0.0}
\rfDef{abl.F2.b16.lpips.hw}{0.004}
\rfDef{abl.F2.b16.lpips.ci}{[\ensuremath{-}0.004, +0.003]}
\rfDef{abl.F2.b16.lpips.lo}{\ensuremath{-}0.004}
\rfDef{abl.F2.b16.lpips.hi}{+0.003}
\rfDef{abl.F2.b16.lpips.neglo}{0.004}
\rfDef{abl.F2.b16.lpips.verdict}{inconclusive}
\rfDef{abl.F2.b16.lpips.n}{127}
\rfDef{abl.F2.b16.lpips.m}{1}
\rfDef{abl.F2.b16.lpips.abs}{0.265}
\rfDef{abl.F2.b16ref.psnr}{+0.02}
\rfDef{abl.F2.b16ref.psnr.r1abs}{0.0}
\rfDef{abl.F2.b16ref.psnr.hw}{0.10}
\rfDef{abl.F2.b16ref.psnr.ci}{[\ensuremath{-}0.08, +0.11]}
\rfDef{abl.F2.b16ref.psnr.lo}{\ensuremath{-}0.08}
\rfDef{abl.F2.b16ref.psnr.hi}{+0.11}
\rfDef{abl.F2.b16ref.psnr.neglo}{0.08}
\rfDef{abl.F2.b16ref.psnr.verdict}{inconclusive}
\rfDef{abl.F2.b16ref.psnr.n}{127}
\rfDef{abl.F2.b16ref.psnr.m}{1}
\rfDef{abl.F2.b16ref.psnr.abs}{21.91}
\rfDef{abl.F2.b16ref.ssim}{+0.001}
\rfDef{abl.F2.b16ref.ssim.r1abs}{0.0}
\rfDef{abl.F2.b16ref.ssim.hw}{0.006}
\rfDef{abl.F2.b16ref.ssim.ci}{[\ensuremath{-}0.004, +0.007]}
\rfDef{abl.F2.b16ref.ssim.lo}{\ensuremath{-}0.004}
\rfDef{abl.F2.b16ref.ssim.hi}{+0.007}
\rfDef{abl.F2.b16ref.ssim.neglo}{0.004}
\rfDef{abl.F2.b16ref.ssim.verdict}{inconclusive}
\rfDef{abl.F2.b16ref.ssim.n}{127}
\rfDef{abl.F2.b16ref.ssim.m}{1}
\rfDef{abl.F2.b16ref.ssim.abs}{0.687}
\rfDef{abl.F2.b16ref.lpips}{\ensuremath{-}0.001}
\rfDef{abl.F2.b16ref.lpips.r1abs}{0.0}
\rfDef{abl.F2.b16ref.lpips.hw}{0.004}
\rfDef{abl.F2.b16ref.lpips.ci}{[\ensuremath{-}0.004, +0.003]}
\rfDef{abl.F2.b16ref.lpips.lo}{\ensuremath{-}0.004}
\rfDef{abl.F2.b16ref.lpips.hi}{+0.003}
\rfDef{abl.F2.b16ref.lpips.neglo}{0.004}
\rfDef{abl.F2.b16ref.lpips.verdict}{inconclusive}
\rfDef{abl.F2.b16ref.lpips.n}{127}
\rfDef{abl.F2.b16ref.lpips.m}{1}
\rfDef{abl.F2.b16ref.lpips.abs}{0.267}
\rfDef{abl.F2.b64.psnr}{+0.03}
\rfDef{abl.F2.b64.psnr.r1abs}{0.0}
\rfDef{abl.F2.b64.psnr.hw}{0.14}
\rfDef{abl.F2.b64.psnr.ci}{[\ensuremath{-}0.11, +0.18]}
\rfDef{abl.F2.b64.psnr.lo}{\ensuremath{-}0.11}
\rfDef{abl.F2.b64.psnr.hi}{+0.18}
\rfDef{abl.F2.b64.psnr.neglo}{0.11}
\rfDef{abl.F2.b64.psnr.verdict}{inconclusive}
\rfDef{abl.F2.b64.psnr.n}{127}
\rfDef{abl.F2.b64.psnr.m}{1}
\rfDef{abl.F2.b64.psnr.abs}{23.18}
\rfDef{abl.F2.b64.ssim}{+0.002}
\rfDef{abl.F2.b64.ssim.r1abs}{0.0}
\rfDef{abl.F2.b64.ssim.hw}{0.007}
\rfDef{abl.F2.b64.ssim.ci}{[\ensuremath{-}0.005, +0.009]}
\rfDef{abl.F2.b64.ssim.lo}{\ensuremath{-}0.005}
\rfDef{abl.F2.b64.ssim.hi}{+0.009}
\rfDef{abl.F2.b64.ssim.neglo}{0.005}
\rfDef{abl.F2.b64.ssim.verdict}{inconclusive}
\rfDef{abl.F2.b64.ssim.n}{127}
\rfDef{abl.F2.b64.ssim.m}{1}
\rfDef{abl.F2.b64.ssim.abs}{0.724}
\rfDef{abl.F2.b64.lpips}{\ensuremath{-}0.001}
\rfDef{abl.F2.b64.lpips.r1abs}{0.0}
\rfDef{abl.F2.b64.lpips.hw}{0.005}
\rfDef{abl.F2.b64.lpips.ci}{[\ensuremath{-}0.006, +0.004]}
\rfDef{abl.F2.b64.lpips.lo}{\ensuremath{-}0.006}
\rfDef{abl.F2.b64.lpips.hi}{+0.004}
\rfDef{abl.F2.b64.lpips.neglo}{0.006}
\rfDef{abl.F2.b64.lpips.verdict}{inconclusive}
\rfDef{abl.F2.b64.lpips.n}{127}
\rfDef{abl.F2.b64.lpips.m}{1}
\rfDef{abl.F2.b64.lpips.abs}{0.225}
\rfDef{abl.F2.rs.psnr}{+0.13}
\rfDef{abl.F2.rs.psnr.r1abs}{0.1}
\rfDef{abl.F2.rs.psnr.hw}{0.35}
\rfDef{abl.F2.rs.psnr.ci}{[\ensuremath{-}0.21, +0.48]}
\rfDef{abl.F2.rs.psnr.lo}{\ensuremath{-}0.21}
\rfDef{abl.F2.rs.psnr.hi}{+0.48}
\rfDef{abl.F2.rs.psnr.neglo}{0.21}
\rfDef{abl.F2.rs.psnr.verdict}{inconclusive}
\rfDef{abl.F2.rs.psnr.n}{64}
\rfDef{abl.F2.rs.psnr.m}{1}
\rfDef{abl.F2.rs.psnr.abs}{28.42}
\rfDef{abl.F2.rs.ssim}{+0.003}
\rfDef{abl.F2.rs.ssim.r1abs}{0.0}
\rfDef{abl.F2.rs.ssim.hw}{0.008}
\rfDef{abl.F2.rs.ssim.ci}{[\ensuremath{-}0.005, +0.011]}
\rfDef{abl.F2.rs.ssim.lo}{\ensuremath{-}0.005}
\rfDef{abl.F2.rs.ssim.hi}{+0.011}
\rfDef{abl.F2.rs.ssim.neglo}{0.005}
\rfDef{abl.F2.rs.ssim.verdict}{inconclusive}
\rfDef{abl.F2.rs.ssim.n}{64}
\rfDef{abl.F2.rs.ssim.m}{1}
\rfDef{abl.F2.rs.ssim.abs}{0.890}
\rfDef{abl.F2.rs.lpips}{\ensuremath{-}0.001}
\rfDef{abl.F2.rs.lpips.r1abs}{0.0}
\rfDef{abl.F2.rs.lpips.hw}{0.004}
\rfDef{abl.F2.rs.lpips.ci}{[\ensuremath{-}0.005, +0.004]}
\rfDef{abl.F2.rs.lpips.lo}{\ensuremath{-}0.005}
\rfDef{abl.F2.rs.lpips.hi}{+0.004}
\rfDef{abl.F2.rs.lpips.neglo}{0.005}
\rfDef{abl.F2.rs.lpips.verdict}{inconclusive}
\rfDef{abl.F2.rs.lpips.n}{64}
\rfDef{abl.F2.rs.lpips.m}{1}
\rfDef{abl.F2.rs.lpips.abs}{0.099}
\rfDef{abl.F2.yo.psnr}{\ensuremath{-}0.04}
\rfDef{abl.F2.yo.psnr.r1abs}{0.0}
\rfDef{abl.F2.yo.psnr.hw}{0.19}
\rfDef{abl.F2.yo.psnr.ci}{[\ensuremath{-}0.22, +0.15]}
\rfDef{abl.F2.yo.psnr.lo}{\ensuremath{-}0.22}
\rfDef{abl.F2.yo.psnr.hi}{+0.15}
\rfDef{abl.F2.yo.psnr.neglo}{0.22}
\rfDef{abl.F2.yo.psnr.verdict}{inconclusive}
\rfDef{abl.F2.yo.psnr.n}{64}
\rfDef{abl.F2.yo.psnr.m}{1}
\rfDef{abl.F2.yo.psnr.abs}{26.84}
\rfDef{abl.F2.yo.ssim}{\ensuremath{-}0.001}
\rfDef{abl.F2.yo.ssim.r1abs}{0.0}
\rfDef{abl.F2.yo.ssim.hw}{0.005}
\rfDef{abl.F2.yo.ssim.ci}{[\ensuremath{-}0.006, +0.004]}
\rfDef{abl.F2.yo.ssim.lo}{\ensuremath{-}0.006}
\rfDef{abl.F2.yo.ssim.hi}{+0.004}
\rfDef{abl.F2.yo.ssim.neglo}{0.006}
\rfDef{abl.F2.yo.ssim.verdict}{inconclusive}
\rfDef{abl.F2.yo.ssim.n}{64}
\rfDef{abl.F2.yo.ssim.m}{1}
\rfDef{abl.F2.yo.ssim.abs}{0.863}
\rfDef{abl.F2.yo.lpips}{+0.002}
\rfDef{abl.F2.yo.lpips.r1abs}{0.0}
\rfDef{abl.F2.yo.lpips.hw}{0.003}
\rfDef{abl.F2.yo.lpips.ci}{[\ensuremath{-}0.001, +0.005]}
\rfDef{abl.F2.yo.lpips.lo}{\ensuremath{-}0.001}
\rfDef{abl.F2.yo.lpips.hi}{+0.005}
\rfDef{abl.F2.yo.lpips.neglo}{0.001}
\rfDef{abl.F2.yo.lpips.verdict}{inconclusive}
\rfDef{abl.F2.yo.lpips.n}{64}
\rfDef{abl.F2.yo.lpips.m}{1}
\rfDef{abl.F2.yo.lpips.abs}{0.111}
\rfDef{abl.F4.b16.psnr}{+0.01}
\rfDef{abl.F4.b16.ssim}{+0.001}
\rfDef{abl.F4.b16.lpips}{+0.000}
\rfDef{abl.F4.b16ref.psnr}{+0.02}
\rfDef{abl.F4.b16ref.psnr.r1abs}{0.0}
\rfDef{abl.F4.b16ref.psnr.hw}{0.10}
\rfDef{abl.F4.b16ref.psnr.ci}{[\ensuremath{-}0.08, +0.11]}
\rfDef{abl.F4.b16ref.psnr.lo}{\ensuremath{-}0.08}
\rfDef{abl.F4.b16ref.psnr.hi}{+0.11}
\rfDef{abl.F4.b16ref.psnr.neglo}{0.08}
\rfDef{abl.F4.b16ref.psnr.verdict}{inconclusive}
\rfDef{abl.F4.b16ref.psnr.n}{127}
\rfDef{abl.F4.b16ref.psnr.m}{1}
\rfDef{abl.F4.b16ref.psnr.abs}{21.90}
\rfDef{abl.F4.b16ref.ssim}{+0.001}
\rfDef{abl.F4.b16ref.ssim.r1abs}{0.0}
\rfDef{abl.F4.b16ref.ssim.hw}{0.006}
\rfDef{abl.F4.b16ref.ssim.ci}{[\ensuremath{-}0.005, +0.006]}
\rfDef{abl.F4.b16ref.ssim.lo}{\ensuremath{-}0.005}
\rfDef{abl.F4.b16ref.ssim.hi}{+0.006}
\rfDef{abl.F4.b16ref.ssim.neglo}{0.005}
\rfDef{abl.F4.b16ref.ssim.verdict}{inconclusive}
\rfDef{abl.F4.b16ref.ssim.n}{127}
\rfDef{abl.F4.b16ref.ssim.m}{1}
\rfDef{abl.F4.b16ref.ssim.abs}{0.686}
\rfDef{abl.F4.b16ref.lpips}{+0.000}
\rfDef{abl.F4.b16ref.lpips.r1abs}{0.0}
\rfDef{abl.F4.b16ref.lpips.hw}{0.004}
\rfDef{abl.F4.b16ref.lpips.ci}{[\ensuremath{-}0.004, +0.004]}
\rfDef{abl.F4.b16ref.lpips.lo}{\ensuremath{-}0.004}
\rfDef{abl.F4.b16ref.lpips.hi}{+0.004}
\rfDef{abl.F4.b16ref.lpips.neglo}{0.004}
\rfDef{abl.F4.b16ref.lpips.verdict}{inconclusive}
\rfDef{abl.F4.b16ref.lpips.n}{127}
\rfDef{abl.F4.b16ref.lpips.m}{1}
\rfDef{abl.F4.b16ref.lpips.abs}{0.268}
\rfDef{abl.F4.b64.psnr}{+0.01}
\rfDef{abl.F4.b64.psnr.r1abs}{0.0}
\rfDef{abl.F4.b64.psnr.hw}{0.14}
\rfDef{abl.F4.b64.psnr.ci}{[\ensuremath{-}0.13, +0.16]}
\rfDef{abl.F4.b64.psnr.lo}{\ensuremath{-}0.13}
\rfDef{abl.F4.b64.psnr.hi}{+0.16}
\rfDef{abl.F4.b64.psnr.neglo}{0.13}
\rfDef{abl.F4.b64.psnr.verdict}{inconclusive}
\rfDef{abl.F4.b64.psnr.n}{127}
\rfDef{abl.F4.b64.psnr.m}{1}
\rfDef{abl.F4.b64.psnr.abs}{23.16}
\rfDef{abl.F4.b64.ssim}{+0.000}
\rfDef{abl.F4.b64.ssim.r1abs}{0.0}
\rfDef{abl.F4.b64.ssim.hw}{0.007}
\rfDef{abl.F4.b64.ssim.ci}{[\ensuremath{-}0.007, +0.007]}
\rfDef{abl.F4.b64.ssim.lo}{\ensuremath{-}0.007}
\rfDef{abl.F4.b64.ssim.hi}{+0.007}
\rfDef{abl.F4.b64.ssim.neglo}{0.007}
\rfDef{abl.F4.b64.ssim.verdict}{inconclusive}
\rfDef{abl.F4.b64.ssim.n}{127}
\rfDef{abl.F4.b64.ssim.m}{1}
\rfDef{abl.F4.b64.ssim.abs}{0.723}
\rfDef{abl.F4.b64.lpips}{+0.000}
\rfDef{abl.F4.b64.lpips.r1abs}{0.0}
\rfDef{abl.F4.b64.lpips.hw}{0.005}
\rfDef{abl.F4.b64.lpips.ci}{[\ensuremath{-}0.005, +0.005]}
\rfDef{abl.F4.b64.lpips.lo}{\ensuremath{-}0.005}
\rfDef{abl.F4.b64.lpips.hi}{+0.005}
\rfDef{abl.F4.b64.lpips.neglo}{0.005}
\rfDef{abl.F4.b64.lpips.verdict}{inconclusive}
\rfDef{abl.F4.b64.lpips.n}{127}
\rfDef{abl.F4.b64.lpips.m}{1}
\rfDef{abl.F4.b64.lpips.abs}{0.225}
\rfDef{abl.F4.rs.psnr}{+0.07}
\rfDef{abl.F4.rs.psnr.r1abs}{0.1}
\rfDef{abl.F4.rs.psnr.hw}{0.35}
\rfDef{abl.F4.rs.psnr.ci}{[\ensuremath{-}0.27, +0.42]}
\rfDef{abl.F4.rs.psnr.lo}{\ensuremath{-}0.27}
\rfDef{abl.F4.rs.psnr.hi}{+0.42}
\rfDef{abl.F4.rs.psnr.neglo}{0.27}
\rfDef{abl.F4.rs.psnr.verdict}{inconclusive}
\rfDef{abl.F4.rs.psnr.n}{64}
\rfDef{abl.F4.rs.psnr.m}{1}
\rfDef{abl.F4.rs.psnr.abs}{28.36}
\rfDef{abl.F4.rs.ssim}{+0.002}
\rfDef{abl.F4.rs.ssim.r1abs}{0.0}
\rfDef{abl.F4.rs.ssim.hw}{0.008}
\rfDef{abl.F4.rs.ssim.ci}{[\ensuremath{-}0.006, +0.010]}
\rfDef{abl.F4.rs.ssim.lo}{\ensuremath{-}0.006}
\rfDef{abl.F4.rs.ssim.hi}{+0.010}
\rfDef{abl.F4.rs.ssim.neglo}{0.006}
\rfDef{abl.F4.rs.ssim.verdict}{inconclusive}
\rfDef{abl.F4.rs.ssim.n}{64}
\rfDef{abl.F4.rs.ssim.m}{1}
\rfDef{abl.F4.rs.ssim.abs}{0.889}
\rfDef{abl.F4.rs.lpips}{+0.000}
\rfDef{abl.F4.rs.lpips.r1abs}{0.0}
\rfDef{abl.F4.rs.lpips.hw}{0.004}
\rfDef{abl.F4.rs.lpips.ci}{[\ensuremath{-}0.005, +0.004]}
\rfDef{abl.F4.rs.lpips.lo}{\ensuremath{-}0.005}
\rfDef{abl.F4.rs.lpips.hi}{+0.004}
\rfDef{abl.F4.rs.lpips.neglo}{0.005}
\rfDef{abl.F4.rs.lpips.verdict}{inconclusive}
\rfDef{abl.F4.rs.lpips.n}{64}
\rfDef{abl.F4.rs.lpips.m}{1}
\rfDef{abl.F4.rs.lpips.abs}{0.100}
\rfDef{abl.F4.yo.psnr}{\ensuremath{-}0.09}
\rfDef{abl.F4.yo.psnr.r1abs}{0.1}
\rfDef{abl.F4.yo.psnr.hw}{0.19}
\rfDef{abl.F4.yo.psnr.ci}{[\ensuremath{-}0.28, +0.10]}
\rfDef{abl.F4.yo.psnr.lo}{\ensuremath{-}0.28}
\rfDef{abl.F4.yo.psnr.hi}{+0.10}
\rfDef{abl.F4.yo.psnr.neglo}{0.28}
\rfDef{abl.F4.yo.psnr.verdict}{inconclusive}
\rfDef{abl.F4.yo.psnr.n}{64}
\rfDef{abl.F4.yo.psnr.m}{1}
\rfDef{abl.F4.yo.psnr.abs}{26.78}
\rfDef{abl.F4.yo.ssim}{\ensuremath{-}0.002}
\rfDef{abl.F4.yo.ssim.r1abs}{0.0}
\rfDef{abl.F4.yo.ssim.hw}{0.005}
\rfDef{abl.F4.yo.ssim.ci}{[\ensuremath{-}0.007, +0.003]}
\rfDef{abl.F4.yo.ssim.lo}{\ensuremath{-}0.007}
\rfDef{abl.F4.yo.ssim.hi}{+0.003}
\rfDef{abl.F4.yo.ssim.neglo}{0.007}
\rfDef{abl.F4.yo.ssim.verdict}{inconclusive}
\rfDef{abl.F4.yo.ssim.n}{64}
\rfDef{abl.F4.yo.ssim.m}{1}
\rfDef{abl.F4.yo.ssim.abs}{0.862}
\rfDef{abl.F4.yo.lpips}{+0.002}
\rfDef{abl.F4.yo.lpips.r1abs}{0.0}
\rfDef{abl.F4.yo.lpips.hw}{0.003}
\rfDef{abl.F4.yo.lpips.ci}{[\ensuremath{-}0.001, +0.006]}
\rfDef{abl.F4.yo.lpips.lo}{\ensuremath{-}0.001}
\rfDef{abl.F4.yo.lpips.hi}{+0.006}
\rfDef{abl.F4.yo.lpips.neglo}{0.001}
\rfDef{abl.F4.yo.lpips.verdict}{inconclusive}
\rfDef{abl.F4.yo.lpips.n}{64}
\rfDef{abl.F4.yo.lpips.m}{1}
\rfDef{abl.F4.yo.lpips.abs}{0.111}
\rfDef{abl.F1.b16.psnr}{+0.01}
\rfDef{abl.F1.b16.psnr.r1abs}{0.0}
\rfDef{abl.F1.b16.psnr.hw}{0.09}
\rfDef{abl.F1.b16.psnr.ci}{[\ensuremath{-}0.08, +0.11]}
\rfDef{abl.F1.b16.psnr.lo}{\ensuremath{-}0.08}
\rfDef{abl.F1.b16.psnr.hi}{+0.11}
\rfDef{abl.F1.b16.psnr.neglo}{0.08}
\rfDef{abl.F1.b16.psnr.verdict}{inconclusive}
\rfDef{abl.F1.b16.psnr.n}{127}
\rfDef{abl.F1.b16.psnr.m}{1}
\rfDef{abl.F1.b16.psnr.abs}{21.99}
\rfDef{abl.F1.b16.ssim}{+0.004}
\rfDef{abl.F1.b16.ssim.r1abs}{0.0}
\rfDef{abl.F1.b16.ssim.hw}{0.006}
\rfDef{abl.F1.b16.ssim.ci}{[\ensuremath{-}0.002, +0.010]}
\rfDef{abl.F1.b16.ssim.lo}{\ensuremath{-}0.002}
\rfDef{abl.F1.b16.ssim.hi}{+0.010}
\rfDef{abl.F1.b16.ssim.neglo}{0.002}
\rfDef{abl.F1.b16.ssim.verdict}{inconclusive}
\rfDef{abl.F1.b16.ssim.n}{127}
\rfDef{abl.F1.b16.ssim.m}{1}
\rfDef{abl.F1.b16.ssim.abs}{0.692}
\rfDef{abl.F1.b16.lpips}{+0.043}
\rfDef{abl.F1.b16.lpips.r1abs}{0.0}
\rfDef{abl.F1.b16.lpips.hw}{0.004}
\rfDef{abl.F1.b16.lpips.ci}{[+0.040, +0.047]}
\rfDef{abl.F1.b16.lpips.lo}{+0.040}
\rfDef{abl.F1.b16.lpips.hi}{+0.047}
\rfDef{abl.F1.b16.lpips.neglo}{\ensuremath{-}0.040}
\rfDef{abl.F1.b16.lpips.verdict}{worse}
\rfDef{abl.F1.b16.lpips.n}{127}
\rfDef{abl.F1.b16.lpips.m}{1}
\rfDef{abl.F1.b16.lpips.abs}{0.309}
\rfDef{abl.F1.b16ref.psnr}{+0.07}
\rfDef{abl.F1.b16ref.psnr.r1abs}{0.1}
\rfDef{abl.F1.b16ref.psnr.hw}{0.10}
\rfDef{abl.F1.b16ref.psnr.ci}{[\ensuremath{-}0.03, +0.16]}
\rfDef{abl.F1.b16ref.psnr.lo}{\ensuremath{-}0.03}
\rfDef{abl.F1.b16ref.psnr.hi}{+0.16}
\rfDef{abl.F1.b16ref.psnr.neglo}{0.03}
\rfDef{abl.F1.b16ref.psnr.verdict}{inconclusive}
\rfDef{abl.F1.b16ref.psnr.n}{127}
\rfDef{abl.F1.b16ref.psnr.m}{1}
\rfDef{abl.F1.b16ref.psnr.abs}{21.95}
\rfDef{abl.F1.b16ref.ssim}{+0.007}
\rfDef{abl.F1.b16ref.ssim.r1abs}{0.0}
\rfDef{abl.F1.b16ref.ssim.hw}{0.006}
\rfDef{abl.F1.b16ref.ssim.ci}{[+0.001, +0.012]}
\rfDef{abl.F1.b16ref.ssim.lo}{+0.001}
\rfDef{abl.F1.b16ref.ssim.hi}{+0.012}
\rfDef{abl.F1.b16ref.ssim.neglo}{\ensuremath{-}0.001}
\rfDef{abl.F1.b16ref.ssim.verdict}{better}
\rfDef{abl.F1.b16ref.ssim.n}{127}
\rfDef{abl.F1.b16ref.ssim.m}{1}
\rfDef{abl.F1.b16ref.ssim.abs}{0.692}
\rfDef{abl.F1.b16ref.lpips}{+0.042}
\rfDef{abl.F1.b16ref.lpips.r1abs}{0.0}
\rfDef{abl.F1.b16ref.lpips.hw}{0.004}
\rfDef{abl.F1.b16ref.lpips.ci}{[+0.038, +0.046]}
\rfDef{abl.F1.b16ref.lpips.lo}{+0.038}
\rfDef{abl.F1.b16ref.lpips.hi}{+0.046}
\rfDef{abl.F1.b16ref.lpips.neglo}{\ensuremath{-}0.038}
\rfDef{abl.F1.b16ref.lpips.verdict}{worse}
\rfDef{abl.F1.b16ref.lpips.n}{127}
\rfDef{abl.F1.b16ref.lpips.m}{1}
\rfDef{abl.F1.b16ref.lpips.abs}{0.310}
\rfDef{abl.F1.b64.psnr}{+0.12}
\rfDef{abl.F1.b64.psnr.r1abs}{0.1}
\rfDef{abl.F1.b64.psnr.hw}{0.14}
\rfDef{abl.F1.b64.psnr.ci}{[\ensuremath{-}0.02, +0.26]}
\rfDef{abl.F1.b64.psnr.lo}{\ensuremath{-}0.02}
\rfDef{abl.F1.b64.psnr.hi}{+0.26}
\rfDef{abl.F1.b64.psnr.neglo}{0.02}
\rfDef{abl.F1.b64.psnr.verdict}{inconclusive}
\rfDef{abl.F1.b64.psnr.n}{127}
\rfDef{abl.F1.b64.psnr.m}{1}
\rfDef{abl.F1.b64.psnr.abs}{23.27}
\rfDef{abl.F1.b64.ssim}{+0.008}
\rfDef{abl.F1.b64.ssim.r1abs}{0.0}
\rfDef{abl.F1.b64.ssim.hw}{0.007}
\rfDef{abl.F1.b64.ssim.ci}{[+0.001, +0.015]}
\rfDef{abl.F1.b64.ssim.lo}{+0.001}
\rfDef{abl.F1.b64.ssim.hi}{+0.015}
\rfDef{abl.F1.b64.ssim.neglo}{\ensuremath{-}0.001}
\rfDef{abl.F1.b64.ssim.verdict}{better}
\rfDef{abl.F1.b64.ssim.n}{127}
\rfDef{abl.F1.b64.ssim.m}{1}
\rfDef{abl.F1.b64.ssim.abs}{0.731}
\rfDef{abl.F1.b64.lpips}{+0.067}
\rfDef{abl.F1.b64.lpips.r1abs}{0.1}
\rfDef{abl.F1.b64.lpips.hw}{0.005}
\rfDef{abl.F1.b64.lpips.ci}{[+0.062, +0.072]}
\rfDef{abl.F1.b64.lpips.lo}{+0.062}
\rfDef{abl.F1.b64.lpips.hi}{+0.072}
\rfDef{abl.F1.b64.lpips.neglo}{\ensuremath{-}0.062}
\rfDef{abl.F1.b64.lpips.verdict}{worse}
\rfDef{abl.F1.b64.lpips.n}{127}
\rfDef{abl.F1.b64.lpips.m}{1}
\rfDef{abl.F1.b64.lpips.abs}{0.292}
\rfDef{abl.F1.rs.psnr}{+0.07}
\rfDef{abl.F1.rs.psnr.r1abs}{0.1}
\rfDef{abl.F1.rs.psnr.hw}{0.35}
\rfDef{abl.F1.rs.psnr.ci}{[\ensuremath{-}0.28, +0.41]}
\rfDef{abl.F1.rs.psnr.lo}{\ensuremath{-}0.28}
\rfDef{abl.F1.rs.psnr.hi}{+0.41}
\rfDef{abl.F1.rs.psnr.neglo}{0.28}
\rfDef{abl.F1.rs.psnr.verdict}{inconclusive}
\rfDef{abl.F1.rs.psnr.n}{64}
\rfDef{abl.F1.rs.psnr.m}{1}
\rfDef{abl.F1.rs.psnr.abs}{28.35}
\rfDef{abl.F1.rs.ssim}{+0.003}
\rfDef{abl.F1.rs.ssim.r1abs}{0.0}
\rfDef{abl.F1.rs.ssim.hw}{0.008}
\rfDef{abl.F1.rs.ssim.ci}{[\ensuremath{-}0.005, +0.010]}
\rfDef{abl.F1.rs.ssim.lo}{\ensuremath{-}0.005}
\rfDef{abl.F1.rs.ssim.hi}{+0.010}
\rfDef{abl.F1.rs.ssim.neglo}{0.005}
\rfDef{abl.F1.rs.ssim.verdict}{inconclusive}
\rfDef{abl.F1.rs.ssim.n}{64}
\rfDef{abl.F1.rs.ssim.m}{1}
\rfDef{abl.F1.rs.ssim.abs}{0.889}
\rfDef{abl.F1.rs.lpips}{+0.033}
\rfDef{abl.F1.rs.lpips.r1abs}{0.0}
\rfDef{abl.F1.rs.lpips.hw}{0.005}
\rfDef{abl.F1.rs.lpips.ci}{[+0.029, +0.038]}
\rfDef{abl.F1.rs.lpips.lo}{+0.029}
\rfDef{abl.F1.rs.lpips.hi}{+0.038}
\rfDef{abl.F1.rs.lpips.neglo}{\ensuremath{-}0.029}
\rfDef{abl.F1.rs.lpips.verdict}{worse}
\rfDef{abl.F1.rs.lpips.n}{64}
\rfDef{abl.F1.rs.lpips.m}{1}
\rfDef{abl.F1.rs.lpips.abs}{0.134}
\rfDef{abl.F1.yo.psnr}{\ensuremath{-}0.10}
\rfDef{abl.F1.yo.psnr.r1abs}{0.1}
\rfDef{abl.F1.yo.psnr.hw}{0.19}
\rfDef{abl.F1.yo.psnr.ci}{[\ensuremath{-}0.29, +0.09]}
\rfDef{abl.F1.yo.psnr.lo}{\ensuremath{-}0.29}
\rfDef{abl.F1.yo.psnr.hi}{+0.09}
\rfDef{abl.F1.yo.psnr.neglo}{0.29}
\rfDef{abl.F1.yo.psnr.verdict}{inconclusive}
\rfDef{abl.F1.yo.psnr.n}{64}
\rfDef{abl.F1.yo.psnr.m}{1}
\rfDef{abl.F1.yo.psnr.abs}{26.77}
\rfDef{abl.F1.yo.ssim}{\ensuremath{-}0.003}
\rfDef{abl.F1.yo.ssim.r1abs}{0.0}
\rfDef{abl.F1.yo.ssim.hw}{0.005}
\rfDef{abl.F1.yo.ssim.ci}{[\ensuremath{-}0.008, +0.002]}
\rfDef{abl.F1.yo.ssim.lo}{\ensuremath{-}0.008}
\rfDef{abl.F1.yo.ssim.hi}{+0.002}
\rfDef{abl.F1.yo.ssim.neglo}{0.008}
\rfDef{abl.F1.yo.ssim.verdict}{inconclusive}
\rfDef{abl.F1.yo.ssim.n}{64}
\rfDef{abl.F1.yo.ssim.m}{1}
\rfDef{abl.F1.yo.ssim.abs}{0.861}
\rfDef{abl.F1.yo.lpips}{+0.019}
\rfDef{abl.F1.yo.lpips.r1abs}{0.0}
\rfDef{abl.F1.yo.lpips.hw}{0.004}
\rfDef{abl.F1.yo.lpips.ci}{[+0.015, +0.023]}
\rfDef{abl.F1.yo.lpips.lo}{+0.015}
\rfDef{abl.F1.yo.lpips.hi}{+0.023}
\rfDef{abl.F1.yo.lpips.neglo}{\ensuremath{-}0.015}
\rfDef{abl.F1.yo.lpips.verdict}{worse}
\rfDef{abl.F1.yo.lpips.n}{64}
\rfDef{abl.F1.yo.lpips.m}{1}
\rfDef{abl.F1.yo.lpips.abs}{0.128}
\rfDef{abl.U1.b16.psnr}{+0.00}
\rfDef{abl.U1.b16.psnr.r1abs}{0.0}
\rfDef{abl.U1.b16.psnr.hw}{0.09}
\rfDef{abl.U1.b16.psnr.ci}{[\ensuremath{-}0.10, +0.09]}
\rfDef{abl.U1.b16.psnr.lo}{\ensuremath{-}0.10}
\rfDef{abl.U1.b16.psnr.hi}{+0.09}
\rfDef{abl.U1.b16.psnr.neglo}{0.10}
\rfDef{abl.U1.b16.psnr.verdict}{inconclusive}
\rfDef{abl.U1.b16.psnr.n}{127}
\rfDef{abl.U1.b16.psnr.m}{1}
\rfDef{abl.U1.b16.psnr.abs}{21.97}
\rfDef{abl.U1.b16.ssim}{+0.000}
\rfDef{abl.U1.b16.ssim.r1abs}{0.0}
\rfDef{abl.U1.b16.ssim.hw}{0.006}
\rfDef{abl.U1.b16.ssim.ci}{[\ensuremath{-}0.006, +0.006]}
\rfDef{abl.U1.b16.ssim.lo}{\ensuremath{-}0.006}
\rfDef{abl.U1.b16.ssim.hi}{+0.006}
\rfDef{abl.U1.b16.ssim.neglo}{0.006}
\rfDef{abl.U1.b16.ssim.verdict}{inconclusive}
\rfDef{abl.U1.b16.ssim.n}{127}
\rfDef{abl.U1.b16.ssim.m}{1}
\rfDef{abl.U1.b16.ssim.abs}{0.688}
\rfDef{abl.U1.b16.lpips}{+0.000}
\rfDef{abl.U1.b16.lpips.r1abs}{0.0}
\rfDef{abl.U1.b16.lpips.hw}{0.004}
\rfDef{abl.U1.b16.lpips.ci}{[\ensuremath{-}0.004, +0.003]}
\rfDef{abl.U1.b16.lpips.lo}{\ensuremath{-}0.004}
\rfDef{abl.U1.b16.lpips.hi}{+0.003}
\rfDef{abl.U1.b16.lpips.neglo}{0.004}
\rfDef{abl.U1.b16.lpips.verdict}{inconclusive}
\rfDef{abl.U1.b16.lpips.n}{127}
\rfDef{abl.U1.b16.lpips.m}{1}
\rfDef{abl.U1.b16.lpips.abs}{0.266}
\rfDef{abl.U1.b16ref.psnr}{+0.01}
\rfDef{abl.U1.b16ref.psnr.r1abs}{0.0}
\rfDef{abl.U1.b16ref.psnr.hw}{0.10}
\rfDef{abl.U1.b16ref.psnr.ci}{[\ensuremath{-}0.09, +0.10]}
\rfDef{abl.U1.b16ref.psnr.lo}{\ensuremath{-}0.09}
\rfDef{abl.U1.b16ref.psnr.hi}{+0.10}
\rfDef{abl.U1.b16ref.psnr.neglo}{0.09}
\rfDef{abl.U1.b16ref.psnr.verdict}{inconclusive}
\rfDef{abl.U1.b16ref.psnr.n}{127}
\rfDef{abl.U1.b16ref.psnr.m}{1}
\rfDef{abl.U1.b16ref.psnr.abs}{21.90}
\rfDef{abl.U1.b16ref.ssim}{+0.001}
\rfDef{abl.U1.b16ref.ssim.r1abs}{0.0}
\rfDef{abl.U1.b16ref.ssim.hw}{0.006}
\rfDef{abl.U1.b16ref.ssim.ci}{[\ensuremath{-}0.005, +0.006]}
\rfDef{abl.U1.b16ref.ssim.lo}{\ensuremath{-}0.005}
\rfDef{abl.U1.b16ref.ssim.hi}{+0.006}
\rfDef{abl.U1.b16ref.ssim.neglo}{0.005}
\rfDef{abl.U1.b16ref.ssim.verdict}{inconclusive}
\rfDef{abl.U1.b16ref.ssim.n}{127}
\rfDef{abl.U1.b16ref.ssim.m}{1}
\rfDef{abl.U1.b16ref.ssim.abs}{0.686}
\rfDef{abl.U1.b16ref.lpips}{+0.000}
\rfDef{abl.U1.b16ref.lpips.r1abs}{0.0}
\rfDef{abl.U1.b16ref.lpips.hw}{0.004}
\rfDef{abl.U1.b16ref.lpips.ci}{[\ensuremath{-}0.004, +0.003]}
\rfDef{abl.U1.b16ref.lpips.lo}{\ensuremath{-}0.004}
\rfDef{abl.U1.b16ref.lpips.hi}{+0.003}
\rfDef{abl.U1.b16ref.lpips.neglo}{0.004}
\rfDef{abl.U1.b16ref.lpips.verdict}{inconclusive}
\rfDef{abl.U1.b16ref.lpips.n}{127}
\rfDef{abl.U1.b16ref.lpips.m}{1}
\rfDef{abl.U1.b16ref.lpips.abs}{0.267}
\rfDef{abl.U1.b64.psnr}{+0.01}
\rfDef{abl.U1.b64.psnr.r1abs}{0.0}
\rfDef{abl.U1.b64.psnr.hw}{0.14}
\rfDef{abl.U1.b64.psnr.ci}{[\ensuremath{-}0.14, +0.15]}
\rfDef{abl.U1.b64.psnr.lo}{\ensuremath{-}0.14}
\rfDef{abl.U1.b64.psnr.hi}{+0.15}
\rfDef{abl.U1.b64.psnr.neglo}{0.14}
\rfDef{abl.U1.b64.psnr.verdict}{inconclusive}
\rfDef{abl.U1.b64.psnr.n}{127}
\rfDef{abl.U1.b64.psnr.m}{1}
\rfDef{abl.U1.b64.psnr.abs}{23.15}
\rfDef{abl.U1.b64.ssim}{+0.000}
\rfDef{abl.U1.b64.ssim.r1abs}{0.0}
\rfDef{abl.U1.b64.ssim.hw}{0.007}
\rfDef{abl.U1.b64.ssim.ci}{[\ensuremath{-}0.007, +0.007]}
\rfDef{abl.U1.b64.ssim.lo}{\ensuremath{-}0.007}
\rfDef{abl.U1.b64.ssim.hi}{+0.007}
\rfDef{abl.U1.b64.ssim.neglo}{0.007}
\rfDef{abl.U1.b64.ssim.verdict}{inconclusive}
\rfDef{abl.U1.b64.ssim.n}{127}
\rfDef{abl.U1.b64.ssim.m}{1}
\rfDef{abl.U1.b64.ssim.abs}{0.723}
\rfDef{abl.U1.b64.lpips}{+0.000}
\rfDef{abl.U1.b64.lpips.r1abs}{0.0}
\rfDef{abl.U1.b64.lpips.hw}{0.005}
\rfDef{abl.U1.b64.lpips.ci}{[\ensuremath{-}0.005, +0.005]}
\rfDef{abl.U1.b64.lpips.lo}{\ensuremath{-}0.005}
\rfDef{abl.U1.b64.lpips.hi}{+0.005}
\rfDef{abl.U1.b64.lpips.neglo}{0.005}
\rfDef{abl.U1.b64.lpips.verdict}{inconclusive}
\rfDef{abl.U1.b64.lpips.n}{127}
\rfDef{abl.U1.b64.lpips.m}{1}
\rfDef{abl.U1.b64.lpips.abs}{0.225}
\rfDef{abl.U1.rs.psnr}{+0.04}
\rfDef{abl.U1.rs.psnr.r1abs}{0.0}
\rfDef{abl.U1.rs.psnr.hw}{0.35}
\rfDef{abl.U1.rs.psnr.ci}{[\ensuremath{-}0.31, +0.39]}
\rfDef{abl.U1.rs.psnr.lo}{\ensuremath{-}0.31}
\rfDef{abl.U1.rs.psnr.hi}{+0.39}
\rfDef{abl.U1.rs.psnr.neglo}{0.31}
\rfDef{abl.U1.rs.psnr.verdict}{inconclusive}
\rfDef{abl.U1.rs.psnr.n}{64}
\rfDef{abl.U1.rs.psnr.m}{1}
\rfDef{abl.U1.rs.psnr.abs}{28.32}
\rfDef{abl.U1.rs.ssim}{+0.001}
\rfDef{abl.U1.rs.ssim.r1abs}{0.0}
\rfDef{abl.U1.rs.ssim.hw}{0.008}
\rfDef{abl.U1.rs.ssim.ci}{[\ensuremath{-}0.007, +0.008]}
\rfDef{abl.U1.rs.ssim.lo}{\ensuremath{-}0.007}
\rfDef{abl.U1.rs.ssim.hi}{+0.008}
\rfDef{abl.U1.rs.ssim.neglo}{0.007}
\rfDef{abl.U1.rs.ssim.verdict}{inconclusive}
\rfDef{abl.U1.rs.ssim.n}{64}
\rfDef{abl.U1.rs.ssim.m}{1}
\rfDef{abl.U1.rs.ssim.abs}{0.887}
\rfDef{abl.U1.rs.lpips}{+0.000}
\rfDef{abl.U1.rs.lpips.r1abs}{0.0}
\rfDef{abl.U1.rs.lpips.hw}{0.004}
\rfDef{abl.U1.rs.lpips.ci}{[\ensuremath{-}0.004, +0.004]}
\rfDef{abl.U1.rs.lpips.lo}{\ensuremath{-}0.004}
\rfDef{abl.U1.rs.lpips.hi}{+0.004}
\rfDef{abl.U1.rs.lpips.neglo}{0.004}
\rfDef{abl.U1.rs.lpips.verdict}{inconclusive}
\rfDef{abl.U1.rs.lpips.n}{64}
\rfDef{abl.U1.rs.lpips.m}{1}
\rfDef{abl.U1.rs.lpips.abs}{0.100}
\rfDef{abl.U1.yo.psnr}{\ensuremath{-}0.02}
\rfDef{abl.U1.yo.psnr.r1abs}{0.0}
\rfDef{abl.U1.yo.psnr.hw}{0.19}
\rfDef{abl.U1.yo.psnr.ci}{[\ensuremath{-}0.21, +0.17]}
\rfDef{abl.U1.yo.psnr.lo}{\ensuremath{-}0.21}
\rfDef{abl.U1.yo.psnr.hi}{+0.17}
\rfDef{abl.U1.yo.psnr.neglo}{0.21}
\rfDef{abl.U1.yo.psnr.verdict}{inconclusive}
\rfDef{abl.U1.yo.psnr.n}{64}
\rfDef{abl.U1.yo.psnr.m}{1}
\rfDef{abl.U1.yo.psnr.abs}{26.85}
\rfDef{abl.U1.yo.ssim}{+0.000}
\rfDef{abl.U1.yo.ssim.r1abs}{0.0}
\rfDef{abl.U1.yo.ssim.hw}{0.005}
\rfDef{abl.U1.yo.ssim.ci}{[\ensuremath{-}0.005, +0.005]}
\rfDef{abl.U1.yo.ssim.lo}{\ensuremath{-}0.005}
\rfDef{abl.U1.yo.ssim.hi}{+0.005}
\rfDef{abl.U1.yo.ssim.neglo}{0.005}
\rfDef{abl.U1.yo.ssim.verdict}{inconclusive}
\rfDef{abl.U1.yo.ssim.n}{64}
\rfDef{abl.U1.yo.ssim.m}{1}
\rfDef{abl.U1.yo.ssim.abs}{0.863}
\rfDef{abl.U1.yo.lpips}{+0.001}
\rfDef{abl.U1.yo.lpips.r1abs}{0.0}
\rfDef{abl.U1.yo.lpips.hw}{0.003}
\rfDef{abl.U1.yo.lpips.ci}{[\ensuremath{-}0.002, +0.004]}
\rfDef{abl.U1.yo.lpips.lo}{\ensuremath{-}0.002}
\rfDef{abl.U1.yo.lpips.hi}{+0.004}
\rfDef{abl.U1.yo.lpips.neglo}{0.002}
\rfDef{abl.U1.yo.lpips.verdict}{inconclusive}
\rfDef{abl.U1.yo.lpips.n}{64}
\rfDef{abl.U1.yo.lpips.m}{1}
\rfDef{abl.U1.yo.lpips.abs}{0.110}
\rfDef{abl.U2.b16.psnr}{\pending{--}}
\rfDef{abl.U2.b16.ssim}{\pending{--}}
\rfDef{abl.U2.b16.lpips}{\pending{--}}
\rfDef{abl.U2.b16ref.psnr}{\pending{--}}
\rfDef{abl.U2.b16ref.ssim}{\pending{--}}
\rfDef{abl.U2.b16ref.lpips}{\pending{--}}
\rfDef{abl.U2.b64.psnr}{\pending{--}}
\rfDef{abl.U2.b64.ssim}{\pending{--}}
\rfDef{abl.U2.b64.lpips}{\pending{--}}
\rfDef{abl.U2.rs.psnr}{\pending{--}}
\rfDef{abl.U2.rs.ssim}{\pending{--}}
\rfDef{abl.U2.rs.lpips}{\pending{--}}
\rfDef{abl.U2.yo.psnr}{\pending{--}}
\rfDef{abl.U2.yo.ssim}{\pending{--}}
\rfDef{abl.U2.yo.lpips}{\pending{--}}
\rfDef{abl.U3.b16.psnr}{\pending{--}}
\rfDef{abl.U3.b16.ssim}{\pending{--}}
\rfDef{abl.U3.b16.lpips}{\pending{--}}
\rfDef{abl.U3.b16ref.psnr}{\pending{--}}
\rfDef{abl.U3.b16ref.ssim}{\pending{--}}
\rfDef{abl.U3.b16ref.lpips}{\pending{--}}
\rfDef{abl.U3.b64.psnr}{\pending{--}}
\rfDef{abl.U3.b64.ssim}{\pending{--}}
\rfDef{abl.U3.b64.lpips}{\pending{--}}
\rfDef{abl.U3.rs.psnr}{\pending{--}}
\rfDef{abl.U3.rs.ssim}{\pending{--}}
\rfDef{abl.U3.rs.lpips}{\pending{--}}
\rfDef{abl.U3.yo.psnr}{\pending{--}}
\rfDef{abl.U3.yo.ssim}{\pending{--}}
\rfDef{abl.U3.yo.lpips}{\pending{--}}
\rfDef{abl.U4.b16.psnr}{\ensuremath{-}0.04}
\rfDef{abl.U4.b16.ssim}{\ensuremath{-}0.001}
\rfDef{abl.U4.b16.lpips}{+0.002}
\rfDef{abl.U4.b16ref.psnr}{\ensuremath{-}0.05}
\rfDef{abl.U4.b16ref.psnr.r1abs}{0.0}
\rfDef{abl.U4.b16ref.psnr.hw}{0.10}
\rfDef{abl.U4.b16ref.psnr.ci}{[\ensuremath{-}0.14, +0.05]}
\rfDef{abl.U4.b16ref.psnr.lo}{\ensuremath{-}0.14}
\rfDef{abl.U4.b16ref.psnr.hi}{+0.05}
\rfDef{abl.U4.b16ref.psnr.neglo}{0.14}
\rfDef{abl.U4.b16ref.psnr.verdict}{inconclusive}
\rfDef{abl.U4.b16ref.psnr.n}{127}
\rfDef{abl.U4.b16ref.psnr.m}{1}
\rfDef{abl.U4.b16ref.psnr.abs}{21.84}
\rfDef{abl.U4.b16ref.ssim}{\ensuremath{-}0.002}
\rfDef{abl.U4.b16ref.ssim.r1abs}{0.0}
\rfDef{abl.U4.b16ref.ssim.hw}{0.006}
\rfDef{abl.U4.b16ref.ssim.ci}{[\ensuremath{-}0.007, +0.004]}
\rfDef{abl.U4.b16ref.ssim.lo}{\ensuremath{-}0.007}
\rfDef{abl.U4.b16ref.ssim.hi}{+0.004}
\rfDef{abl.U4.b16ref.ssim.neglo}{0.007}
\rfDef{abl.U4.b16ref.ssim.verdict}{inconclusive}
\rfDef{abl.U4.b16ref.ssim.n}{127}
\rfDef{abl.U4.b16ref.ssim.m}{1}
\rfDef{abl.U4.b16ref.ssim.abs}{0.684}
\rfDef{abl.U4.b16ref.lpips}{+0.002}
\rfDef{abl.U4.b16ref.lpips.r1abs}{0.0}
\rfDef{abl.U4.b16ref.lpips.hw}{0.004}
\rfDef{abl.U4.b16ref.lpips.ci}{[\ensuremath{-}0.002, +0.005]}
\rfDef{abl.U4.b16ref.lpips.lo}{\ensuremath{-}0.002}
\rfDef{abl.U4.b16ref.lpips.hi}{+0.005}
\rfDef{abl.U4.b16ref.lpips.neglo}{0.002}
\rfDef{abl.U4.b16ref.lpips.verdict}{inconclusive}
\rfDef{abl.U4.b16ref.lpips.n}{127}
\rfDef{abl.U4.b16ref.lpips.m}{1}
\rfDef{abl.U4.b16ref.lpips.abs}{0.269}
\rfDef{abl.U4.b64.psnr}{\pending{--}}
\rfDef{abl.U4.b64.ssim}{\pending{--}}
\rfDef{abl.U4.b64.lpips}{\pending{--}}
\rfDef{abl.U4.rs.psnr}{+0.11}
\rfDef{abl.U4.rs.psnr.r1abs}{0.1}
\rfDef{abl.U4.rs.psnr.hw}{0.35}
\rfDef{abl.U4.rs.psnr.ci}{[\ensuremath{-}0.24, +0.46]}
\rfDef{abl.U4.rs.psnr.lo}{\ensuremath{-}0.24}
\rfDef{abl.U4.rs.psnr.hi}{+0.46}
\rfDef{abl.U4.rs.psnr.neglo}{0.24}
\rfDef{abl.U4.rs.psnr.verdict}{inconclusive}
\rfDef{abl.U4.rs.psnr.n}{64}
\rfDef{abl.U4.rs.psnr.m}{1}
\rfDef{abl.U4.rs.psnr.abs}{28.40}
\rfDef{abl.U4.rs.ssim}{+0.003}
\rfDef{abl.U4.rs.ssim.r1abs}{0.0}
\rfDef{abl.U4.rs.ssim.hw}{0.008}
\rfDef{abl.U4.rs.ssim.ci}{[\ensuremath{-}0.005, +0.011]}
\rfDef{abl.U4.rs.ssim.lo}{\ensuremath{-}0.005}
\rfDef{abl.U4.rs.ssim.hi}{+0.011}
\rfDef{abl.U4.rs.ssim.neglo}{0.005}
\rfDef{abl.U4.rs.ssim.verdict}{inconclusive}
\rfDef{abl.U4.rs.ssim.n}{64}
\rfDef{abl.U4.rs.ssim.m}{1}
\rfDef{abl.U4.rs.ssim.abs}{0.889}
\rfDef{abl.U4.rs.lpips}{\ensuremath{-}0.001}
\rfDef{abl.U4.rs.lpips.r1abs}{0.0}
\rfDef{abl.U4.rs.lpips.hw}{0.004}
\rfDef{abl.U4.rs.lpips.ci}{[\ensuremath{-}0.006, +0.003]}
\rfDef{abl.U4.rs.lpips.lo}{\ensuremath{-}0.006}
\rfDef{abl.U4.rs.lpips.hi}{+0.003}
\rfDef{abl.U4.rs.lpips.neglo}{0.006}
\rfDef{abl.U4.rs.lpips.verdict}{inconclusive}
\rfDef{abl.U4.rs.lpips.n}{64}
\rfDef{abl.U4.rs.lpips.m}{1}
\rfDef{abl.U4.rs.lpips.abs}{0.099}
\rfDef{abl.U4.yo.psnr}{\ensuremath{-}0.09}
\rfDef{abl.U4.yo.psnr.r1abs}{0.1}
\rfDef{abl.U4.yo.psnr.hw}{0.19}
\rfDef{abl.U4.yo.psnr.ci}{[\ensuremath{-}0.28, +0.10]}
\rfDef{abl.U4.yo.psnr.lo}{\ensuremath{-}0.28}
\rfDef{abl.U4.yo.psnr.hi}{+0.10}
\rfDef{abl.U4.yo.psnr.neglo}{0.28}
\rfDef{abl.U4.yo.psnr.verdict}{inconclusive}
\rfDef{abl.U4.yo.psnr.n}{64}
\rfDef{abl.U4.yo.psnr.m}{1}
\rfDef{abl.U4.yo.psnr.abs}{26.78}
\rfDef{abl.U4.yo.ssim}{\ensuremath{-}0.002}
\rfDef{abl.U4.yo.ssim.r1abs}{0.0}
\rfDef{abl.U4.yo.ssim.hw}{0.005}
\rfDef{abl.U4.yo.ssim.ci}{[\ensuremath{-}0.007, +0.003]}
\rfDef{abl.U4.yo.ssim.lo}{\ensuremath{-}0.007}
\rfDef{abl.U4.yo.ssim.hi}{+0.003}
\rfDef{abl.U4.yo.ssim.neglo}{0.007}
\rfDef{abl.U4.yo.ssim.verdict}{inconclusive}
\rfDef{abl.U4.yo.ssim.n}{64}
\rfDef{abl.U4.yo.ssim.m}{1}
\rfDef{abl.U4.yo.ssim.abs}{0.862}
\rfDef{abl.U4.yo.lpips}{+0.002}
\rfDef{abl.U4.yo.lpips.r1abs}{0.0}
\rfDef{abl.U4.yo.lpips.hw}{0.003}
\rfDef{abl.U4.yo.lpips.ci}{[\ensuremath{-}0.001, +0.005]}
\rfDef{abl.U4.yo.lpips.lo}{\ensuremath{-}0.001}
\rfDef{abl.U4.yo.lpips.hi}{+0.005}
\rfDef{abl.U4.yo.lpips.neglo}{0.001}
\rfDef{abl.U4.yo.lpips.verdict}{inconclusive}
\rfDef{abl.U4.yo.lpips.n}{64}
\rfDef{abl.U4.yo.lpips.m}{1}
\rfDef{abl.U4.yo.lpips.abs}{0.111}
\rfDef{abl.U5.b16.psnr}{+0.01}
\rfDef{abl.U5.b16.ssim}{+0.001}
\rfDef{abl.U5.b16.lpips}{+0.004}
\rfDef{abl.U5.b16ref.psnr}{+0.01}
\rfDef{abl.U5.b16ref.psnr.r1abs}{0.0}
\rfDef{abl.U5.b16ref.psnr.hw}{0.10}
\rfDef{abl.U5.b16ref.psnr.ci}{[\ensuremath{-}0.09, +0.10]}
\rfDef{abl.U5.b16ref.psnr.lo}{\ensuremath{-}0.09}
\rfDef{abl.U5.b16ref.psnr.hi}{+0.10}
\rfDef{abl.U5.b16ref.psnr.neglo}{0.09}
\rfDef{abl.U5.b16ref.psnr.verdict}{inconclusive}
\rfDef{abl.U5.b16ref.psnr.n}{127}
\rfDef{abl.U5.b16ref.psnr.m}{1}
\rfDef{abl.U5.b16ref.psnr.abs}{21.90}
\rfDef{abl.U5.b16ref.ssim}{+0.001}
\rfDef{abl.U5.b16ref.ssim.r1abs}{0.0}
\rfDef{abl.U5.b16ref.ssim.hw}{0.006}
\rfDef{abl.U5.b16ref.ssim.ci}{[\ensuremath{-}0.005, +0.006]}
\rfDef{abl.U5.b16ref.ssim.lo}{\ensuremath{-}0.005}
\rfDef{abl.U5.b16ref.ssim.hi}{+0.006}
\rfDef{abl.U5.b16ref.ssim.neglo}{0.005}
\rfDef{abl.U5.b16ref.ssim.verdict}{inconclusive}
\rfDef{abl.U5.b16ref.ssim.n}{127}
\rfDef{abl.U5.b16ref.ssim.m}{1}
\rfDef{abl.U5.b16ref.ssim.abs}{0.686}
\rfDef{abl.U5.b16ref.lpips}{+0.004}
\rfDef{abl.U5.b16ref.lpips.r1abs}{0.0}
\rfDef{abl.U5.b16ref.lpips.hw}{0.004}
\rfDef{abl.U5.b16ref.lpips.ci}{[+0.000, +0.007]}
\rfDef{abl.U5.b16ref.lpips.lo}{+0.000}
\rfDef{abl.U5.b16ref.lpips.hi}{+0.007}
\rfDef{abl.U5.b16ref.lpips.neglo}{0.000}
\rfDef{abl.U5.b16ref.lpips.verdict}{inconclusive}
\rfDef{abl.U5.b16ref.lpips.n}{127}
\rfDef{abl.U5.b16ref.lpips.m}{1}
\rfDef{abl.U5.b16ref.lpips.abs}{0.271}
\rfDef{abl.U5.b64.psnr}{\pending{--}}
\rfDef{abl.U5.b64.ssim}{\pending{--}}
\rfDef{abl.U5.b64.lpips}{\pending{--}}
\rfDef{abl.U5.rs.psnr}{+0.07}
\rfDef{abl.U5.rs.psnr.r1abs}{0.1}
\rfDef{abl.U5.rs.psnr.hw}{0.35}
\rfDef{abl.U5.rs.psnr.ci}{[\ensuremath{-}0.28, +0.42]}
\rfDef{abl.U5.rs.psnr.lo}{\ensuremath{-}0.28}
\rfDef{abl.U5.rs.psnr.hi}{+0.42}
\rfDef{abl.U5.rs.psnr.neglo}{0.28}
\rfDef{abl.U5.rs.psnr.verdict}{inconclusive}
\rfDef{abl.U5.rs.psnr.n}{64}
\rfDef{abl.U5.rs.psnr.m}{1}
\rfDef{abl.U5.rs.psnr.abs}{28.35}
\rfDef{abl.U5.rs.ssim}{+0.001}
\rfDef{abl.U5.rs.ssim.r1abs}{0.0}
\rfDef{abl.U5.rs.ssim.hw}{0.008}
\rfDef{abl.U5.rs.ssim.ci}{[\ensuremath{-}0.006, +0.009]}
\rfDef{abl.U5.rs.ssim.lo}{\ensuremath{-}0.006}
\rfDef{abl.U5.rs.ssim.hi}{+0.009}
\rfDef{abl.U5.rs.ssim.neglo}{0.006}
\rfDef{abl.U5.rs.ssim.verdict}{inconclusive}
\rfDef{abl.U5.rs.ssim.n}{64}
\rfDef{abl.U5.rs.ssim.m}{1}
\rfDef{abl.U5.rs.ssim.abs}{0.888}
\rfDef{abl.U5.rs.lpips}{+0.001}
\rfDef{abl.U5.rs.lpips.r1abs}{0.0}
\rfDef{abl.U5.rs.lpips.hw}{0.004}
\rfDef{abl.U5.rs.lpips.ci}{[\ensuremath{-}0.003, +0.006]}
\rfDef{abl.U5.rs.lpips.lo}{\ensuremath{-}0.003}
\rfDef{abl.U5.rs.lpips.hi}{+0.006}
\rfDef{abl.U5.rs.lpips.neglo}{0.003}
\rfDef{abl.U5.rs.lpips.verdict}{inconclusive}
\rfDef{abl.U5.rs.lpips.n}{64}
\rfDef{abl.U5.rs.lpips.m}{1}
\rfDef{abl.U5.rs.lpips.abs}{0.101}
\rfDef{abl.U5.yo.psnr}{\ensuremath{-}0.02}
\rfDef{abl.U5.yo.psnr.r1abs}{0.0}
\rfDef{abl.U5.yo.psnr.hw}{0.19}
\rfDef{abl.U5.yo.psnr.ci}{[\ensuremath{-}0.21, +0.17]}
\rfDef{abl.U5.yo.psnr.lo}{\ensuremath{-}0.21}
\rfDef{abl.U5.yo.psnr.hi}{+0.17}
\rfDef{abl.U5.yo.psnr.neglo}{0.21}
\rfDef{abl.U5.yo.psnr.verdict}{inconclusive}
\rfDef{abl.U5.yo.psnr.n}{64}
\rfDef{abl.U5.yo.psnr.m}{1}
\rfDef{abl.U5.yo.psnr.abs}{26.85}
\rfDef{abl.U5.yo.ssim}{\ensuremath{-}0.001}
\rfDef{abl.U5.yo.ssim.r1abs}{0.0}
\rfDef{abl.U5.yo.ssim.hw}{0.005}
\rfDef{abl.U5.yo.ssim.ci}{[\ensuremath{-}0.006, +0.004]}
\rfDef{abl.U5.yo.ssim.lo}{\ensuremath{-}0.006}
\rfDef{abl.U5.yo.ssim.hi}{+0.004}
\rfDef{abl.U5.yo.ssim.neglo}{0.006}
\rfDef{abl.U5.yo.ssim.verdict}{inconclusive}
\rfDef{abl.U5.yo.ssim.n}{64}
\rfDef{abl.U5.yo.ssim.m}{1}
\rfDef{abl.U5.yo.ssim.abs}{0.862}
\rfDef{abl.U5.yo.lpips}{+0.002}
\rfDef{abl.U5.yo.lpips.r1abs}{0.0}
\rfDef{abl.U5.yo.lpips.hw}{0.003}
\rfDef{abl.U5.yo.lpips.ci}{[\ensuremath{-}0.001, +0.005]}
\rfDef{abl.U5.yo.lpips.lo}{\ensuremath{-}0.001}
\rfDef{abl.U5.yo.lpips.hi}{+0.005}
\rfDef{abl.U5.yo.lpips.neglo}{0.001}
\rfDef{abl.U5.yo.lpips.verdict}{inconclusive}
\rfDef{abl.U5.yo.lpips.n}{64}
\rfDef{abl.U5.yo.lpips.m}{1}
\rfDef{abl.U5.yo.lpips.abs}{0.111}
\rfDef{abl.L1.b16.psnr}{\ensuremath{-}0.64}
\rfDef{abl.L1.b16.ssim}{\ensuremath{-}0.036}
\rfDef{abl.L1.b16.lpips}{+0.037}
\rfDef{abl.L1.b16ref.psnr}{\ensuremath{-}0.67}
\rfDef{abl.L1.b16ref.psnr.r1abs}{0.7}
\rfDef{abl.L1.b16ref.psnr.hw}{0.10}
\rfDef{abl.L1.b16ref.psnr.ci}{[\ensuremath{-}0.77, \ensuremath{-}0.57]}
\rfDef{abl.L1.b16ref.psnr.lo}{\ensuremath{-}0.77}
\rfDef{abl.L1.b16ref.psnr.hi}{\ensuremath{-}0.57}
\rfDef{abl.L1.b16ref.psnr.neglo}{0.77}
\rfDef{abl.L1.b16ref.psnr.verdict}{worse}
\rfDef{abl.L1.b16ref.psnr.n}{127}
\rfDef{abl.L1.b16ref.psnr.m}{1}
\rfDef{abl.L1.b16ref.psnr.abs}{21.22}
\rfDef{abl.L1.b16ref.ssim}{\ensuremath{-}0.036}
\rfDef{abl.L1.b16ref.ssim.r1abs}{0.0}
\rfDef{abl.L1.b16ref.ssim.hw}{0.006}
\rfDef{abl.L1.b16ref.ssim.ci}{[\ensuremath{-}0.042, \ensuremath{-}0.031]}
\rfDef{abl.L1.b16ref.ssim.lo}{\ensuremath{-}0.042}
\rfDef{abl.L1.b16ref.ssim.hi}{\ensuremath{-}0.031}
\rfDef{abl.L1.b16ref.ssim.neglo}{0.042}
\rfDef{abl.L1.b16ref.ssim.verdict}{worse}
\rfDef{abl.L1.b16ref.ssim.n}{127}
\rfDef{abl.L1.b16ref.ssim.m}{1}
\rfDef{abl.L1.b16ref.ssim.abs}{0.649}
\rfDef{abl.L1.b16ref.lpips}{+0.038}
\rfDef{abl.L1.b16ref.lpips.r1abs}{0.0}
\rfDef{abl.L1.b16ref.lpips.hw}{0.004}
\rfDef{abl.L1.b16ref.lpips.ci}{[+0.034, +0.042]}
\rfDef{abl.L1.b16ref.lpips.lo}{+0.034}
\rfDef{abl.L1.b16ref.lpips.hi}{+0.042}
\rfDef{abl.L1.b16ref.lpips.neglo}{\ensuremath{-}0.034}
\rfDef{abl.L1.b16ref.lpips.verdict}{worse}
\rfDef{abl.L1.b16ref.lpips.n}{127}
\rfDef{abl.L1.b16ref.lpips.m}{1}
\rfDef{abl.L1.b16ref.lpips.abs}{0.306}
\rfDef{abl.L1.b64.psnr}{\pending{--}}
\rfDef{abl.L1.b64.ssim}{\pending{--}}
\rfDef{abl.L1.b64.lpips}{\pending{--}}
\rfDef{abl.L1.rs.psnr}{\ensuremath{-}0.47}
\rfDef{abl.L1.rs.psnr.r1abs}{0.5}
\rfDef{abl.L1.rs.psnr.hw}{0.35}
\rfDef{abl.L1.rs.psnr.ci}{[\ensuremath{-}0.82, \ensuremath{-}0.13]}
\rfDef{abl.L1.rs.psnr.lo}{\ensuremath{-}0.82}
\rfDef{abl.L1.rs.psnr.hi}{\ensuremath{-}0.13}
\rfDef{abl.L1.rs.psnr.neglo}{0.82}
\rfDef{abl.L1.rs.psnr.verdict}{worse}
\rfDef{abl.L1.rs.psnr.n}{64}
\rfDef{abl.L1.rs.psnr.m}{1}
\rfDef{abl.L1.rs.psnr.abs}{27.81}
\rfDef{abl.L1.rs.ssim}{\ensuremath{-}0.006}
\rfDef{abl.L1.rs.ssim.r1abs}{0.0}
\rfDef{abl.L1.rs.ssim.hw}{0.008}
\rfDef{abl.L1.rs.ssim.ci}{[\ensuremath{-}0.014, +0.002]}
\rfDef{abl.L1.rs.ssim.lo}{\ensuremath{-}0.014}
\rfDef{abl.L1.rs.ssim.hi}{+0.002}
\rfDef{abl.L1.rs.ssim.neglo}{0.014}
\rfDef{abl.L1.rs.ssim.verdict}{inconclusive}
\rfDef{abl.L1.rs.ssim.n}{64}
\rfDef{abl.L1.rs.ssim.m}{1}
\rfDef{abl.L1.rs.ssim.abs}{0.880}
\rfDef{abl.L1.rs.lpips}{+0.005}
\rfDef{abl.L1.rs.lpips.r1abs}{0.0}
\rfDef{abl.L1.rs.lpips.hw}{0.004}
\rfDef{abl.L1.rs.lpips.ci}{[+0.001, +0.009]}
\rfDef{abl.L1.rs.lpips.lo}{+0.001}
\rfDef{abl.L1.rs.lpips.hi}{+0.009}
\rfDef{abl.L1.rs.lpips.neglo}{\ensuremath{-}0.001}
\rfDef{abl.L1.rs.lpips.verdict}{worse}
\rfDef{abl.L1.rs.lpips.n}{64}
\rfDef{abl.L1.rs.lpips.m}{1}
\rfDef{abl.L1.rs.lpips.abs}{0.105}
\rfDef{abl.L1.yo.psnr}{\ensuremath{-}0.74}
\rfDef{abl.L1.yo.psnr.r1abs}{0.7}
\rfDef{abl.L1.yo.psnr.hw}{0.21}
\rfDef{abl.L1.yo.psnr.ci}{[\ensuremath{-}0.95, \ensuremath{-}0.52]}
\rfDef{abl.L1.yo.psnr.lo}{\ensuremath{-}0.95}
\rfDef{abl.L1.yo.psnr.hi}{\ensuremath{-}0.52}
\rfDef{abl.L1.yo.psnr.neglo}{0.95}
\rfDef{abl.L1.yo.psnr.verdict}{worse}
\rfDef{abl.L1.yo.psnr.n}{64}
\rfDef{abl.L1.yo.psnr.m}{1}
\rfDef{abl.L1.yo.psnr.abs}{26.13}
\rfDef{abl.L1.yo.ssim}{\ensuremath{-}0.012}
\rfDef{abl.L1.yo.ssim.r1abs}{0.0}
\rfDef{abl.L1.yo.ssim.hw}{0.005}
\rfDef{abl.L1.yo.ssim.ci}{[\ensuremath{-}0.018, \ensuremath{-}0.007]}
\rfDef{abl.L1.yo.ssim.lo}{\ensuremath{-}0.018}
\rfDef{abl.L1.yo.ssim.hi}{\ensuremath{-}0.007}
\rfDef{abl.L1.yo.ssim.neglo}{0.018}
\rfDef{abl.L1.yo.ssim.verdict}{worse}
\rfDef{abl.L1.yo.ssim.n}{64}
\rfDef{abl.L1.yo.ssim.m}{1}
\rfDef{abl.L1.yo.ssim.abs}{0.851}
\rfDef{abl.L1.yo.lpips}{+0.007}
\rfDef{abl.L1.yo.lpips.r1abs}{0.0}
\rfDef{abl.L1.yo.lpips.hw}{0.003}
\rfDef{abl.L1.yo.lpips.ci}{[+0.004, +0.010]}
\rfDef{abl.L1.yo.lpips.lo}{+0.004}
\rfDef{abl.L1.yo.lpips.hi}{+0.010}
\rfDef{abl.L1.yo.lpips.neglo}{\ensuremath{-}0.004}
\rfDef{abl.L1.yo.lpips.verdict}{worse}
\rfDef{abl.L1.yo.lpips.n}{64}
\rfDef{abl.L1.yo.lpips.m}{1}
\rfDef{abl.L1.yo.lpips.abs}{0.116}
\rfDef{abl.L23.b16.psnr}{\ensuremath{-}0.24}
\rfDef{abl.L23.b16.ssim}{\ensuremath{-}0.014}
\rfDef{abl.L23.b16.lpips}{+0.020}
\rfDef{abl.L23.b16ref.psnr}{\ensuremath{-}0.24}
\rfDef{abl.L23.b16ref.psnr.r1abs}{0.2}
\rfDef{abl.L23.b16ref.psnr.hw}{0.10}
\rfDef{abl.L23.b16ref.psnr.ci}{[\ensuremath{-}0.34, \ensuremath{-}0.14]}
\rfDef{abl.L23.b16ref.psnr.lo}{\ensuremath{-}0.34}
\rfDef{abl.L23.b16ref.psnr.hi}{\ensuremath{-}0.14}
\rfDef{abl.L23.b16ref.psnr.neglo}{0.34}
\rfDef{abl.L23.b16ref.psnr.verdict}{worse}
\rfDef{abl.L23.b16ref.psnr.n}{127}
\rfDef{abl.L23.b16ref.psnr.m}{1}
\rfDef{abl.L23.b16ref.psnr.abs}{21.65}
\rfDef{abl.L23.b16ref.ssim}{\ensuremath{-}0.014}
\rfDef{abl.L23.b16ref.ssim.r1abs}{0.0}
\rfDef{abl.L23.b16ref.ssim.hw}{0.006}
\rfDef{abl.L23.b16ref.ssim.ci}{[\ensuremath{-}0.019, \ensuremath{-}0.008]}
\rfDef{abl.L23.b16ref.ssim.lo}{\ensuremath{-}0.019}
\rfDef{abl.L23.b16ref.ssim.hi}{\ensuremath{-}0.008}
\rfDef{abl.L23.b16ref.ssim.neglo}{0.019}
\rfDef{abl.L23.b16ref.ssim.verdict}{worse}
\rfDef{abl.L23.b16ref.ssim.n}{127}
\rfDef{abl.L23.b16ref.ssim.m}{1}
\rfDef{abl.L23.b16ref.ssim.abs}{0.672}
\rfDef{abl.L23.b16ref.lpips}{+0.020}
\rfDef{abl.L23.b16ref.lpips.r1abs}{0.0}
\rfDef{abl.L23.b16ref.lpips.hw}{0.004}
\rfDef{abl.L23.b16ref.lpips.ci}{[+0.016, +0.023]}
\rfDef{abl.L23.b16ref.lpips.lo}{+0.016}
\rfDef{abl.L23.b16ref.lpips.hi}{+0.023}
\rfDef{abl.L23.b16ref.lpips.neglo}{\ensuremath{-}0.016}
\rfDef{abl.L23.b16ref.lpips.verdict}{worse}
\rfDef{abl.L23.b16ref.lpips.n}{127}
\rfDef{abl.L23.b16ref.lpips.m}{1}
\rfDef{abl.L23.b16ref.lpips.abs}{0.287}
\rfDef{abl.L23.b64.psnr}{\pending{--}}
\rfDef{abl.L23.b64.ssim}{\pending{--}}
\rfDef{abl.L23.b64.lpips}{\pending{--}}
\rfDef{abl.L23.rs.psnr}{+0.13}
\rfDef{abl.L23.rs.psnr.r1abs}{0.1}
\rfDef{abl.L23.rs.psnr.hw}{0.35}
\rfDef{abl.L23.rs.psnr.ci}{[\ensuremath{-}0.22, +0.47]}
\rfDef{abl.L23.rs.psnr.lo}{\ensuremath{-}0.22}
\rfDef{abl.L23.rs.psnr.hi}{+0.47}
\rfDef{abl.L23.rs.psnr.neglo}{0.22}
\rfDef{abl.L23.rs.psnr.verdict}{inconclusive}
\rfDef{abl.L23.rs.psnr.n}{64}
\rfDef{abl.L23.rs.psnr.m}{1}
\rfDef{abl.L23.rs.psnr.abs}{28.41}
\rfDef{abl.L23.rs.ssim}{+0.004}
\rfDef{abl.L23.rs.ssim.r1abs}{0.0}
\rfDef{abl.L23.rs.ssim.hw}{0.008}
\rfDef{abl.L23.rs.ssim.ci}{[\ensuremath{-}0.004, +0.012]}
\rfDef{abl.L23.rs.ssim.lo}{\ensuremath{-}0.004}
\rfDef{abl.L23.rs.ssim.hi}{+0.012}
\rfDef{abl.L23.rs.ssim.neglo}{0.004}
\rfDef{abl.L23.rs.ssim.verdict}{inconclusive}
\rfDef{abl.L23.rs.ssim.n}{64}
\rfDef{abl.L23.rs.ssim.m}{1}
\rfDef{abl.L23.rs.ssim.abs}{0.890}
\rfDef{abl.L23.rs.lpips}{\ensuremath{-}0.002}
\rfDef{abl.L23.rs.lpips.r1abs}{0.0}
\rfDef{abl.L23.rs.lpips.hw}{0.004}
\rfDef{abl.L23.rs.lpips.ci}{[\ensuremath{-}0.006, +0.002]}
\rfDef{abl.L23.rs.lpips.lo}{\ensuremath{-}0.006}
\rfDef{abl.L23.rs.lpips.hi}{+0.002}
\rfDef{abl.L23.rs.lpips.neglo}{0.006}
\rfDef{abl.L23.rs.lpips.verdict}{inconclusive}
\rfDef{abl.L23.rs.lpips.n}{64}
\rfDef{abl.L23.rs.lpips.m}{1}
\rfDef{abl.L23.rs.lpips.abs}{0.098}
\rfDef{abl.L23.yo.psnr}{\ensuremath{-}0.04}
\rfDef{abl.L23.yo.psnr.r1abs}{0.0}
\rfDef{abl.L23.yo.psnr.hw}{0.19}
\rfDef{abl.L23.yo.psnr.ci}{[\ensuremath{-}0.23, +0.15]}
\rfDef{abl.L23.yo.psnr.lo}{\ensuremath{-}0.23}
\rfDef{abl.L23.yo.psnr.hi}{+0.15}
\rfDef{abl.L23.yo.psnr.neglo}{0.23}
\rfDef{abl.L23.yo.psnr.verdict}{inconclusive}
\rfDef{abl.L23.yo.psnr.n}{64}
\rfDef{abl.L23.yo.psnr.m}{1}
\rfDef{abl.L23.yo.psnr.abs}{26.83}
\rfDef{abl.L23.yo.ssim}{\ensuremath{-}0.002}
\rfDef{abl.L23.yo.ssim.r1abs}{0.0}
\rfDef{abl.L23.yo.ssim.hw}{0.005}
\rfDef{abl.L23.yo.ssim.ci}{[\ensuremath{-}0.007, +0.003]}
\rfDef{abl.L23.yo.ssim.lo}{\ensuremath{-}0.007}
\rfDef{abl.L23.yo.ssim.hi}{+0.003}
\rfDef{abl.L23.yo.ssim.neglo}{0.007}
\rfDef{abl.L23.yo.ssim.verdict}{inconclusive}
\rfDef{abl.L23.yo.ssim.n}{64}
\rfDef{abl.L23.yo.ssim.m}{1}
\rfDef{abl.L23.yo.ssim.abs}{0.862}
\rfDef{abl.L23.yo.lpips}{+0.001}
\rfDef{abl.L23.yo.lpips.r1abs}{0.0}
\rfDef{abl.L23.yo.lpips.hw}{0.003}
\rfDef{abl.L23.yo.lpips.ci}{[\ensuremath{-}0.002, +0.004]}
\rfDef{abl.L23.yo.lpips.lo}{\ensuremath{-}0.002}
\rfDef{abl.L23.yo.lpips.hi}{+0.004}
\rfDef{abl.L23.yo.lpips.neglo}{0.002}
\rfDef{abl.L23.yo.lpips.verdict}{inconclusive}
\rfDef{abl.L23.yo.lpips.n}{64}
\rfDef{abl.L23.yo.lpips.m}{1}
\rfDef{abl.L23.yo.lpips.abs}{0.110}
\rfDef{abl.A4.b16.psnr}{+0.06}
\rfDef{abl.A4.b16.psnr.r1abs}{0.1}
\rfDef{abl.A4.b16.psnr.hw}{0.09}
\rfDef{abl.A4.b16.psnr.ci}{[\ensuremath{-}0.03, +0.16]}
\rfDef{abl.A4.b16.psnr.lo}{\ensuremath{-}0.03}
\rfDef{abl.A4.b16.psnr.hi}{+0.16}
\rfDef{abl.A4.b16.psnr.neglo}{0.03}
\rfDef{abl.A4.b16.psnr.verdict}{inconclusive}
\rfDef{abl.A4.b16.psnr.n}{127}
\rfDef{abl.A4.b16.psnr.m}{1}
\rfDef{abl.A4.b16.psnr.abs}{22.03}
\rfDef{abl.A4.b16.ssim}{+0.004}
\rfDef{abl.A4.b16.ssim.r1abs}{0.0}
\rfDef{abl.A4.b16.ssim.hw}{0.006}
\rfDef{abl.A4.b16.ssim.ci}{[\ensuremath{-}0.002, +0.010]}
\rfDef{abl.A4.b16.ssim.lo}{\ensuremath{-}0.002}
\rfDef{abl.A4.b16.ssim.hi}{+0.010}
\rfDef{abl.A4.b16.ssim.neglo}{0.002}
\rfDef{abl.A4.b16.ssim.verdict}{inconclusive}
\rfDef{abl.A4.b16.ssim.n}{127}
\rfDef{abl.A4.b16.ssim.m}{1}
\rfDef{abl.A4.b16.ssim.abs}{0.692}
\rfDef{abl.A4.b16.lpips}{\ensuremath{-}0.002}
\rfDef{abl.A4.b16.lpips.r1abs}{0.0}
\rfDef{abl.A4.b16.lpips.hw}{0.004}
\rfDef{abl.A4.b16.lpips.ci}{[\ensuremath{-}0.005, +0.002]}
\rfDef{abl.A4.b16.lpips.lo}{\ensuremath{-}0.005}
\rfDef{abl.A4.b16.lpips.hi}{+0.002}
\rfDef{abl.A4.b16.lpips.neglo}{0.005}
\rfDef{abl.A4.b16.lpips.verdict}{inconclusive}
\rfDef{abl.A4.b16.lpips.n}{127}
\rfDef{abl.A4.b16.lpips.m}{1}
\rfDef{abl.A4.b16.lpips.abs}{0.264}
\rfDef{abl.A4.b16ref.psnr}{+0.07}
\rfDef{abl.A4.b16ref.psnr.r1abs}{0.1}
\rfDef{abl.A4.b16ref.psnr.hw}{0.10}
\rfDef{abl.A4.b16ref.psnr.ci}{[\ensuremath{-}0.03, +0.16]}
\rfDef{abl.A4.b16ref.psnr.lo}{\ensuremath{-}0.03}
\rfDef{abl.A4.b16ref.psnr.hi}{+0.16}
\rfDef{abl.A4.b16ref.psnr.neglo}{0.03}
\rfDef{abl.A4.b16ref.psnr.verdict}{inconclusive}
\rfDef{abl.A4.b16ref.psnr.n}{127}
\rfDef{abl.A4.b16ref.psnr.m}{1}
\rfDef{abl.A4.b16ref.psnr.abs}{21.96}
\rfDef{abl.A4.b16ref.ssim}{+0.004}
\rfDef{abl.A4.b16ref.ssim.r1abs}{0.0}
\rfDef{abl.A4.b16ref.ssim.hw}{0.006}
\rfDef{abl.A4.b16ref.ssim.ci}{[\ensuremath{-}0.002, +0.009]}
\rfDef{abl.A4.b16ref.ssim.lo}{\ensuremath{-}0.002}
\rfDef{abl.A4.b16ref.ssim.hi}{+0.009}
\rfDef{abl.A4.b16ref.ssim.neglo}{0.002}
\rfDef{abl.A4.b16ref.ssim.verdict}{inconclusive}
\rfDef{abl.A4.b16ref.ssim.n}{127}
\rfDef{abl.A4.b16ref.ssim.m}{1}
\rfDef{abl.A4.b16ref.ssim.abs}{0.689}
\rfDef{abl.A4.b16ref.lpips}{\ensuremath{-}0.002}
\rfDef{abl.A4.b16ref.lpips.r1abs}{0.0}
\rfDef{abl.A4.b16ref.lpips.hw}{0.004}
\rfDef{abl.A4.b16ref.lpips.ci}{[\ensuremath{-}0.005, +0.002]}
\rfDef{abl.A4.b16ref.lpips.lo}{\ensuremath{-}0.005}
\rfDef{abl.A4.b16ref.lpips.hi}{+0.002}
\rfDef{abl.A4.b16ref.lpips.neglo}{0.005}
\rfDef{abl.A4.b16ref.lpips.verdict}{inconclusive}
\rfDef{abl.A4.b16ref.lpips.n}{127}
\rfDef{abl.A4.b16ref.lpips.m}{1}
\rfDef{abl.A4.b16ref.lpips.abs}{0.266}
\rfDef{abl.A4.b64.psnr}{+0.15}
\rfDef{abl.A4.b64.psnr.r1abs}{0.1}
\rfDef{abl.A4.b64.psnr.hw}{0.14}
\rfDef{abl.A4.b64.psnr.ci}{[+0.01, +0.29]}
\rfDef{abl.A4.b64.psnr.lo}{+0.01}
\rfDef{abl.A4.b64.psnr.hi}{+0.29}
\rfDef{abl.A4.b64.psnr.neglo}{\ensuremath{-}0.01}
\rfDef{abl.A4.b64.psnr.verdict}{better}
\rfDef{abl.A4.b64.psnr.n}{127}
\rfDef{abl.A4.b64.psnr.m}{1}
\rfDef{abl.A4.b64.psnr.abs}{23.29}
\rfDef{abl.A4.b64.ssim}{+0.007}
\rfDef{abl.A4.b64.ssim.r1abs}{0.0}
\rfDef{abl.A4.b64.ssim.hw}{0.007}
\rfDef{abl.A4.b64.ssim.ci}{[+0.000, +0.014]}
\rfDef{abl.A4.b64.ssim.lo}{+0.000}
\rfDef{abl.A4.b64.ssim.hi}{+0.014}
\rfDef{abl.A4.b64.ssim.neglo}{0.000}
\rfDef{abl.A4.b64.ssim.verdict}{inconclusive}
\rfDef{abl.A4.b64.ssim.n}{127}
\rfDef{abl.A4.b64.ssim.m}{1}
\rfDef{abl.A4.b64.ssim.abs}{0.729}
\rfDef{abl.A4.b64.lpips}{\ensuremath{-}0.003}
\rfDef{abl.A4.b64.lpips.r1abs}{0.0}
\rfDef{abl.A4.b64.lpips.hw}{0.005}
\rfDef{abl.A4.b64.lpips.ci}{[\ensuremath{-}0.008, +0.002]}
\rfDef{abl.A4.b64.lpips.lo}{\ensuremath{-}0.008}
\rfDef{abl.A4.b64.lpips.hi}{+0.002}
\rfDef{abl.A4.b64.lpips.neglo}{0.008}
\rfDef{abl.A4.b64.lpips.verdict}{inconclusive}
\rfDef{abl.A4.b64.lpips.n}{127}
\rfDef{abl.A4.b64.lpips.m}{1}
\rfDef{abl.A4.b64.lpips.abs}{0.222}
\rfDef{abl.A4.rs.psnr}{+0.19}
\rfDef{abl.A4.rs.psnr.r1abs}{0.2}
\rfDef{abl.A4.rs.psnr.hw}{0.35}
\rfDef{abl.A4.rs.psnr.ci}{[\ensuremath{-}0.16, +0.53]}
\rfDef{abl.A4.rs.psnr.lo}{\ensuremath{-}0.16}
\rfDef{abl.A4.rs.psnr.hi}{+0.53}
\rfDef{abl.A4.rs.psnr.neglo}{0.16}
\rfDef{abl.A4.rs.psnr.verdict}{inconclusive}
\rfDef{abl.A4.rs.psnr.n}{64}
\rfDef{abl.A4.rs.psnr.m}{1}
\rfDef{abl.A4.rs.psnr.abs}{28.47}
\rfDef{abl.A4.rs.ssim}{+0.004}
\rfDef{abl.A4.rs.ssim.r1abs}{0.0}
\rfDef{abl.A4.rs.ssim.hw}{0.008}
\rfDef{abl.A4.rs.ssim.ci}{[\ensuremath{-}0.004, +0.011]}
\rfDef{abl.A4.rs.ssim.lo}{\ensuremath{-}0.004}
\rfDef{abl.A4.rs.ssim.hi}{+0.011}
\rfDef{abl.A4.rs.ssim.neglo}{0.004}
\rfDef{abl.A4.rs.ssim.verdict}{inconclusive}
\rfDef{abl.A4.rs.ssim.n}{64}
\rfDef{abl.A4.rs.ssim.m}{1}
\rfDef{abl.A4.rs.ssim.abs}{0.890}
\rfDef{abl.A4.rs.lpips}{\ensuremath{-}0.001}
\rfDef{abl.A4.rs.lpips.r1abs}{0.0}
\rfDef{abl.A4.rs.lpips.hw}{0.004}
\rfDef{abl.A4.rs.lpips.ci}{[\ensuremath{-}0.006, +0.003]}
\rfDef{abl.A4.rs.lpips.lo}{\ensuremath{-}0.006}
\rfDef{abl.A4.rs.lpips.hi}{+0.003}
\rfDef{abl.A4.rs.lpips.neglo}{0.006}
\rfDef{abl.A4.rs.lpips.verdict}{inconclusive}
\rfDef{abl.A4.rs.lpips.n}{64}
\rfDef{abl.A4.rs.lpips.m}{1}
\rfDef{abl.A4.rs.lpips.abs}{0.099}
\rfDef{abl.A4.yo.psnr}{\ensuremath{-}0.08}
\rfDef{abl.A4.yo.psnr.r1abs}{0.1}
\rfDef{abl.A4.yo.psnr.hw}{0.19}
\rfDef{abl.A4.yo.psnr.ci}{[\ensuremath{-}0.27, +0.11]}
\rfDef{abl.A4.yo.psnr.lo}{\ensuremath{-}0.27}
\rfDef{abl.A4.yo.psnr.hi}{+0.11}
\rfDef{abl.A4.yo.psnr.neglo}{0.27}
\rfDef{abl.A4.yo.psnr.verdict}{inconclusive}
\rfDef{abl.A4.yo.psnr.n}{64}
\rfDef{abl.A4.yo.psnr.m}{1}
\rfDef{abl.A4.yo.psnr.abs}{26.79}
\rfDef{abl.A4.yo.ssim}{\ensuremath{-}0.001}
\rfDef{abl.A4.yo.ssim.r1abs}{0.0}
\rfDef{abl.A4.yo.ssim.hw}{0.005}
\rfDef{abl.A4.yo.ssim.ci}{[\ensuremath{-}0.006, +0.004]}
\rfDef{abl.A4.yo.ssim.lo}{\ensuremath{-}0.006}
\rfDef{abl.A4.yo.ssim.hi}{+0.004}
\rfDef{abl.A4.yo.ssim.neglo}{0.006}
\rfDef{abl.A4.yo.ssim.verdict}{inconclusive}
\rfDef{abl.A4.yo.ssim.n}{64}
\rfDef{abl.A4.yo.ssim.m}{1}
\rfDef{abl.A4.yo.ssim.abs}{0.862}
\rfDef{abl.A4.yo.lpips}{+0.002}
\rfDef{abl.A4.yo.lpips.r1abs}{0.0}
\rfDef{abl.A4.yo.lpips.hw}{0.003}
\rfDef{abl.A4.yo.lpips.ci}{[\ensuremath{-}0.001, +0.006]}
\rfDef{abl.A4.yo.lpips.lo}{\ensuremath{-}0.001}
\rfDef{abl.A4.yo.lpips.hi}{+0.006}
\rfDef{abl.A4.yo.lpips.neglo}{0.001}
\rfDef{abl.A4.yo.lpips.verdict}{inconclusive}
\rfDef{abl.A4.yo.lpips.n}{64}
\rfDef{abl.A4.yo.lpips.m}{1}
\rfDef{abl.A4.yo.lpips.abs}{0.111}
\rfDef{abl.A6.b16.psnr}{+0.04}
\rfDef{abl.A6.b16.ssim}{+0.003}
\rfDef{abl.A6.b16.lpips}{\ensuremath{-}0.002}
\rfDef{abl.A6.b16ref.psnr}{+0.05}
\rfDef{abl.A6.b16ref.psnr.r1abs}{0.0}
\rfDef{abl.A6.b16ref.psnr.hw}{0.10}
\rfDef{abl.A6.b16ref.psnr.ci}{[\ensuremath{-}0.05, +0.14]}
\rfDef{abl.A6.b16ref.psnr.lo}{\ensuremath{-}0.05}
\rfDef{abl.A6.b16ref.psnr.hi}{+0.14}
\rfDef{abl.A6.b16ref.psnr.neglo}{0.05}
\rfDef{abl.A6.b16ref.psnr.verdict}{inconclusive}
\rfDef{abl.A6.b16ref.psnr.n}{127}
\rfDef{abl.A6.b16ref.psnr.m}{1}
\rfDef{abl.A6.b16ref.psnr.abs}{21.94}
\rfDef{abl.A6.b16ref.ssim}{+0.003}
\rfDef{abl.A6.b16ref.ssim.r1abs}{0.0}
\rfDef{abl.A6.b16ref.ssim.hw}{0.006}
\rfDef{abl.A6.b16ref.ssim.ci}{[\ensuremath{-}0.003, +0.008]}
\rfDef{abl.A6.b16ref.ssim.lo}{\ensuremath{-}0.003}
\rfDef{abl.A6.b16ref.ssim.hi}{+0.008}
\rfDef{abl.A6.b16ref.ssim.neglo}{0.003}
\rfDef{abl.A6.b16ref.ssim.verdict}{inconclusive}
\rfDef{abl.A6.b16ref.ssim.n}{127}
\rfDef{abl.A6.b16ref.ssim.m}{1}
\rfDef{abl.A6.b16ref.ssim.abs}{0.689}
\rfDef{abl.A6.b16ref.lpips}{\ensuremath{-}0.002}
\rfDef{abl.A6.b16ref.lpips.r1abs}{0.0}
\rfDef{abl.A6.b16ref.lpips.hw}{0.004}
\rfDef{abl.A6.b16ref.lpips.ci}{[\ensuremath{-}0.006, +0.002]}
\rfDef{abl.A6.b16ref.lpips.lo}{\ensuremath{-}0.006}
\rfDef{abl.A6.b16ref.lpips.hi}{+0.002}
\rfDef{abl.A6.b16ref.lpips.neglo}{0.006}
\rfDef{abl.A6.b16ref.lpips.verdict}{inconclusive}
\rfDef{abl.A6.b16ref.lpips.n}{127}
\rfDef{abl.A6.b16ref.lpips.m}{1}
\rfDef{abl.A6.b16ref.lpips.abs}{0.266}
\rfDef{abl.A6.b64.psnr}{\pending{--}}
\rfDef{abl.A6.b64.ssim}{\pending{--}}
\rfDef{abl.A6.b64.lpips}{\pending{--}}
\rfDef{abl.A6.rs.psnr}{+0.16}
\rfDef{abl.A6.rs.psnr.r1abs}{0.2}
\rfDef{abl.A6.rs.psnr.hw}{0.35}
\rfDef{abl.A6.rs.psnr.ci}{[\ensuremath{-}0.19, +0.51]}
\rfDef{abl.A6.rs.psnr.lo}{\ensuremath{-}0.19}
\rfDef{abl.A6.rs.psnr.hi}{+0.51}
\rfDef{abl.A6.rs.psnr.neglo}{0.19}
\rfDef{abl.A6.rs.psnr.verdict}{inconclusive}
\rfDef{abl.A6.rs.psnr.n}{64}
\rfDef{abl.A6.rs.psnr.m}{1}
\rfDef{abl.A6.rs.psnr.abs}{28.45}
\rfDef{abl.A6.rs.ssim}{+0.004}
\rfDef{abl.A6.rs.ssim.r1abs}{0.0}
\rfDef{abl.A6.rs.ssim.hw}{0.008}
\rfDef{abl.A6.rs.ssim.ci}{[\ensuremath{-}0.004, +0.011]}
\rfDef{abl.A6.rs.ssim.lo}{\ensuremath{-}0.004}
\rfDef{abl.A6.rs.ssim.hi}{+0.011}
\rfDef{abl.A6.rs.ssim.neglo}{0.004}
\rfDef{abl.A6.rs.ssim.verdict}{inconclusive}
\rfDef{abl.A6.rs.ssim.n}{64}
\rfDef{abl.A6.rs.ssim.m}{1}
\rfDef{abl.A6.rs.ssim.abs}{0.890}
\rfDef{abl.A6.rs.lpips}{\ensuremath{-}0.002}
\rfDef{abl.A6.rs.lpips.r1abs}{0.0}
\rfDef{abl.A6.rs.lpips.hw}{0.004}
\rfDef{abl.A6.rs.lpips.ci}{[\ensuremath{-}0.006, +0.002]}
\rfDef{abl.A6.rs.lpips.lo}{\ensuremath{-}0.006}
\rfDef{abl.A6.rs.lpips.hi}{+0.002}
\rfDef{abl.A6.rs.lpips.neglo}{0.006}
\rfDef{abl.A6.rs.lpips.verdict}{inconclusive}
\rfDef{abl.A6.rs.lpips.n}{64}
\rfDef{abl.A6.rs.lpips.m}{1}
\rfDef{abl.A6.rs.lpips.abs}{0.098}
\rfDef{abl.A6.yo.psnr}{+0.11}
\rfDef{abl.A6.yo.psnr.r1abs}{0.1}
\rfDef{abl.A6.yo.psnr.hw}{0.19}
\rfDef{abl.A6.yo.psnr.ci}{[\ensuremath{-}0.08, +0.30]}
\rfDef{abl.A6.yo.psnr.lo}{\ensuremath{-}0.08}
\rfDef{abl.A6.yo.psnr.hi}{+0.30}
\rfDef{abl.A6.yo.psnr.neglo}{0.08}
\rfDef{abl.A6.yo.psnr.verdict}{inconclusive}
\rfDef{abl.A6.yo.psnr.n}{64}
\rfDef{abl.A6.yo.psnr.m}{1}
\rfDef{abl.A6.yo.psnr.abs}{26.98}
\rfDef{abl.A6.yo.ssim}{+0.002}
\rfDef{abl.A6.yo.ssim.r1abs}{0.0}
\rfDef{abl.A6.yo.ssim.hw}{0.005}
\rfDef{abl.A6.yo.ssim.ci}{[\ensuremath{-}0.003, +0.007]}
\rfDef{abl.A6.yo.ssim.lo}{\ensuremath{-}0.003}
\rfDef{abl.A6.yo.ssim.hi}{+0.007}
\rfDef{abl.A6.yo.ssim.neglo}{0.003}
\rfDef{abl.A6.yo.ssim.verdict}{inconclusive}
\rfDef{abl.A6.yo.ssim.n}{64}
\rfDef{abl.A6.yo.ssim.m}{1}
\rfDef{abl.A6.yo.ssim.abs}{0.866}
\rfDef{abl.A6.yo.lpips}{\ensuremath{-}0.002}
\rfDef{abl.A6.yo.lpips.r1abs}{0.0}
\rfDef{abl.A6.yo.lpips.hw}{0.003}
\rfDef{abl.A6.yo.lpips.ci}{[\ensuremath{-}0.005, +0.001]}
\rfDef{abl.A6.yo.lpips.lo}{\ensuremath{-}0.005}
\rfDef{abl.A6.yo.lpips.hi}{+0.001}
\rfDef{abl.A6.yo.lpips.neglo}{0.005}
\rfDef{abl.A6.yo.lpips.verdict}{inconclusive}
\rfDef{abl.A6.yo.lpips.n}{64}
\rfDef{abl.A6.yo.lpips.m}{1}
\rfDef{abl.A6.yo.lpips.abs}{0.107}
\rfDef{abl.A10.b16.psnr}{\ensuremath{-}0.02}
\rfDef{abl.A10.b16.psnr.r1abs}{0.0}
\rfDef{abl.A10.b16.psnr.hw}{0.09}
\rfDef{abl.A10.b16.psnr.ci}{[\ensuremath{-}0.11, +0.08]}
\rfDef{abl.A10.b16.psnr.lo}{\ensuremath{-}0.11}
\rfDef{abl.A10.b16.psnr.hi}{+0.08}
\rfDef{abl.A10.b16.psnr.neglo}{0.11}
\rfDef{abl.A10.b16.psnr.verdict}{inconclusive}
\rfDef{abl.A10.b16.psnr.n}{127}
\rfDef{abl.A10.b16.psnr.m}{1}
\rfDef{abl.A10.b16.psnr.abs}{21.96}
\rfDef{abl.A10.b16.ssim}{+0.000}
\rfDef{abl.A10.b16.ssim.r1abs}{0.0}
\rfDef{abl.A10.b16.ssim.hw}{0.006}
\rfDef{abl.A10.b16.ssim.ci}{[\ensuremath{-}0.006, +0.006]}
\rfDef{abl.A10.b16.ssim.lo}{\ensuremath{-}0.006}
\rfDef{abl.A10.b16.ssim.hi}{+0.006}
\rfDef{abl.A10.b16.ssim.neglo}{0.006}
\rfDef{abl.A10.b16.ssim.verdict}{inconclusive}
\rfDef{abl.A10.b16.ssim.n}{127}
\rfDef{abl.A10.b16.ssim.m}{1}
\rfDef{abl.A10.b16.ssim.abs}{0.688}
\rfDef{abl.A10.b16.lpips}{+0.001}
\rfDef{abl.A10.b16.lpips.r1abs}{0.0}
\rfDef{abl.A10.b16.lpips.hw}{0.004}
\rfDef{abl.A10.b16.lpips.ci}{[\ensuremath{-}0.002, +0.005]}
\rfDef{abl.A10.b16.lpips.lo}{\ensuremath{-}0.002}
\rfDef{abl.A10.b16.lpips.hi}{+0.005}
\rfDef{abl.A10.b16.lpips.neglo}{0.002}
\rfDef{abl.A10.b16.lpips.verdict}{inconclusive}
\rfDef{abl.A10.b16.lpips.n}{127}
\rfDef{abl.A10.b16.lpips.m}{1}
\rfDef{abl.A10.b16.lpips.abs}{0.267}
\rfDef{abl.A10.b16ref.psnr}{\ensuremath{-}0.01}
\rfDef{abl.A10.b16ref.psnr.r1abs}{0.0}
\rfDef{abl.A10.b16ref.psnr.hw}{0.10}
\rfDef{abl.A10.b16ref.psnr.ci}{[\ensuremath{-}0.11, +0.09]}
\rfDef{abl.A10.b16ref.psnr.lo}{\ensuremath{-}0.11}
\rfDef{abl.A10.b16ref.psnr.hi}{+0.09}
\rfDef{abl.A10.b16ref.psnr.neglo}{0.11}
\rfDef{abl.A10.b16ref.psnr.verdict}{inconclusive}
\rfDef{abl.A10.b16ref.psnr.n}{127}
\rfDef{abl.A10.b16ref.psnr.m}{1}
\rfDef{abl.A10.b16ref.psnr.abs}{21.88}
\rfDef{abl.A10.b16ref.ssim}{+0.000}
\rfDef{abl.A10.b16ref.ssim.r1abs}{0.0}
\rfDef{abl.A10.b16ref.ssim.hw}{0.006}
\rfDef{abl.A10.b16ref.ssim.ci}{[\ensuremath{-}0.006, +0.005]}
\rfDef{abl.A10.b16ref.ssim.lo}{\ensuremath{-}0.006}
\rfDef{abl.A10.b16ref.ssim.hi}{+0.005}
\rfDef{abl.A10.b16ref.ssim.neglo}{0.006}
\rfDef{abl.A10.b16ref.ssim.verdict}{inconclusive}
\rfDef{abl.A10.b16ref.ssim.n}{127}
\rfDef{abl.A10.b16ref.ssim.m}{1}
\rfDef{abl.A10.b16ref.ssim.abs}{0.685}
\rfDef{abl.A10.b16ref.lpips}{+0.001}
\rfDef{abl.A10.b16ref.lpips.r1abs}{0.0}
\rfDef{abl.A10.b16ref.lpips.hw}{0.004}
\rfDef{abl.A10.b16ref.lpips.ci}{[\ensuremath{-}0.002, +0.005]}
\rfDef{abl.A10.b16ref.lpips.lo}{\ensuremath{-}0.002}
\rfDef{abl.A10.b16ref.lpips.hi}{+0.005}
\rfDef{abl.A10.b16ref.lpips.neglo}{0.002}
\rfDef{abl.A10.b16ref.lpips.verdict}{inconclusive}
\rfDef{abl.A10.b16ref.lpips.n}{127}
\rfDef{abl.A10.b16ref.lpips.m}{1}
\rfDef{abl.A10.b16ref.lpips.abs}{0.269}
\rfDef{abl.A10.b64.psnr}{+0.02}
\rfDef{abl.A10.b64.psnr.r1abs}{0.0}
\rfDef{abl.A10.b64.psnr.hw}{0.14}
\rfDef{abl.A10.b64.psnr.ci}{[\ensuremath{-}0.13, +0.16]}
\rfDef{abl.A10.b64.psnr.lo}{\ensuremath{-}0.13}
\rfDef{abl.A10.b64.psnr.hi}{+0.16}
\rfDef{abl.A10.b64.psnr.neglo}{0.13}
\rfDef{abl.A10.b64.psnr.verdict}{inconclusive}
\rfDef{abl.A10.b64.psnr.n}{127}
\rfDef{abl.A10.b64.psnr.m}{1}
\rfDef{abl.A10.b64.psnr.abs}{23.16}
\rfDef{abl.A10.b64.ssim}{+0.001}
\rfDef{abl.A10.b64.ssim.r1abs}{0.0}
\rfDef{abl.A10.b64.ssim.hw}{0.007}
\rfDef{abl.A10.b64.ssim.ci}{[\ensuremath{-}0.006, +0.008]}
\rfDef{abl.A10.b64.ssim.lo}{\ensuremath{-}0.006}
\rfDef{abl.A10.b64.ssim.hi}{+0.008}
\rfDef{abl.A10.b64.ssim.neglo}{0.006}
\rfDef{abl.A10.b64.ssim.verdict}{inconclusive}
\rfDef{abl.A10.b64.ssim.n}{127}
\rfDef{abl.A10.b64.ssim.m}{1}
\rfDef{abl.A10.b64.ssim.abs}{0.724}
\rfDef{abl.A10.b64.lpips}{+0.001}
\rfDef{abl.A10.b64.lpips.r1abs}{0.0}
\rfDef{abl.A10.b64.lpips.hw}{0.005}
\rfDef{abl.A10.b64.lpips.ci}{[\ensuremath{-}0.004, +0.005]}
\rfDef{abl.A10.b64.lpips.lo}{\ensuremath{-}0.004}
\rfDef{abl.A10.b64.lpips.hi}{+0.005}
\rfDef{abl.A10.b64.lpips.neglo}{0.004}
\rfDef{abl.A10.b64.lpips.verdict}{inconclusive}
\rfDef{abl.A10.b64.lpips.n}{127}
\rfDef{abl.A10.b64.lpips.m}{1}
\rfDef{abl.A10.b64.lpips.abs}{0.226}
\rfDef{abl.A10.rs.psnr}{+0.23}
\rfDef{abl.A10.rs.psnr.r1abs}{0.2}
\rfDef{abl.A10.rs.psnr.hw}{0.35}
\rfDef{abl.A10.rs.psnr.ci}{[\ensuremath{-}0.12, +0.58]}
\rfDef{abl.A10.rs.psnr.lo}{\ensuremath{-}0.12}
\rfDef{abl.A10.rs.psnr.hi}{+0.58}
\rfDef{abl.A10.rs.psnr.neglo}{0.12}
\rfDef{abl.A10.rs.psnr.verdict}{inconclusive}
\rfDef{abl.A10.rs.psnr.n}{64}
\rfDef{abl.A10.rs.psnr.m}{1}
\rfDef{abl.A10.rs.psnr.abs}{28.52}
\rfDef{abl.A10.rs.ssim}{+0.004}
\rfDef{abl.A10.rs.ssim.r1abs}{0.0}
\rfDef{abl.A10.rs.ssim.hw}{0.008}
\rfDef{abl.A10.rs.ssim.ci}{[\ensuremath{-}0.003, +0.012]}
\rfDef{abl.A10.rs.ssim.lo}{\ensuremath{-}0.003}
\rfDef{abl.A10.rs.ssim.hi}{+0.012}
\rfDef{abl.A10.rs.ssim.neglo}{0.003}
\rfDef{abl.A10.rs.ssim.verdict}{inconclusive}
\rfDef{abl.A10.rs.ssim.n}{64}
\rfDef{abl.A10.rs.ssim.m}{1}
\rfDef{abl.A10.rs.ssim.abs}{0.891}
\rfDef{abl.A10.rs.lpips}{\ensuremath{-}0.003}
\rfDef{abl.A10.rs.lpips.r1abs}{0.0}
\rfDef{abl.A10.rs.lpips.hw}{0.004}
\rfDef{abl.A10.rs.lpips.ci}{[\ensuremath{-}0.007, +0.001]}
\rfDef{abl.A10.rs.lpips.lo}{\ensuremath{-}0.007}
\rfDef{abl.A10.rs.lpips.hi}{+0.001}
\rfDef{abl.A10.rs.lpips.neglo}{0.007}
\rfDef{abl.A10.rs.lpips.verdict}{inconclusive}
\rfDef{abl.A10.rs.lpips.n}{64}
\rfDef{abl.A10.rs.lpips.m}{1}
\rfDef{abl.A10.rs.lpips.abs}{0.097}
\rfDef{abl.A10.yo.psnr}{\ensuremath{-}0.14}
\rfDef{abl.A10.yo.psnr.r1abs}{0.1}
\rfDef{abl.A10.yo.psnr.hw}{0.20}
\rfDef{abl.A10.yo.psnr.ci}{[\ensuremath{-}0.34, +0.07]}
\rfDef{abl.A10.yo.psnr.lo}{\ensuremath{-}0.34}
\rfDef{abl.A10.yo.psnr.hi}{+0.07}
\rfDef{abl.A10.yo.psnr.neglo}{0.34}
\rfDef{abl.A10.yo.psnr.verdict}{inconclusive}
\rfDef{abl.A10.yo.psnr.n}{64}
\rfDef{abl.A10.yo.psnr.m}{1}
\rfDef{abl.A10.yo.psnr.abs}{26.74}
\rfDef{abl.A10.yo.ssim}{\ensuremath{-}0.005}
\rfDef{abl.A10.yo.ssim.r1abs}{0.0}
\rfDef{abl.A10.yo.ssim.hw}{0.005}
\rfDef{abl.A10.yo.ssim.ci}{[\ensuremath{-}0.010, +0.000]}
\rfDef{abl.A10.yo.ssim.lo}{\ensuremath{-}0.010}
\rfDef{abl.A10.yo.ssim.hi}{+0.000}
\rfDef{abl.A10.yo.ssim.neglo}{0.010}
\rfDef{abl.A10.yo.ssim.verdict}{worse}
\rfDef{abl.A10.yo.ssim.n}{64}
\rfDef{abl.A10.yo.ssim.m}{1}
\rfDef{abl.A10.yo.ssim.abs}{0.858}
\rfDef{abl.A10.yo.lpips}{+0.007}
\rfDef{abl.A10.yo.lpips.r1abs}{0.0}
\rfDef{abl.A10.yo.lpips.hw}{0.004}
\rfDef{abl.A10.yo.lpips.ci}{[+0.004, +0.011]}
\rfDef{abl.A10.yo.lpips.lo}{+0.004}
\rfDef{abl.A10.yo.lpips.hi}{+0.011}
\rfDef{abl.A10.yo.lpips.neglo}{\ensuremath{-}0.004}
\rfDef{abl.A10.yo.lpips.verdict}{worse}
\rfDef{abl.A10.yo.lpips.n}{64}
\rfDef{abl.A10.yo.lpips.m}{1}
\rfDef{abl.A10.yo.lpips.abs}{0.116}
\rfDef{abl.A11.b16.psnr}{\ensuremath{-}0.09}
\rfDef{abl.A11.b16.psnr.r1abs}{0.1}
\rfDef{abl.A11.b16.psnr.hw}{0.31}
\rfDef{abl.A11.b16.psnr.ci}{[\ensuremath{-}0.40, +0.22]}
\rfDef{abl.A11.b16.psnr.lo}{\ensuremath{-}0.40}
\rfDef{abl.A11.b16.psnr.hi}{+0.22}
\rfDef{abl.A11.b16.psnr.neglo}{0.40}
\rfDef{abl.A11.b16.psnr.verdict}{inconclusive}
\rfDef{abl.A11.b16.psnr.n}{127}
\rfDef{abl.A11.b16.psnr.m}{2}
\rfDef{abl.A11.b16.psnr.abs}{21.92}
\rfDef{abl.A11.b16.ssim}{\ensuremath{-}0.004}
\rfDef{abl.A11.b16.ssim.r1abs}{0.0}
\rfDef{abl.A11.b16.ssim.hw}{0.022}
\rfDef{abl.A11.b16.ssim.ci}{[\ensuremath{-}0.027, +0.018]}
\rfDef{abl.A11.b16.ssim.lo}{\ensuremath{-}0.027}
\rfDef{abl.A11.b16.ssim.hi}{+0.018}
\rfDef{abl.A11.b16.ssim.neglo}{0.027}
\rfDef{abl.A11.b16.ssim.verdict}{inconclusive}
\rfDef{abl.A11.b16.ssim.n}{127}
\rfDef{abl.A11.b16.ssim.m}{2}
\rfDef{abl.A11.b16.ssim.abs}{0.686}
\rfDef{abl.A11.b16.lpips}{+0.004}
\rfDef{abl.A11.b16.lpips.r1abs}{0.0}
\rfDef{abl.A11.b16.lpips.hw}{0.007}
\rfDef{abl.A11.b16.lpips.ci}{[\ensuremath{-}0.003, +0.011]}
\rfDef{abl.A11.b16.lpips.lo}{\ensuremath{-}0.003}
\rfDef{abl.A11.b16.lpips.hi}{+0.011}
\rfDef{abl.A11.b16.lpips.neglo}{0.003}
\rfDef{abl.A11.b16.lpips.verdict}{inconclusive}
\rfDef{abl.A11.b16.lpips.n}{127}
\rfDef{abl.A11.b16.lpips.m}{2}
\rfDef{abl.A11.b16.lpips.abs}{0.268}
\rfDef{abl.A11.b16ref.psnr}{\ensuremath{-}0.09}
\rfDef{abl.A11.b16ref.psnr.r1abs}{0.1}
\rfDef{abl.A11.b16ref.psnr.hw}{0.31}
\rfDef{abl.A11.b16ref.psnr.ci}{[\ensuremath{-}0.40, +0.22]}
\rfDef{abl.A11.b16ref.psnr.lo}{\ensuremath{-}0.40}
\rfDef{abl.A11.b16ref.psnr.hi}{+0.22}
\rfDef{abl.A11.b16ref.psnr.neglo}{0.40}
\rfDef{abl.A11.b16ref.psnr.verdict}{inconclusive}
\rfDef{abl.A11.b16ref.psnr.n}{127}
\rfDef{abl.A11.b16ref.psnr.m}{2}
\rfDef{abl.A11.b16ref.psnr.abs}{21.85}
\rfDef{abl.A11.b16ref.ssim}{\ensuremath{-}0.004}
\rfDef{abl.A11.b16ref.ssim.r1abs}{0.0}
\rfDef{abl.A11.b16ref.ssim.hw}{0.020}
\rfDef{abl.A11.b16ref.ssim.ci}{[\ensuremath{-}0.025, +0.016]}
\rfDef{abl.A11.b16ref.ssim.lo}{\ensuremath{-}0.025}
\rfDef{abl.A11.b16ref.ssim.hi}{+0.016}
\rfDef{abl.A11.b16ref.ssim.neglo}{0.025}
\rfDef{abl.A11.b16ref.ssim.verdict}{inconclusive}
\rfDef{abl.A11.b16ref.ssim.n}{127}
\rfDef{abl.A11.b16ref.ssim.m}{2}
\rfDef{abl.A11.b16ref.ssim.abs}{0.684}
\rfDef{abl.A11.b16ref.lpips}{+0.004}
\rfDef{abl.A11.b16ref.lpips.r1abs}{0.0}
\rfDef{abl.A11.b16ref.lpips.hw}{0.007}
\rfDef{abl.A11.b16ref.lpips.ci}{[\ensuremath{-}0.003, +0.011]}
\rfDef{abl.A11.b16ref.lpips.lo}{\ensuremath{-}0.003}
\rfDef{abl.A11.b16ref.lpips.hi}{+0.011}
\rfDef{abl.A11.b16ref.lpips.neglo}{0.003}
\rfDef{abl.A11.b16ref.lpips.verdict}{inconclusive}
\rfDef{abl.A11.b16ref.lpips.n}{127}
\rfDef{abl.A11.b16ref.lpips.m}{2}
\rfDef{abl.A11.b16ref.lpips.abs}{0.270}
\rfDef{abl.A11.b64.psnr}{\ensuremath{-}0.09}
\rfDef{abl.A11.b64.psnr.r1abs}{0.1}
\rfDef{abl.A11.b64.psnr.hw}{0.40}
\rfDef{abl.A11.b64.psnr.ci}{[\ensuremath{-}0.49, +0.32]}
\rfDef{abl.A11.b64.psnr.lo}{\ensuremath{-}0.49}
\rfDef{abl.A11.b64.psnr.hi}{+0.32}
\rfDef{abl.A11.b64.psnr.neglo}{0.49}
\rfDef{abl.A11.b64.psnr.verdict}{inconclusive}
\rfDef{abl.A11.b64.psnr.n}{127}
\rfDef{abl.A11.b64.psnr.m}{2}
\rfDef{abl.A11.b64.psnr.abs}{23.13}
\rfDef{abl.A11.b64.ssim}{\ensuremath{-}0.004}
\rfDef{abl.A11.b64.ssim.r1abs}{0.0}
\rfDef{abl.A11.b64.ssim.hw}{0.023}
\rfDef{abl.A11.b64.ssim.ci}{[\ensuremath{-}0.027, +0.019]}
\rfDef{abl.A11.b64.ssim.lo}{\ensuremath{-}0.027}
\rfDef{abl.A11.b64.ssim.hi}{+0.019}
\rfDef{abl.A11.b64.ssim.neglo}{0.027}
\rfDef{abl.A11.b64.ssim.verdict}{inconclusive}
\rfDef{abl.A11.b64.ssim.n}{127}
\rfDef{abl.A11.b64.ssim.m}{2}
\rfDef{abl.A11.b64.ssim.abs}{0.723}
\rfDef{abl.A11.b64.lpips}{+0.004}
\rfDef{abl.A11.b64.lpips.r1abs}{0.0}
\rfDef{abl.A11.b64.lpips.hw}{0.008}
\rfDef{abl.A11.b64.lpips.ci}{[\ensuremath{-}0.004, +0.012]}
\rfDef{abl.A11.b64.lpips.lo}{\ensuremath{-}0.004}
\rfDef{abl.A11.b64.lpips.hi}{+0.012}
\rfDef{abl.A11.b64.lpips.neglo}{0.004}
\rfDef{abl.A11.b64.lpips.verdict}{inconclusive}
\rfDef{abl.A11.b64.lpips.n}{127}
\rfDef{abl.A11.b64.lpips.m}{2}
\rfDef{abl.A11.b64.lpips.abs}{0.227}
\rfDef{abl.A11.rs.psnr}{+0.14}
\rfDef{abl.A11.rs.psnr.r1abs}{0.1}
\rfDef{abl.A11.rs.psnr.hw}{1.95}
\rfDef{abl.A11.rs.psnr.ci}{[\ensuremath{-}1.81, +2.09]}
\rfDef{abl.A11.rs.psnr.lo}{\ensuremath{-}1.81}
\rfDef{abl.A11.rs.psnr.hi}{+2.09}
\rfDef{abl.A11.rs.psnr.neglo}{1.81}
\rfDef{abl.A11.rs.psnr.verdict}{inconclusive}
\rfDef{abl.A11.rs.psnr.n}{64}
\rfDef{abl.A11.rs.psnr.m}{2}
\rfDef{abl.A11.rs.psnr.abs}{28.58}
\rfDef{abl.A11.rs.ssim}{+0.003}
\rfDef{abl.A11.rs.ssim.r1abs}{0.0}
\rfDef{abl.A11.rs.ssim.hw}{0.046}
\rfDef{abl.A11.rs.ssim.ci}{[\ensuremath{-}0.043, +0.048]}
\rfDef{abl.A11.rs.ssim.lo}{\ensuremath{-}0.043}
\rfDef{abl.A11.rs.ssim.hi}{+0.048}
\rfDef{abl.A11.rs.ssim.neglo}{0.043}
\rfDef{abl.A11.rs.ssim.verdict}{inconclusive}
\rfDef{abl.A11.rs.ssim.n}{64}
\rfDef{abl.A11.rs.ssim.m}{2}
\rfDef{abl.A11.rs.ssim.abs}{0.893}
\rfDef{abl.A11.rs.lpips}{\ensuremath{-}0.002}
\rfDef{abl.A11.rs.lpips.r1abs}{0.0}
\rfDef{abl.A11.rs.lpips.hw}{0.023}
\rfDef{abl.A11.rs.lpips.ci}{[\ensuremath{-}0.025, +0.021]}
\rfDef{abl.A11.rs.lpips.lo}{\ensuremath{-}0.025}
\rfDef{abl.A11.rs.lpips.hi}{+0.021}
\rfDef{abl.A11.rs.lpips.neglo}{0.025}
\rfDef{abl.A11.rs.lpips.verdict}{inconclusive}
\rfDef{abl.A11.rs.lpips.n}{64}
\rfDef{abl.A11.rs.lpips.m}{2}
\rfDef{abl.A11.rs.lpips.abs}{0.097}
\rfDef{abl.A11.yo.psnr}{+0.06}
\rfDef{abl.A11.yo.psnr.r1abs}{0.1}
\rfDef{abl.A11.yo.psnr.hw}{0.52}
\rfDef{abl.A11.yo.psnr.ci}{[\ensuremath{-}0.46, +0.58]}
\rfDef{abl.A11.yo.psnr.lo}{\ensuremath{-}0.46}
\rfDef{abl.A11.yo.psnr.hi}{+0.58}
\rfDef{abl.A11.yo.psnr.neglo}{0.46}
\rfDef{abl.A11.yo.psnr.verdict}{inconclusive}
\rfDef{abl.A11.yo.psnr.n}{64}
\rfDef{abl.A11.yo.psnr.m}{2}
\rfDef{abl.A11.yo.psnr.abs}{27.01}
\rfDef{abl.A11.yo.ssim}{+0.001}
\rfDef{abl.A11.yo.ssim.r1abs}{0.0}
\rfDef{abl.A11.yo.ssim.hw}{0.022}
\rfDef{abl.A11.yo.ssim.ci}{[\ensuremath{-}0.021, +0.023]}
\rfDef{abl.A11.yo.ssim.lo}{\ensuremath{-}0.021}
\rfDef{abl.A11.yo.ssim.hi}{+0.023}
\rfDef{abl.A11.yo.ssim.neglo}{0.021}
\rfDef{abl.A11.yo.ssim.verdict}{inconclusive}
\rfDef{abl.A11.yo.ssim.n}{64}
\rfDef{abl.A11.yo.ssim.m}{2}
\rfDef{abl.A11.yo.ssim.abs}{0.867}
\rfDef{abl.A11.yo.lpips}{+0.000}
\rfDef{abl.A11.yo.lpips.r1abs}{0.0}
\rfDef{abl.A11.yo.lpips.hw}{0.009}
\rfDef{abl.A11.yo.lpips.ci}{[\ensuremath{-}0.009, +0.009]}
\rfDef{abl.A11.yo.lpips.lo}{\ensuremath{-}0.009}
\rfDef{abl.A11.yo.lpips.hi}{+0.009}
\rfDef{abl.A11.yo.lpips.neglo}{0.009}
\rfDef{abl.A11.yo.lpips.verdict}{inconclusive}
\rfDef{abl.A11.yo.lpips.n}{64}
\rfDef{abl.A11.yo.lpips.m}{2}
\rfDef{abl.A11.yo.lpips.abs}{0.107}
\rfDef{abl.P1.b16.psnr}{\ensuremath{-}1.37}
\rfDef{abl.P1.b16.psnr.r1abs}{1.4}
\rfDef{abl.P1.b16.psnr.hw}{0.13}
\rfDef{abl.P1.b16.psnr.ci}{[\ensuremath{-}1.49, \ensuremath{-}1.24]}
\rfDef{abl.P1.b16.psnr.lo}{\ensuremath{-}1.49}
\rfDef{abl.P1.b16.psnr.hi}{\ensuremath{-}1.24}
\rfDef{abl.P1.b16.psnr.neglo}{1.49}
\rfDef{abl.P1.b16.psnr.verdict}{worse}
\rfDef{abl.P1.b16.psnr.n}{127}
\rfDef{abl.P1.b16.psnr.m}{1}
\rfDef{abl.P1.b16.psnr.abs}{20.60}
\rfDef{abl.P1.b16.ssim}{\ensuremath{-}0.069}
\rfDef{abl.P1.b16.ssim.r1abs}{0.1}
\rfDef{abl.P1.b16.ssim.hw}{0.007}
\rfDef{abl.P1.b16.ssim.ci}{[\ensuremath{-}0.076, \ensuremath{-}0.063]}
\rfDef{abl.P1.b16.ssim.lo}{\ensuremath{-}0.076}
\rfDef{abl.P1.b16.ssim.hi}{\ensuremath{-}0.063}
\rfDef{abl.P1.b16.ssim.neglo}{0.076}
\rfDef{abl.P1.b16.ssim.verdict}{worse}
\rfDef{abl.P1.b16.ssim.n}{127}
\rfDef{abl.P1.b16.ssim.m}{1}
\rfDef{abl.P1.b16.ssim.abs}{0.619}
\rfDef{abl.P1.b16.lpips}{+0.079}
\rfDef{abl.P1.b16.lpips.r1abs}{0.1}
\rfDef{abl.P1.b16.lpips.hw}{0.005}
\rfDef{abl.P1.b16.lpips.ci}{[+0.074, +0.083]}
\rfDef{abl.P1.b16.lpips.lo}{+0.074}
\rfDef{abl.P1.b16.lpips.hi}{+0.083}
\rfDef{abl.P1.b16.lpips.neglo}{\ensuremath{-}0.074}
\rfDef{abl.P1.b16.lpips.verdict}{worse}
\rfDef{abl.P1.b16.lpips.n}{127}
\rfDef{abl.P1.b16.lpips.m}{1}
\rfDef{abl.P1.b16.lpips.abs}{0.345}
\rfDef{abl.P1.b16ref.psnr}{\ensuremath{-}1.44}
\rfDef{abl.P1.b16ref.psnr.r1abs}{1.4}
\rfDef{abl.P1.b16ref.psnr.hw}{0.13}
\rfDef{abl.P1.b16ref.psnr.ci}{[\ensuremath{-}1.57, \ensuremath{-}1.31]}
\rfDef{abl.P1.b16ref.psnr.lo}{\ensuremath{-}1.57}
\rfDef{abl.P1.b16ref.psnr.hi}{\ensuremath{-}1.31}
\rfDef{abl.P1.b16ref.psnr.neglo}{1.57}
\rfDef{abl.P1.b16ref.psnr.verdict}{worse}
\rfDef{abl.P1.b16ref.psnr.n}{127}
\rfDef{abl.P1.b16ref.psnr.m}{1}
\rfDef{abl.P1.b16ref.psnr.abs}{20.45}
\rfDef{abl.P1.b16ref.ssim}{\ensuremath{-}0.071}
\rfDef{abl.P1.b16ref.ssim.r1abs}{0.1}
\rfDef{abl.P1.b16ref.ssim.hw}{0.006}
\rfDef{abl.P1.b16ref.ssim.ci}{[\ensuremath{-}0.078, \ensuremath{-}0.065]}
\rfDef{abl.P1.b16ref.ssim.lo}{\ensuremath{-}0.078}
\rfDef{abl.P1.b16ref.ssim.hi}{\ensuremath{-}0.065}
\rfDef{abl.P1.b16ref.ssim.neglo}{0.078}
\rfDef{abl.P1.b16ref.ssim.verdict}{worse}
\rfDef{abl.P1.b16ref.ssim.n}{127}
\rfDef{abl.P1.b16ref.ssim.m}{1}
\rfDef{abl.P1.b16ref.ssim.abs}{0.614}
\rfDef{abl.P1.b16ref.lpips}{+0.080}
\rfDef{abl.P1.b16ref.lpips.r1abs}{0.1}
\rfDef{abl.P1.b16ref.lpips.hw}{0.005}
\rfDef{abl.P1.b16ref.lpips.ci}{[+0.075, +0.084]}
\rfDef{abl.P1.b16ref.lpips.lo}{+0.075}
\rfDef{abl.P1.b16ref.lpips.hi}{+0.084}
\rfDef{abl.P1.b16ref.lpips.neglo}{\ensuremath{-}0.075}
\rfDef{abl.P1.b16ref.lpips.verdict}{worse}
\rfDef{abl.P1.b16ref.lpips.n}{127}
\rfDef{abl.P1.b16ref.lpips.m}{1}
\rfDef{abl.P1.b16ref.lpips.abs}{0.347}
\rfDef{abl.P1.b64.psnr}{\pending{--}}
\rfDef{abl.P1.b64.ssim}{\pending{--}}
\rfDef{abl.P1.b64.lpips}{\pending{--}}
\rfDef{abl.P1.rs.psnr}{\ensuremath{-}1.67}
\rfDef{abl.P1.rs.psnr.r1abs}{1.7}
\rfDef{abl.P1.rs.psnr.hw}{0.35}
\rfDef{abl.P1.rs.psnr.ci}{[\ensuremath{-}2.02, \ensuremath{-}1.32]}
\rfDef{abl.P1.rs.psnr.lo}{\ensuremath{-}2.02}
\rfDef{abl.P1.rs.psnr.hi}{\ensuremath{-}1.32}
\rfDef{abl.P1.rs.psnr.neglo}{2.02}
\rfDef{abl.P1.rs.psnr.verdict}{worse}
\rfDef{abl.P1.rs.psnr.n}{64}
\rfDef{abl.P1.rs.psnr.m}{1}
\rfDef{abl.P1.rs.psnr.abs}{26.61}
\rfDef{abl.P1.rs.ssim}{\ensuremath{-}0.023}
\rfDef{abl.P1.rs.ssim.r1abs}{0.0}
\rfDef{abl.P1.rs.ssim.hw}{0.008}
\rfDef{abl.P1.rs.ssim.ci}{[\ensuremath{-}0.031, \ensuremath{-}0.015]}
\rfDef{abl.P1.rs.ssim.lo}{\ensuremath{-}0.031}
\rfDef{abl.P1.rs.ssim.hi}{\ensuremath{-}0.015}
\rfDef{abl.P1.rs.ssim.neglo}{0.031}
\rfDef{abl.P1.rs.ssim.verdict}{worse}
\rfDef{abl.P1.rs.ssim.n}{64}
\rfDef{abl.P1.rs.ssim.m}{1}
\rfDef{abl.P1.rs.ssim.abs}{0.864}
\rfDef{abl.P1.rs.lpips}{+0.027}
\rfDef{abl.P1.rs.lpips.r1abs}{0.0}
\rfDef{abl.P1.rs.lpips.hw}{0.004}
\rfDef{abl.P1.rs.lpips.ci}{[+0.023, +0.032]}
\rfDef{abl.P1.rs.lpips.lo}{+0.023}
\rfDef{abl.P1.rs.lpips.hi}{+0.032}
\rfDef{abl.P1.rs.lpips.neglo}{\ensuremath{-}0.023}
\rfDef{abl.P1.rs.lpips.verdict}{worse}
\rfDef{abl.P1.rs.lpips.n}{64}
\rfDef{abl.P1.rs.lpips.m}{1}
\rfDef{abl.P1.rs.lpips.abs}{0.127}
\rfDef{abl.P1.yo.psnr}{\ensuremath{-}2.40}
\rfDef{abl.P1.yo.psnr.r1abs}{2.4}
\rfDef{abl.P1.yo.psnr.hw}{0.34}
\rfDef{abl.P1.yo.psnr.ci}{[\ensuremath{-}2.75, \ensuremath{-}2.06]}
\rfDef{abl.P1.yo.psnr.lo}{\ensuremath{-}2.75}
\rfDef{abl.P1.yo.psnr.hi}{\ensuremath{-}2.06}
\rfDef{abl.P1.yo.psnr.neglo}{2.75}
\rfDef{abl.P1.yo.psnr.verdict}{worse}
\rfDef{abl.P1.yo.psnr.n}{64}
\rfDef{abl.P1.yo.psnr.m}{1}
\rfDef{abl.P1.yo.psnr.abs}{24.47}
\rfDef{abl.P1.yo.ssim}{\ensuremath{-}0.044}
\rfDef{abl.P1.yo.ssim.r1abs}{0.0}
\rfDef{abl.P1.yo.ssim.hw}{0.006}
\rfDef{abl.P1.yo.ssim.ci}{[\ensuremath{-}0.050, \ensuremath{-}0.038]}
\rfDef{abl.P1.yo.ssim.lo}{\ensuremath{-}0.050}
\rfDef{abl.P1.yo.ssim.hi}{\ensuremath{-}0.038}
\rfDef{abl.P1.yo.ssim.neglo}{0.050}
\rfDef{abl.P1.yo.ssim.verdict}{worse}
\rfDef{abl.P1.yo.ssim.n}{64}
\rfDef{abl.P1.yo.ssim.m}{1}
\rfDef{abl.P1.yo.ssim.abs}{0.819}
\rfDef{abl.P1.yo.lpips}{+0.042}
\rfDef{abl.P1.yo.lpips.r1abs}{0.0}
\rfDef{abl.P1.yo.lpips.hw}{0.005}
\rfDef{abl.P1.yo.lpips.ci}{[+0.038, +0.047]}
\rfDef{abl.P1.yo.lpips.lo}{+0.038}
\rfDef{abl.P1.yo.lpips.hi}{+0.047}
\rfDef{abl.P1.yo.lpips.neglo}{\ensuremath{-}0.038}
\rfDef{abl.P1.yo.lpips.verdict}{worse}
\rfDef{abl.P1.yo.lpips.n}{64}
\rfDef{abl.P1.yo.lpips.m}{1}
\rfDef{abl.P1.yo.lpips.abs}{0.151}
\rfDef{abl.M1.b16.psnr}{\ensuremath{-}0.10}
\rfDef{abl.M1.b16.ssim}{\ensuremath{-}0.002}
\rfDef{abl.M1.b16.lpips}{+0.008}
\rfDef{abl.M1.b16ref.psnr}{\ensuremath{-}0.10}
\rfDef{abl.M1.b16ref.psnr.r1abs}{0.1}
\rfDef{abl.M1.b16ref.psnr.hw}{0.10}
\rfDef{abl.M1.b16ref.psnr.ci}{[\ensuremath{-}0.20, \ensuremath{-}0.01]}
\rfDef{abl.M1.b16ref.psnr.lo}{\ensuremath{-}0.20}
\rfDef{abl.M1.b16ref.psnr.hi}{\ensuremath{-}0.01}
\rfDef{abl.M1.b16ref.psnr.neglo}{0.20}
\rfDef{abl.M1.b16ref.psnr.verdict}{worse}
\rfDef{abl.M1.b16ref.psnr.n}{127}
\rfDef{abl.M1.b16ref.psnr.m}{1}
\rfDef{abl.M1.b16ref.psnr.abs}{21.78}
\rfDef{abl.M1.b16ref.ssim}{\ensuremath{-}0.003}
\rfDef{abl.M1.b16ref.ssim.r1abs}{0.0}
\rfDef{abl.M1.b16ref.ssim.hw}{0.006}
\rfDef{abl.M1.b16ref.ssim.ci}{[\ensuremath{-}0.008, +0.003]}
\rfDef{abl.M1.b16ref.ssim.lo}{\ensuremath{-}0.008}
\rfDef{abl.M1.b16ref.ssim.hi}{+0.003}
\rfDef{abl.M1.b16ref.ssim.neglo}{0.008}
\rfDef{abl.M1.b16ref.ssim.verdict}{inconclusive}
\rfDef{abl.M1.b16ref.ssim.n}{127}
\rfDef{abl.M1.b16ref.ssim.m}{1}
\rfDef{abl.M1.b16ref.ssim.abs}{0.683}
\rfDef{abl.M1.b16ref.lpips}{+0.008}
\rfDef{abl.M1.b16ref.lpips.r1abs}{0.0}
\rfDef{abl.M1.b16ref.lpips.hw}{0.004}
\rfDef{abl.M1.b16ref.lpips.ci}{[+0.004, +0.012]}
\rfDef{abl.M1.b16ref.lpips.lo}{+0.004}
\rfDef{abl.M1.b16ref.lpips.hi}{+0.012}
\rfDef{abl.M1.b16ref.lpips.neglo}{\ensuremath{-}0.004}
\rfDef{abl.M1.b16ref.lpips.verdict}{worse}
\rfDef{abl.M1.b16ref.lpips.n}{127}
\rfDef{abl.M1.b16ref.lpips.m}{1}
\rfDef{abl.M1.b16ref.lpips.abs}{0.276}
\rfDef{abl.M1.b64.psnr}{\pending{--}}
\rfDef{abl.M1.b64.ssim}{\pending{--}}
\rfDef{abl.M1.b64.lpips}{\pending{--}}
\rfDef{abl.M1.rs.psnr}{\ensuremath{-}0.54}
\rfDef{abl.M1.rs.psnr.r1abs}{0.5}
\rfDef{abl.M1.rs.psnr.hw}{0.35}
\rfDef{abl.M1.rs.psnr.ci}{[\ensuremath{-}0.88, \ensuremath{-}0.19]}
\rfDef{abl.M1.rs.psnr.lo}{\ensuremath{-}0.88}
\rfDef{abl.M1.rs.psnr.hi}{\ensuremath{-}0.19}
\rfDef{abl.M1.rs.psnr.neglo}{0.88}
\rfDef{abl.M1.rs.psnr.verdict}{worse}
\rfDef{abl.M1.rs.psnr.n}{64}
\rfDef{abl.M1.rs.psnr.m}{1}
\rfDef{abl.M1.rs.psnr.abs}{27.75}
\rfDef{abl.M1.rs.ssim}{\ensuremath{-}0.009}
\rfDef{abl.M1.rs.ssim.r1abs}{0.0}
\rfDef{abl.M1.rs.ssim.hw}{0.008}
\rfDef{abl.M1.rs.ssim.ci}{[\ensuremath{-}0.017, \ensuremath{-}0.002]}
\rfDef{abl.M1.rs.ssim.lo}{\ensuremath{-}0.017}
\rfDef{abl.M1.rs.ssim.hi}{\ensuremath{-}0.002}
\rfDef{abl.M1.rs.ssim.neglo}{0.017}
\rfDef{abl.M1.rs.ssim.verdict}{worse}
\rfDef{abl.M1.rs.ssim.n}{64}
\rfDef{abl.M1.rs.ssim.m}{1}
\rfDef{abl.M1.rs.ssim.abs}{0.877}
\rfDef{abl.M1.rs.lpips}{+0.015}
\rfDef{abl.M1.rs.lpips.r1abs}{0.0}
\rfDef{abl.M1.rs.lpips.hw}{0.004}
\rfDef{abl.M1.rs.lpips.ci}{[+0.011, +0.019]}
\rfDef{abl.M1.rs.lpips.lo}{+0.011}
\rfDef{abl.M1.rs.lpips.hi}{+0.019}
\rfDef{abl.M1.rs.lpips.neglo}{\ensuremath{-}0.011}
\rfDef{abl.M1.rs.lpips.verdict}{worse}
\rfDef{abl.M1.rs.lpips.n}{64}
\rfDef{abl.M1.rs.lpips.m}{1}
\rfDef{abl.M1.rs.lpips.abs}{0.115}
\rfDef{abl.M1.yo.psnr}{\ensuremath{-}0.60}
\rfDef{abl.M1.yo.psnr.r1abs}{0.6}
\rfDef{abl.M1.yo.psnr.hw}{0.20}
\rfDef{abl.M1.yo.psnr.ci}{[\ensuremath{-}0.80, \ensuremath{-}0.40]}
\rfDef{abl.M1.yo.psnr.lo}{\ensuremath{-}0.80}
\rfDef{abl.M1.yo.psnr.hi}{\ensuremath{-}0.40}
\rfDef{abl.M1.yo.psnr.neglo}{0.80}
\rfDef{abl.M1.yo.psnr.verdict}{worse}
\rfDef{abl.M1.yo.psnr.n}{64}
\rfDef{abl.M1.yo.psnr.m}{1}
\rfDef{abl.M1.yo.psnr.abs}{26.27}
\rfDef{abl.M1.yo.ssim}{\ensuremath{-}0.013}
\rfDef{abl.M1.yo.ssim.r1abs}{0.0}
\rfDef{abl.M1.yo.ssim.hw}{0.005}
\rfDef{abl.M1.yo.ssim.ci}{[\ensuremath{-}0.019, \ensuremath{-}0.008]}
\rfDef{abl.M1.yo.ssim.lo}{\ensuremath{-}0.019}
\rfDef{abl.M1.yo.ssim.hi}{\ensuremath{-}0.008}
\rfDef{abl.M1.yo.ssim.neglo}{0.019}
\rfDef{abl.M1.yo.ssim.verdict}{worse}
\rfDef{abl.M1.yo.ssim.n}{64}
\rfDef{abl.M1.yo.ssim.m}{1}
\rfDef{abl.M1.yo.ssim.abs}{0.850}
\rfDef{abl.M1.yo.lpips}{+0.016}
\rfDef{abl.M1.yo.lpips.r1abs}{0.0}
\rfDef{abl.M1.yo.lpips.hw}{0.003}
\rfDef{abl.M1.yo.lpips.ci}{[+0.013, +0.019]}
\rfDef{abl.M1.yo.lpips.lo}{+0.013}
\rfDef{abl.M1.yo.lpips.hi}{+0.019}
\rfDef{abl.M1.yo.lpips.neglo}{\ensuremath{-}0.013}
\rfDef{abl.M1.yo.lpips.verdict}{worse}
\rfDef{abl.M1.yo.lpips.n}{64}
\rfDef{abl.M1.yo.lpips.m}{1}
\rfDef{abl.M1.yo.lpips.abs}{0.125}
\rfDef{abl.M2.b16.psnr}{\ensuremath{-}0.01}
\rfDef{abl.M2.b16.ssim}{\ensuremath{-}0.001}
\rfDef{abl.M2.b16.lpips}{+0.001}
\rfDef{abl.M2.b16ref.psnr}{\ensuremath{-}0.01}
\rfDef{abl.M2.b16ref.psnr.r1abs}{0.0}
\rfDef{abl.M2.b16ref.psnr.hw}{0.10}
\rfDef{abl.M2.b16ref.psnr.ci}{[\ensuremath{-}0.11, +0.09]}
\rfDef{abl.M2.b16ref.psnr.lo}{\ensuremath{-}0.11}
\rfDef{abl.M2.b16ref.psnr.hi}{+0.09}
\rfDef{abl.M2.b16ref.psnr.neglo}{0.11}
\rfDef{abl.M2.b16ref.psnr.verdict}{inconclusive}
\rfDef{abl.M2.b16ref.psnr.n}{127}
\rfDef{abl.M2.b16ref.psnr.m}{1}
\rfDef{abl.M2.b16ref.psnr.abs}{21.88}
\rfDef{abl.M2.b16ref.ssim}{\ensuremath{-}0.001}
\rfDef{abl.M2.b16ref.ssim.r1abs}{0.0}
\rfDef{abl.M2.b16ref.ssim.hw}{0.006}
\rfDef{abl.M2.b16ref.ssim.ci}{[\ensuremath{-}0.006, +0.005]}
\rfDef{abl.M2.b16ref.ssim.lo}{\ensuremath{-}0.006}
\rfDef{abl.M2.b16ref.ssim.hi}{+0.005}
\rfDef{abl.M2.b16ref.ssim.neglo}{0.006}
\rfDef{abl.M2.b16ref.ssim.verdict}{inconclusive}
\rfDef{abl.M2.b16ref.ssim.n}{127}
\rfDef{abl.M2.b16ref.ssim.m}{1}
\rfDef{abl.M2.b16ref.ssim.abs}{0.685}
\rfDef{abl.M2.b16ref.lpips}{+0.001}
\rfDef{abl.M2.b16ref.lpips.r1abs}{0.0}
\rfDef{abl.M2.b16ref.lpips.hw}{0.004}
\rfDef{abl.M2.b16ref.lpips.ci}{[\ensuremath{-}0.003, +0.005]}
\rfDef{abl.M2.b16ref.lpips.lo}{\ensuremath{-}0.003}
\rfDef{abl.M2.b16ref.lpips.hi}{+0.005}
\rfDef{abl.M2.b16ref.lpips.neglo}{0.003}
\rfDef{abl.M2.b16ref.lpips.verdict}{inconclusive}
\rfDef{abl.M2.b16ref.lpips.n}{127}
\rfDef{abl.M2.b16ref.lpips.m}{1}
\rfDef{abl.M2.b16ref.lpips.abs}{0.269}
\rfDef{abl.M2.b64.psnr}{\pending{--}}
\rfDef{abl.M2.b64.ssim}{\pending{--}}
\rfDef{abl.M2.b64.lpips}{\pending{--}}
\rfDef{abl.M2.rs.psnr}{+0.17}
\rfDef{abl.M2.rs.psnr.r1abs}{0.2}
\rfDef{abl.M2.rs.psnr.hw}{0.35}
\rfDef{abl.M2.rs.psnr.ci}{[\ensuremath{-}0.18, +0.51]}
\rfDef{abl.M2.rs.psnr.lo}{\ensuremath{-}0.18}
\rfDef{abl.M2.rs.psnr.hi}{+0.51}
\rfDef{abl.M2.rs.psnr.neglo}{0.18}
\rfDef{abl.M2.rs.psnr.verdict}{inconclusive}
\rfDef{abl.M2.rs.psnr.n}{64}
\rfDef{abl.M2.rs.psnr.m}{1}
\rfDef{abl.M2.rs.psnr.abs}{28.45}
\rfDef{abl.M2.rs.ssim}{+0.004}
\rfDef{abl.M2.rs.ssim.r1abs}{0.0}
\rfDef{abl.M2.rs.ssim.hw}{0.008}
\rfDef{abl.M2.rs.ssim.ci}{[\ensuremath{-}0.004, +0.011]}
\rfDef{abl.M2.rs.ssim.lo}{\ensuremath{-}0.004}
\rfDef{abl.M2.rs.ssim.hi}{+0.011}
\rfDef{abl.M2.rs.ssim.neglo}{0.004}
\rfDef{abl.M2.rs.ssim.verdict}{inconclusive}
\rfDef{abl.M2.rs.ssim.n}{64}
\rfDef{abl.M2.rs.ssim.m}{1}
\rfDef{abl.M2.rs.ssim.abs}{0.890}
\rfDef{abl.M2.rs.lpips}{\ensuremath{-}0.002}
\rfDef{abl.M2.rs.lpips.r1abs}{0.0}
\rfDef{abl.M2.rs.lpips.hw}{0.004}
\rfDef{abl.M2.rs.lpips.ci}{[\ensuremath{-}0.006, +0.002]}
\rfDef{abl.M2.rs.lpips.lo}{\ensuremath{-}0.006}
\rfDef{abl.M2.rs.lpips.hi}{+0.002}
\rfDef{abl.M2.rs.lpips.neglo}{0.006}
\rfDef{abl.M2.rs.lpips.verdict}{inconclusive}
\rfDef{abl.M2.rs.lpips.n}{64}
\rfDef{abl.M2.rs.lpips.m}{1}
\rfDef{abl.M2.rs.lpips.abs}{0.098}
\rfDef{abl.M2.yo.psnr}{\ensuremath{-}0.03}
\rfDef{abl.M2.yo.psnr.r1abs}{0.0}
\rfDef{abl.M2.yo.psnr.hw}{0.19}
\rfDef{abl.M2.yo.psnr.ci}{[\ensuremath{-}0.22, +0.16]}
\rfDef{abl.M2.yo.psnr.lo}{\ensuremath{-}0.22}
\rfDef{abl.M2.yo.psnr.hi}{+0.16}
\rfDef{abl.M2.yo.psnr.neglo}{0.22}
\rfDef{abl.M2.yo.psnr.verdict}{inconclusive}
\rfDef{abl.M2.yo.psnr.n}{64}
\rfDef{abl.M2.yo.psnr.m}{1}
\rfDef{abl.M2.yo.psnr.abs}{26.84}
\rfDef{abl.M2.yo.ssim}{+0.000}
\rfDef{abl.M2.yo.ssim.r1abs}{0.0}
\rfDef{abl.M2.yo.ssim.hw}{0.005}
\rfDef{abl.M2.yo.ssim.ci}{[\ensuremath{-}0.005, +0.005]}
\rfDef{abl.M2.yo.ssim.lo}{\ensuremath{-}0.005}
\rfDef{abl.M2.yo.ssim.hi}{+0.005}
\rfDef{abl.M2.yo.ssim.neglo}{0.005}
\rfDef{abl.M2.yo.ssim.verdict}{inconclusive}
\rfDef{abl.M2.yo.ssim.n}{64}
\rfDef{abl.M2.yo.ssim.m}{1}
\rfDef{abl.M2.yo.ssim.abs}{0.863}
\rfDef{abl.M2.yo.lpips}{+0.001}
\rfDef{abl.M2.yo.lpips.r1abs}{0.0}
\rfDef{abl.M2.yo.lpips.hw}{0.003}
\rfDef{abl.M2.yo.lpips.ci}{[\ensuremath{-}0.002, +0.004]}
\rfDef{abl.M2.yo.lpips.lo}{\ensuremath{-}0.002}
\rfDef{abl.M2.yo.lpips.hi}{+0.004}
\rfDef{abl.M2.yo.lpips.neglo}{0.002}
\rfDef{abl.M2.yo.lpips.verdict}{inconclusive}
\rfDef{abl.M2.yo.lpips.n}{64}
\rfDef{abl.M2.yo.lpips.m}{1}
\rfDef{abl.M2.yo.lpips.abs}{0.110}
\rfDef{abl.A7.b16.psnr}{+0.00}
\rfDef{abl.A7.b16.psnr.r1abs}{0.0}
\rfDef{abl.A7.b16.psnr.hw}{0.01}
\rfDef{abl.A7.b16.psnr.ci}{[\ensuremath{-}0.01, +0.01]}
\rfDef{abl.A7.b16.psnr.lo}{\ensuremath{-}0.01}
\rfDef{abl.A7.b16.psnr.hi}{+0.01}
\rfDef{abl.A7.b16.psnr.neglo}{0.01}
\rfDef{abl.A7.b16.psnr.verdict}{equivalent}
\rfDef{abl.A7.b16.psnr.n}{127}
\rfDef{abl.A7.b16.psnr.m}{1}
\rfDef{abl.A7.b16.psnr.abs}{21.97}
\rfDef{abl.A7.b16.ssim}{+0.000}
\rfDef{abl.A7.b16.ssim.r1abs}{0.0}
\rfDef{abl.A7.b16.ssim.hw}{0.001}
\rfDef{abl.A7.b16.ssim.ci}{[+0.000, +0.001]}
\rfDef{abl.A7.b16.ssim.lo}{+0.000}
\rfDef{abl.A7.b16.ssim.hi}{+0.001}
\rfDef{abl.A7.b16.ssim.neglo}{0.000}
\rfDef{abl.A7.b16.ssim.verdict}{inconclusive}
\rfDef{abl.A7.b16.ssim.n}{127}
\rfDef{abl.A7.b16.ssim.m}{1}
\rfDef{abl.A7.b16.ssim.abs}{0.688}
\rfDef{abl.A7.b16.lpips}{+0.000}
\rfDef{abl.A7.b16.lpips.r1abs}{0.0}
\rfDef{abl.A7.b16.lpips.hw}{0.000}
\rfDef{abl.A7.b16.lpips.ci}{[+0.000, +0.000]}
\rfDef{abl.A7.b16.lpips.lo}{+0.000}
\rfDef{abl.A7.b16.lpips.hi}{+0.000}
\rfDef{abl.A7.b16.lpips.neglo}{0.000}
\rfDef{abl.A7.b16.lpips.verdict}{inconclusive}
\rfDef{abl.A7.b16.lpips.n}{127}
\rfDef{abl.A7.b16.lpips.m}{1}
\rfDef{abl.A7.b16.lpips.abs}{0.266}
\rfDef{abl.A7.b16ref.psnr}{+0.00}
\rfDef{abl.A7.b16ref.psnr.r1abs}{0.0}
\rfDef{abl.A7.b16ref.psnr.hw}{0.00}
\rfDef{abl.A7.b16ref.psnr.ci}{[+0.00, +0.00]}
\rfDef{abl.A7.b16ref.psnr.lo}{+0.00}
\rfDef{abl.A7.b16ref.psnr.hi}{+0.00}
\rfDef{abl.A7.b16ref.psnr.neglo}{0.00}
\rfDef{abl.A7.b16ref.psnr.verdict}{equivalent}
\rfDef{abl.A7.b16ref.psnr.n}{127}
\rfDef{abl.A7.b16ref.psnr.m}{1}
\rfDef{abl.A7.b16ref.psnr.abs}{21.89}
\rfDef{abl.A7.b16ref.ssim}{+0.000}
\rfDef{abl.A7.b16ref.ssim.r1abs}{0.0}
\rfDef{abl.A7.b16ref.ssim.hw}{0.000}
\rfDef{abl.A7.b16ref.ssim.ci}{[+0.000, +0.000]}
\rfDef{abl.A7.b16ref.ssim.lo}{+0.000}
\rfDef{abl.A7.b16ref.ssim.hi}{+0.000}
\rfDef{abl.A7.b16ref.ssim.neglo}{0.000}
\rfDef{abl.A7.b16ref.ssim.verdict}{inconclusive}
\rfDef{abl.A7.b16ref.ssim.n}{127}
\rfDef{abl.A7.b16ref.ssim.m}{1}
\rfDef{abl.A7.b16ref.ssim.abs}{0.686}
\rfDef{abl.A7.b16ref.lpips}{+0.000}
\rfDef{abl.A7.b16ref.lpips.r1abs}{0.0}
\rfDef{abl.A7.b16ref.lpips.hw}{0.000}
\rfDef{abl.A7.b16ref.lpips.ci}{[+0.000, +0.000]}
\rfDef{abl.A7.b16ref.lpips.lo}{+0.000}
\rfDef{abl.A7.b16ref.lpips.hi}{+0.000}
\rfDef{abl.A7.b16ref.lpips.neglo}{0.000}
\rfDef{abl.A7.b16ref.lpips.verdict}{inconclusive}
\rfDef{abl.A7.b16ref.lpips.n}{127}
\rfDef{abl.A7.b16ref.lpips.m}{1}
\rfDef{abl.A7.b16ref.lpips.abs}{0.268}
\rfDef{abl.A7.b64.psnr}{\pending{--}}
\rfDef{abl.A7.b64.ssim}{\pending{--}}
\rfDef{abl.A7.b64.lpips}{\pending{--}}
\rfDef{abl.A7.rs.psnr}{\ensuremath{-}0.59}
\rfDef{abl.A7.rs.psnr.r1abs}{0.6}
\rfDef{abl.A7.rs.psnr.hw}{0.07}
\rfDef{abl.A7.rs.psnr.ci}{[\ensuremath{-}0.66, \ensuremath{-}0.53]}
\rfDef{abl.A7.rs.psnr.lo}{\ensuremath{-}0.66}
\rfDef{abl.A7.rs.psnr.hi}{\ensuremath{-}0.53}
\rfDef{abl.A7.rs.psnr.neglo}{0.66}
\rfDef{abl.A7.rs.psnr.verdict}{worse}
\rfDef{abl.A7.rs.psnr.n}{128}
\rfDef{abl.A7.rs.psnr.m}{1}
\rfDef{abl.A7.rs.psnr.abs}{28.03}
\rfDef{abl.A7.rs.ssim}{\ensuremath{-}0.015}
\rfDef{abl.A7.rs.ssim.r1abs}{0.0}
\rfDef{abl.A7.rs.ssim.hw}{0.001}
\rfDef{abl.A7.rs.ssim.ci}{[\ensuremath{-}0.016, \ensuremath{-}0.014]}
\rfDef{abl.A7.rs.ssim.lo}{\ensuremath{-}0.016}
\rfDef{abl.A7.rs.ssim.hi}{\ensuremath{-}0.014}
\rfDef{abl.A7.rs.ssim.neglo}{0.016}
\rfDef{abl.A7.rs.ssim.verdict}{worse}
\rfDef{abl.A7.rs.ssim.n}{128}
\rfDef{abl.A7.rs.ssim.m}{1}
\rfDef{abl.A7.rs.ssim.abs}{0.876}
\rfDef{abl.A7.rs.lpips}{+0.009}
\rfDef{abl.A7.rs.lpips.r1abs}{0.0}
\rfDef{abl.A7.rs.lpips.hw}{0.001}
\rfDef{abl.A7.rs.lpips.ci}{[+0.009, +0.010]}
\rfDef{abl.A7.rs.lpips.lo}{+0.009}
\rfDef{abl.A7.rs.lpips.hi}{+0.010}
\rfDef{abl.A7.rs.lpips.neglo}{\ensuremath{-}0.009}
\rfDef{abl.A7.rs.lpips.verdict}{worse}
\rfDef{abl.A7.rs.lpips.n}{128}
\rfDef{abl.A7.rs.lpips.m}{1}
\rfDef{abl.A7.rs.lpips.abs}{0.108}
\rfDef{abl.A7.yo.psnr}{\ensuremath{-}0.50}
\rfDef{abl.A7.yo.psnr.r1abs}{0.5}
\rfDef{abl.A7.yo.psnr.hw}{0.07}
\rfDef{abl.A7.yo.psnr.ci}{[\ensuremath{-}0.56, \ensuremath{-}0.43]}
\rfDef{abl.A7.yo.psnr.lo}{\ensuremath{-}0.56}
\rfDef{abl.A7.yo.psnr.hi}{\ensuremath{-}0.43}
\rfDef{abl.A7.yo.psnr.neglo}{0.56}
\rfDef{abl.A7.yo.psnr.verdict}{worse}
\rfDef{abl.A7.yo.psnr.n}{128}
\rfDef{abl.A7.yo.psnr.m}{1}
\rfDef{abl.A7.yo.psnr.abs}{26.78}
\rfDef{abl.A7.yo.ssim}{\ensuremath{-}0.013}
\rfDef{abl.A7.yo.ssim.r1abs}{0.0}
\rfDef{abl.A7.yo.ssim.hw}{0.001}
\rfDef{abl.A7.yo.ssim.ci}{[\ensuremath{-}0.014, \ensuremath{-}0.012]}
\rfDef{abl.A7.yo.ssim.lo}{\ensuremath{-}0.014}
\rfDef{abl.A7.yo.ssim.hi}{\ensuremath{-}0.012}
\rfDef{abl.A7.yo.ssim.neglo}{0.014}
\rfDef{abl.A7.yo.ssim.verdict}{worse}
\rfDef{abl.A7.yo.ssim.n}{128}
\rfDef{abl.A7.yo.ssim.m}{1}
\rfDef{abl.A7.yo.ssim.abs}{0.857}
\rfDef{abl.A7.yo.lpips}{+0.009}
\rfDef{abl.A7.yo.lpips.r1abs}{0.0}
\rfDef{abl.A7.yo.lpips.hw}{0.001}
\rfDef{abl.A7.yo.lpips.ci}{[+0.009, +0.010]}
\rfDef{abl.A7.yo.lpips.lo}{+0.009}
\rfDef{abl.A7.yo.lpips.hi}{+0.010}
\rfDef{abl.A7.yo.lpips.neglo}{\ensuremath{-}0.009}
\rfDef{abl.A7.yo.lpips.verdict}{worse}
\rfDef{abl.A7.yo.lpips.n}{128}
\rfDef{abl.A7.yo.lpips.m}{1}
\rfDef{abl.A7.yo.lpips.abs}{0.115}
\rfDef{abl.A8.b16.psnr}{+0.02}
\rfDef{abl.A8.b16.ssim}{+0.002}
\rfDef{abl.A8.b16.lpips}{\ensuremath{-}0.001}
\rfDef{abl.A8.b16ref.psnr}{+0.03}
\rfDef{abl.A8.b16ref.psnr.r1abs}{0.0}
\rfDef{abl.A8.b16ref.psnr.hw}{0.10}
\rfDef{abl.A8.b16ref.psnr.ci}{[\ensuremath{-}0.07, +0.13]}
\rfDef{abl.A8.b16ref.psnr.lo}{\ensuremath{-}0.07}
\rfDef{abl.A8.b16ref.psnr.hi}{+0.13}
\rfDef{abl.A8.b16ref.psnr.neglo}{0.07}
\rfDef{abl.A8.b16ref.psnr.verdict}{inconclusive}
\rfDef{abl.A8.b16ref.psnr.n}{127}
\rfDef{abl.A8.b16ref.psnr.m}{1}
\rfDef{abl.A8.b16ref.psnr.abs}{21.92}
\rfDef{abl.A8.b16ref.ssim}{+0.002}
\rfDef{abl.A8.b16ref.ssim.r1abs}{0.0}
\rfDef{abl.A8.b16ref.ssim.hw}{0.006}
\rfDef{abl.A8.b16ref.ssim.ci}{[\ensuremath{-}0.004, +0.007]}
\rfDef{abl.A8.b16ref.ssim.lo}{\ensuremath{-}0.004}
\rfDef{abl.A8.b16ref.ssim.hi}{+0.007}
\rfDef{abl.A8.b16ref.ssim.neglo}{0.004}
\rfDef{abl.A8.b16ref.ssim.verdict}{inconclusive}
\rfDef{abl.A8.b16ref.ssim.n}{127}
\rfDef{abl.A8.b16ref.ssim.m}{1}
\rfDef{abl.A8.b16ref.ssim.abs}{0.687}
\rfDef{abl.A8.b16ref.lpips}{\ensuremath{-}0.001}
\rfDef{abl.A8.b16ref.lpips.r1abs}{0.0}
\rfDef{abl.A8.b16ref.lpips.hw}{0.004}
\rfDef{abl.A8.b16ref.lpips.ci}{[\ensuremath{-}0.005, +0.003]}
\rfDef{abl.A8.b16ref.lpips.lo}{\ensuremath{-}0.005}
\rfDef{abl.A8.b16ref.lpips.hi}{+0.003}
\rfDef{abl.A8.b16ref.lpips.neglo}{0.005}
\rfDef{abl.A8.b16ref.lpips.verdict}{inconclusive}
\rfDef{abl.A8.b16ref.lpips.n}{127}
\rfDef{abl.A8.b16ref.lpips.m}{1}
\rfDef{abl.A8.b16ref.lpips.abs}{0.267}
\rfDef{abl.A8.b64.psnr}{\pending{--}}
\rfDef{abl.A8.b64.ssim}{\pending{--}}
\rfDef{abl.A8.b64.lpips}{\pending{--}}
\rfDef{abl.A8.rs.psnr}{+0.04}
\rfDef{abl.A8.rs.psnr.r1abs}{0.0}
\rfDef{abl.A8.rs.psnr.hw}{0.35}
\rfDef{abl.A8.rs.psnr.ci}{[\ensuremath{-}0.30, +0.39]}
\rfDef{abl.A8.rs.psnr.lo}{\ensuremath{-}0.30}
\rfDef{abl.A8.rs.psnr.hi}{+0.39}
\rfDef{abl.A8.rs.psnr.neglo}{0.30}
\rfDef{abl.A8.rs.psnr.verdict}{inconclusive}
\rfDef{abl.A8.rs.psnr.n}{64}
\rfDef{abl.A8.rs.psnr.m}{1}
\rfDef{abl.A8.rs.psnr.abs}{28.33}
\rfDef{abl.A8.rs.ssim}{+0.001}
\rfDef{abl.A8.rs.ssim.r1abs}{0.0}
\rfDef{abl.A8.rs.ssim.hw}{0.008}
\rfDef{abl.A8.rs.ssim.ci}{[\ensuremath{-}0.007, +0.008]}
\rfDef{abl.A8.rs.ssim.lo}{\ensuremath{-}0.007}
\rfDef{abl.A8.rs.ssim.hi}{+0.008}
\rfDef{abl.A8.rs.ssim.neglo}{0.007}
\rfDef{abl.A8.rs.ssim.verdict}{inconclusive}
\rfDef{abl.A8.rs.ssim.n}{64}
\rfDef{abl.A8.rs.ssim.m}{1}
\rfDef{abl.A8.rs.ssim.abs}{0.887}
\rfDef{abl.A8.rs.lpips}{+0.001}
\rfDef{abl.A8.rs.lpips.r1abs}{0.0}
\rfDef{abl.A8.rs.lpips.hw}{0.004}
\rfDef{abl.A8.rs.lpips.ci}{[\ensuremath{-}0.003, +0.006]}
\rfDef{abl.A8.rs.lpips.lo}{\ensuremath{-}0.003}
\rfDef{abl.A8.rs.lpips.hi}{+0.006}
\rfDef{abl.A8.rs.lpips.neglo}{0.003}
\rfDef{abl.A8.rs.lpips.verdict}{inconclusive}
\rfDef{abl.A8.rs.lpips.n}{64}
\rfDef{abl.A8.rs.lpips.m}{1}
\rfDef{abl.A8.rs.lpips.abs}{0.102}
\rfDef{abl.A8.yo.psnr}{+0.07}
\rfDef{abl.A8.yo.psnr.r1abs}{0.1}
\rfDef{abl.A8.yo.psnr.hw}{0.19}
\rfDef{abl.A8.yo.psnr.ci}{[\ensuremath{-}0.12, +0.26]}
\rfDef{abl.A8.yo.psnr.lo}{\ensuremath{-}0.12}
\rfDef{abl.A8.yo.psnr.hi}{+0.26}
\rfDef{abl.A8.yo.psnr.neglo}{0.12}
\rfDef{abl.A8.yo.psnr.verdict}{inconclusive}
\rfDef{abl.A8.yo.psnr.n}{64}
\rfDef{abl.A8.yo.psnr.m}{1}
\rfDef{abl.A8.yo.psnr.abs}{26.94}
\rfDef{abl.A8.yo.ssim}{+0.003}
\rfDef{abl.A8.yo.ssim.r1abs}{0.0}
\rfDef{abl.A8.yo.ssim.hw}{0.005}
\rfDef{abl.A8.yo.ssim.ci}{[\ensuremath{-}0.003, +0.008]}
\rfDef{abl.A8.yo.ssim.lo}{\ensuremath{-}0.003}
\rfDef{abl.A8.yo.ssim.hi}{+0.008}
\rfDef{abl.A8.yo.ssim.neglo}{0.003}
\rfDef{abl.A8.yo.ssim.verdict}{inconclusive}
\rfDef{abl.A8.yo.ssim.n}{64}
\rfDef{abl.A8.yo.ssim.m}{1}
\rfDef{abl.A8.yo.ssim.abs}{0.866}
\rfDef{abl.A8.yo.lpips}{+0.000}
\rfDef{abl.A8.yo.lpips.r1abs}{0.0}
\rfDef{abl.A8.yo.lpips.hw}{0.003}
\rfDef{abl.A8.yo.lpips.ci}{[\ensuremath{-}0.004, +0.003]}
\rfDef{abl.A8.yo.lpips.lo}{\ensuremath{-}0.004}
\rfDef{abl.A8.yo.lpips.hi}{+0.003}
\rfDef{abl.A8.yo.lpips.neglo}{0.004}
\rfDef{abl.A8.yo.lpips.verdict}{inconclusive}
\rfDef{abl.A8.yo.lpips.n}{64}
\rfDef{abl.A8.yo.lpips.m}{1}
\rfDef{abl.A8.yo.lpips.abs}{0.108}
\rfDef{abl.T0.b16.psnr}{\ensuremath{-}0.29}
\rfDef{abl.T0.b16.psnr.r1abs}{0.3}
\rfDef{abl.T0.b16.psnr.hw}{0.10}
\rfDef{abl.T0.b16.psnr.ci}{[\ensuremath{-}0.39, \ensuremath{-}0.19]}
\rfDef{abl.T0.b16.psnr.lo}{\ensuremath{-}0.39}
\rfDef{abl.T0.b16.psnr.hi}{\ensuremath{-}0.19}
\rfDef{abl.T0.b16.psnr.neglo}{0.39}
\rfDef{abl.T0.b16.psnr.verdict}{worse}
\rfDef{abl.T0.b16.psnr.n}{127}
\rfDef{abl.T0.b16.psnr.m}{1}
\rfDef{abl.T0.b16.psnr.abs}{21.68}
\rfDef{abl.T0.b16.ssim}{\ensuremath{-}0.016}
\rfDef{abl.T0.b16.ssim.r1abs}{0.0}
\rfDef{abl.T0.b16.ssim.hw}{0.006}
\rfDef{abl.T0.b16.ssim.ci}{[\ensuremath{-}0.022, \ensuremath{-}0.010]}
\rfDef{abl.T0.b16.ssim.lo}{\ensuremath{-}0.022}
\rfDef{abl.T0.b16.ssim.hi}{\ensuremath{-}0.010}
\rfDef{abl.T0.b16.ssim.neglo}{0.022}
\rfDef{abl.T0.b16.ssim.verdict}{worse}
\rfDef{abl.T0.b16.ssim.n}{127}
\rfDef{abl.T0.b16.ssim.m}{1}
\rfDef{abl.T0.b16.ssim.abs}{0.672}
\rfDef{abl.T0.b16.lpips}{+0.023}
\rfDef{abl.T0.b16.lpips.r1abs}{0.0}
\rfDef{abl.T0.b16.lpips.hw}{0.004}
\rfDef{abl.T0.b16.lpips.ci}{[+0.019, +0.026]}
\rfDef{abl.T0.b16.lpips.lo}{+0.019}
\rfDef{abl.T0.b16.lpips.hi}{+0.026}
\rfDef{abl.T0.b16.lpips.neglo}{\ensuremath{-}0.019}
\rfDef{abl.T0.b16.lpips.verdict}{worse}
\rfDef{abl.T0.b16.lpips.n}{127}
\rfDef{abl.T0.b16.lpips.m}{1}
\rfDef{abl.T0.b16.lpips.abs}{0.289}
\rfDef{abl.T0.b16ref.psnr}{\ensuremath{-}0.27}
\rfDef{abl.T0.b16ref.psnr.r1abs}{0.3}
\rfDef{abl.T0.b16ref.psnr.hw}{0.10}
\rfDef{abl.T0.b16ref.psnr.ci}{[\ensuremath{-}0.36, \ensuremath{-}0.17]}
\rfDef{abl.T0.b16ref.psnr.lo}{\ensuremath{-}0.36}
\rfDef{abl.T0.b16ref.psnr.hi}{\ensuremath{-}0.17}
\rfDef{abl.T0.b16ref.psnr.neglo}{0.36}
\rfDef{abl.T0.b16ref.psnr.verdict}{worse}
\rfDef{abl.T0.b16ref.psnr.n}{127}
\rfDef{abl.T0.b16ref.psnr.m}{1}
\rfDef{abl.T0.b16ref.psnr.abs}{21.62}
\rfDef{abl.T0.b16ref.ssim}{\ensuremath{-}0.014}
\rfDef{abl.T0.b16ref.ssim.r1abs}{0.0}
\rfDef{abl.T0.b16ref.ssim.hw}{0.006}
\rfDef{abl.T0.b16ref.ssim.ci}{[\ensuremath{-}0.020, \ensuremath{-}0.009]}
\rfDef{abl.T0.b16ref.ssim.lo}{\ensuremath{-}0.020}
\rfDef{abl.T0.b16ref.ssim.hi}{\ensuremath{-}0.009}
\rfDef{abl.T0.b16ref.ssim.neglo}{0.020}
\rfDef{abl.T0.b16ref.ssim.verdict}{worse}
\rfDef{abl.T0.b16ref.ssim.n}{127}
\rfDef{abl.T0.b16ref.ssim.m}{1}
\rfDef{abl.T0.b16ref.ssim.abs}{0.671}
\rfDef{abl.T0.b16ref.lpips}{+0.022}
\rfDef{abl.T0.b16ref.lpips.r1abs}{0.0}
\rfDef{abl.T0.b16ref.lpips.hw}{0.004}
\rfDef{abl.T0.b16ref.lpips.ci}{[+0.019, +0.026]}
\rfDef{abl.T0.b16ref.lpips.lo}{+0.019}
\rfDef{abl.T0.b16ref.lpips.hi}{+0.026}
\rfDef{abl.T0.b16ref.lpips.neglo}{\ensuremath{-}0.019}
\rfDef{abl.T0.b16ref.lpips.verdict}{worse}
\rfDef{abl.T0.b16ref.lpips.n}{127}
\rfDef{abl.T0.b16ref.lpips.m}{1}
\rfDef{abl.T0.b16ref.lpips.abs}{0.290}
\rfDef{abl.T0.b64.psnr}{\ensuremath{-}0.37}
\rfDef{abl.T0.b64.psnr.r1abs}{0.4}
\rfDef{abl.T0.b64.psnr.hw}{0.14}
\rfDef{abl.T0.b64.psnr.ci}{[\ensuremath{-}0.51, \ensuremath{-}0.22]}
\rfDef{abl.T0.b64.psnr.lo}{\ensuremath{-}0.51}
\rfDef{abl.T0.b64.psnr.hi}{\ensuremath{-}0.22}
\rfDef{abl.T0.b64.psnr.neglo}{0.51}
\rfDef{abl.T0.b64.psnr.verdict}{worse}
\rfDef{abl.T0.b64.psnr.n}{127}
\rfDef{abl.T0.b64.psnr.m}{1}
\rfDef{abl.T0.b64.psnr.abs}{22.78}
\rfDef{abl.T0.b64.ssim}{\ensuremath{-}0.016}
\rfDef{abl.T0.b64.ssim.r1abs}{0.0}
\rfDef{abl.T0.b64.ssim.hw}{0.007}
\rfDef{abl.T0.b64.ssim.ci}{[\ensuremath{-}0.023, \ensuremath{-}0.009]}
\rfDef{abl.T0.b64.ssim.lo}{\ensuremath{-}0.023}
\rfDef{abl.T0.b64.ssim.hi}{\ensuremath{-}0.009}
\rfDef{abl.T0.b64.ssim.neglo}{0.023}
\rfDef{abl.T0.b64.ssim.verdict}{worse}
\rfDef{abl.T0.b64.ssim.n}{127}
\rfDef{abl.T0.b64.ssim.m}{1}
\rfDef{abl.T0.b64.ssim.abs}{0.707}
\rfDef{abl.T0.b64.lpips}{+0.025}
\rfDef{abl.T0.b64.lpips.r1abs}{0.0}
\rfDef{abl.T0.b64.lpips.hw}{0.005}
\rfDef{abl.T0.b64.lpips.ci}{[+0.020, +0.030]}
\rfDef{abl.T0.b64.lpips.lo}{+0.020}
\rfDef{abl.T0.b64.lpips.hi}{+0.030}
\rfDef{abl.T0.b64.lpips.neglo}{\ensuremath{-}0.020}
\rfDef{abl.T0.b64.lpips.verdict}{worse}
\rfDef{abl.T0.b64.lpips.n}{127}
\rfDef{abl.T0.b64.lpips.m}{1}
\rfDef{abl.T0.b64.lpips.abs}{0.250}
\rfDef{abl.T0.rs.psnr}{\ensuremath{-}1.22}
\rfDef{abl.T0.rs.psnr.r1abs}{1.2}
\rfDef{abl.T0.rs.psnr.hw}{0.35}
\rfDef{abl.T0.rs.psnr.ci}{[\ensuremath{-}1.57, \ensuremath{-}0.87]}
\rfDef{abl.T0.rs.psnr.lo}{\ensuremath{-}1.57}
\rfDef{abl.T0.rs.psnr.hi}{\ensuremath{-}0.87}
\rfDef{abl.T0.rs.psnr.neglo}{1.57}
\rfDef{abl.T0.rs.psnr.verdict}{worse}
\rfDef{abl.T0.rs.psnr.n}{64}
\rfDef{abl.T0.rs.psnr.m}{1}
\rfDef{abl.T0.rs.psnr.abs}{27.07}
\rfDef{abl.T0.rs.ssim}{\ensuremath{-}0.028}
\rfDef{abl.T0.rs.ssim.r1abs}{0.0}
\rfDef{abl.T0.rs.ssim.hw}{0.008}
\rfDef{abl.T0.rs.ssim.ci}{[\ensuremath{-}0.036, \ensuremath{-}0.020]}
\rfDef{abl.T0.rs.ssim.lo}{\ensuremath{-}0.036}
\rfDef{abl.T0.rs.ssim.hi}{\ensuremath{-}0.020}
\rfDef{abl.T0.rs.ssim.neglo}{0.036}
\rfDef{abl.T0.rs.ssim.verdict}{worse}
\rfDef{abl.T0.rs.ssim.n}{64}
\rfDef{abl.T0.rs.ssim.m}{1}
\rfDef{abl.T0.rs.ssim.abs}{0.859}
\rfDef{abl.T0.rs.lpips}{+0.040}
\rfDef{abl.T0.rs.lpips.r1abs}{0.0}
\rfDef{abl.T0.rs.lpips.hw}{0.005}
\rfDef{abl.T0.rs.lpips.ci}{[+0.034, +0.045]}
\rfDef{abl.T0.rs.lpips.lo}{+0.034}
\rfDef{abl.T0.rs.lpips.hi}{+0.045}
\rfDef{abl.T0.rs.lpips.neglo}{\ensuremath{-}0.034}
\rfDef{abl.T0.rs.lpips.verdict}{worse}
\rfDef{abl.T0.rs.lpips.n}{64}
\rfDef{abl.T0.rs.lpips.m}{1}
\rfDef{abl.T0.rs.lpips.abs}{0.140}
\rfDef{abl.T0.yo.psnr}{\ensuremath{-}1.27}
\rfDef{abl.T0.yo.psnr.r1abs}{1.3}
\rfDef{abl.T0.yo.psnr.hw}{0.28}
\rfDef{abl.T0.yo.psnr.ci}{[\ensuremath{-}1.55, \ensuremath{-}0.99]}
\rfDef{abl.T0.yo.psnr.lo}{\ensuremath{-}1.55}
\rfDef{abl.T0.yo.psnr.hi}{\ensuremath{-}0.99}
\rfDef{abl.T0.yo.psnr.neglo}{1.55}
\rfDef{abl.T0.yo.psnr.verdict}{worse}
\rfDef{abl.T0.yo.psnr.n}{64}
\rfDef{abl.T0.yo.psnr.m}{1}
\rfDef{abl.T0.yo.psnr.abs}{25.60}
\rfDef{abl.T0.yo.ssim}{\ensuremath{-}0.029}
\rfDef{abl.T0.yo.ssim.r1abs}{0.0}
\rfDef{abl.T0.yo.ssim.hw}{0.005}
\rfDef{abl.T0.yo.ssim.ci}{[\ensuremath{-}0.034, \ensuremath{-}0.024]}
\rfDef{abl.T0.yo.ssim.lo}{\ensuremath{-}0.034}
\rfDef{abl.T0.yo.ssim.hi}{\ensuremath{-}0.024}
\rfDef{abl.T0.yo.ssim.neglo}{0.034}
\rfDef{abl.T0.yo.ssim.verdict}{worse}
\rfDef{abl.T0.yo.ssim.n}{64}
\rfDef{abl.T0.yo.ssim.m}{1}
\rfDef{abl.T0.yo.ssim.abs}{0.834}
\rfDef{abl.T0.yo.lpips}{+0.037}
\rfDef{abl.T0.yo.lpips.r1abs}{0.0}
\rfDef{abl.T0.yo.lpips.hw}{0.004}
\rfDef{abl.T0.yo.lpips.ci}{[+0.034, +0.041]}
\rfDef{abl.T0.yo.lpips.lo}{+0.034}
\rfDef{abl.T0.yo.lpips.hi}{+0.041}
\rfDef{abl.T0.yo.lpips.neglo}{\ensuremath{-}0.034}
\rfDef{abl.T0.yo.lpips.verdict}{worse}
\rfDef{abl.T0.yo.lpips.n}{64}
\rfDef{abl.T0.yo.lpips.m}{1}
\rfDef{abl.T0.yo.lpips.abs}{0.146}
\rfDef{abl.T1.b16.psnr}{\ensuremath{-}0.52}
\rfDef{abl.T1.b16.ssim}{\ensuremath{-}0.028}
\rfDef{abl.T1.b16.lpips}{+0.034}
\rfDef{abl.T1.b16ref.psnr}{\ensuremath{-}0.52}
\rfDef{abl.T1.b16ref.psnr.r1abs}{0.5}
\rfDef{abl.T1.b16ref.psnr.hw}{0.10}
\rfDef{abl.T1.b16ref.psnr.ci}{[\ensuremath{-}0.62, \ensuremath{-}0.41]}
\rfDef{abl.T1.b16ref.psnr.lo}{\ensuremath{-}0.62}
\rfDef{abl.T1.b16ref.psnr.hi}{\ensuremath{-}0.41}
\rfDef{abl.T1.b16ref.psnr.neglo}{0.62}
\rfDef{abl.T1.b16ref.psnr.verdict}{worse}
\rfDef{abl.T1.b16ref.psnr.n}{127}
\rfDef{abl.T1.b16ref.psnr.m}{1}
\rfDef{abl.T1.b16ref.psnr.abs}{21.37}
\rfDef{abl.T1.b16ref.ssim}{\ensuremath{-}0.028}
\rfDef{abl.T1.b16ref.ssim.r1abs}{0.0}
\rfDef{abl.T1.b16ref.ssim.hw}{0.006}
\rfDef{abl.T1.b16ref.ssim.ci}{[\ensuremath{-}0.033, \ensuremath{-}0.022]}
\rfDef{abl.T1.b16ref.ssim.lo}{\ensuremath{-}0.033}
\rfDef{abl.T1.b16ref.ssim.hi}{\ensuremath{-}0.022}
\rfDef{abl.T1.b16ref.ssim.neglo}{0.033}
\rfDef{abl.T1.b16ref.ssim.verdict}{worse}
\rfDef{abl.T1.b16ref.ssim.n}{127}
\rfDef{abl.T1.b16ref.ssim.m}{1}
\rfDef{abl.T1.b16ref.ssim.abs}{0.658}
\rfDef{abl.T1.b16ref.lpips}{+0.034}
\rfDef{abl.T1.b16ref.lpips.r1abs}{0.0}
\rfDef{abl.T1.b16ref.lpips.hw}{0.004}
\rfDef{abl.T1.b16ref.lpips.ci}{[+0.030, +0.037]}
\rfDef{abl.T1.b16ref.lpips.lo}{+0.030}
\rfDef{abl.T1.b16ref.lpips.hi}{+0.037}
\rfDef{abl.T1.b16ref.lpips.neglo}{\ensuremath{-}0.030}
\rfDef{abl.T1.b16ref.lpips.verdict}{worse}
\rfDef{abl.T1.b16ref.lpips.n}{127}
\rfDef{abl.T1.b16ref.lpips.m}{1}
\rfDef{abl.T1.b16ref.lpips.abs}{0.301}
\rfDef{abl.T1.b64.psnr}{\pending{--}}
\rfDef{abl.T1.b64.ssim}{\pending{--}}
\rfDef{abl.T1.b64.lpips}{\pending{--}}
\rfDef{abl.T1.rs.psnr}{\ensuremath{-}2.14}
\rfDef{abl.T1.rs.psnr.r1abs}{2.1}
\rfDef{abl.T1.rs.psnr.hw}{0.37}
\rfDef{abl.T1.rs.psnr.ci}{[\ensuremath{-}2.51, \ensuremath{-}1.77]}
\rfDef{abl.T1.rs.psnr.lo}{\ensuremath{-}2.51}
\rfDef{abl.T1.rs.psnr.hi}{\ensuremath{-}1.77}
\rfDef{abl.T1.rs.psnr.neglo}{2.51}
\rfDef{abl.T1.rs.psnr.verdict}{worse}
\rfDef{abl.T1.rs.psnr.n}{64}
\rfDef{abl.T1.rs.psnr.m}{1}
\rfDef{abl.T1.rs.psnr.abs}{26.15}
\rfDef{abl.T1.rs.ssim}{\ensuremath{-}0.053}
\rfDef{abl.T1.rs.ssim.r1abs}{0.1}
\rfDef{abl.T1.rs.ssim.hw}{0.009}
\rfDef{abl.T1.rs.ssim.ci}{[\ensuremath{-}0.062, \ensuremath{-}0.044]}
\rfDef{abl.T1.rs.ssim.lo}{\ensuremath{-}0.062}
\rfDef{abl.T1.rs.ssim.hi}{\ensuremath{-}0.044}
\rfDef{abl.T1.rs.ssim.neglo}{0.062}
\rfDef{abl.T1.rs.ssim.verdict}{worse}
\rfDef{abl.T1.rs.ssim.n}{64}
\rfDef{abl.T1.rs.ssim.m}{1}
\rfDef{abl.T1.rs.ssim.abs}{0.834}
\rfDef{abl.T1.rs.lpips}{+0.058}
\rfDef{abl.T1.rs.lpips.r1abs}{0.1}
\rfDef{abl.T1.rs.lpips.hw}{0.006}
\rfDef{abl.T1.rs.lpips.ci}{[+0.051, +0.064]}
\rfDef{abl.T1.rs.lpips.lo}{+0.051}
\rfDef{abl.T1.rs.lpips.hi}{+0.064}
\rfDef{abl.T1.rs.lpips.neglo}{\ensuremath{-}0.051}
\rfDef{abl.T1.rs.lpips.verdict}{worse}
\rfDef{abl.T1.rs.lpips.n}{64}
\rfDef{abl.T1.rs.lpips.m}{1}
\rfDef{abl.T1.rs.lpips.abs}{0.158}
\rfDef{abl.T1.yo.psnr}{\ensuremath{-}1.23}
\rfDef{abl.T1.yo.psnr.r1abs}{1.2}
\rfDef{abl.T1.yo.psnr.hw}{0.24}
\rfDef{abl.T1.yo.psnr.ci}{[\ensuremath{-}1.47, \ensuremath{-}0.99]}
\rfDef{abl.T1.yo.psnr.lo}{\ensuremath{-}1.47}
\rfDef{abl.T1.yo.psnr.hi}{\ensuremath{-}0.99}
\rfDef{abl.T1.yo.psnr.neglo}{1.47}
\rfDef{abl.T1.yo.psnr.verdict}{worse}
\rfDef{abl.T1.yo.psnr.n}{64}
\rfDef{abl.T1.yo.psnr.m}{1}
\rfDef{abl.T1.yo.psnr.abs}{25.64}
\rfDef{abl.T1.yo.ssim}{\ensuremath{-}0.031}
\rfDef{abl.T1.yo.ssim.r1abs}{0.0}
\rfDef{abl.T1.yo.ssim.hw}{0.005}
\rfDef{abl.T1.yo.ssim.ci}{[\ensuremath{-}0.036, \ensuremath{-}0.026]}
\rfDef{abl.T1.yo.ssim.lo}{\ensuremath{-}0.036}
\rfDef{abl.T1.yo.ssim.hi}{\ensuremath{-}0.026}
\rfDef{abl.T1.yo.ssim.neglo}{0.036}
\rfDef{abl.T1.yo.ssim.verdict}{worse}
\rfDef{abl.T1.yo.ssim.n}{64}
\rfDef{abl.T1.yo.ssim.m}{1}
\rfDef{abl.T1.yo.ssim.abs}{0.833}
\rfDef{abl.T1.yo.lpips}{+0.036}
\rfDef{abl.T1.yo.lpips.r1abs}{0.0}
\rfDef{abl.T1.yo.lpips.hw}{0.004}
\rfDef{abl.T1.yo.lpips.ci}{[+0.032, +0.040]}
\rfDef{abl.T1.yo.lpips.lo}{+0.032}
\rfDef{abl.T1.yo.lpips.hi}{+0.040}
\rfDef{abl.T1.yo.lpips.neglo}{\ensuremath{-}0.032}
\rfDef{abl.T1.yo.lpips.verdict}{worse}
\rfDef{abl.T1.yo.lpips.n}{64}
\rfDef{abl.T1.yo.lpips.m}{1}
\rfDef{abl.T1.yo.lpips.abs}{0.144}
\rfDef{abl.T2.b16.psnr}{+0.01}
\rfDef{abl.T2.b16.psnr.r1abs}{0.0}
\rfDef{abl.T2.b16.psnr.hw}{0.09}
\rfDef{abl.T2.b16.psnr.ci}{[\ensuremath{-}0.08, +0.10]}
\rfDef{abl.T2.b16.psnr.lo}{\ensuremath{-}0.08}
\rfDef{abl.T2.b16.psnr.hi}{+0.10}
\rfDef{abl.T2.b16.psnr.neglo}{0.08}
\rfDef{abl.T2.b16.psnr.verdict}{inconclusive}
\rfDef{abl.T2.b16.psnr.n}{127}
\rfDef{abl.T2.b16.psnr.m}{1}
\rfDef{abl.T2.b16.psnr.abs}{21.98}
\rfDef{abl.T2.b16.ssim}{+0.001}
\rfDef{abl.T2.b16.ssim.r1abs}{0.0}
\rfDef{abl.T2.b16.ssim.hw}{0.006}
\rfDef{abl.T2.b16.ssim.ci}{[\ensuremath{-}0.005, +0.007]}
\rfDef{abl.T2.b16.ssim.lo}{\ensuremath{-}0.005}
\rfDef{abl.T2.b16.ssim.hi}{+0.007}
\rfDef{abl.T2.b16.ssim.neglo}{0.005}
\rfDef{abl.T2.b16.ssim.verdict}{inconclusive}
\rfDef{abl.T2.b16.ssim.n}{127}
\rfDef{abl.T2.b16.ssim.m}{1}
\rfDef{abl.T2.b16.ssim.abs}{0.690}
\rfDef{abl.T2.b16.lpips}{\ensuremath{-}0.001}
\rfDef{abl.T2.b16.lpips.r1abs}{0.0}
\rfDef{abl.T2.b16.lpips.hw}{0.004}
\rfDef{abl.T2.b16.lpips.ci}{[\ensuremath{-}0.005, +0.002]}
\rfDef{abl.T2.b16.lpips.lo}{\ensuremath{-}0.005}
\rfDef{abl.T2.b16.lpips.hi}{+0.002}
\rfDef{abl.T2.b16.lpips.neglo}{0.005}
\rfDef{abl.T2.b16.lpips.verdict}{inconclusive}
\rfDef{abl.T2.b16.lpips.n}{127}
\rfDef{abl.T2.b16.lpips.m}{1}
\rfDef{abl.T2.b16.lpips.abs}{0.265}
\rfDef{abl.T2.b16ref.psnr}{+0.01}
\rfDef{abl.T2.b16ref.psnr.r1abs}{0.0}
\rfDef{abl.T2.b16ref.psnr.hw}{0.10}
\rfDef{abl.T2.b16ref.psnr.ci}{[\ensuremath{-}0.09, +0.10]}
\rfDef{abl.T2.b16ref.psnr.lo}{\ensuremath{-}0.09}
\rfDef{abl.T2.b16ref.psnr.hi}{+0.10}
\rfDef{abl.T2.b16ref.psnr.neglo}{0.09}
\rfDef{abl.T2.b16ref.psnr.verdict}{inconclusive}
\rfDef{abl.T2.b16ref.psnr.n}{127}
\rfDef{abl.T2.b16ref.psnr.m}{1}
\rfDef{abl.T2.b16ref.psnr.abs}{21.90}
\rfDef{abl.T2.b16ref.ssim}{+0.001}
\rfDef{abl.T2.b16ref.ssim.r1abs}{0.0}
\rfDef{abl.T2.b16ref.ssim.hw}{0.006}
\rfDef{abl.T2.b16ref.ssim.ci}{[\ensuremath{-}0.004, +0.007]}
\rfDef{abl.T2.b16ref.ssim.lo}{\ensuremath{-}0.004}
\rfDef{abl.T2.b16ref.ssim.hi}{+0.007}
\rfDef{abl.T2.b16ref.ssim.neglo}{0.004}
\rfDef{abl.T2.b16ref.ssim.verdict}{inconclusive}
\rfDef{abl.T2.b16ref.ssim.n}{127}
\rfDef{abl.T2.b16ref.ssim.m}{1}
\rfDef{abl.T2.b16ref.ssim.abs}{0.687}
\rfDef{abl.T2.b16ref.lpips}{\ensuremath{-}0.001}
\rfDef{abl.T2.b16ref.lpips.r1abs}{0.0}
\rfDef{abl.T2.b16ref.lpips.hw}{0.004}
\rfDef{abl.T2.b16ref.lpips.ci}{[\ensuremath{-}0.005, +0.003]}
\rfDef{abl.T2.b16ref.lpips.lo}{\ensuremath{-}0.005}
\rfDef{abl.T2.b16ref.lpips.hi}{+0.003}
\rfDef{abl.T2.b16ref.lpips.neglo}{0.005}
\rfDef{abl.T2.b16ref.lpips.verdict}{inconclusive}
\rfDef{abl.T2.b16ref.lpips.n}{127}
\rfDef{abl.T2.b16ref.lpips.m}{1}
\rfDef{abl.T2.b16ref.lpips.abs}{0.266}
\rfDef{abl.T2.b64.psnr}{+0.02}
\rfDef{abl.T2.b64.psnr.r1abs}{0.0}
\rfDef{abl.T2.b64.psnr.hw}{0.14}
\rfDef{abl.T2.b64.psnr.ci}{[\ensuremath{-}0.13, +0.16]}
\rfDef{abl.T2.b64.psnr.lo}{\ensuremath{-}0.13}
\rfDef{abl.T2.b64.psnr.hi}{+0.16}
\rfDef{abl.T2.b64.psnr.neglo}{0.13}
\rfDef{abl.T2.b64.psnr.verdict}{inconclusive}
\rfDef{abl.T2.b64.psnr.n}{127}
\rfDef{abl.T2.b64.psnr.m}{1}
\rfDef{abl.T2.b64.psnr.abs}{23.16}
\rfDef{abl.T2.b64.ssim}{+0.002}
\rfDef{abl.T2.b64.ssim.r1abs}{0.0}
\rfDef{abl.T2.b64.ssim.hw}{0.007}
\rfDef{abl.T2.b64.ssim.ci}{[\ensuremath{-}0.005, +0.009]}
\rfDef{abl.T2.b64.ssim.lo}{\ensuremath{-}0.005}
\rfDef{abl.T2.b64.ssim.hi}{+0.009}
\rfDef{abl.T2.b64.ssim.neglo}{0.005}
\rfDef{abl.T2.b64.ssim.verdict}{inconclusive}
\rfDef{abl.T2.b64.ssim.n}{127}
\rfDef{abl.T2.b64.ssim.m}{1}
\rfDef{abl.T2.b64.ssim.abs}{0.725}
\rfDef{abl.T2.b64.lpips}{\ensuremath{-}0.001}
\rfDef{abl.T2.b64.lpips.r1abs}{0.0}
\rfDef{abl.T2.b64.lpips.hw}{0.005}
\rfDef{abl.T2.b64.lpips.ci}{[\ensuremath{-}0.006, +0.003]}
\rfDef{abl.T2.b64.lpips.lo}{\ensuremath{-}0.006}
\rfDef{abl.T2.b64.lpips.hi}{+0.003}
\rfDef{abl.T2.b64.lpips.neglo}{0.006}
\rfDef{abl.T2.b64.lpips.verdict}{inconclusive}
\rfDef{abl.T2.b64.lpips.n}{127}
\rfDef{abl.T2.b64.lpips.m}{1}
\rfDef{abl.T2.b64.lpips.abs}{0.224}
\rfDef{abl.T2.rs.psnr}{+0.07}
\rfDef{abl.T2.rs.psnr.r1abs}{0.1}
\rfDef{abl.T2.rs.psnr.hw}{0.35}
\rfDef{abl.T2.rs.psnr.ci}{[\ensuremath{-}0.28, +0.42]}
\rfDef{abl.T2.rs.psnr.lo}{\ensuremath{-}0.28}
\rfDef{abl.T2.rs.psnr.hi}{+0.42}
\rfDef{abl.T2.rs.psnr.neglo}{0.28}
\rfDef{abl.T2.rs.psnr.verdict}{inconclusive}
\rfDef{abl.T2.rs.psnr.n}{64}
\rfDef{abl.T2.rs.psnr.m}{1}
\rfDef{abl.T2.rs.psnr.abs}{28.36}
\rfDef{abl.T2.rs.ssim}{+0.002}
\rfDef{abl.T2.rs.ssim.r1abs}{0.0}
\rfDef{abl.T2.rs.ssim.hw}{0.008}
\rfDef{abl.T2.rs.ssim.ci}{[\ensuremath{-}0.006, +0.009]}
\rfDef{abl.T2.rs.ssim.lo}{\ensuremath{-}0.006}
\rfDef{abl.T2.rs.ssim.hi}{+0.009}
\rfDef{abl.T2.rs.ssim.neglo}{0.006}
\rfDef{abl.T2.rs.ssim.verdict}{inconclusive}
\rfDef{abl.T2.rs.ssim.n}{64}
\rfDef{abl.T2.rs.ssim.m}{1}
\rfDef{abl.T2.rs.ssim.abs}{0.888}
\rfDef{abl.T2.rs.lpips}{\ensuremath{-}0.001}
\rfDef{abl.T2.rs.lpips.r1abs}{0.0}
\rfDef{abl.T2.rs.lpips.hw}{0.004}
\rfDef{abl.T2.rs.lpips.ci}{[\ensuremath{-}0.005, +0.004]}
\rfDef{abl.T2.rs.lpips.lo}{\ensuremath{-}0.005}
\rfDef{abl.T2.rs.lpips.hi}{+0.004}
\rfDef{abl.T2.rs.lpips.neglo}{0.005}
\rfDef{abl.T2.rs.lpips.verdict}{inconclusive}
\rfDef{abl.T2.rs.lpips.n}{64}
\rfDef{abl.T2.rs.lpips.m}{1}
\rfDef{abl.T2.rs.lpips.abs}{0.099}
\rfDef{abl.T2.yo.psnr}{\ensuremath{-}0.05}
\rfDef{abl.T2.yo.psnr.r1abs}{0.1}
\rfDef{abl.T2.yo.psnr.hw}{0.19}
\rfDef{abl.T2.yo.psnr.ci}{[\ensuremath{-}0.24, +0.13]}
\rfDef{abl.T2.yo.psnr.lo}{\ensuremath{-}0.24}
\rfDef{abl.T2.yo.psnr.hi}{+0.13}
\rfDef{abl.T2.yo.psnr.neglo}{0.24}
\rfDef{abl.T2.yo.psnr.verdict}{inconclusive}
\rfDef{abl.T2.yo.psnr.n}{64}
\rfDef{abl.T2.yo.psnr.m}{1}
\rfDef{abl.T2.yo.psnr.abs}{26.82}
\rfDef{abl.T2.yo.ssim}{\ensuremath{-}0.001}
\rfDef{abl.T2.yo.ssim.r1abs}{0.0}
\rfDef{abl.T2.yo.ssim.hw}{0.005}
\rfDef{abl.T2.yo.ssim.ci}{[\ensuremath{-}0.006, +0.004]}
\rfDef{abl.T2.yo.ssim.lo}{\ensuremath{-}0.006}
\rfDef{abl.T2.yo.ssim.hi}{+0.004}
\rfDef{abl.T2.yo.ssim.neglo}{0.006}
\rfDef{abl.T2.yo.ssim.verdict}{inconclusive}
\rfDef{abl.T2.yo.ssim.n}{64}
\rfDef{abl.T2.yo.ssim.m}{1}
\rfDef{abl.T2.yo.ssim.abs}{0.862}
\rfDef{abl.T2.yo.lpips}{+0.002}
\rfDef{abl.T2.yo.lpips.r1abs}{0.0}
\rfDef{abl.T2.yo.lpips.hw}{0.003}
\rfDef{abl.T2.yo.lpips.ci}{[\ensuremath{-}0.001, +0.005]}
\rfDef{abl.T2.yo.lpips.lo}{\ensuremath{-}0.001}
\rfDef{abl.T2.yo.lpips.hi}{+0.005}
\rfDef{abl.T2.yo.lpips.neglo}{0.001}
\rfDef{abl.T2.yo.lpips.verdict}{inconclusive}
\rfDef{abl.T2.yo.lpips.n}{64}
\rfDef{abl.T2.yo.lpips.m}{1}
\rfDef{abl.T2.yo.lpips.abs}{0.111}
\rfDef{abl.T4.b16.psnr}{+0.01}
\rfDef{abl.T4.b16.ssim}{+0.001}
\rfDef{abl.T4.b16.lpips}{\ensuremath{-}0.001}
\rfDef{abl.T4.b16ref.psnr}{+0.01}
\rfDef{abl.T4.b16ref.psnr.r1abs}{0.0}
\rfDef{abl.T4.b16ref.psnr.hw}{0.10}
\rfDef{abl.T4.b16ref.psnr.ci}{[\ensuremath{-}0.09, +0.11]}
\rfDef{abl.T4.b16ref.psnr.lo}{\ensuremath{-}0.09}
\rfDef{abl.T4.b16ref.psnr.hi}{+0.11}
\rfDef{abl.T4.b16ref.psnr.neglo}{0.09}
\rfDef{abl.T4.b16ref.psnr.verdict}{inconclusive}
\rfDef{abl.T4.b16ref.psnr.n}{127}
\rfDef{abl.T4.b16ref.psnr.m}{1}
\rfDef{abl.T4.b16ref.psnr.abs}{21.90}
\rfDef{abl.T4.b16ref.ssim}{+0.001}
\rfDef{abl.T4.b16ref.ssim.r1abs}{0.0}
\rfDef{abl.T4.b16ref.ssim.hw}{0.006}
\rfDef{abl.T4.b16ref.ssim.ci}{[\ensuremath{-}0.005, +0.006]}
\rfDef{abl.T4.b16ref.ssim.lo}{\ensuremath{-}0.005}
\rfDef{abl.T4.b16ref.ssim.hi}{+0.006}
\rfDef{abl.T4.b16ref.ssim.neglo}{0.005}
\rfDef{abl.T4.b16ref.ssim.verdict}{inconclusive}
\rfDef{abl.T4.b16ref.ssim.n}{127}
\rfDef{abl.T4.b16ref.ssim.m}{1}
\rfDef{abl.T4.b16ref.ssim.abs}{0.687}
\rfDef{abl.T4.b16ref.lpips}{\ensuremath{-}0.001}
\rfDef{abl.T4.b16ref.lpips.r1abs}{0.0}
\rfDef{abl.T4.b16ref.lpips.hw}{0.004}
\rfDef{abl.T4.b16ref.lpips.ci}{[\ensuremath{-}0.004, +0.003]}
\rfDef{abl.T4.b16ref.lpips.lo}{\ensuremath{-}0.004}
\rfDef{abl.T4.b16ref.lpips.hi}{+0.003}
\rfDef{abl.T4.b16ref.lpips.neglo}{0.004}
\rfDef{abl.T4.b16ref.lpips.verdict}{inconclusive}
\rfDef{abl.T4.b16ref.lpips.n}{127}
\rfDef{abl.T4.b16ref.lpips.m}{1}
\rfDef{abl.T4.b16ref.lpips.abs}{0.267}
\rfDef{abl.T4.b64.psnr}{\pending{--}}
\rfDef{abl.T4.b64.ssim}{\pending{--}}
\rfDef{abl.T4.b64.lpips}{\pending{--}}
\rfDef{abl.T4.rs.psnr}{+0.09}
\rfDef{abl.T4.rs.psnr.r1abs}{0.1}
\rfDef{abl.T4.rs.psnr.hw}{0.35}
\rfDef{abl.T4.rs.psnr.ci}{[\ensuremath{-}0.26, +0.44]}
\rfDef{abl.T4.rs.psnr.lo}{\ensuremath{-}0.26}
\rfDef{abl.T4.rs.psnr.hi}{+0.44}
\rfDef{abl.T4.rs.psnr.neglo}{0.26}
\rfDef{abl.T4.rs.psnr.verdict}{inconclusive}
\rfDef{abl.T4.rs.psnr.n}{64}
\rfDef{abl.T4.rs.psnr.m}{1}
\rfDef{abl.T4.rs.psnr.abs}{28.38}
\rfDef{abl.T4.rs.ssim}{+0.002}
\rfDef{abl.T4.rs.ssim.r1abs}{0.0}
\rfDef{abl.T4.rs.ssim.hw}{0.008}
\rfDef{abl.T4.rs.ssim.ci}{[\ensuremath{-}0.005, +0.010]}
\rfDef{abl.T4.rs.ssim.lo}{\ensuremath{-}0.005}
\rfDef{abl.T4.rs.ssim.hi}{+0.010}
\rfDef{abl.T4.rs.ssim.neglo}{0.005}
\rfDef{abl.T4.rs.ssim.verdict}{inconclusive}
\rfDef{abl.T4.rs.ssim.n}{64}
\rfDef{abl.T4.rs.ssim.m}{1}
\rfDef{abl.T4.rs.ssim.abs}{0.889}
\rfDef{abl.T4.rs.lpips}{+0.000}
\rfDef{abl.T4.rs.lpips.r1abs}{0.0}
\rfDef{abl.T4.rs.lpips.hw}{0.004}
\rfDef{abl.T4.rs.lpips.ci}{[\ensuremath{-}0.005, +0.004]}
\rfDef{abl.T4.rs.lpips.lo}{\ensuremath{-}0.005}
\rfDef{abl.T4.rs.lpips.hi}{+0.004}
\rfDef{abl.T4.rs.lpips.neglo}{0.005}
\rfDef{abl.T4.rs.lpips.verdict}{inconclusive}
\rfDef{abl.T4.rs.lpips.n}{64}
\rfDef{abl.T4.rs.lpips.m}{1}
\rfDef{abl.T4.rs.lpips.abs}{0.100}
\rfDef{abl.T4.yo.psnr}{\ensuremath{-}0.02}
\rfDef{abl.T4.yo.psnr.r1abs}{0.0}
\rfDef{abl.T4.yo.psnr.hw}{0.19}
\rfDef{abl.T4.yo.psnr.ci}{[\ensuremath{-}0.21, +0.17]}
\rfDef{abl.T4.yo.psnr.lo}{\ensuremath{-}0.21}
\rfDef{abl.T4.yo.psnr.hi}{+0.17}
\rfDef{abl.T4.yo.psnr.neglo}{0.21}
\rfDef{abl.T4.yo.psnr.verdict}{inconclusive}
\rfDef{abl.T4.yo.psnr.n}{64}
\rfDef{abl.T4.yo.psnr.m}{1}
\rfDef{abl.T4.yo.psnr.abs}{26.85}
\rfDef{abl.T4.yo.ssim}{+0.001}
\rfDef{abl.T4.yo.ssim.r1abs}{0.0}
\rfDef{abl.T4.yo.ssim.hw}{0.005}
\rfDef{abl.T4.yo.ssim.ci}{[\ensuremath{-}0.004, +0.006]}
\rfDef{abl.T4.yo.ssim.lo}{\ensuremath{-}0.004}
\rfDef{abl.T4.yo.ssim.hi}{+0.006}
\rfDef{abl.T4.yo.ssim.neglo}{0.004}
\rfDef{abl.T4.yo.ssim.verdict}{inconclusive}
\rfDef{abl.T4.yo.ssim.n}{64}
\rfDef{abl.T4.yo.ssim.m}{1}
\rfDef{abl.T4.yo.ssim.abs}{0.864}
\rfDef{abl.T4.yo.lpips}{+0.001}
\rfDef{abl.T4.yo.lpips.r1abs}{0.0}
\rfDef{abl.T4.yo.lpips.hw}{0.003}
\rfDef{abl.T4.yo.lpips.ci}{[\ensuremath{-}0.002, +0.004]}
\rfDef{abl.T4.yo.lpips.lo}{\ensuremath{-}0.002}
\rfDef{abl.T4.yo.lpips.hi}{+0.004}
\rfDef{abl.T4.yo.lpips.neglo}{0.002}
\rfDef{abl.T4.yo.lpips.verdict}{inconclusive}
\rfDef{abl.T4.yo.lpips.n}{64}
\rfDef{abl.T4.yo.lpips.m}{1}
\rfDef{abl.T4.yo.lpips.abs}{0.110}
\rfDef{abl.A0L.b16.psnr}{+0.28}
\rfDef{abl.A0L.b16.psnr.r1abs}{0.3}
\rfDef{abl.A0L.b16.psnr.hw}{0.28}
\rfDef{abl.A0L.b16.psnr.ci}{[+0.00, +0.56]}
\rfDef{abl.A0L.b16.psnr.lo}{+0.00}
\rfDef{abl.A0L.b16.psnr.hi}{+0.56}
\rfDef{abl.A0L.b16.psnr.neglo}{0.00}
\rfDef{abl.A0L.b16.psnr.verdict}{inconclusive}
\rfDef{abl.A0L.b16.psnr.n}{127}
\rfDef{abl.A0L.b16.psnr.m}{1}
\rfDef{abl.A0L.b16.psnr.abs}{22.25}
\rfDef{abl.A0L.b16.ssim}{+0.016}
\rfDef{abl.A0L.b16.ssim.r1abs}{0.0}
\rfDef{abl.A0L.b16.ssim.hw}{0.020}
\rfDef{abl.A0L.b16.ssim.ci}{[\ensuremath{-}0.004, +0.036]}
\rfDef{abl.A0L.b16.ssim.lo}{\ensuremath{-}0.004}
\rfDef{abl.A0L.b16.ssim.hi}{+0.036}
\rfDef{abl.A0L.b16.ssim.neglo}{0.004}
\rfDef{abl.A0L.b16.ssim.verdict}{inconclusive}
\rfDef{abl.A0L.b16.ssim.n}{127}
\rfDef{abl.A0L.b16.ssim.m}{1}
\rfDef{abl.A0L.b16.ssim.abs}{0.704}
\rfDef{abl.A0L.b16.lpips}{\ensuremath{-}0.014}
\rfDef{abl.A0L.b16.lpips.r1abs}{0.0}
\rfDef{abl.A0L.b16.lpips.hw}{0.010}
\rfDef{abl.A0L.b16.lpips.ci}{[\ensuremath{-}0.024, \ensuremath{-}0.004]}
\rfDef{abl.A0L.b16.lpips.lo}{\ensuremath{-}0.024}
\rfDef{abl.A0L.b16.lpips.hi}{\ensuremath{-}0.004}
\rfDef{abl.A0L.b16.lpips.neglo}{0.024}
\rfDef{abl.A0L.b16.lpips.verdict}{better}
\rfDef{abl.A0L.b16.lpips.n}{127}
\rfDef{abl.A0L.b16.lpips.m}{1}
\rfDef{abl.A0L.b16.lpips.abs}{0.252}
\rfDef{abl.A0L.b16ref.psnr}{+0.31}
\rfDef{abl.A0L.b16ref.psnr.r1abs}{0.3}
\rfDef{abl.A0L.b16ref.psnr.hw}{0.36}
\rfDef{abl.A0L.b16ref.psnr.ci}{[\ensuremath{-}0.04, +0.67]}
\rfDef{abl.A0L.b16ref.psnr.lo}{\ensuremath{-}0.04}
\rfDef{abl.A0L.b16ref.psnr.hi}{+0.67}
\rfDef{abl.A0L.b16ref.psnr.neglo}{0.04}
\rfDef{abl.A0L.b16ref.psnr.verdict}{inconclusive}
\rfDef{abl.A0L.b16ref.psnr.n}{127}
\rfDef{abl.A0L.b16ref.psnr.m}{1}
\rfDef{abl.A0L.b16ref.psnr.abs}{22.20}
\rfDef{abl.A0L.b16ref.ssim}{+0.017}
\rfDef{abl.A0L.b16ref.ssim.r1abs}{0.0}
\rfDef{abl.A0L.b16ref.ssim.hw}{0.022}
\rfDef{abl.A0L.b16ref.ssim.ci}{[\ensuremath{-}0.005, +0.039]}
\rfDef{abl.A0L.b16ref.ssim.lo}{\ensuremath{-}0.005}
\rfDef{abl.A0L.b16ref.ssim.hi}{+0.039}
\rfDef{abl.A0L.b16ref.ssim.neglo}{0.005}
\rfDef{abl.A0L.b16ref.ssim.verdict}{inconclusive}
\rfDef{abl.A0L.b16ref.ssim.n}{127}
\rfDef{abl.A0L.b16ref.ssim.m}{1}
\rfDef{abl.A0L.b16ref.ssim.abs}{0.703}
\rfDef{abl.A0L.b16ref.lpips}{\ensuremath{-}0.015}
\rfDef{abl.A0L.b16ref.lpips.r1abs}{0.0}
\rfDef{abl.A0L.b16ref.lpips.hw}{0.011}
\rfDef{abl.A0L.b16ref.lpips.ci}{[\ensuremath{-}0.026, \ensuremath{-}0.003]}
\rfDef{abl.A0L.b16ref.lpips.lo}{\ensuremath{-}0.026}
\rfDef{abl.A0L.b16ref.lpips.hi}{\ensuremath{-}0.003}
\rfDef{abl.A0L.b16ref.lpips.neglo}{0.026}
\rfDef{abl.A0L.b16ref.lpips.verdict}{better}
\rfDef{abl.A0L.b16ref.lpips.n}{127}
\rfDef{abl.A0L.b16ref.lpips.m}{1}
\rfDef{abl.A0L.b16ref.lpips.abs}{0.253}
\rfDef{abl.A0L.b64.psnr}{+0.50}
\rfDef{abl.A0L.b64.psnr.r1abs}{0.5}
\rfDef{abl.A0L.b64.psnr.hw}{0.51}
\rfDef{abl.A0L.b64.psnr.ci}{[\ensuremath{-}0.01, +1.01]}
\rfDef{abl.A0L.b64.psnr.lo}{\ensuremath{-}0.01}
\rfDef{abl.A0L.b64.psnr.hi}{+1.01}
\rfDef{abl.A0L.b64.psnr.neglo}{0.01}
\rfDef{abl.A0L.b64.psnr.verdict}{inconclusive}
\rfDef{abl.A0L.b64.psnr.n}{127}
\rfDef{abl.A0L.b64.psnr.m}{1}
\rfDef{abl.A0L.b64.psnr.abs}{23.64}
\rfDef{abl.A0L.b64.ssim}{+0.022}
\rfDef{abl.A0L.b64.ssim.r1abs}{0.0}
\rfDef{abl.A0L.b64.ssim.hw}{0.027}
\rfDef{abl.A0L.b64.ssim.ci}{[\ensuremath{-}0.005, +0.049]}
\rfDef{abl.A0L.b64.ssim.lo}{\ensuremath{-}0.005}
\rfDef{abl.A0L.b64.ssim.hi}{+0.049}
\rfDef{abl.A0L.b64.ssim.neglo}{0.005}
\rfDef{abl.A0L.b64.ssim.verdict}{inconclusive}
\rfDef{abl.A0L.b64.ssim.n}{127}
\rfDef{abl.A0L.b64.ssim.m}{1}
\rfDef{abl.A0L.b64.ssim.abs}{0.745}
\rfDef{abl.A0L.b64.lpips}{\ensuremath{-}0.018}
\rfDef{abl.A0L.b64.lpips.r1abs}{0.0}
\rfDef{abl.A0L.b64.lpips.hw}{0.014}
\rfDef{abl.A0L.b64.lpips.ci}{[\ensuremath{-}0.032, \ensuremath{-}0.004]}
\rfDef{abl.A0L.b64.lpips.lo}{\ensuremath{-}0.032}
\rfDef{abl.A0L.b64.lpips.hi}{\ensuremath{-}0.004}
\rfDef{abl.A0L.b64.lpips.neglo}{0.032}
\rfDef{abl.A0L.b64.lpips.verdict}{better}
\rfDef{abl.A0L.b64.lpips.n}{127}
\rfDef{abl.A0L.b64.lpips.m}{1}
\rfDef{abl.A0L.b64.lpips.abs}{0.207}
\rfDef{abl.A0L.rs.psnr}{+0.27}
\rfDef{abl.A0L.rs.psnr.r1abs}{0.3}
\rfDef{abl.A0L.rs.psnr.hw}{1.18}
\rfDef{abl.A0L.rs.psnr.ci}{[\ensuremath{-}0.91, +1.45]}
\rfDef{abl.A0L.rs.psnr.lo}{\ensuremath{-}0.91}
\rfDef{abl.A0L.rs.psnr.hi}{+1.45}
\rfDef{abl.A0L.rs.psnr.neglo}{0.91}
\rfDef{abl.A0L.rs.psnr.verdict}{inconclusive}
\rfDef{abl.A0L.rs.psnr.n}{64}
\rfDef{abl.A0L.rs.psnr.m}{1}
\rfDef{abl.A0L.rs.psnr.abs}{28.55}
\rfDef{abl.A0L.rs.ssim}{+0.008}
\rfDef{abl.A0L.rs.ssim.r1abs}{0.0}
\rfDef{abl.A0L.rs.ssim.hw}{0.028}
\rfDef{abl.A0L.rs.ssim.ci}{[\ensuremath{-}0.020, +0.036]}
\rfDef{abl.A0L.rs.ssim.lo}{\ensuremath{-}0.020}
\rfDef{abl.A0L.rs.ssim.hi}{+0.036}
\rfDef{abl.A0L.rs.ssim.neglo}{0.020}
\rfDef{abl.A0L.rs.ssim.verdict}{inconclusive}
\rfDef{abl.A0L.rs.ssim.n}{64}
\rfDef{abl.A0L.rs.ssim.m}{1}
\rfDef{abl.A0L.rs.ssim.abs}{0.894}
\rfDef{abl.A0L.rs.lpips}{\ensuremath{-}0.003}
\rfDef{abl.A0L.rs.lpips.r1abs}{0.0}
\rfDef{abl.A0L.rs.lpips.hw}{0.013}
\rfDef{abl.A0L.rs.lpips.ci}{[\ensuremath{-}0.016, +0.010]}
\rfDef{abl.A0L.rs.lpips.lo}{\ensuremath{-}0.016}
\rfDef{abl.A0L.rs.lpips.hi}{+0.010}
\rfDef{abl.A0L.rs.lpips.neglo}{0.016}
\rfDef{abl.A0L.rs.lpips.verdict}{inconclusive}
\rfDef{abl.A0L.rs.lpips.n}{64}
\rfDef{abl.A0L.rs.lpips.m}{1}
\rfDef{abl.A0L.rs.lpips.abs}{0.097}
\rfDef{abl.A0L.yo.psnr}{\ensuremath{-}0.10}
\rfDef{abl.A0L.yo.psnr.r1abs}{0.1}
\rfDef{abl.A0L.yo.psnr.hw}{0.40}
\rfDef{abl.A0L.yo.psnr.ci}{[\ensuremath{-}0.50, +0.30]}
\rfDef{abl.A0L.yo.psnr.lo}{\ensuremath{-}0.50}
\rfDef{abl.A0L.yo.psnr.hi}{+0.30}
\rfDef{abl.A0L.yo.psnr.neglo}{0.50}
\rfDef{abl.A0L.yo.psnr.verdict}{inconclusive}
\rfDef{abl.A0L.yo.psnr.n}{64}
\rfDef{abl.A0L.yo.psnr.m}{1}
\rfDef{abl.A0L.yo.psnr.abs}{26.77}
\rfDef{abl.A0L.yo.ssim}{+0.000}
\rfDef{abl.A0L.yo.ssim.r1abs}{0.0}
\rfDef{abl.A0L.yo.ssim.hw}{0.014}
\rfDef{abl.A0L.yo.ssim.ci}{[\ensuremath{-}0.014, +0.013]}
\rfDef{abl.A0L.yo.ssim.lo}{\ensuremath{-}0.014}
\rfDef{abl.A0L.yo.ssim.hi}{+0.013}
\rfDef{abl.A0L.yo.ssim.neglo}{0.014}
\rfDef{abl.A0L.yo.ssim.verdict}{inconclusive}
\rfDef{abl.A0L.yo.ssim.n}{64}
\rfDef{abl.A0L.yo.ssim.m}{1}
\rfDef{abl.A0L.yo.ssim.abs}{0.863}
\rfDef{abl.A0L.yo.lpips}{+0.003}
\rfDef{abl.A0L.yo.lpips.r1abs}{0.0}
\rfDef{abl.A0L.yo.lpips.hw}{0.005}
\rfDef{abl.A0L.yo.lpips.ci}{[\ensuremath{-}0.002, +0.008]}
\rfDef{abl.A0L.yo.lpips.lo}{\ensuremath{-}0.002}
\rfDef{abl.A0L.yo.lpips.hi}{+0.008}
\rfDef{abl.A0L.yo.lpips.neglo}{0.002}
\rfDef{abl.A0L.yo.lpips.verdict}{inconclusive}
\rfDef{abl.A0L.yo.lpips.n}{64}
\rfDef{abl.A0L.yo.lpips.m}{1}
\rfDef{abl.A0L.yo.lpips.abs}{0.112}
\rfDef{abl.A2L.b16.psnr}{\ensuremath{-}0.01}
\rfDef{abl.A2L.b16.psnr.r1abs}{0.0}
\rfDef{abl.A2L.b16.psnr.hw}{0.09}
\rfDef{abl.A2L.b16.psnr.ci}{[\ensuremath{-}0.11, +0.08]}
\rfDef{abl.A2L.b16.psnr.lo}{\ensuremath{-}0.11}
\rfDef{abl.A2L.b16.psnr.hi}{+0.08}
\rfDef{abl.A2L.b16.psnr.neglo}{0.11}
\rfDef{abl.A2L.b16.psnr.verdict}{inconclusive}
\rfDef{abl.A2L.b16.psnr.n}{127}
\rfDef{abl.A2L.b16.psnr.m}{1}
\rfDef{abl.A2L.b16.psnr.abs}{22.24}
\rfDef{abl.A2L.b16.ssim}{\ensuremath{-}0.001}
\rfDef{abl.A2L.b16.ssim.r1abs}{0.0}
\rfDef{abl.A2L.b16.ssim.hw}{0.006}
\rfDef{abl.A2L.b16.ssim.ci}{[\ensuremath{-}0.007, +0.005]}
\rfDef{abl.A2L.b16.ssim.lo}{\ensuremath{-}0.007}
\rfDef{abl.A2L.b16.ssim.hi}{+0.005}
\rfDef{abl.A2L.b16.ssim.neglo}{0.007}
\rfDef{abl.A2L.b16.ssim.verdict}{inconclusive}
\rfDef{abl.A2L.b16.ssim.n}{127}
\rfDef{abl.A2L.b16.ssim.m}{1}
\rfDef{abl.A2L.b16.ssim.abs}{0.703}
\rfDef{abl.A2L.b16.lpips}{+0.002}
\rfDef{abl.A2L.b16.lpips.r1abs}{0.0}
\rfDef{abl.A2L.b16.lpips.hw}{0.004}
\rfDef{abl.A2L.b16.lpips.ci}{[\ensuremath{-}0.002, +0.006]}
\rfDef{abl.A2L.b16.lpips.lo}{\ensuremath{-}0.002}
\rfDef{abl.A2L.b16.lpips.hi}{+0.006}
\rfDef{abl.A2L.b16.lpips.neglo}{0.002}
\rfDef{abl.A2L.b16.lpips.verdict}{inconclusive}
\rfDef{abl.A2L.b16.lpips.n}{127}
\rfDef{abl.A2L.b16.lpips.m}{1}
\rfDef{abl.A2L.b16.lpips.abs}{0.254}
\rfDef{abl.A2L.b16ref.psnr}{\ensuremath{-}0.01}
\rfDef{abl.A2L.b16ref.psnr.r1abs}{0.0}
\rfDef{abl.A2L.b16ref.psnr.hw}{0.10}
\rfDef{abl.A2L.b16ref.psnr.ci}{[\ensuremath{-}0.10, +0.09]}
\rfDef{abl.A2L.b16ref.psnr.lo}{\ensuremath{-}0.10}
\rfDef{abl.A2L.b16ref.psnr.hi}{+0.09}
\rfDef{abl.A2L.b16ref.psnr.neglo}{0.10}
\rfDef{abl.A2L.b16ref.psnr.verdict}{inconclusive}
\rfDef{abl.A2L.b16ref.psnr.n}{127}
\rfDef{abl.A2L.b16ref.psnr.m}{1}
\rfDef{abl.A2L.b16ref.psnr.abs}{22.20}
\rfDef{abl.A2L.b16ref.ssim}{\ensuremath{-}0.001}
\rfDef{abl.A2L.b16ref.ssim.r1abs}{0.0}
\rfDef{abl.A2L.b16ref.ssim.hw}{0.006}
\rfDef{abl.A2L.b16ref.ssim.ci}{[\ensuremath{-}0.006, +0.005]}
\rfDef{abl.A2L.b16ref.ssim.lo}{\ensuremath{-}0.006}
\rfDef{abl.A2L.b16ref.ssim.hi}{+0.005}
\rfDef{abl.A2L.b16ref.ssim.neglo}{0.006}
\rfDef{abl.A2L.b16ref.ssim.verdict}{inconclusive}
\rfDef{abl.A2L.b16ref.ssim.n}{127}
\rfDef{abl.A2L.b16ref.ssim.m}{1}
\rfDef{abl.A2L.b16ref.ssim.abs}{0.702}
\rfDef{abl.A2L.b16ref.lpips}{+0.002}
\rfDef{abl.A2L.b16ref.lpips.r1abs}{0.0}
\rfDef{abl.A2L.b16ref.lpips.hw}{0.004}
\rfDef{abl.A2L.b16ref.lpips.ci}{[\ensuremath{-}0.002, +0.006]}
\rfDef{abl.A2L.b16ref.lpips.lo}{\ensuremath{-}0.002}
\rfDef{abl.A2L.b16ref.lpips.hi}{+0.006}
\rfDef{abl.A2L.b16ref.lpips.neglo}{0.002}
\rfDef{abl.A2L.b16ref.lpips.verdict}{inconclusive}
\rfDef{abl.A2L.b16ref.lpips.n}{127}
\rfDef{abl.A2L.b16ref.lpips.m}{1}
\rfDef{abl.A2L.b16ref.lpips.abs}{0.255}
\rfDef{abl.A2L.b64.psnr}{\ensuremath{-}0.02}
\rfDef{abl.A2L.b64.psnr.r1abs}{0.0}
\rfDef{abl.A2L.b64.psnr.hw}{0.14}
\rfDef{abl.A2L.b64.psnr.ci}{[\ensuremath{-}0.16, +0.12]}
\rfDef{abl.A2L.b64.psnr.lo}{\ensuremath{-}0.16}
\rfDef{abl.A2L.b64.psnr.hi}{+0.12}
\rfDef{abl.A2L.b64.psnr.neglo}{0.16}
\rfDef{abl.A2L.b64.psnr.verdict}{inconclusive}
\rfDef{abl.A2L.b64.psnr.n}{127}
\rfDef{abl.A2L.b64.psnr.m}{1}
\rfDef{abl.A2L.b64.psnr.abs}{23.62}
\rfDef{abl.A2L.b64.ssim}{\ensuremath{-}0.002}
\rfDef{abl.A2L.b64.ssim.r1abs}{0.0}
\rfDef{abl.A2L.b64.ssim.hw}{0.007}
\rfDef{abl.A2L.b64.ssim.ci}{[\ensuremath{-}0.009, +0.006]}
\rfDef{abl.A2L.b64.ssim.lo}{\ensuremath{-}0.009}
\rfDef{abl.A2L.b64.ssim.hi}{+0.006}
\rfDef{abl.A2L.b64.ssim.neglo}{0.009}
\rfDef{abl.A2L.b64.ssim.verdict}{inconclusive}
\rfDef{abl.A2L.b64.ssim.n}{127}
\rfDef{abl.A2L.b64.ssim.m}{1}
\rfDef{abl.A2L.b64.ssim.abs}{0.743}
\rfDef{abl.A2L.b64.lpips}{+0.003}
\rfDef{abl.A2L.b64.lpips.r1abs}{0.0}
\rfDef{abl.A2L.b64.lpips.hw}{0.005}
\rfDef{abl.A2L.b64.lpips.ci}{[\ensuremath{-}0.002, +0.007]}
\rfDef{abl.A2L.b64.lpips.lo}{\ensuremath{-}0.002}
\rfDef{abl.A2L.b64.lpips.hi}{+0.007}
\rfDef{abl.A2L.b64.lpips.neglo}{0.002}
\rfDef{abl.A2L.b64.lpips.verdict}{inconclusive}
\rfDef{abl.A2L.b64.lpips.n}{127}
\rfDef{abl.A2L.b64.lpips.m}{1}
\rfDef{abl.A2L.b64.lpips.abs}{0.210}
\rfDef{abl.A2L.rs.psnr}{+0.21}
\rfDef{abl.A2L.rs.psnr.r1abs}{0.2}
\rfDef{abl.A2L.rs.psnr.hw}{0.35}
\rfDef{abl.A2L.rs.psnr.ci}{[\ensuremath{-}0.14, +0.55]}
\rfDef{abl.A2L.rs.psnr.lo}{\ensuremath{-}0.14}
\rfDef{abl.A2L.rs.psnr.hi}{+0.55}
\rfDef{abl.A2L.rs.psnr.neglo}{0.14}
\rfDef{abl.A2L.rs.psnr.verdict}{inconclusive}
\rfDef{abl.A2L.rs.psnr.n}{64}
\rfDef{abl.A2L.rs.psnr.m}{1}
\rfDef{abl.A2L.rs.psnr.abs}{28.76}
\rfDef{abl.A2L.rs.ssim}{+0.003}
\rfDef{abl.A2L.rs.ssim.r1abs}{0.0}
\rfDef{abl.A2L.rs.ssim.hw}{0.008}
\rfDef{abl.A2L.rs.ssim.ci}{[\ensuremath{-}0.004, +0.011]}
\rfDef{abl.A2L.rs.ssim.lo}{\ensuremath{-}0.004}
\rfDef{abl.A2L.rs.ssim.hi}{+0.011}
\rfDef{abl.A2L.rs.ssim.neglo}{0.004}
\rfDef{abl.A2L.rs.ssim.verdict}{inconclusive}
\rfDef{abl.A2L.rs.ssim.n}{64}
\rfDef{abl.A2L.rs.ssim.m}{1}
\rfDef{abl.A2L.rs.ssim.abs}{0.898}
\rfDef{abl.A2L.rs.lpips}{\ensuremath{-}0.003}
\rfDef{abl.A2L.rs.lpips.r1abs}{0.0}
\rfDef{abl.A2L.rs.lpips.hw}{0.004}
\rfDef{abl.A2L.rs.lpips.ci}{[\ensuremath{-}0.007, +0.001]}
\rfDef{abl.A2L.rs.lpips.lo}{\ensuremath{-}0.007}
\rfDef{abl.A2L.rs.lpips.hi}{+0.001}
\rfDef{abl.A2L.rs.lpips.neglo}{0.007}
\rfDef{abl.A2L.rs.lpips.verdict}{inconclusive}
\rfDef{abl.A2L.rs.lpips.n}{64}
\rfDef{abl.A2L.rs.lpips.m}{1}
\rfDef{abl.A2L.rs.lpips.abs}{0.094}
\rfDef{abl.A2L.yo.psnr}{\ensuremath{-}0.16}
\rfDef{abl.A2L.yo.psnr.r1abs}{0.2}
\rfDef{abl.A2L.yo.psnr.hw}{0.20}
\rfDef{abl.A2L.yo.psnr.ci}{[\ensuremath{-}0.37, +0.04]}
\rfDef{abl.A2L.yo.psnr.lo}{\ensuremath{-}0.37}
\rfDef{abl.A2L.yo.psnr.hi}{+0.04}
\rfDef{abl.A2L.yo.psnr.neglo}{0.37}
\rfDef{abl.A2L.yo.psnr.verdict}{inconclusive}
\rfDef{abl.A2L.yo.psnr.n}{64}
\rfDef{abl.A2L.yo.psnr.m}{1}
\rfDef{abl.A2L.yo.psnr.abs}{26.61}
\rfDef{abl.A2L.yo.ssim}{\ensuremath{-}0.004}
\rfDef{abl.A2L.yo.ssim.r1abs}{0.0}
\rfDef{abl.A2L.yo.ssim.hw}{0.005}
\rfDef{abl.A2L.yo.ssim.ci}{[\ensuremath{-}0.009, +0.002]}
\rfDef{abl.A2L.yo.ssim.lo}{\ensuremath{-}0.009}
\rfDef{abl.A2L.yo.ssim.hi}{+0.002}
\rfDef{abl.A2L.yo.ssim.neglo}{0.009}
\rfDef{abl.A2L.yo.ssim.verdict}{inconclusive}
\rfDef{abl.A2L.yo.ssim.n}{64}
\rfDef{abl.A2L.yo.ssim.m}{1}
\rfDef{abl.A2L.yo.ssim.abs}{0.859}
\rfDef{abl.A2L.yo.lpips}{+0.003}
\rfDef{abl.A2L.yo.lpips.r1abs}{0.0}
\rfDef{abl.A2L.yo.lpips.hw}{0.004}
\rfDef{abl.A2L.yo.lpips.ci}{[\ensuremath{-}0.001, +0.006]}
\rfDef{abl.A2L.yo.lpips.lo}{\ensuremath{-}0.001}
\rfDef{abl.A2L.yo.lpips.hi}{+0.006}
\rfDef{abl.A2L.yo.lpips.neglo}{0.001}
\rfDef{abl.A2L.yo.lpips.verdict}{inconclusive}
\rfDef{abl.A2L.yo.lpips.n}{64}
\rfDef{abl.A2L.yo.lpips.m}{1}
\rfDef{abl.A2L.yo.lpips.abs}{0.115}
\rfDef{abl.A2bL.b16.psnr}{\ensuremath{-}0.14}
\rfDef{abl.A2bL.b16.psnr.r1abs}{0.1}
\rfDef{abl.A2bL.b16.psnr.hw}{0.09}
\rfDef{abl.A2bL.b16.psnr.ci}{[\ensuremath{-}0.23, \ensuremath{-}0.04]}
\rfDef{abl.A2bL.b16.psnr.lo}{\ensuremath{-}0.23}
\rfDef{abl.A2bL.b16.psnr.hi}{\ensuremath{-}0.04}
\rfDef{abl.A2bL.b16.psnr.neglo}{0.23}
\rfDef{abl.A2bL.b16.psnr.verdict}{worse}
\rfDef{abl.A2bL.b16.psnr.n}{127}
\rfDef{abl.A2bL.b16.psnr.m}{1}
\rfDef{abl.A2bL.b16.psnr.abs}{22.11}
\rfDef{abl.A2bL.b16.ssim}{\ensuremath{-}0.009}
\rfDef{abl.A2bL.b16.ssim.r1abs}{0.0}
\rfDef{abl.A2bL.b16.ssim.hw}{0.006}
\rfDef{abl.A2bL.b16.ssim.ci}{[\ensuremath{-}0.015, \ensuremath{-}0.003]}
\rfDef{abl.A2bL.b16.ssim.lo}{\ensuremath{-}0.015}
\rfDef{abl.A2bL.b16.ssim.hi}{\ensuremath{-}0.003}
\rfDef{abl.A2bL.b16.ssim.neglo}{0.015}
\rfDef{abl.A2bL.b16.ssim.verdict}{worse}
\rfDef{abl.A2bL.b16.ssim.n}{127}
\rfDef{abl.A2bL.b16.ssim.m}{1}
\rfDef{abl.A2bL.b16.ssim.abs}{0.695}
\rfDef{abl.A2bL.b16.lpips}{+0.007}
\rfDef{abl.A2bL.b16.lpips.r1abs}{0.0}
\rfDef{abl.A2bL.b16.lpips.hw}{0.004}
\rfDef{abl.A2bL.b16.lpips.ci}{[+0.004, +0.011]}
\rfDef{abl.A2bL.b16.lpips.lo}{+0.004}
\rfDef{abl.A2bL.b16.lpips.hi}{+0.011}
\rfDef{abl.A2bL.b16.lpips.neglo}{\ensuremath{-}0.004}
\rfDef{abl.A2bL.b16.lpips.verdict}{worse}
\rfDef{abl.A2bL.b16.lpips.n}{127}
\rfDef{abl.A2bL.b16.lpips.m}{1}
\rfDef{abl.A2bL.b16.lpips.abs}{0.259}
\rfDef{abl.A2bL.b16ref.psnr}{\ensuremath{-}0.14}
\rfDef{abl.A2bL.b16ref.psnr.r1abs}{0.1}
\rfDef{abl.A2bL.b16ref.psnr.hw}{0.10}
\rfDef{abl.A2bL.b16ref.psnr.ci}{[\ensuremath{-}0.23, \ensuremath{-}0.04]}
\rfDef{abl.A2bL.b16ref.psnr.lo}{\ensuremath{-}0.23}
\rfDef{abl.A2bL.b16ref.psnr.hi}{\ensuremath{-}0.04}
\rfDef{abl.A2bL.b16ref.psnr.neglo}{0.23}
\rfDef{abl.A2bL.b16ref.psnr.verdict}{worse}
\rfDef{abl.A2bL.b16ref.psnr.n}{127}
\rfDef{abl.A2bL.b16ref.psnr.m}{1}
\rfDef{abl.A2bL.b16ref.psnr.abs}{22.06}
\rfDef{abl.A2bL.b16ref.ssim}{\ensuremath{-}0.009}
\rfDef{abl.A2bL.b16ref.ssim.r1abs}{0.0}
\rfDef{abl.A2bL.b16ref.ssim.hw}{0.006}
\rfDef{abl.A2bL.b16ref.ssim.ci}{[\ensuremath{-}0.014, \ensuremath{-}0.003]}
\rfDef{abl.A2bL.b16ref.ssim.lo}{\ensuremath{-}0.014}
\rfDef{abl.A2bL.b16ref.ssim.hi}{\ensuremath{-}0.003}
\rfDef{abl.A2bL.b16ref.ssim.neglo}{0.014}
\rfDef{abl.A2bL.b16ref.ssim.verdict}{worse}
\rfDef{abl.A2bL.b16ref.ssim.n}{127}
\rfDef{abl.A2bL.b16ref.ssim.m}{1}
\rfDef{abl.A2bL.b16ref.ssim.abs}{0.694}
\rfDef{abl.A2bL.b16ref.lpips}{+0.007}
\rfDef{abl.A2bL.b16ref.lpips.r1abs}{0.0}
\rfDef{abl.A2bL.b16ref.lpips.hw}{0.004}
\rfDef{abl.A2bL.b16ref.lpips.ci}{[+0.003, +0.011]}
\rfDef{abl.A2bL.b16ref.lpips.lo}{+0.003}
\rfDef{abl.A2bL.b16ref.lpips.hi}{+0.011}
\rfDef{abl.A2bL.b16ref.lpips.neglo}{\ensuremath{-}0.003}
\rfDef{abl.A2bL.b16ref.lpips.verdict}{worse}
\rfDef{abl.A2bL.b16ref.lpips.n}{127}
\rfDef{abl.A2bL.b16ref.lpips.m}{1}
\rfDef{abl.A2bL.b16ref.lpips.abs}{0.260}
\rfDef{abl.A2bL.b64.psnr}{\ensuremath{-}0.18}
\rfDef{abl.A2bL.b64.psnr.r1abs}{0.2}
\rfDef{abl.A2bL.b64.psnr.hw}{0.14}
\rfDef{abl.A2bL.b64.psnr.ci}{[\ensuremath{-}0.32, \ensuremath{-}0.03]}
\rfDef{abl.A2bL.b64.psnr.lo}{\ensuremath{-}0.32}
\rfDef{abl.A2bL.b64.psnr.hi}{\ensuremath{-}0.03}
\rfDef{abl.A2bL.b64.psnr.neglo}{0.32}
\rfDef{abl.A2bL.b64.psnr.verdict}{worse}
\rfDef{abl.A2bL.b64.psnr.n}{127}
\rfDef{abl.A2bL.b64.psnr.m}{1}
\rfDef{abl.A2bL.b64.psnr.abs}{23.47}
\rfDef{abl.A2bL.b64.ssim}{\ensuremath{-}0.009}
\rfDef{abl.A2bL.b64.ssim.r1abs}{0.0}
\rfDef{abl.A2bL.b64.ssim.hw}{0.007}
\rfDef{abl.A2bL.b64.ssim.ci}{[\ensuremath{-}0.016, \ensuremath{-}0.002]}
\rfDef{abl.A2bL.b64.ssim.lo}{\ensuremath{-}0.016}
\rfDef{abl.A2bL.b64.ssim.hi}{\ensuremath{-}0.002}
\rfDef{abl.A2bL.b64.ssim.neglo}{0.016}
\rfDef{abl.A2bL.b64.ssim.verdict}{worse}
\rfDef{abl.A2bL.b64.ssim.n}{127}
\rfDef{abl.A2bL.b64.ssim.m}{1}
\rfDef{abl.A2bL.b64.ssim.abs}{0.736}
\rfDef{abl.A2bL.b64.lpips}{+0.008}
\rfDef{abl.A2bL.b64.lpips.r1abs}{0.0}
\rfDef{abl.A2bL.b64.lpips.hw}{0.005}
\rfDef{abl.A2bL.b64.lpips.ci}{[+0.003, +0.013]}
\rfDef{abl.A2bL.b64.lpips.lo}{+0.003}
\rfDef{abl.A2bL.b64.lpips.hi}{+0.013}
\rfDef{abl.A2bL.b64.lpips.neglo}{\ensuremath{-}0.003}
\rfDef{abl.A2bL.b64.lpips.verdict}{worse}
\rfDef{abl.A2bL.b64.lpips.n}{127}
\rfDef{abl.A2bL.b64.lpips.m}{1}
\rfDef{abl.A2bL.b64.lpips.abs}{0.215}
\rfDef{abl.A2bL.rs.psnr}{+0.17}
\rfDef{abl.A2bL.rs.psnr.r1abs}{0.2}
\rfDef{abl.A2bL.rs.psnr.hw}{0.35}
\rfDef{abl.A2bL.rs.psnr.ci}{[\ensuremath{-}0.18, +0.52]}
\rfDef{abl.A2bL.rs.psnr.lo}{\ensuremath{-}0.18}
\rfDef{abl.A2bL.rs.psnr.hi}{+0.52}
\rfDef{abl.A2bL.rs.psnr.neglo}{0.18}
\rfDef{abl.A2bL.rs.psnr.verdict}{inconclusive}
\rfDef{abl.A2bL.rs.psnr.n}{64}
\rfDef{abl.A2bL.rs.psnr.m}{1}
\rfDef{abl.A2bL.rs.psnr.abs}{28.72}
\rfDef{abl.A2bL.rs.ssim}{+0.003}
\rfDef{abl.A2bL.rs.ssim.r1abs}{0.0}
\rfDef{abl.A2bL.rs.ssim.hw}{0.008}
\rfDef{abl.A2bL.rs.ssim.ci}{[\ensuremath{-}0.005, +0.011]}
\rfDef{abl.A2bL.rs.ssim.lo}{\ensuremath{-}0.005}
\rfDef{abl.A2bL.rs.ssim.hi}{+0.011}
\rfDef{abl.A2bL.rs.ssim.neglo}{0.005}
\rfDef{abl.A2bL.rs.ssim.verdict}{inconclusive}
\rfDef{abl.A2bL.rs.ssim.n}{64}
\rfDef{abl.A2bL.rs.ssim.m}{1}
\rfDef{abl.A2bL.rs.ssim.abs}{0.897}
\rfDef{abl.A2bL.rs.lpips}{\ensuremath{-}0.003}
\rfDef{abl.A2bL.rs.lpips.r1abs}{0.0}
\rfDef{abl.A2bL.rs.lpips.hw}{0.004}
\rfDef{abl.A2bL.rs.lpips.ci}{[\ensuremath{-}0.007, +0.001]}
\rfDef{abl.A2bL.rs.lpips.lo}{\ensuremath{-}0.007}
\rfDef{abl.A2bL.rs.lpips.hi}{+0.001}
\rfDef{abl.A2bL.rs.lpips.neglo}{0.007}
\rfDef{abl.A2bL.rs.lpips.verdict}{inconclusive}
\rfDef{abl.A2bL.rs.lpips.n}{64}
\rfDef{abl.A2bL.rs.lpips.m}{1}
\rfDef{abl.A2bL.rs.lpips.abs}{0.094}
\rfDef{abl.A2bL.yo.psnr}{\ensuremath{-}0.52}
\rfDef{abl.A2bL.yo.psnr.r1abs}{0.5}
\rfDef{abl.A2bL.yo.psnr.hw}{0.30}
\rfDef{abl.A2bL.yo.psnr.ci}{[\ensuremath{-}0.83, \ensuremath{-}0.22]}
\rfDef{abl.A2bL.yo.psnr.lo}{\ensuremath{-}0.83}
\rfDef{abl.A2bL.yo.psnr.hi}{\ensuremath{-}0.22}
\rfDef{abl.A2bL.yo.psnr.neglo}{0.83}
\rfDef{abl.A2bL.yo.psnr.verdict}{worse}
\rfDef{abl.A2bL.yo.psnr.n}{64}
\rfDef{abl.A2bL.yo.psnr.m}{1}
\rfDef{abl.A2bL.yo.psnr.abs}{26.25}
\rfDef{abl.A2bL.yo.ssim}{\ensuremath{-}0.008}
\rfDef{abl.A2bL.yo.ssim.r1abs}{0.0}
\rfDef{abl.A2bL.yo.ssim.hw}{0.006}
\rfDef{abl.A2bL.yo.ssim.ci}{[\ensuremath{-}0.013, \ensuremath{-}0.002]}
\rfDef{abl.A2bL.yo.ssim.lo}{\ensuremath{-}0.013}
\rfDef{abl.A2bL.yo.ssim.hi}{\ensuremath{-}0.002}
\rfDef{abl.A2bL.yo.ssim.neglo}{0.013}
\rfDef{abl.A2bL.yo.ssim.verdict}{worse}
\rfDef{abl.A2bL.yo.ssim.n}{64}
\rfDef{abl.A2bL.yo.ssim.m}{1}
\rfDef{abl.A2bL.yo.ssim.abs}{0.855}
\rfDef{abl.A2bL.yo.lpips}{+0.006}
\rfDef{abl.A2bL.yo.lpips.r1abs}{0.0}
\rfDef{abl.A2bL.yo.lpips.hw}{0.004}
\rfDef{abl.A2bL.yo.lpips.ci}{[+0.002, +0.010]}
\rfDef{abl.A2bL.yo.lpips.lo}{+0.002}
\rfDef{abl.A2bL.yo.lpips.hi}{+0.010}
\rfDef{abl.A2bL.yo.lpips.neglo}{\ensuremath{-}0.002}
\rfDef{abl.A2bL.yo.lpips.verdict}{worse}
\rfDef{abl.A2bL.yo.lpips.n}{64}
\rfDef{abl.A2bL.yo.lpips.m}{1}
\rfDef{abl.A2bL.yo.lpips.abs}{0.118}
\rfDef{abl.C1.b16.psnr}{+0.05}
\rfDef{abl.C1.b16.psnr.r1abs}{0.1}
\rfDef{abl.C1.b16.psnr.hw}{0.10}
\rfDef{abl.C1.b16.psnr.ci}{[\ensuremath{-}0.05, +0.15]}
\rfDef{abl.C1.b16.psnr.lo}{\ensuremath{-}0.05}
\rfDef{abl.C1.b16.psnr.hi}{+0.15}
\rfDef{abl.C1.b16.psnr.neglo}{0.05}
\rfDef{abl.C1.b16.psnr.verdict}{inconclusive}
\rfDef{abl.C1.b16.psnr.n}{127}
\rfDef{abl.C1.b16.psnr.m}{1}
\rfDef{abl.C1.b16.psnr.abs}{22.59}
\rfDef{abl.C1.b16.ssim}{+0.002}
\rfDef{abl.C1.b16.ssim.r1abs}{0.0}
\rfDef{abl.C1.b16.ssim.hw}{0.006}
\rfDef{abl.C1.b16.ssim.ci}{[\ensuremath{-}0.004, +0.008]}
\rfDef{abl.C1.b16.ssim.lo}{\ensuremath{-}0.004}
\rfDef{abl.C1.b16.ssim.hi}{+0.008}
\rfDef{abl.C1.b16.ssim.neglo}{0.004}
\rfDef{abl.C1.b16.ssim.verdict}{inconclusive}
\rfDef{abl.C1.b16.ssim.n}{127}
\rfDef{abl.C1.b16.ssim.m}{1}
\rfDef{abl.C1.b16.ssim.abs}{0.721}
\rfDef{abl.C1.b16.lpips}{\ensuremath{-}0.002}
\rfDef{abl.C1.b16.lpips.r1abs}{0.0}
\rfDef{abl.C1.b16.lpips.hw}{0.004}
\rfDef{abl.C1.b16.lpips.ci}{[\ensuremath{-}0.006, +0.001]}
\rfDef{abl.C1.b16.lpips.lo}{\ensuremath{-}0.006}
\rfDef{abl.C1.b16.lpips.hi}{+0.001}
\rfDef{abl.C1.b16.lpips.neglo}{0.006}
\rfDef{abl.C1.b16.lpips.verdict}{inconclusive}
\rfDef{abl.C1.b16.lpips.n}{127}
\rfDef{abl.C1.b16.lpips.m}{1}
\rfDef{abl.C1.b16.lpips.abs}{0.228}
\rfDef{abl.C1.b16ref.psnr}{+0.03}
\rfDef{abl.C1.b16ref.psnr.r1abs}{0.0}
\rfDef{abl.C1.b16ref.psnr.hw}{0.10}
\rfDef{abl.C1.b16ref.psnr.ci}{[\ensuremath{-}0.07, +0.12]}
\rfDef{abl.C1.b16ref.psnr.lo}{\ensuremath{-}0.07}
\rfDef{abl.C1.b16ref.psnr.hi}{+0.12}
\rfDef{abl.C1.b16ref.psnr.neglo}{0.07}
\rfDef{abl.C1.b16ref.psnr.verdict}{inconclusive}
\rfDef{abl.C1.b16ref.psnr.n}{127}
\rfDef{abl.C1.b16ref.psnr.m}{1}
\rfDef{abl.C1.b16ref.psnr.abs}{22.62}
\rfDef{abl.C1.b16ref.ssim}{+0.001}
\rfDef{abl.C1.b16ref.ssim.r1abs}{0.0}
\rfDef{abl.C1.b16ref.ssim.hw}{0.006}
\rfDef{abl.C1.b16ref.ssim.ci}{[\ensuremath{-}0.005, +0.006]}
\rfDef{abl.C1.b16ref.ssim.lo}{\ensuremath{-}0.005}
\rfDef{abl.C1.b16ref.ssim.hi}{+0.006}
\rfDef{abl.C1.b16ref.ssim.neglo}{0.005}
\rfDef{abl.C1.b16ref.ssim.verdict}{inconclusive}
\rfDef{abl.C1.b16ref.ssim.n}{127}
\rfDef{abl.C1.b16ref.ssim.m}{1}
\rfDef{abl.C1.b16ref.ssim.abs}{0.723}
\rfDef{abl.C1.b16ref.lpips}{\ensuremath{-}0.002}
\rfDef{abl.C1.b16ref.lpips.r1abs}{0.0}
\rfDef{abl.C1.b16ref.lpips.hw}{0.004}
\rfDef{abl.C1.b16ref.lpips.ci}{[\ensuremath{-}0.006, +0.002]}
\rfDef{abl.C1.b16ref.lpips.lo}{\ensuremath{-}0.006}
\rfDef{abl.C1.b16ref.lpips.hi}{+0.002}
\rfDef{abl.C1.b16ref.lpips.neglo}{0.006}
\rfDef{abl.C1.b16ref.lpips.verdict}{inconclusive}
\rfDef{abl.C1.b16ref.lpips.n}{127}
\rfDef{abl.C1.b16ref.lpips.m}{1}
\rfDef{abl.C1.b16ref.lpips.abs}{0.228}
\rfDef{abl.C1.b64.psnr}{+0.04}
\rfDef{abl.C1.b64.psnr.r1abs}{0.0}
\rfDef{abl.C1.b64.psnr.hw}{0.14}
\rfDef{abl.C1.b64.psnr.ci}{[\ensuremath{-}0.11, +0.18]}
\rfDef{abl.C1.b64.psnr.lo}{\ensuremath{-}0.11}
\rfDef{abl.C1.b64.psnr.hi}{+0.18}
\rfDef{abl.C1.b64.psnr.neglo}{0.11}
\rfDef{abl.C1.b64.psnr.verdict}{inconclusive}
\rfDef{abl.C1.b64.psnr.n}{127}
\rfDef{abl.C1.b64.psnr.m}{1}
\rfDef{abl.C1.b64.psnr.abs}{24.25}
\rfDef{abl.C1.b64.ssim}{+0.001}
\rfDef{abl.C1.b64.ssim.r1abs}{0.0}
\rfDef{abl.C1.b64.ssim.hw}{0.007}
\rfDef{abl.C1.b64.ssim.ci}{[\ensuremath{-}0.006, +0.008]}
\rfDef{abl.C1.b64.ssim.lo}{\ensuremath{-}0.006}
\rfDef{abl.C1.b64.ssim.hi}{+0.008}
\rfDef{abl.C1.b64.ssim.neglo}{0.006}
\rfDef{abl.C1.b64.ssim.verdict}{inconclusive}
\rfDef{abl.C1.b64.ssim.n}{127}
\rfDef{abl.C1.b64.ssim.m}{1}
\rfDef{abl.C1.b64.ssim.abs}{0.768}
\rfDef{abl.C1.b64.lpips}{\ensuremath{-}0.002}
\rfDef{abl.C1.b64.lpips.r1abs}{0.0}
\rfDef{abl.C1.b64.lpips.hw}{0.005}
\rfDef{abl.C1.b64.lpips.ci}{[\ensuremath{-}0.007, +0.003]}
\rfDef{abl.C1.b64.lpips.lo}{\ensuremath{-}0.007}
\rfDef{abl.C1.b64.lpips.hi}{+0.003}
\rfDef{abl.C1.b64.lpips.neglo}{0.007}
\rfDef{abl.C1.b64.lpips.verdict}{inconclusive}
\rfDef{abl.C1.b64.lpips.n}{127}
\rfDef{abl.C1.b64.lpips.m}{1}
\rfDef{abl.C1.b64.lpips.abs}{0.183}
\rfDef{abl.C1.rs.psnr}{+0.24}
\rfDef{abl.C1.rs.psnr.r1abs}{0.2}
\rfDef{abl.C1.rs.psnr.hw}{0.35}
\rfDef{abl.C1.rs.psnr.ci}{[\ensuremath{-}0.10, +0.59]}
\rfDef{abl.C1.rs.psnr.lo}{\ensuremath{-}0.10}
\rfDef{abl.C1.rs.psnr.hi}{+0.59}
\rfDef{abl.C1.rs.psnr.neglo}{0.10}
\rfDef{abl.C1.rs.psnr.verdict}{inconclusive}
\rfDef{abl.C1.rs.psnr.n}{64}
\rfDef{abl.C1.rs.psnr.m}{1}
\rfDef{abl.C1.rs.psnr.abs}{28.88}
\rfDef{abl.C1.rs.ssim}{+0.005}
\rfDef{abl.C1.rs.ssim.r1abs}{0.0}
\rfDef{abl.C1.rs.ssim.hw}{0.008}
\rfDef{abl.C1.rs.ssim.ci}{[\ensuremath{-}0.002, +0.013]}
\rfDef{abl.C1.rs.ssim.lo}{\ensuremath{-}0.002}
\rfDef{abl.C1.rs.ssim.hi}{+0.013}
\rfDef{abl.C1.rs.ssim.neglo}{0.002}
\rfDef{abl.C1.rs.ssim.verdict}{inconclusive}
\rfDef{abl.C1.rs.ssim.n}{64}
\rfDef{abl.C1.rs.ssim.m}{1}
\rfDef{abl.C1.rs.ssim.abs}{0.898}
\rfDef{abl.C1.rs.lpips}{\ensuremath{-}0.005}
\rfDef{abl.C1.rs.lpips.r1abs}{0.0}
\rfDef{abl.C1.rs.lpips.hw}{0.004}
\rfDef{abl.C1.rs.lpips.ci}{[\ensuremath{-}0.009, \ensuremath{-}0.001]}
\rfDef{abl.C1.rs.lpips.lo}{\ensuremath{-}0.009}
\rfDef{abl.C1.rs.lpips.hi}{\ensuremath{-}0.001}
\rfDef{abl.C1.rs.lpips.neglo}{0.009}
\rfDef{abl.C1.rs.lpips.verdict}{better}
\rfDef{abl.C1.rs.lpips.n}{64}
\rfDef{abl.C1.rs.lpips.m}{1}
\rfDef{abl.C1.rs.lpips.abs}{0.096}
\rfDef{abl.C1.yo.psnr}{\ensuremath{-}0.17}
\rfDef{abl.C1.yo.psnr.r1abs}{0.2}
\rfDef{abl.C1.yo.psnr.hw}{0.30}
\rfDef{abl.C1.yo.psnr.ci}{[\ensuremath{-}0.47, +0.13]}
\rfDef{abl.C1.yo.psnr.lo}{\ensuremath{-}0.47}
\rfDef{abl.C1.yo.psnr.hi}{+0.13}
\rfDef{abl.C1.yo.psnr.neglo}{0.47}
\rfDef{abl.C1.yo.psnr.verdict}{inconclusive}
\rfDef{abl.C1.yo.psnr.n}{64}
\rfDef{abl.C1.yo.psnr.m}{1}
\rfDef{abl.C1.yo.psnr.abs}{26.84}
\rfDef{abl.C1.yo.ssim}{\ensuremath{-}0.003}
\rfDef{abl.C1.yo.ssim.r1abs}{0.0}
\rfDef{abl.C1.yo.ssim.hw}{0.006}
\rfDef{abl.C1.yo.ssim.ci}{[\ensuremath{-}0.009, +0.003]}
\rfDef{abl.C1.yo.ssim.lo}{\ensuremath{-}0.009}
\rfDef{abl.C1.yo.ssim.hi}{+0.003}
\rfDef{abl.C1.yo.ssim.neglo}{0.009}
\rfDef{abl.C1.yo.ssim.verdict}{inconclusive}
\rfDef{abl.C1.yo.ssim.n}{64}
\rfDef{abl.C1.yo.ssim.m}{1}
\rfDef{abl.C1.yo.ssim.abs}{0.861}
\rfDef{abl.C1.yo.lpips}{\ensuremath{-}0.001}
\rfDef{abl.C1.yo.lpips.r1abs}{0.0}
\rfDef{abl.C1.yo.lpips.hw}{0.004}
\rfDef{abl.C1.yo.lpips.ci}{[\ensuremath{-}0.005, +0.003]}
\rfDef{abl.C1.yo.lpips.lo}{\ensuremath{-}0.005}
\rfDef{abl.C1.yo.lpips.hi}{+0.003}
\rfDef{abl.C1.yo.lpips.neglo}{0.005}
\rfDef{abl.C1.yo.lpips.verdict}{inconclusive}
\rfDef{abl.C1.yo.lpips.n}{64}
\rfDef{abl.C1.yo.lpips.m}{1}
\rfDef{abl.C1.yo.lpips.abs}{0.115}
\rfDef{abl.C2.b16.psnr}{\ensuremath{-}0.72}
\rfDef{abl.C2.b16.psnr.r1abs}{0.7}
\rfDef{abl.C2.b16.psnr.hw}{0.28}
\rfDef{abl.C2.b16.psnr.ci}{[\ensuremath{-}0.99, \ensuremath{-}0.44]}
\rfDef{abl.C2.b16.psnr.lo}{\ensuremath{-}0.99}
\rfDef{abl.C2.b16.psnr.hi}{\ensuremath{-}0.44}
\rfDef{abl.C2.b16.psnr.neglo}{0.99}
\rfDef{abl.C2.b16.psnr.verdict}{worse}
\rfDef{abl.C2.b16.psnr.n}{127}
\rfDef{abl.C2.b16.psnr.m}{1}
\rfDef{abl.C2.b16.psnr.abs}{21.82}
\rfDef{abl.C2.b16.ssim}{\ensuremath{-}0.032}
\rfDef{abl.C2.b16.ssim.r1abs}{0.0}
\rfDef{abl.C2.b16.ssim.hw}{0.011}
\rfDef{abl.C2.b16.ssim.ci}{[\ensuremath{-}0.043, \ensuremath{-}0.020]}
\rfDef{abl.C2.b16.ssim.lo}{\ensuremath{-}0.043}
\rfDef{abl.C2.b16.ssim.hi}{\ensuremath{-}0.020}
\rfDef{abl.C2.b16.ssim.neglo}{0.043}
\rfDef{abl.C2.b16.ssim.verdict}{worse}
\rfDef{abl.C2.b16.ssim.n}{127}
\rfDef{abl.C2.b16.ssim.m}{1}
\rfDef{abl.C2.b16.ssim.abs}{0.688}
\rfDef{abl.C2.b16.lpips}{+0.014}
\rfDef{abl.C2.b16.lpips.r1abs}{0.0}
\rfDef{abl.C2.b16.lpips.hw}{0.007}
\rfDef{abl.C2.b16.lpips.ci}{[+0.008, +0.021]}
\rfDef{abl.C2.b16.lpips.lo}{+0.008}
\rfDef{abl.C2.b16.lpips.hi}{+0.021}
\rfDef{abl.C2.b16.lpips.neglo}{\ensuremath{-}0.008}
\rfDef{abl.C2.b16.lpips.verdict}{worse}
\rfDef{abl.C2.b16.lpips.n}{127}
\rfDef{abl.C2.b16.lpips.m}{1}
\rfDef{abl.C2.b16.lpips.abs}{0.245}
\rfDef{abl.C2.b16ref.psnr}{+0.00}
\rfDef{abl.C2.b16ref.psnr.r1abs}{0.0}
\rfDef{abl.C2.b16ref.psnr.hw}{0.10}
\rfDef{abl.C2.b16ref.psnr.ci}{[\ensuremath{-}0.09, +0.10]}
\rfDef{abl.C2.b16ref.psnr.lo}{\ensuremath{-}0.09}
\rfDef{abl.C2.b16ref.psnr.hi}{+0.10}
\rfDef{abl.C2.b16ref.psnr.neglo}{0.09}
\rfDef{abl.C2.b16ref.psnr.verdict}{inconclusive}
\rfDef{abl.C2.b16ref.psnr.n}{127}
\rfDef{abl.C2.b16ref.psnr.m}{1}
\rfDef{abl.C2.b16ref.psnr.abs}{22.60}
\rfDef{abl.C2.b16ref.ssim}{+0.000}
\rfDef{abl.C2.b16ref.ssim.r1abs}{0.0}
\rfDef{abl.C2.b16ref.ssim.hw}{0.006}
\rfDef{abl.C2.b16ref.ssim.ci}{[\ensuremath{-}0.005, +0.006]}
\rfDef{abl.C2.b16ref.ssim.lo}{\ensuremath{-}0.005}
\rfDef{abl.C2.b16ref.ssim.hi}{+0.006}
\rfDef{abl.C2.b16ref.ssim.neglo}{0.005}
\rfDef{abl.C2.b16ref.ssim.verdict}{inconclusive}
\rfDef{abl.C2.b16ref.ssim.n}{127}
\rfDef{abl.C2.b16ref.ssim.m}{1}
\rfDef{abl.C2.b16ref.ssim.abs}{0.723}
\rfDef{abl.C2.b16ref.lpips}{\ensuremath{-}0.002}
\rfDef{abl.C2.b16ref.lpips.r1abs}{0.0}
\rfDef{abl.C2.b16ref.lpips.hw}{0.004}
\rfDef{abl.C2.b16ref.lpips.ci}{[\ensuremath{-}0.006, +0.001]}
\rfDef{abl.C2.b16ref.lpips.lo}{\ensuremath{-}0.006}
\rfDef{abl.C2.b16ref.lpips.hi}{+0.001}
\rfDef{abl.C2.b16ref.lpips.neglo}{0.006}
\rfDef{abl.C2.b16ref.lpips.verdict}{inconclusive}
\rfDef{abl.C2.b16ref.lpips.n}{127}
\rfDef{abl.C2.b16ref.lpips.m}{1}
\rfDef{abl.C2.b16ref.lpips.abs}{0.228}
\rfDef{abl.C2.b64.psnr}{\ensuremath{-}0.02}
\rfDef{abl.C2.b64.psnr.r1abs}{0.0}
\rfDef{abl.C2.b64.psnr.hw}{0.14}
\rfDef{abl.C2.b64.psnr.ci}{[\ensuremath{-}0.16, +0.13]}
\rfDef{abl.C2.b64.psnr.lo}{\ensuremath{-}0.16}
\rfDef{abl.C2.b64.psnr.hi}{+0.13}
\rfDef{abl.C2.b64.psnr.neglo}{0.16}
\rfDef{abl.C2.b64.psnr.verdict}{inconclusive}
\rfDef{abl.C2.b64.psnr.n}{127}
\rfDef{abl.C2.b64.psnr.m}{1}
\rfDef{abl.C2.b64.psnr.abs}{24.20}
\rfDef{abl.C2.b64.ssim}{+0.000}
\rfDef{abl.C2.b64.ssim.r1abs}{0.0}
\rfDef{abl.C2.b64.ssim.hw}{0.007}
\rfDef{abl.C2.b64.ssim.ci}{[\ensuremath{-}0.007, +0.007]}
\rfDef{abl.C2.b64.ssim.lo}{\ensuremath{-}0.007}
\rfDef{abl.C2.b64.ssim.hi}{+0.007}
\rfDef{abl.C2.b64.ssim.neglo}{0.007}
\rfDef{abl.C2.b64.ssim.verdict}{inconclusive}
\rfDef{abl.C2.b64.ssim.n}{127}
\rfDef{abl.C2.b64.ssim.m}{1}
\rfDef{abl.C2.b64.ssim.abs}{0.767}
\rfDef{abl.C2.b64.lpips}{\ensuremath{-}0.001}
\rfDef{abl.C2.b64.lpips.r1abs}{0.0}
\rfDef{abl.C2.b64.lpips.hw}{0.005}
\rfDef{abl.C2.b64.lpips.ci}{[\ensuremath{-}0.006, +0.003]}
\rfDef{abl.C2.b64.lpips.lo}{\ensuremath{-}0.006}
\rfDef{abl.C2.b64.lpips.hi}{+0.003}
\rfDef{abl.C2.b64.lpips.neglo}{0.006}
\rfDef{abl.C2.b64.lpips.verdict}{inconclusive}
\rfDef{abl.C2.b64.lpips.n}{127}
\rfDef{abl.C2.b64.lpips.m}{1}
\rfDef{abl.C2.b64.lpips.abs}{0.183}
\rfDef{abl.C2.rs.psnr}{\ensuremath{-}0.08}
\rfDef{abl.C2.rs.psnr.r1abs}{0.1}
\rfDef{abl.C2.rs.psnr.hw}{0.35}
\rfDef{abl.C2.rs.psnr.ci}{[\ensuremath{-}0.43, +0.27]}
\rfDef{abl.C2.rs.psnr.lo}{\ensuremath{-}0.43}
\rfDef{abl.C2.rs.psnr.hi}{+0.27}
\rfDef{abl.C2.rs.psnr.neglo}{0.43}
\rfDef{abl.C2.rs.psnr.verdict}{inconclusive}
\rfDef{abl.C2.rs.psnr.n}{64}
\rfDef{abl.C2.rs.psnr.m}{1}
\rfDef{abl.C2.rs.psnr.abs}{28.56}
\rfDef{abl.C2.rs.ssim}{\ensuremath{-}0.001}
\rfDef{abl.C2.rs.ssim.r1abs}{0.0}
\rfDef{abl.C2.rs.ssim.hw}{0.008}
\rfDef{abl.C2.rs.ssim.ci}{[\ensuremath{-}0.009, +0.006]}
\rfDef{abl.C2.rs.ssim.lo}{\ensuremath{-}0.009}
\rfDef{abl.C2.rs.ssim.hi}{+0.006}
\rfDef{abl.C2.rs.ssim.neglo}{0.009}
\rfDef{abl.C2.rs.ssim.verdict}{inconclusive}
\rfDef{abl.C2.rs.ssim.n}{64}
\rfDef{abl.C2.rs.ssim.m}{1}
\rfDef{abl.C2.rs.ssim.abs}{0.891}
\rfDef{abl.C2.rs.lpips}{+0.003}
\rfDef{abl.C2.rs.lpips.r1abs}{0.0}
\rfDef{abl.C2.rs.lpips.hw}{0.004}
\rfDef{abl.C2.rs.lpips.ci}{[\ensuremath{-}0.002, +0.007]}
\rfDef{abl.C2.rs.lpips.lo}{\ensuremath{-}0.002}
\rfDef{abl.C2.rs.lpips.hi}{+0.007}
\rfDef{abl.C2.rs.lpips.neglo}{0.002}
\rfDef{abl.C2.rs.lpips.verdict}{inconclusive}
\rfDef{abl.C2.rs.lpips.n}{64}
\rfDef{abl.C2.rs.lpips.m}{1}
\rfDef{abl.C2.rs.lpips.abs}{0.103}
\rfDef{abl.C2.yo.psnr}{\ensuremath{-}0.76}
\rfDef{abl.C2.yo.psnr.r1abs}{0.8}
\rfDef{abl.C2.yo.psnr.hw}{0.33}
\rfDef{abl.C2.yo.psnr.ci}{[\ensuremath{-}1.08, \ensuremath{-}0.43]}
\rfDef{abl.C2.yo.psnr.lo}{\ensuremath{-}1.08}
\rfDef{abl.C2.yo.psnr.hi}{\ensuremath{-}0.43}
\rfDef{abl.C2.yo.psnr.neglo}{1.08}
\rfDef{abl.C2.yo.psnr.verdict}{worse}
\rfDef{abl.C2.yo.psnr.n}{64}
\rfDef{abl.C2.yo.psnr.m}{1}
\rfDef{abl.C2.yo.psnr.abs}{26.26}
\rfDef{abl.C2.yo.ssim}{\ensuremath{-}0.019}
\rfDef{abl.C2.yo.ssim.r1abs}{0.0}
\rfDef{abl.C2.yo.ssim.hw}{0.008}
\rfDef{abl.C2.yo.ssim.ci}{[\ensuremath{-}0.028, \ensuremath{-}0.011]}
\rfDef{abl.C2.yo.ssim.lo}{\ensuremath{-}0.028}
\rfDef{abl.C2.yo.ssim.hi}{\ensuremath{-}0.011}
\rfDef{abl.C2.yo.ssim.neglo}{0.028}
\rfDef{abl.C2.yo.ssim.verdict}{worse}
\rfDef{abl.C2.yo.ssim.n}{64}
\rfDef{abl.C2.yo.ssim.m}{1}
\rfDef{abl.C2.yo.ssim.abs}{0.845}
\rfDef{abl.C2.yo.lpips}{+0.017}
\rfDef{abl.C2.yo.lpips.r1abs}{0.0}
\rfDef{abl.C2.yo.lpips.hw}{0.008}
\rfDef{abl.C2.yo.lpips.ci}{[+0.009, +0.025]}
\rfDef{abl.C2.yo.lpips.lo}{+0.009}
\rfDef{abl.C2.yo.lpips.hi}{+0.025}
\rfDef{abl.C2.yo.lpips.neglo}{\ensuremath{-}0.009}
\rfDef{abl.C2.yo.lpips.verdict}{worse}
\rfDef{abl.C2.yo.lpips.n}{64}
\rfDef{abl.C2.yo.lpips.m}{1}
\rfDef{abl.C2.yo.lpips.abs}{0.133}
\rfDef{abl.C3.b16.psnr}{+0.19}
\rfDef{abl.C3.b16.ssim}{+0.010}
\rfDef{abl.C3.b16.lpips}{\ensuremath{-}0.010}
\rfDef{abl.C3.b16ref.psnr}{+0.11}
\rfDef{abl.C3.b16ref.psnr.r1abs}{0.1}
\rfDef{abl.C3.b16ref.psnr.hw}{0.10}
\rfDef{abl.C3.b16ref.psnr.ci}{[+0.02, +0.21]}
\rfDef{abl.C3.b16ref.psnr.lo}{+0.02}
\rfDef{abl.C3.b16ref.psnr.hi}{+0.21}
\rfDef{abl.C3.b16ref.psnr.neglo}{\ensuremath{-}0.02}
\rfDef{abl.C3.b16ref.psnr.verdict}{better}
\rfDef{abl.C3.b16ref.psnr.n}{127}
\rfDef{abl.C3.b16ref.psnr.m}{1}
\rfDef{abl.C3.b16ref.psnr.abs}{22.71}
\rfDef{abl.C3.b16ref.ssim}{+0.006}
\rfDef{abl.C3.b16ref.ssim.r1abs}{0.0}
\rfDef{abl.C3.b16ref.ssim.hw}{0.006}
\rfDef{abl.C3.b16ref.ssim.ci}{[+0.000, +0.011]}
\rfDef{abl.C3.b16ref.ssim.lo}{+0.000}
\rfDef{abl.C3.b16ref.ssim.hi}{+0.011}
\rfDef{abl.C3.b16ref.ssim.neglo}{0.000}
\rfDef{abl.C3.b16ref.ssim.verdict}{better}
\rfDef{abl.C3.b16ref.ssim.n}{127}
\rfDef{abl.C3.b16ref.ssim.m}{1}
\rfDef{abl.C3.b16ref.ssim.abs}{0.729}
\rfDef{abl.C3.b16ref.lpips}{\ensuremath{-}0.009}
\rfDef{abl.C3.b16ref.lpips.r1abs}{0.0}
\rfDef{abl.C3.b16ref.lpips.hw}{0.004}
\rfDef{abl.C3.b16ref.lpips.ci}{[\ensuremath{-}0.012, \ensuremath{-}0.005]}
\rfDef{abl.C3.b16ref.lpips.lo}{\ensuremath{-}0.012}
\rfDef{abl.C3.b16ref.lpips.hi}{\ensuremath{-}0.005}
\rfDef{abl.C3.b16ref.lpips.neglo}{0.012}
\rfDef{abl.C3.b16ref.lpips.verdict}{better}
\rfDef{abl.C3.b16ref.lpips.n}{127}
\rfDef{abl.C3.b16ref.lpips.m}{1}
\rfDef{abl.C3.b16ref.lpips.abs}{0.222}
\rfDef{abl.C3.b64.psnr}{+0.19}
\rfDef{abl.C3.b64.psnr.r1abs}{0.2}
\rfDef{abl.C3.b64.psnr.hw}{0.14}
\rfDef{abl.C3.b64.psnr.ci}{[+0.05, +0.33]}
\rfDef{abl.C3.b64.psnr.lo}{+0.05}
\rfDef{abl.C3.b64.psnr.hi}{+0.33}
\rfDef{abl.C3.b64.psnr.neglo}{\ensuremath{-}0.05}
\rfDef{abl.C3.b64.psnr.verdict}{better}
\rfDef{abl.C3.b64.psnr.n}{127}
\rfDef{abl.C3.b64.psnr.m}{1}
\rfDef{abl.C3.b64.psnr.abs}{24.41}
\rfDef{abl.C3.b64.ssim}{+0.008}
\rfDef{abl.C3.b64.ssim.r1abs}{0.0}
\rfDef{abl.C3.b64.ssim.hw}{0.007}
\rfDef{abl.C3.b64.ssim.ci}{[+0.001, +0.015]}
\rfDef{abl.C3.b64.ssim.lo}{+0.001}
\rfDef{abl.C3.b64.ssim.hi}{+0.015}
\rfDef{abl.C3.b64.ssim.neglo}{\ensuremath{-}0.001}
\rfDef{abl.C3.b64.ssim.verdict}{better}
\rfDef{abl.C3.b64.ssim.n}{127}
\rfDef{abl.C3.b64.ssim.m}{1}
\rfDef{abl.C3.b64.ssim.abs}{0.775}
\rfDef{abl.C3.b64.lpips}{\ensuremath{-}0.010}
\rfDef{abl.C3.b64.lpips.r1abs}{0.0}
\rfDef{abl.C3.b64.lpips.hw}{0.005}
\rfDef{abl.C3.b64.lpips.ci}{[\ensuremath{-}0.015, \ensuremath{-}0.005]}
\rfDef{abl.C3.b64.lpips.lo}{\ensuremath{-}0.015}
\rfDef{abl.C3.b64.lpips.hi}{\ensuremath{-}0.005}
\rfDef{abl.C3.b64.lpips.neglo}{0.015}
\rfDef{abl.C3.b64.lpips.verdict}{better}
\rfDef{abl.C3.b64.lpips.n}{127}
\rfDef{abl.C3.b64.lpips.m}{1}
\rfDef{abl.C3.b64.lpips.abs}{0.175}
\rfDef{abl.C3.rs.psnr}{+0.00}
\rfDef{abl.C3.rs.psnr.r1abs}{0.0}
\rfDef{abl.C3.rs.psnr.hw}{0.35}
\rfDef{abl.C3.rs.psnr.ci}{[\ensuremath{-}0.35, +0.35]}
\rfDef{abl.C3.rs.psnr.lo}{\ensuremath{-}0.35}
\rfDef{abl.C3.rs.psnr.hi}{+0.35}
\rfDef{abl.C3.rs.psnr.neglo}{0.35}
\rfDef{abl.C3.rs.psnr.verdict}{inconclusive}
\rfDef{abl.C3.rs.psnr.n}{64}
\rfDef{abl.C3.rs.psnr.m}{1}
\rfDef{abl.C3.rs.psnr.abs}{28.64}
\rfDef{abl.C3.rs.ssim}{+0.001}
\rfDef{abl.C3.rs.ssim.r1abs}{0.0}
\rfDef{abl.C3.rs.ssim.hw}{0.008}
\rfDef{abl.C3.rs.ssim.ci}{[\ensuremath{-}0.006, +0.009]}
\rfDef{abl.C3.rs.ssim.lo}{\ensuremath{-}0.006}
\rfDef{abl.C3.rs.ssim.hi}{+0.009}
\rfDef{abl.C3.rs.ssim.neglo}{0.006}
\rfDef{abl.C3.rs.ssim.verdict}{inconclusive}
\rfDef{abl.C3.rs.ssim.n}{64}
\rfDef{abl.C3.rs.ssim.m}{1}
\rfDef{abl.C3.rs.ssim.abs}{0.894}
\rfDef{abl.C3.rs.lpips}{\ensuremath{-}0.001}
\rfDef{abl.C3.rs.lpips.r1abs}{0.0}
\rfDef{abl.C3.rs.lpips.hw}{0.004}
\rfDef{abl.C3.rs.lpips.ci}{[\ensuremath{-}0.005, +0.003]}
\rfDef{abl.C3.rs.lpips.lo}{\ensuremath{-}0.005}
\rfDef{abl.C3.rs.lpips.hi}{+0.003}
\rfDef{abl.C3.rs.lpips.neglo}{0.005}
\rfDef{abl.C3.rs.lpips.verdict}{inconclusive}
\rfDef{abl.C3.rs.lpips.n}{64}
\rfDef{abl.C3.rs.lpips.m}{1}
\rfDef{abl.C3.rs.lpips.abs}{0.100}
\rfDef{abl.C3.yo.psnr}{\ensuremath{-}0.67}
\rfDef{abl.C3.yo.psnr.r1abs}{0.7}
\rfDef{abl.C3.yo.psnr.hw}{0.43}
\rfDef{abl.C3.yo.psnr.ci}{[\ensuremath{-}1.10, \ensuremath{-}0.25]}
\rfDef{abl.C3.yo.psnr.lo}{\ensuremath{-}1.10}
\rfDef{abl.C3.yo.psnr.hi}{\ensuremath{-}0.25}
\rfDef{abl.C3.yo.psnr.neglo}{1.10}
\rfDef{abl.C3.yo.psnr.verdict}{worse}
\rfDef{abl.C3.yo.psnr.n}{64}
\rfDef{abl.C3.yo.psnr.m}{1}
\rfDef{abl.C3.yo.psnr.abs}{26.34}
\rfDef{abl.C3.yo.ssim}{\ensuremath{-}0.012}
\rfDef{abl.C3.yo.ssim.r1abs}{0.0}
\rfDef{abl.C3.yo.ssim.hw}{0.008}
\rfDef{abl.C3.yo.ssim.ci}{[\ensuremath{-}0.020, \ensuremath{-}0.003]}
\rfDef{abl.C3.yo.ssim.lo}{\ensuremath{-}0.020}
\rfDef{abl.C3.yo.ssim.hi}{\ensuremath{-}0.003}
\rfDef{abl.C3.yo.ssim.neglo}{0.020}
\rfDef{abl.C3.yo.ssim.verdict}{worse}
\rfDef{abl.C3.yo.ssim.n}{64}
\rfDef{abl.C3.yo.ssim.m}{1}
\rfDef{abl.C3.yo.ssim.abs}{0.852}
\rfDef{abl.C3.yo.lpips}{+0.008}
\rfDef{abl.C3.yo.lpips.r1abs}{0.0}
\rfDef{abl.C3.yo.lpips.hw}{0.007}
\rfDef{abl.C3.yo.lpips.ci}{[+0.001, +0.015]}
\rfDef{abl.C3.yo.lpips.lo}{+0.001}
\rfDef{abl.C3.yo.lpips.hi}{+0.015}
\rfDef{abl.C3.yo.lpips.neglo}{\ensuremath{-}0.001}
\rfDef{abl.C3.yo.lpips.verdict}{worse}
\rfDef{abl.C3.yo.lpips.n}{64}
\rfDef{abl.C3.yo.lpips.m}{1}
\rfDef{abl.C3.yo.lpips.abs}{0.124}
\rfDef{abl.C4.b16.psnr}{+0.10}
\rfDef{abl.C4.b16.ssim}{+0.004}
\rfDef{abl.C4.b16.lpips}{\ensuremath{-}0.002}
\rfDef{abl.C4.b16ref.psnr}{+0.03}
\rfDef{abl.C4.b16ref.psnr.r1abs}{0.0}
\rfDef{abl.C4.b16ref.psnr.hw}{0.10}
\rfDef{abl.C4.b16ref.psnr.ci}{[\ensuremath{-}0.07, +0.12]}
\rfDef{abl.C4.b16ref.psnr.lo}{\ensuremath{-}0.07}
\rfDef{abl.C4.b16ref.psnr.hi}{+0.12}
\rfDef{abl.C4.b16ref.psnr.neglo}{0.07}
\rfDef{abl.C4.b16ref.psnr.verdict}{inconclusive}
\rfDef{abl.C4.b16ref.psnr.n}{127}
\rfDef{abl.C4.b16ref.psnr.m}{1}
\rfDef{abl.C4.b16ref.psnr.abs}{22.62}
\rfDef{abl.C4.b16ref.ssim}{+0.001}
\rfDef{abl.C4.b16ref.ssim.r1abs}{0.0}
\rfDef{abl.C4.b16ref.ssim.hw}{0.006}
\rfDef{abl.C4.b16ref.ssim.ci}{[\ensuremath{-}0.005, +0.006]}
\rfDef{abl.C4.b16ref.ssim.lo}{\ensuremath{-}0.005}
\rfDef{abl.C4.b16ref.ssim.hi}{+0.006}
\rfDef{abl.C4.b16ref.ssim.neglo}{0.005}
\rfDef{abl.C4.b16ref.ssim.verdict}{inconclusive}
\rfDef{abl.C4.b16ref.ssim.n}{127}
\rfDef{abl.C4.b16ref.ssim.m}{1}
\rfDef{abl.C4.b16ref.ssim.abs}{0.724}
\rfDef{abl.C4.b16ref.lpips}{+0.000}
\rfDef{abl.C4.b16ref.lpips.r1abs}{0.0}
\rfDef{abl.C4.b16ref.lpips.hw}{0.004}
\rfDef{abl.C4.b16ref.lpips.ci}{[\ensuremath{-}0.004, +0.003]}
\rfDef{abl.C4.b16ref.lpips.lo}{\ensuremath{-}0.004}
\rfDef{abl.C4.b16ref.lpips.hi}{+0.003}
\rfDef{abl.C4.b16ref.lpips.neglo}{0.004}
\rfDef{abl.C4.b16ref.lpips.verdict}{inconclusive}
\rfDef{abl.C4.b16ref.lpips.n}{127}
\rfDef{abl.C4.b16ref.lpips.m}{1}
\rfDef{abl.C4.b16ref.lpips.abs}{0.230}
\rfDef{abl.C4.b64.psnr}{+0.04}
\rfDef{abl.C4.b64.psnr.r1abs}{0.0}
\rfDef{abl.C4.b64.psnr.hw}{0.14}
\rfDef{abl.C4.b64.psnr.ci}{[\ensuremath{-}0.10, +0.18]}
\rfDef{abl.C4.b64.psnr.lo}{\ensuremath{-}0.10}
\rfDef{abl.C4.b64.psnr.hi}{+0.18}
\rfDef{abl.C4.b64.psnr.neglo}{0.10}
\rfDef{abl.C4.b64.psnr.verdict}{inconclusive}
\rfDef{abl.C4.b64.psnr.n}{127}
\rfDef{abl.C4.b64.psnr.m}{1}
\rfDef{abl.C4.b64.psnr.abs}{24.26}
\rfDef{abl.C4.b64.ssim}{+0.001}
\rfDef{abl.C4.b64.ssim.r1abs}{0.0}
\rfDef{abl.C4.b64.ssim.hw}{0.007}
\rfDef{abl.C4.b64.ssim.ci}{[\ensuremath{-}0.006, +0.008]}
\rfDef{abl.C4.b64.ssim.lo}{\ensuremath{-}0.006}
\rfDef{abl.C4.b64.ssim.hi}{+0.008}
\rfDef{abl.C4.b64.ssim.neglo}{0.006}
\rfDef{abl.C4.b64.ssim.verdict}{inconclusive}
\rfDef{abl.C4.b64.ssim.n}{127}
\rfDef{abl.C4.b64.ssim.m}{1}
\rfDef{abl.C4.b64.ssim.abs}{0.768}
\rfDef{abl.C4.b64.lpips}{\ensuremath{-}0.001}
\rfDef{abl.C4.b64.lpips.r1abs}{0.0}
\rfDef{abl.C4.b64.lpips.hw}{0.005}
\rfDef{abl.C4.b64.lpips.ci}{[\ensuremath{-}0.006, +0.004]}
\rfDef{abl.C4.b64.lpips.lo}{\ensuremath{-}0.006}
\rfDef{abl.C4.b64.lpips.hi}{+0.004}
\rfDef{abl.C4.b64.lpips.neglo}{0.006}
\rfDef{abl.C4.b64.lpips.verdict}{inconclusive}
\rfDef{abl.C4.b64.lpips.n}{127}
\rfDef{abl.C4.b64.lpips.m}{1}
\rfDef{abl.C4.b64.lpips.abs}{0.184}
\rfDef{abl.C4.rs.psnr}{+0.07}
\rfDef{abl.C4.rs.psnr.r1abs}{0.1}
\rfDef{abl.C4.rs.psnr.hw}{0.35}
\rfDef{abl.C4.rs.psnr.ci}{[\ensuremath{-}0.28, +0.41]}
\rfDef{abl.C4.rs.psnr.lo}{\ensuremath{-}0.28}
\rfDef{abl.C4.rs.psnr.hi}{+0.41}
\rfDef{abl.C4.rs.psnr.neglo}{0.28}
\rfDef{abl.C4.rs.psnr.verdict}{inconclusive}
\rfDef{abl.C4.rs.psnr.n}{64}
\rfDef{abl.C4.rs.psnr.m}{1}
\rfDef{abl.C4.rs.psnr.abs}{28.70}
\rfDef{abl.C4.rs.ssim}{+0.002}
\rfDef{abl.C4.rs.ssim.r1abs}{0.0}
\rfDef{abl.C4.rs.ssim.hw}{0.008}
\rfDef{abl.C4.rs.ssim.ci}{[\ensuremath{-}0.005, +0.010]}
\rfDef{abl.C4.rs.ssim.lo}{\ensuremath{-}0.005}
\rfDef{abl.C4.rs.ssim.hi}{+0.010}
\rfDef{abl.C4.rs.ssim.neglo}{0.005}
\rfDef{abl.C4.rs.ssim.verdict}{inconclusive}
\rfDef{abl.C4.rs.ssim.n}{64}
\rfDef{abl.C4.rs.ssim.m}{1}
\rfDef{abl.C4.rs.ssim.abs}{0.895}
\rfDef{abl.C4.rs.lpips}{\ensuremath{-}0.002}
\rfDef{abl.C4.rs.lpips.r1abs}{0.0}
\rfDef{abl.C4.rs.lpips.hw}{0.004}
\rfDef{abl.C4.rs.lpips.ci}{[\ensuremath{-}0.006, +0.003]}
\rfDef{abl.C4.rs.lpips.lo}{\ensuremath{-}0.006}
\rfDef{abl.C4.rs.lpips.hi}{+0.003}
\rfDef{abl.C4.rs.lpips.neglo}{0.006}
\rfDef{abl.C4.rs.lpips.verdict}{inconclusive}
\rfDef{abl.C4.rs.lpips.n}{64}
\rfDef{abl.C4.rs.lpips.m}{1}
\rfDef{abl.C4.rs.lpips.abs}{0.099}
\rfDef{abl.C4.yo.psnr}{\ensuremath{-}0.39}
\rfDef{abl.C4.yo.psnr.r1abs}{0.4}
\rfDef{abl.C4.yo.psnr.hw}{0.24}
\rfDef{abl.C4.yo.psnr.ci}{[\ensuremath{-}0.62, \ensuremath{-}0.15]}
\rfDef{abl.C4.yo.psnr.lo}{\ensuremath{-}0.62}
\rfDef{abl.C4.yo.psnr.hi}{\ensuremath{-}0.15}
\rfDef{abl.C4.yo.psnr.neglo}{0.62}
\rfDef{abl.C4.yo.psnr.verdict}{worse}
\rfDef{abl.C4.yo.psnr.n}{64}
\rfDef{abl.C4.yo.psnr.m}{1}
\rfDef{abl.C4.yo.psnr.abs}{26.63}
\rfDef{abl.C4.yo.ssim}{\ensuremath{-}0.008}
\rfDef{abl.C4.yo.ssim.r1abs}{0.0}
\rfDef{abl.C4.yo.ssim.hw}{0.006}
\rfDef{abl.C4.yo.ssim.ci}{[\ensuremath{-}0.014, \ensuremath{-}0.001]}
\rfDef{abl.C4.yo.ssim.lo}{\ensuremath{-}0.014}
\rfDef{abl.C4.yo.ssim.hi}{\ensuremath{-}0.001}
\rfDef{abl.C4.yo.ssim.neglo}{0.014}
\rfDef{abl.C4.yo.ssim.verdict}{worse}
\rfDef{abl.C4.yo.ssim.n}{64}
\rfDef{abl.C4.yo.ssim.m}{1}
\rfDef{abl.C4.yo.ssim.abs}{0.856}
\rfDef{abl.C4.yo.lpips}{+0.005}
\rfDef{abl.C4.yo.lpips.r1abs}{0.0}
\rfDef{abl.C4.yo.lpips.hw}{0.005}
\rfDef{abl.C4.yo.lpips.ci}{[+0.001, +0.010]}
\rfDef{abl.C4.yo.lpips.lo}{+0.001}
\rfDef{abl.C4.yo.lpips.hi}{+0.010}
\rfDef{abl.C4.yo.lpips.neglo}{\ensuremath{-}0.001}
\rfDef{abl.C4.yo.lpips.verdict}{worse}
\rfDef{abl.C4.yo.lpips.n}{64}
\rfDef{abl.C4.yo.lpips.m}{1}
\rfDef{abl.C4.yo.lpips.abs}{0.121}
\rfDef{abl.C5.b16.psnr}{+0.01}
\rfDef{abl.C5.b16.ssim}{+0.000}
\rfDef{abl.C5.b16.lpips}{+0.003}
\rfDef{abl.C5.b16ref.psnr}{\ensuremath{-}0.09}
\rfDef{abl.C5.b16ref.psnr.r1abs}{0.1}
\rfDef{abl.C5.b16ref.psnr.hw}{0.10}
\rfDef{abl.C5.b16ref.psnr.ci}{[\ensuremath{-}0.19, +0.01]}
\rfDef{abl.C5.b16ref.psnr.lo}{\ensuremath{-}0.19}
\rfDef{abl.C5.b16ref.psnr.hi}{+0.01}
\rfDef{abl.C5.b16ref.psnr.neglo}{0.19}
\rfDef{abl.C5.b16ref.psnr.verdict}{inconclusive}
\rfDef{abl.C5.b16ref.psnr.n}{127}
\rfDef{abl.C5.b16ref.psnr.m}{1}
\rfDef{abl.C5.b16ref.psnr.abs}{22.50}
\rfDef{abl.C5.b16ref.ssim}{\ensuremath{-}0.004}
\rfDef{abl.C5.b16ref.ssim.r1abs}{0.0}
\rfDef{abl.C5.b16ref.ssim.hw}{0.006}
\rfDef{abl.C5.b16ref.ssim.ci}{[\ensuremath{-}0.010, +0.002]}
\rfDef{abl.C5.b16ref.ssim.lo}{\ensuremath{-}0.010}
\rfDef{abl.C5.b16ref.ssim.hi}{+0.002}
\rfDef{abl.C5.b16ref.ssim.neglo}{0.010}
\rfDef{abl.C5.b16ref.ssim.verdict}{inconclusive}
\rfDef{abl.C5.b16ref.ssim.n}{127}
\rfDef{abl.C5.b16ref.ssim.m}{1}
\rfDef{abl.C5.b16ref.ssim.abs}{0.719}
\rfDef{abl.C5.b16ref.lpips}{+0.005}
\rfDef{abl.C5.b16ref.lpips.r1abs}{0.0}
\rfDef{abl.C5.b16ref.lpips.hw}{0.004}
\rfDef{abl.C5.b16ref.lpips.ci}{[+0.001, +0.009]}
\rfDef{abl.C5.b16ref.lpips.lo}{+0.001}
\rfDef{abl.C5.b16ref.lpips.hi}{+0.009}
\rfDef{abl.C5.b16ref.lpips.neglo}{\ensuremath{-}0.001}
\rfDef{abl.C5.b16ref.lpips.verdict}{worse}
\rfDef{abl.C5.b16ref.lpips.n}{127}
\rfDef{abl.C5.b16ref.lpips.m}{1}
\rfDef{abl.C5.b16ref.lpips.abs}{0.235}
\rfDef{abl.C5.b64.psnr}{\ensuremath{-}0.11}
\rfDef{abl.C5.b64.psnr.r1abs}{0.1}
\rfDef{abl.C5.b64.psnr.hw}{0.14}
\rfDef{abl.C5.b64.psnr.ci}{[\ensuremath{-}0.25, +0.03]}
\rfDef{abl.C5.b64.psnr.lo}{\ensuremath{-}0.25}
\rfDef{abl.C5.b64.psnr.hi}{+0.03}
\rfDef{abl.C5.b64.psnr.neglo}{0.25}
\rfDef{abl.C5.b64.psnr.verdict}{inconclusive}
\rfDef{abl.C5.b64.psnr.n}{127}
\rfDef{abl.C5.b64.psnr.m}{1}
\rfDef{abl.C5.b64.psnr.abs}{24.11}
\rfDef{abl.C5.b64.ssim}{\ensuremath{-}0.003}
\rfDef{abl.C5.b64.ssim.r1abs}{0.0}
\rfDef{abl.C5.b64.ssim.hw}{0.007}
\rfDef{abl.C5.b64.ssim.ci}{[\ensuremath{-}0.010, +0.004]}
\rfDef{abl.C5.b64.ssim.lo}{\ensuremath{-}0.010}
\rfDef{abl.C5.b64.ssim.hi}{+0.004}
\rfDef{abl.C5.b64.ssim.neglo}{0.010}
\rfDef{abl.C5.b64.ssim.verdict}{inconclusive}
\rfDef{abl.C5.b64.ssim.n}{127}
\rfDef{abl.C5.b64.ssim.m}{1}
\rfDef{abl.C5.b64.ssim.abs}{0.763}
\rfDef{abl.C5.b64.lpips}{+0.004}
\rfDef{abl.C5.b64.lpips.r1abs}{0.0}
\rfDef{abl.C5.b64.lpips.hw}{0.005}
\rfDef{abl.C5.b64.lpips.ci}{[\ensuremath{-}0.001, +0.009]}
\rfDef{abl.C5.b64.lpips.lo}{\ensuremath{-}0.001}
\rfDef{abl.C5.b64.lpips.hi}{+0.009}
\rfDef{abl.C5.b64.lpips.neglo}{0.001}
\rfDef{abl.C5.b64.lpips.verdict}{inconclusive}
\rfDef{abl.C5.b64.lpips.n}{127}
\rfDef{abl.C5.b64.lpips.m}{1}
\rfDef{abl.C5.b64.lpips.abs}{0.189}
\rfDef{abl.C5.rs.psnr}{+0.04}
\rfDef{abl.C5.rs.psnr.r1abs}{0.0}
\rfDef{abl.C5.rs.psnr.hw}{0.35}
\rfDef{abl.C5.rs.psnr.ci}{[\ensuremath{-}0.31, +0.38]}
\rfDef{abl.C5.rs.psnr.lo}{\ensuremath{-}0.31}
\rfDef{abl.C5.rs.psnr.hi}{+0.38}
\rfDef{abl.C5.rs.psnr.neglo}{0.31}
\rfDef{abl.C5.rs.psnr.verdict}{inconclusive}
\rfDef{abl.C5.rs.psnr.n}{64}
\rfDef{abl.C5.rs.psnr.m}{1}
\rfDef{abl.C5.rs.psnr.abs}{28.67}
\rfDef{abl.C5.rs.ssim}{+0.000}
\rfDef{abl.C5.rs.ssim.r1abs}{0.0}
\rfDef{abl.C5.rs.ssim.hw}{0.008}
\rfDef{abl.C5.rs.ssim.ci}{[\ensuremath{-}0.007, +0.008]}
\rfDef{abl.C5.rs.ssim.lo}{\ensuremath{-}0.007}
\rfDef{abl.C5.rs.ssim.hi}{+0.008}
\rfDef{abl.C5.rs.ssim.neglo}{0.007}
\rfDef{abl.C5.rs.ssim.verdict}{inconclusive}
\rfDef{abl.C5.rs.ssim.n}{64}
\rfDef{abl.C5.rs.ssim.m}{1}
\rfDef{abl.C5.rs.ssim.abs}{0.893}
\rfDef{abl.C5.rs.lpips}{+0.001}
\rfDef{abl.C5.rs.lpips.r1abs}{0.0}
\rfDef{abl.C5.rs.lpips.hw}{0.004}
\rfDef{abl.C5.rs.lpips.ci}{[\ensuremath{-}0.004, +0.005]}
\rfDef{abl.C5.rs.lpips.lo}{\ensuremath{-}0.004}
\rfDef{abl.C5.rs.lpips.hi}{+0.005}
\rfDef{abl.C5.rs.lpips.neglo}{0.004}
\rfDef{abl.C5.rs.lpips.verdict}{inconclusive}
\rfDef{abl.C5.rs.lpips.n}{64}
\rfDef{abl.C5.rs.lpips.m}{1}
\rfDef{abl.C5.rs.lpips.abs}{0.101}
\rfDef{abl.C5.yo.psnr}{\ensuremath{-}0.38}
\rfDef{abl.C5.yo.psnr.r1abs}{0.4}
\rfDef{abl.C5.yo.psnr.hw}{0.27}
\rfDef{abl.C5.yo.psnr.ci}{[\ensuremath{-}0.65, \ensuremath{-}0.11]}
\rfDef{abl.C5.yo.psnr.lo}{\ensuremath{-}0.65}
\rfDef{abl.C5.yo.psnr.hi}{\ensuremath{-}0.11}
\rfDef{abl.C5.yo.psnr.neglo}{0.65}
\rfDef{abl.C5.yo.psnr.verdict}{worse}
\rfDef{abl.C5.yo.psnr.n}{64}
\rfDef{abl.C5.yo.psnr.m}{1}
\rfDef{abl.C5.yo.psnr.abs}{26.63}
\rfDef{abl.C5.yo.ssim}{\ensuremath{-}0.007}
\rfDef{abl.C5.yo.ssim.r1abs}{0.0}
\rfDef{abl.C5.yo.ssim.hw}{0.006}
\rfDef{abl.C5.yo.ssim.ci}{[\ensuremath{-}0.013, \ensuremath{-}0.001]}
\rfDef{abl.C5.yo.ssim.lo}{\ensuremath{-}0.013}
\rfDef{abl.C5.yo.ssim.hi}{\ensuremath{-}0.001}
\rfDef{abl.C5.yo.ssim.neglo}{0.013}
\rfDef{abl.C5.yo.ssim.verdict}{worse}
\rfDef{abl.C5.yo.ssim.n}{64}
\rfDef{abl.C5.yo.ssim.m}{1}
\rfDef{abl.C5.yo.ssim.abs}{0.857}
\rfDef{abl.C5.yo.lpips}{+0.003}
\rfDef{abl.C5.yo.lpips.r1abs}{0.0}
\rfDef{abl.C5.yo.lpips.hw}{0.004}
\rfDef{abl.C5.yo.lpips.ci}{[\ensuremath{-}0.001, +0.008]}
\rfDef{abl.C5.yo.lpips.lo}{\ensuremath{-}0.001}
\rfDef{abl.C5.yo.lpips.hi}{+0.008}
\rfDef{abl.C5.yo.lpips.neglo}{0.001}
\rfDef{abl.C5.yo.lpips.verdict}{inconclusive}
\rfDef{abl.C5.yo.lpips.n}{64}
\rfDef{abl.C5.yo.lpips.m}{1}
\rfDef{abl.C5.yo.lpips.abs}{0.119}
\rfDef{abl.C6.b16.psnr}{\ensuremath{-}0.12}
\rfDef{abl.C6.b16.ssim}{\ensuremath{-}0.009}
\rfDef{abl.C6.b16.lpips}{+0.011}
\rfDef{abl.C6.b16ref.psnr}{\ensuremath{-}0.21}
\rfDef{abl.C6.b16ref.psnr.r1abs}{0.2}
\rfDef{abl.C6.b16ref.psnr.hw}{0.10}
\rfDef{abl.C6.b16ref.psnr.ci}{[\ensuremath{-}0.31, \ensuremath{-}0.12]}
\rfDef{abl.C6.b16ref.psnr.lo}{\ensuremath{-}0.31}
\rfDef{abl.C6.b16ref.psnr.hi}{\ensuremath{-}0.12}
\rfDef{abl.C6.b16ref.psnr.neglo}{0.31}
\rfDef{abl.C6.b16ref.psnr.verdict}{worse}
\rfDef{abl.C6.b16ref.psnr.n}{127}
\rfDef{abl.C6.b16ref.psnr.m}{1}
\rfDef{abl.C6.b16ref.psnr.abs}{22.38}
\rfDef{abl.C6.b16ref.ssim}{\ensuremath{-}0.013}
\rfDef{abl.C6.b16ref.ssim.r1abs}{0.0}
\rfDef{abl.C6.b16ref.ssim.hw}{0.006}
\rfDef{abl.C6.b16ref.ssim.ci}{[\ensuremath{-}0.019, \ensuremath{-}0.008]}
\rfDef{abl.C6.b16ref.ssim.lo}{\ensuremath{-}0.019}
\rfDef{abl.C6.b16ref.ssim.hi}{\ensuremath{-}0.008}
\rfDef{abl.C6.b16ref.ssim.neglo}{0.019}
\rfDef{abl.C6.b16ref.ssim.verdict}{worse}
\rfDef{abl.C6.b16ref.ssim.n}{127}
\rfDef{abl.C6.b16ref.ssim.m}{1}
\rfDef{abl.C6.b16ref.ssim.abs}{0.710}
\rfDef{abl.C6.b16ref.lpips}{+0.013}
\rfDef{abl.C6.b16ref.lpips.r1abs}{0.0}
\rfDef{abl.C6.b16ref.lpips.hw}{0.004}
\rfDef{abl.C6.b16ref.lpips.ci}{[+0.010, +0.017]}
\rfDef{abl.C6.b16ref.lpips.lo}{+0.010}
\rfDef{abl.C6.b16ref.lpips.hi}{+0.017}
\rfDef{abl.C6.b16ref.lpips.neglo}{\ensuremath{-}0.010}
\rfDef{abl.C6.b16ref.lpips.verdict}{worse}
\rfDef{abl.C6.b16ref.lpips.n}{127}
\rfDef{abl.C6.b16ref.lpips.m}{1}
\rfDef{abl.C6.b16ref.lpips.abs}{0.244}
\rfDef{abl.C6.b64.psnr}{\ensuremath{-}0.21}
\rfDef{abl.C6.b64.psnr.r1abs}{0.2}
\rfDef{abl.C6.b64.psnr.hw}{0.14}
\rfDef{abl.C6.b64.psnr.ci}{[\ensuremath{-}0.35, \ensuremath{-}0.07]}
\rfDef{abl.C6.b64.psnr.lo}{\ensuremath{-}0.35}
\rfDef{abl.C6.b64.psnr.hi}{\ensuremath{-}0.07}
\rfDef{abl.C6.b64.psnr.neglo}{0.35}
\rfDef{abl.C6.b64.psnr.verdict}{worse}
\rfDef{abl.C6.b64.psnr.n}{127}
\rfDef{abl.C6.b64.psnr.m}{1}
\rfDef{abl.C6.b64.psnr.abs}{24.01}
\rfDef{abl.C6.b64.ssim}{\ensuremath{-}0.011}
\rfDef{abl.C6.b64.ssim.r1abs}{0.0}
\rfDef{abl.C6.b64.ssim.hw}{0.007}
\rfDef{abl.C6.b64.ssim.ci}{[\ensuremath{-}0.018, \ensuremath{-}0.004]}
\rfDef{abl.C6.b64.ssim.lo}{\ensuremath{-}0.018}
\rfDef{abl.C6.b64.ssim.hi}{\ensuremath{-}0.004}
\rfDef{abl.C6.b64.ssim.neglo}{0.018}
\rfDef{abl.C6.b64.ssim.verdict}{worse}
\rfDef{abl.C6.b64.ssim.n}{127}
\rfDef{abl.C6.b64.ssim.m}{1}
\rfDef{abl.C6.b64.ssim.abs}{0.756}
\rfDef{abl.C6.b64.lpips}{+0.011}
\rfDef{abl.C6.b64.lpips.r1abs}{0.0}
\rfDef{abl.C6.b64.lpips.hw}{0.005}
\rfDef{abl.C6.b64.lpips.ci}{[+0.006, +0.015]}
\rfDef{abl.C6.b64.lpips.lo}{+0.006}
\rfDef{abl.C6.b64.lpips.hi}{+0.015}
\rfDef{abl.C6.b64.lpips.neglo}{\ensuremath{-}0.006}
\rfDef{abl.C6.b64.lpips.verdict}{worse}
\rfDef{abl.C6.b64.lpips.n}{127}
\rfDef{abl.C6.b64.lpips.m}{1}
\rfDef{abl.C6.b64.lpips.abs}{0.195}
\rfDef{abl.C6.rs.psnr}{+0.14}
\rfDef{abl.C6.rs.psnr.r1abs}{0.1}
\rfDef{abl.C6.rs.psnr.hw}{0.35}
\rfDef{abl.C6.rs.psnr.ci}{[\ensuremath{-}0.21, +0.49]}
\rfDef{abl.C6.rs.psnr.lo}{\ensuremath{-}0.21}
\rfDef{abl.C6.rs.psnr.hi}{+0.49}
\rfDef{abl.C6.rs.psnr.neglo}{0.21}
\rfDef{abl.C6.rs.psnr.verdict}{inconclusive}
\rfDef{abl.C6.rs.psnr.n}{64}
\rfDef{abl.C6.rs.psnr.m}{1}
\rfDef{abl.C6.rs.psnr.abs}{28.78}
\rfDef{abl.C6.rs.ssim}{+0.004}
\rfDef{abl.C6.rs.ssim.r1abs}{0.0}
\rfDef{abl.C6.rs.ssim.hw}{0.008}
\rfDef{abl.C6.rs.ssim.ci}{[\ensuremath{-}0.004, +0.011]}
\rfDef{abl.C6.rs.ssim.lo}{\ensuremath{-}0.004}
\rfDef{abl.C6.rs.ssim.hi}{+0.011}
\rfDef{abl.C6.rs.ssim.neglo}{0.004}
\rfDef{abl.C6.rs.ssim.verdict}{inconclusive}
\rfDef{abl.C6.rs.ssim.n}{64}
\rfDef{abl.C6.rs.ssim.m}{1}
\rfDef{abl.C6.rs.ssim.abs}{0.896}
\rfDef{abl.C6.rs.lpips}{\ensuremath{-}0.003}
\rfDef{abl.C6.rs.lpips.r1abs}{0.0}
\rfDef{abl.C6.rs.lpips.hw}{0.004}
\rfDef{abl.C6.rs.lpips.ci}{[\ensuremath{-}0.008, +0.001]}
\rfDef{abl.C6.rs.lpips.lo}{\ensuremath{-}0.008}
\rfDef{abl.C6.rs.lpips.hi}{+0.001}
\rfDef{abl.C6.rs.lpips.neglo}{0.008}
\rfDef{abl.C6.rs.lpips.verdict}{inconclusive}
\rfDef{abl.C6.rs.lpips.n}{64}
\rfDef{abl.C6.rs.lpips.m}{1}
\rfDef{abl.C6.rs.lpips.abs}{0.097}
\rfDef{abl.C6.yo.psnr}{+0.03}
\rfDef{abl.C6.yo.psnr.r1abs}{0.0}
\rfDef{abl.C6.yo.psnr.hw}{0.26}
\rfDef{abl.C6.yo.psnr.ci}{[\ensuremath{-}0.23, +0.30]}
\rfDef{abl.C6.yo.psnr.lo}{\ensuremath{-}0.23}
\rfDef{abl.C6.yo.psnr.hi}{+0.30}
\rfDef{abl.C6.yo.psnr.neglo}{0.23}
\rfDef{abl.C6.yo.psnr.verdict}{inconclusive}
\rfDef{abl.C6.yo.psnr.n}{64}
\rfDef{abl.C6.yo.psnr.m}{1}
\rfDef{abl.C6.yo.psnr.abs}{27.04}
\rfDef{abl.C6.yo.ssim}{+0.003}
\rfDef{abl.C6.yo.ssim.r1abs}{0.0}
\rfDef{abl.C6.yo.ssim.hw}{0.006}
\rfDef{abl.C6.yo.ssim.ci}{[\ensuremath{-}0.004, +0.009]}
\rfDef{abl.C6.yo.ssim.lo}{\ensuremath{-}0.004}
\rfDef{abl.C6.yo.ssim.hi}{+0.009}
\rfDef{abl.C6.yo.ssim.neglo}{0.004}
\rfDef{abl.C6.yo.ssim.verdict}{inconclusive}
\rfDef{abl.C6.yo.ssim.n}{64}
\rfDef{abl.C6.yo.ssim.m}{1}
\rfDef{abl.C6.yo.ssim.abs}{0.867}
\rfDef{abl.C6.yo.lpips}{\ensuremath{-}0.005}
\rfDef{abl.C6.yo.lpips.r1abs}{0.0}
\rfDef{abl.C6.yo.lpips.hw}{0.005}
\rfDef{abl.C6.yo.lpips.ci}{[\ensuremath{-}0.009, +0.000]}
\rfDef{abl.C6.yo.lpips.lo}{\ensuremath{-}0.009}
\rfDef{abl.C6.yo.lpips.hi}{+0.000}
\rfDef{abl.C6.yo.lpips.neglo}{0.009}
\rfDef{abl.C6.yo.lpips.verdict}{inconclusive}
\rfDef{abl.C6.yo.lpips.n}{64}
\rfDef{abl.C6.yo.lpips.m}{1}
\rfDef{abl.C6.yo.lpips.abs}{0.111}
\rfDef{abl.A1.b16.vsinput}{+0.32}
\rfDef{abl.A1.b16.vsinput.hw}{0.03}
\rfDef{abl.A1.b16.allworse}{yes}
\rfDef{abl.A1.b16.nworse}{127/127}
\rfDef{abl.A1.b16ref.vsinput}{+0.34}
\rfDef{abl.A1.b16ref.vsinput.hw}{0.03}
\rfDef{abl.A1.b16ref.allworse}{yes}
\rfDef{abl.A1.b16ref.nworse}{127/127}
\rfDef{abl.A1.b64.vsinput}{+0.44}
\rfDef{abl.A1.b64.vsinput.hw}{0.03}
\rfDef{abl.A1.b64.allworse}{yes}
\rfDef{abl.A1.b64.nworse}{127/127}
\rfDef{abl.A1.rs.vsinput}{\ensuremath{-}0.78}
\rfDef{abl.A1.rs.vsinput.hw}{0.12}
\rfDef{abl.A1.rs.allworse}{yes}
\rfDef{abl.A1.rs.nworse}{64/64}
\rfDef{abl.A1.yo.vsinput}{\ensuremath{-}0.33}
\rfDef{abl.A1.yo.vsinput.hw}{0.07}
\rfDef{abl.A1.yo.allworse}{yes}
\rfDef{abl.A1.yo.nworse}{64/64}
\rfDef{abl.F6.b16.vsinput}{+0.81}
\rfDef{abl.F6.b16.vsinput.hw}{0.04}
\rfDef{abl.F6.b16.allworse}{yes}
\rfDef{abl.F6.b16.nworse}{127/127}
\rfDef{abl.F6.b16ref.vsinput}{+0.87}
\rfDef{abl.F6.b16ref.vsinput.hw}{0.04}
\rfDef{abl.F6.b16ref.allworse}{yes}
\rfDef{abl.F6.b16ref.nworse}{127/127}
\rfDef{abl.F6.b64.vsinput}{+1.22}
\rfDef{abl.F6.b64.vsinput.hw}{0.04}
\rfDef{abl.F6.b64.allworse}{yes}
\rfDef{abl.F6.b64.nworse}{127/127}
\rfDef{abl.F6.rs.vsinput}{\ensuremath{-}0.24}
\rfDef{abl.F6.rs.vsinput.hw}{0.13}
\rfDef{abl.F6.rs.allworse}{yes}
\rfDef{abl.F6.rs.nworse}{64/64}
\rfDef{abl.F6.yo.vsinput}{+0.00}
\rfDef{abl.F6.yo.vsinput.hw}{0.17}
\rfDef{abl.F6.yo.allworse}{yes}
\rfDef{abl.F6.yo.nworse}{64/64}
\rfDef{abl.A3.b16.vsinput}{+0.23}
\rfDef{abl.A3.b16.vsinput.hw}{0.02}
\rfDef{abl.A3.b16.allworse}{yes}
\rfDef{abl.A3.b16.nworse}{127/127}
\rfDef{abl.A3.b16ref.vsinput}{+0.25}
\rfDef{abl.A3.b16ref.vsinput.hw}{0.02}
\rfDef{abl.A3.b16ref.allworse}{yes}
\rfDef{abl.A3.b16ref.nworse}{127/127}
\rfDef{abl.A3.b64.vsinput}{+0.31}
\rfDef{abl.A3.b64.vsinput.hw}{0.02}
\rfDef{abl.A3.b64.allworse}{yes}
\rfDef{abl.A3.b64.nworse}{127/127}
\rfDef{abl.A3.rs.vsinput}{\ensuremath{-}0.65}
\rfDef{abl.A3.rs.vsinput.hw}{0.12}
\rfDef{abl.A3.rs.allworse}{yes}
\rfDef{abl.A3.rs.nworse}{64/64}
\rfDef{abl.A3.yo.vsinput}{\ensuremath{-}0.25}
\rfDef{abl.A3.yo.vsinput.hw}{0.06}
\rfDef{abl.A3.yo.allworse}{yes}
\rfDef{abl.A3.yo.nworse}{64/64}
\rfDef{abl.A2.b16.vsinput}{+2.29}
\rfDef{abl.A2.b16.vsinput.hw}{0.15}
\rfDef{abl.A2.b16.allworse}{no}
\rfDef{abl.A2.b16.nworse}{69/127}
\rfDef{abl.A2.b16ref.vsinput}{+2.46}
\rfDef{abl.A2.b16ref.vsinput.hw}{0.15}
\rfDef{abl.A2.b16ref.allworse}{no}
\rfDef{abl.A2.b16ref.nworse}{72/127}
\rfDef{abl.A2.b64.vsinput}{+3.76}
\rfDef{abl.A2.b64.vsinput.hw}{0.16}
\rfDef{abl.A2.b64.allworse}{no}
\rfDef{abl.A2.b64.nworse}{47/127}
\rfDef{abl.A2.rs.vsinput}{+1.95}
\rfDef{abl.A2.rs.vsinput.hw}{0.14}
\rfDef{abl.A2.rs.allworse}{no}
\rfDef{abl.A2.rs.nworse}{0/64}
\rfDef{abl.A2.yo.vsinput}{+2.56}
\rfDef{abl.A2.yo.vsinput.hw}{0.26}
\rfDef{abl.A2.yo.allworse}{no}
\rfDef{abl.A2.yo.nworse}{5/64}
\rfDef{abl.A2b.b16.vsinput}{+2.25}
\rfDef{abl.A2b.b16.vsinput.hw}{0.15}
\rfDef{abl.A2b.b16.allworse}{no}
\rfDef{abl.A2b.b16.nworse}{94/127}
\rfDef{abl.A2b.b16ref.vsinput}{+2.40}
\rfDef{abl.A2b.b16ref.vsinput.hw}{0.15}
\rfDef{abl.A2b.b16ref.allworse}{no}
\rfDef{abl.A2b.b16ref.nworse}{89/127}
\rfDef{abl.A2b.b64.vsinput}{+3.69}
\rfDef{abl.A2b.b64.vsinput.hw}{0.15}
\rfDef{abl.A2b.b64.allworse}{no}
\rfDef{abl.A2b.b64.nworse}{78/127}
\rfDef{abl.A2b.rs.vsinput}{+1.95}
\rfDef{abl.A2b.rs.vsinput.hw}{0.14}
\rfDef{abl.A2b.rs.allworse}{no}
\rfDef{abl.A2b.rs.nworse}{0/64}
\rfDef{abl.A2b.yo.vsinput}{+2.55}
\rfDef{abl.A2b.yo.vsinput.hw}{0.26}
\rfDef{abl.A2b.yo.allworse}{no}
\rfDef{abl.A2b.yo.nworse}{13/64}
\rfDef{abl.A9.b16ref.vsinput}{+2.41}
\rfDef{abl.A9.b16ref.vsinput.hw}{0.14}
\rfDef{abl.A9.b16ref.allworse}{no}
\rfDef{abl.A9.b16ref.nworse}{95/127}
\rfDef{abl.A9.rs.vsinput}{+1.79}
\rfDef{abl.A9.rs.vsinput.hw}{0.14}
\rfDef{abl.A9.rs.allworse}{no}
\rfDef{abl.A9.rs.nworse}{2/64}
\rfDef{abl.A9.yo.vsinput}{+2.35}
\rfDef{abl.A9.yo.vsinput.hw}{0.23}
\rfDef{abl.A9.yo.allworse}{no}
\rfDef{abl.A9.yo.nworse}{39/64}
\rfDef{abl.F5.b16.vsinput}{+1.94}
\rfDef{abl.F5.b16.vsinput.hw}{0.12}
\rfDef{abl.F5.b16.allworse}{no}
\rfDef{abl.F5.b16.nworse}{123/127}
\rfDef{abl.F5.b16ref.vsinput}{+2.08}
\rfDef{abl.F5.b16ref.vsinput.hw}{0.12}
\rfDef{abl.F5.b16ref.allworse}{yes}
\rfDef{abl.F5.b16ref.nworse}{127/127}
\rfDef{abl.F5.b64.vsinput}{+3.10}
\rfDef{abl.F5.b64.vsinput.hw}{0.12}
\rfDef{abl.F5.b64.allworse}{yes}
\rfDef{abl.F5.b64.nworse}{127/127}
\rfDef{abl.F5.rs.vsinput}{+1.40}
\rfDef{abl.F5.rs.vsinput.hw}{0.11}
\rfDef{abl.F5.rs.allworse}{no}
\rfDef{abl.F5.rs.nworse}{61/64}
\rfDef{abl.F5.yo.vsinput}{+2.15}
\rfDef{abl.F5.yo.vsinput.hw}{0.20}
\rfDef{abl.F5.yo.allworse}{no}
\rfDef{abl.F5.yo.nworse}{53/64}
\rfDef{abl.F3.b16.vsinput}{+2.23}
\rfDef{abl.F3.b16.vsinput.hw}{0.14}
\rfDef{abl.F3.b16.allworse}{no}
\rfDef{abl.F3.b16.nworse}{104/127}
\rfDef{abl.F3.b16ref.vsinput}{+2.39}
\rfDef{abl.F3.b16ref.vsinput.hw}{0.14}
\rfDef{abl.F3.b16ref.allworse}{no}
\rfDef{abl.F3.b16ref.nworse}{106/127}
\rfDef{abl.F3.b64.vsinput}{+3.56}
\rfDef{abl.F3.b64.vsinput.hw}{0.14}
\rfDef{abl.F3.b64.allworse}{no}
\rfDef{abl.F3.b64.nworse}{122/127}
\rfDef{abl.F3.rs.vsinput}{+1.55}
\rfDef{abl.F3.rs.vsinput.hw}{0.12}
\rfDef{abl.F3.rs.allworse}{no}
\rfDef{abl.F3.rs.nworse}{52/64}
\rfDef{abl.F3.yo.vsinput}{+2.32}
\rfDef{abl.F3.yo.vsinput.hw}{0.23}
\rfDef{abl.F3.yo.allworse}{no}
\rfDef{abl.F3.yo.nworse}{42/64}
\rfDef{abl.F2.b16.vsinput}{+2.29}
\rfDef{abl.F2.b16.vsinput.hw}{0.15}
\rfDef{abl.F2.b16.allworse}{no}
\rfDef{abl.F2.b16.nworse}{37/127}
\rfDef{abl.F2.b16ref.vsinput}{+2.45}
\rfDef{abl.F2.b16ref.vsinput.hw}{0.15}
\rfDef{abl.F2.b16ref.allworse}{no}
\rfDef{abl.F2.b16ref.nworse}{33/127}
\rfDef{abl.F2.b64.vsinput}{+3.74}
\rfDef{abl.F2.b64.vsinput.hw}{0.15}
\rfDef{abl.F2.b64.allworse}{no}
\rfDef{abl.F2.b64.nworse}{14/127}
\rfDef{abl.F2.rs.vsinput}{+1.78}
\rfDef{abl.F2.rs.vsinput.hw}{0.13}
\rfDef{abl.F2.rs.allworse}{no}
\rfDef{abl.F2.rs.nworse}{8/64}
\rfDef{abl.F2.yo.vsinput}{+2.38}
\rfDef{abl.F2.yo.vsinput.hw}{0.23}
\rfDef{abl.F2.yo.allworse}{no}
\rfDef{abl.F2.yo.nworse}{36/64}
\rfDef{abl.F4.b16ref.vsinput}{+2.45}
\rfDef{abl.F4.b16ref.vsinput.hw}{0.15}
\rfDef{abl.F4.b16ref.allworse}{no}
\rfDef{abl.F4.b16ref.nworse}{41/127}
\rfDef{abl.F4.b64.vsinput}{+3.72}
\rfDef{abl.F4.b64.vsinput.hw}{0.15}
\rfDef{abl.F4.b64.allworse}{no}
\rfDef{abl.F4.b64.nworse}{41/127}
\rfDef{abl.F4.rs.vsinput}{+1.72}
\rfDef{abl.F4.rs.vsinput.hw}{0.13}
\rfDef{abl.F4.rs.allworse}{no}
\rfDef{abl.F4.rs.nworse}{11/64}
\rfDef{abl.F4.yo.vsinput}{+2.33}
\rfDef{abl.F4.yo.vsinput.hw}{0.25}
\rfDef{abl.F4.yo.allworse}{no}
\rfDef{abl.F4.yo.nworse}{42/64}
\rfDef{abl.F1.b16.vsinput}{+2.29}
\rfDef{abl.F1.b16.vsinput.hw}{0.15}
\rfDef{abl.F1.b16.allworse}{no}
\rfDef{abl.F1.b16.nworse}{51/127}
\rfDef{abl.F1.b16ref.vsinput}{+2.50}
\rfDef{abl.F1.b16ref.vsinput.hw}{0.15}
\rfDef{abl.F1.b16ref.allworse}{no}
\rfDef{abl.F1.b16ref.nworse}{17/127}
\rfDef{abl.F1.b64.vsinput}{+3.83}
\rfDef{abl.F1.b64.vsinput.hw}{0.15}
\rfDef{abl.F1.b64.allworse}{no}
\rfDef{abl.F1.b64.nworse}{10/127}
\rfDef{abl.F1.rs.vsinput}{+1.71}
\rfDef{abl.F1.rs.vsinput.hw}{0.13}
\rfDef{abl.F1.rs.allworse}{no}
\rfDef{abl.F1.rs.nworse}{16/64}
\rfDef{abl.F1.yo.vsinput}{+2.31}
\rfDef{abl.F1.yo.vsinput.hw}{0.25}
\rfDef{abl.F1.yo.allworse}{no}
\rfDef{abl.F1.yo.nworse}{45/64}
\rfDef{abl.U1.b16.vsinput}{+2.27}
\rfDef{abl.U1.b16.vsinput.hw}{0.15}
\rfDef{abl.U1.b16.allworse}{no}
\rfDef{abl.U1.b16.nworse}{54/127}
\rfDef{abl.U1.b16ref.vsinput}{+2.44}
\rfDef{abl.U1.b16ref.vsinput.hw}{0.15}
\rfDef{abl.U1.b16ref.allworse}{no}
\rfDef{abl.U1.b16ref.nworse}{46/127}
\rfDef{abl.U1.b64.vsinput}{+3.72}
\rfDef{abl.U1.b64.vsinput.hw}{0.15}
\rfDef{abl.U1.b64.allworse}{no}
\rfDef{abl.U1.b64.nworse}{52/127}
\rfDef{abl.U1.rs.vsinput}{+1.69}
\rfDef{abl.U1.rs.vsinput.hw}{0.13}
\rfDef{abl.U1.rs.allworse}{no}
\rfDef{abl.U1.rs.nworse}{12/64}
\rfDef{abl.U1.yo.vsinput}{+2.40}
\rfDef{abl.U1.yo.vsinput.hw}{0.23}
\rfDef{abl.U1.yo.allworse}{no}
\rfDef{abl.U1.yo.nworse}{33/64}
\rfDef{abl.U4.b16ref.vsinput}{+2.39}
\rfDef{abl.U4.b16ref.vsinput.hw}{0.14}
\rfDef{abl.U4.b16ref.allworse}{no}
\rfDef{abl.U4.b16ref.nworse}{107/127}
\rfDef{abl.U4.rs.vsinput}{+1.76}
\rfDef{abl.U4.rs.vsinput.hw}{0.13}
\rfDef{abl.U4.rs.allworse}{no}
\rfDef{abl.U4.rs.nworse}{6/64}
\rfDef{abl.U4.yo.vsinput}{+2.32}
\rfDef{abl.U4.yo.vsinput.hw}{0.23}
\rfDef{abl.U4.yo.allworse}{no}
\rfDef{abl.U4.yo.nworse}{52/64}
\rfDef{abl.U5.b16ref.vsinput}{+2.44}
\rfDef{abl.U5.b16ref.vsinput.hw}{0.15}
\rfDef{abl.U5.b16ref.allworse}{no}
\rfDef{abl.U5.b16ref.nworse}{51/127}
\rfDef{abl.U5.rs.vsinput}{+1.72}
\rfDef{abl.U5.rs.vsinput.hw}{0.13}
\rfDef{abl.U5.rs.allworse}{no}
\rfDef{abl.U5.rs.nworse}{14/64}
\rfDef{abl.U5.yo.vsinput}{+2.39}
\rfDef{abl.U5.yo.vsinput.hw}{0.23}
\rfDef{abl.U5.yo.allworse}{no}
\rfDef{abl.U5.yo.nworse}{43/64}
\rfDef{abl.L1.b16ref.vsinput}{+1.76}
\rfDef{abl.L1.b16ref.vsinput.hw}{0.10}
\rfDef{abl.L1.b16ref.allworse}{yes}
\rfDef{abl.L1.b16ref.nworse}{127/127}
\rfDef{abl.L1.rs.vsinput}{+1.17}
\rfDef{abl.L1.rs.vsinput.hw}{0.09}
\rfDef{abl.L1.rs.allworse}{no}
\rfDef{abl.L1.rs.nworse}{57/64}
\rfDef{abl.L1.yo.vsinput}{+1.68}
\rfDef{abl.L1.yo.vsinput.hw}{0.18}
\rfDef{abl.L1.yo.allworse}{no}
\rfDef{abl.L1.yo.nworse}{61/64}
\rfDef{abl.L23.b16ref.vsinput}{+2.19}
\rfDef{abl.L23.b16ref.vsinput.hw}{0.13}
\rfDef{abl.L23.b16ref.allworse}{no}
\rfDef{abl.L23.b16ref.nworse}{124/127}
\rfDef{abl.L23.rs.vsinput}{+1.77}
\rfDef{abl.L23.rs.vsinput.hw}{0.13}
\rfDef{abl.L23.rs.allworse}{no}
\rfDef{abl.L23.rs.nworse}{8/64}
\rfDef{abl.L23.yo.vsinput}{+2.37}
\rfDef{abl.L23.yo.vsinput.hw}{0.22}
\rfDef{abl.L23.yo.allworse}{no}
\rfDef{abl.L23.yo.nworse}{43/64}
\rfDef{abl.A4.b16.vsinput}{+2.34}
\rfDef{abl.A4.b16.vsinput.hw}{0.15}
\rfDef{abl.A4.b16.allworse}{no}
\rfDef{abl.A4.b16.nworse}{14/127}
\rfDef{abl.A4.b16ref.vsinput}{+2.50}
\rfDef{abl.A4.b16ref.vsinput.hw}{0.15}
\rfDef{abl.A4.b16ref.allworse}{no}
\rfDef{abl.A4.b16ref.nworse}{10/127}
\rfDef{abl.A4.b64.vsinput}{+3.86}
\rfDef{abl.A4.b64.vsinput.hw}{0.16}
\rfDef{abl.A4.b64.allworse}{no}
\rfDef{abl.A4.b64.nworse}{3/127}
\rfDef{abl.A4.rs.vsinput}{+1.83}
\rfDef{abl.A4.rs.vsinput.hw}{0.14}
\rfDef{abl.A4.rs.allworse}{no}
\rfDef{abl.A4.rs.nworse}{3/64}
\rfDef{abl.A4.yo.vsinput}{+2.34}
\rfDef{abl.A4.yo.vsinput.hw}{0.25}
\rfDef{abl.A4.yo.allworse}{no}
\rfDef{abl.A4.yo.nworse}{39/64}
\rfDef{abl.A6.b16ref.vsinput}{+2.48}
\rfDef{abl.A6.b16ref.vsinput.hw}{0.15}
\rfDef{abl.A6.b16ref.allworse}{no}
\rfDef{abl.A6.b16ref.nworse}{12/127}
\rfDef{abl.A6.rs.vsinput}{+1.81}
\rfDef{abl.A6.rs.vsinput.hw}{0.14}
\rfDef{abl.A6.rs.allworse}{no}
\rfDef{abl.A6.rs.nworse}{1/64}
\rfDef{abl.A6.yo.vsinput}{+2.52}
\rfDef{abl.A6.yo.vsinput.hw}{0.24}
\rfDef{abl.A6.yo.allworse}{no}
\rfDef{abl.A6.yo.nworse}{8/64}
\rfDef{abl.A10.b16.vsinput}{+2.26}
\rfDef{abl.A10.b16.vsinput.hw}{0.15}
\rfDef{abl.A10.b16.allworse}{no}
\rfDef{abl.A10.b16.nworse}{87/127}
\rfDef{abl.A10.b16ref.vsinput}{+2.42}
\rfDef{abl.A10.b16ref.vsinput.hw}{0.15}
\rfDef{abl.A10.b16ref.allworse}{no}
\rfDef{abl.A10.b16ref.nworse}{84/127}
\rfDef{abl.A10.b64.vsinput}{+3.73}
\rfDef{abl.A10.b64.vsinput.hw}{0.15}
\rfDef{abl.A10.b64.allworse}{no}
\rfDef{abl.A10.b64.nworse}{47/127}
\rfDef{abl.A10.rs.vsinput}{+1.88}
\rfDef{abl.A10.rs.vsinput.hw}{0.14}
\rfDef{abl.A10.rs.allworse}{no}
\rfDef{abl.A10.rs.nworse}{2/64}
\rfDef{abl.A10.yo.vsinput}{+2.28}
\rfDef{abl.A10.yo.vsinput.hw}{0.28}
\rfDef{abl.A10.yo.allworse}{no}
\rfDef{abl.A10.yo.nworse}{39/64}
\rfDef{abl.A11.b16.vsinput}{+2.23}
\rfDef{abl.A11.b16.vsinput.hw}{0.15}
\rfDef{abl.A11.b16.allworse}{no}
\rfDef{abl.A11.b16.nworse}{108/127}
\rfDef{abl.A11.b16ref.vsinput}{+2.39}
\rfDef{abl.A11.b16ref.vsinput.hw}{0.15}
\rfDef{abl.A11.b16ref.allworse}{no}
\rfDef{abl.A11.b16ref.nworse}{112/127}
\rfDef{abl.A11.b64.vsinput}{+3.69}
\rfDef{abl.A11.b64.vsinput.hw}{0.15}
\rfDef{abl.A11.b64.allworse}{no}
\rfDef{abl.A11.b64.nworse}{106/127}
\rfDef{abl.A11.rs.vsinput}{+1.94}
\rfDef{abl.A11.rs.vsinput.hw}{0.14}
\rfDef{abl.A11.rs.allworse}{no}
\rfDef{abl.A11.rs.nworse}{0/64}
\rfDef{abl.A11.yo.vsinput}{+2.55}
\rfDef{abl.A11.yo.vsinput.hw}{0.26}
\rfDef{abl.A11.yo.allworse}{no}
\rfDef{abl.A11.yo.nworse}{9/64}
\rfDef{abl.P1.b16.vsinput}{+0.91}
\rfDef{abl.P1.b16.vsinput.hw}{0.05}
\rfDef{abl.P1.b16.allworse}{yes}
\rfDef{abl.P1.b16.nworse}{127/127}
\rfDef{abl.P1.b16ref.vsinput}{+0.99}
\rfDef{abl.P1.b16ref.vsinput.hw}{0.05}
\rfDef{abl.P1.b16ref.allworse}{yes}
\rfDef{abl.P1.b16ref.nworse}{127/127}
\rfDef{abl.P1.rs.vsinput}{\ensuremath{-}0.03}
\rfDef{abl.P1.rs.vsinput.hw}{0.09}
\rfDef{abl.P1.rs.allworse}{yes}
\rfDef{abl.P1.rs.nworse}{64/64}
\rfDef{abl.P1.yo.vsinput}{+0.01}
\rfDef{abl.P1.yo.vsinput.hw}{0.21}
\rfDef{abl.P1.yo.allworse}{yes}
\rfDef{abl.P1.yo.nworse}{64/64}
\rfDef{abl.M1.b16ref.vsinput}{+2.33}
\rfDef{abl.M1.b16ref.vsinput.hw}{0.13}
\rfDef{abl.M1.b16ref.allworse}{no}
\rfDef{abl.M1.b16ref.nworse}{103/127}
\rfDef{abl.M1.rs.vsinput}{+1.11}
\rfDef{abl.M1.rs.vsinput.hw}{0.10}
\rfDef{abl.M1.rs.allworse}{yes}
\rfDef{abl.M1.rs.nworse}{64/64}
\rfDef{abl.M1.yo.vsinput}{+1.82}
\rfDef{abl.M1.yo.vsinput.hw}{0.18}
\rfDef{abl.M1.yo.allworse}{no}
\rfDef{abl.M1.yo.nworse}{61/64}
\rfDef{abl.M2.b16ref.vsinput}{+2.42}
\rfDef{abl.M2.b16ref.vsinput.hw}{0.15}
\rfDef{abl.M2.b16ref.allworse}{no}
\rfDef{abl.M2.b16ref.nworse}{87/127}
\rfDef{abl.M2.rs.vsinput}{+1.81}
\rfDef{abl.M2.rs.vsinput.hw}{0.14}
\rfDef{abl.M2.rs.allworse}{no}
\rfDef{abl.M2.rs.nworse}{1/64}
\rfDef{abl.M2.yo.vsinput}{+2.39}
\rfDef{abl.M2.yo.vsinput.hw}{0.24}
\rfDef{abl.M2.yo.allworse}{no}
\rfDef{abl.M2.yo.nworse}{32/64}
\rfDef{abl.A7.b16.vsinput}{+2.28}
\rfDef{abl.A7.b16.vsinput.hw}{0.15}
\rfDef{abl.A7.b16.allworse}{no}
\rfDef{abl.A7.b16.nworse}{61/127}
\rfDef{abl.A7.b16ref.vsinput}{+2.43}
\rfDef{abl.A7.b16ref.vsinput.hw}{0.15}
\rfDef{abl.A7.b16ref.allworse}{no}
\rfDef{abl.A7.b16ref.nworse}{73/127}
\rfDef{abl.A7.rs.vsinput}{+1.11}
\rfDef{abl.A7.rs.vsinput.hw}{0.11}
\rfDef{abl.A7.rs.allworse}{yes}
\rfDef{abl.A7.rs.nworse}{128/128}
\rfDef{abl.A7.yo.vsinput}{+2.04}
\rfDef{abl.A7.yo.vsinput.hw}{0.15}
\rfDef{abl.A7.yo.allworse}{no}
\rfDef{abl.A7.yo.nworse}{125/128}
\rfDef{abl.A8.b16ref.vsinput}{+2.46}
\rfDef{abl.A8.b16ref.vsinput.hw}{0.15}
\rfDef{abl.A8.b16ref.allworse}{no}
\rfDef{abl.A8.b16ref.nworse}{22/127}
\rfDef{abl.A8.rs.vsinput}{+1.69}
\rfDef{abl.A8.rs.vsinput.hw}{0.13}
\rfDef{abl.A8.rs.allworse}{no}
\rfDef{abl.A8.rs.nworse}{19/64}
\rfDef{abl.A8.yo.vsinput}{+2.48}
\rfDef{abl.A8.yo.vsinput.hw}{0.23}
\rfDef{abl.A8.yo.allworse}{no}
\rfDef{abl.A8.yo.nworse}{17/64}
\rfDef{abl.T0.b16.vsinput}{+1.98}
\rfDef{abl.T0.b16.vsinput.hw}{0.12}
\rfDef{abl.T0.b16.allworse}{no}
\rfDef{abl.T0.b16.nworse}{126/127}
\rfDef{abl.T0.b16ref.vsinput}{+2.16}
\rfDef{abl.T0.b16ref.vsinput.hw}{0.12}
\rfDef{abl.T0.b16ref.allworse}{no}
\rfDef{abl.T0.b16ref.nworse}{126/127}
\rfDef{abl.T0.b64.vsinput}{+3.34}
\rfDef{abl.T0.b64.vsinput.hw}{0.13}
\rfDef{abl.T0.b64.allworse}{no}
\rfDef{abl.T0.b64.nworse}{126/127}
\rfDef{abl.T0.rs.vsinput}{+0.43}
\rfDef{abl.T0.rs.vsinput.hw}{0.15}
\rfDef{abl.T0.rs.allworse}{yes}
\rfDef{abl.T0.rs.nworse}{64/64}
\rfDef{abl.T0.yo.vsinput}{+1.15}
\rfDef{abl.T0.yo.vsinput.hw}{0.19}
\rfDef{abl.T0.yo.allworse}{no}
\rfDef{abl.T0.yo.nworse}{63/64}
\rfDef{abl.T1.b16ref.vsinput}{+1.91}
\rfDef{abl.T1.b16ref.vsinput.hw}{0.10}
\rfDef{abl.T1.b16ref.allworse}{yes}
\rfDef{abl.T1.b16ref.nworse}{127/127}
\rfDef{abl.T1.rs.vsinput}{\ensuremath{-}0.49}
\rfDef{abl.T1.rs.vsinput.hw}{0.20}
\rfDef{abl.T1.rs.allworse}{yes}
\rfDef{abl.T1.rs.nworse}{64/64}
\rfDef{abl.T1.yo.vsinput}{+1.19}
\rfDef{abl.T1.yo.vsinput.hw}{0.18}
\rfDef{abl.T1.yo.allworse}{yes}
\rfDef{abl.T1.yo.nworse}{64/64}
\rfDef{abl.T2.b16.vsinput}{+2.29}
\rfDef{abl.T2.b16.vsinput.hw}{0.15}
\rfDef{abl.T2.b16.allworse}{no}
\rfDef{abl.T2.b16.nworse}{59/127}
\rfDef{abl.T2.b16ref.vsinput}{+2.44}
\rfDef{abl.T2.b16ref.vsinput.hw}{0.15}
\rfDef{abl.T2.b16ref.allworse}{no}
\rfDef{abl.T2.b16ref.nworse}{58/127}
\rfDef{abl.T2.b64.vsinput}{+3.73}
\rfDef{abl.T2.b64.vsinput.hw}{0.15}
\rfDef{abl.T2.b64.allworse}{no}
\rfDef{abl.T2.b64.nworse}{38/127}
\rfDef{abl.T2.rs.vsinput}{+1.72}
\rfDef{abl.T2.rs.vsinput.hw}{0.13}
\rfDef{abl.T2.rs.allworse}{no}
\rfDef{abl.T2.rs.nworse}{14/64}
\rfDef{abl.T2.yo.vsinput}{+2.36}
\rfDef{abl.T2.yo.vsinput.hw}{0.25}
\rfDef{abl.T2.yo.allworse}{no}
\rfDef{abl.T2.yo.nworse}{38/64}
\rfDef{abl.T4.b16ref.vsinput}{+2.44}
\rfDef{abl.T4.b16ref.vsinput.hw}{0.15}
\rfDef{abl.T4.b16ref.allworse}{no}
\rfDef{abl.T4.b16ref.nworse}{48/127}
\rfDef{abl.T4.rs.vsinput}{+1.74}
\rfDef{abl.T4.rs.vsinput.hw}{0.13}
\rfDef{abl.T4.rs.allworse}{no}
\rfDef{abl.T4.rs.nworse}{6/64}
\rfDef{abl.T4.yo.vsinput}{+2.39}
\rfDef{abl.T4.yo.vsinput.hw}{0.23}
\rfDef{abl.T4.yo.allworse}{no}
\rfDef{abl.T4.yo.nworse}{40/64}
\rfDef{abl.A0L.b16.vsinput}{+2.56}
\rfDef{abl.A0L.b16.vsinput.hw}{0.16}
\rfDef{abl.A0L.b16.allworse}{no}
\rfDef{abl.A0L.b16.nworse}{2/127}
\rfDef{abl.A0L.b16ref.vsinput}{+2.75}
\rfDef{abl.A0L.b16ref.vsinput.hw}{0.16}
\rfDef{abl.A0L.b16ref.allworse}{no}
\rfDef{abl.A0L.b16ref.nworse}{0/127}
\rfDef{abl.A0L.b64.vsinput}{+4.21}
\rfDef{abl.A0L.b64.vsinput.hw}{0.17}
\rfDef{abl.A0L.b64.allworse}{no}
\rfDef{abl.A0L.b64.nworse}{0/127}
\rfDef{abl.A0L.rs.vsinput}{+1.91}
\rfDef{abl.A0L.rs.vsinput.hw}{0.15}
\rfDef{abl.A0L.rs.allworse}{no}
\rfDef{abl.A0L.rs.nworse}{2/64}
\rfDef{abl.A0L.yo.vsinput}{+2.32}
\rfDef{abl.A0L.yo.vsinput.hw}{0.28}
\rfDef{abl.A0L.yo.allworse}{no}
\rfDef{abl.A0L.yo.nworse}{29/64}
\rfDef{abl.A2L.b16.vsinput}{+2.55}
\rfDef{abl.A2L.b16.vsinput.hw}{0.17}
\rfDef{abl.A2L.b16.allworse}{no}
\rfDef{abl.A2L.b16.nworse}{85/127}
\rfDef{abl.A2L.b16ref.vsinput}{+2.74}
\rfDef{abl.A2L.b16ref.vsinput.hw}{0.17}
\rfDef{abl.A2L.b16ref.allworse}{no}
\rfDef{abl.A2L.b16ref.nworse}{76/127}
\rfDef{abl.A2L.b64.vsinput}{+4.19}
\rfDef{abl.A2L.b64.vsinput.hw}{0.17}
\rfDef{abl.A2L.b64.allworse}{no}
\rfDef{abl.A2L.b64.nworse}{91/127}
\rfDef{abl.A2L.rs.vsinput}{+2.12}
\rfDef{abl.A2L.rs.vsinput.hw}{0.15}
\rfDef{abl.A2L.rs.allworse}{no}
\rfDef{abl.A2L.rs.nworse}{2/64}
\rfDef{abl.A2L.yo.vsinput}{+2.16}
\rfDef{abl.A2L.yo.vsinput.hw}{0.34}
\rfDef{abl.A2L.yo.allworse}{no}
\rfDef{abl.A2L.yo.nworse}{35/64}
\rfDef{abl.A2bL.b16.vsinput}{+2.42}
\rfDef{abl.A2bL.b16.vsinput.hw}{0.16}
\rfDef{abl.A2bL.b16.allworse}{no}
\rfDef{abl.A2bL.b16.nworse}{123/127}
\rfDef{abl.A2bL.b16ref.vsinput}{+2.61}
\rfDef{abl.A2bL.b16ref.vsinput.hw}{0.16}
\rfDef{abl.A2bL.b16ref.allworse}{no}
\rfDef{abl.A2bL.b16ref.nworse}{125/127}
\rfDef{abl.A2bL.b64.vsinput}{+4.03}
\rfDef{abl.A2bL.b64.vsinput.hw}{0.17}
\rfDef{abl.A2bL.b64.allworse}{no}
\rfDef{abl.A2bL.b64.nworse}{125/127}
\rfDef{abl.A2bL.rs.vsinput}{+2.08}
\rfDef{abl.A2bL.rs.vsinput.hw}{0.15}
\rfDef{abl.A2bL.rs.allworse}{no}
\rfDef{abl.A2bL.rs.nworse}{11/64}
\rfDef{abl.A2bL.yo.vsinput}{+1.80}
\rfDef{abl.A2bL.yo.vsinput.hw}{0.45}
\rfDef{abl.A2bL.yo.allworse}{no}
\rfDef{abl.A2bL.yo.nworse}{54/64}
\rfDef{abl.C1.b16.vsinput}{+2.89}
\rfDef{abl.C1.b16.vsinput.hw}{0.20}
\rfDef{abl.C1.b16.allworse}{no}
\rfDef{abl.C1.b16.nworse}{48/127}
\rfDef{abl.C1.b16ref.vsinput}{+3.16}
\rfDef{abl.C1.b16ref.vsinput.hw}{0.19}
\rfDef{abl.C1.b16ref.allworse}{no}
\rfDef{abl.C1.b16ref.nworse}{51/127}
\rfDef{abl.C1.b64.vsinput}{+4.82}
\rfDef{abl.C1.b64.vsinput.hw}{0.21}
\rfDef{abl.C1.b64.allworse}{no}
\rfDef{abl.C1.b64.nworse}{55/127}
\rfDef{abl.C1.rs.vsinput}{+2.24}
\rfDef{abl.C1.rs.vsinput.hw}{0.17}
\rfDef{abl.C1.rs.allworse}{no}
\rfDef{abl.C1.rs.nworse}{0/64}
\rfDef{abl.C1.yo.vsinput}{+2.39}
\rfDef{abl.C1.yo.vsinput.hw}{0.54}
\rfDef{abl.C1.yo.allworse}{no}
\rfDef{abl.C1.yo.nworse}{27/64}
\rfDef{abl.C2.b16.vsinput}{+2.12}
\rfDef{abl.C2.b16.vsinput.hw}{0.34}
\rfDef{abl.C2.b16.allworse}{no}
\rfDef{abl.C2.b16.nworse}{83/127}
\rfDef{abl.C2.b16ref.vsinput}{+3.14}
\rfDef{abl.C2.b16ref.vsinput.hw}{0.19}
\rfDef{abl.C2.b16ref.allworse}{no}
\rfDef{abl.C2.b16ref.nworse}{47/127}
\rfDef{abl.C2.b64.vsinput}{+4.76}
\rfDef{abl.C2.b64.vsinput.hw}{0.21}
\rfDef{abl.C2.b64.allworse}{no}
\rfDef{abl.C2.b64.nworse}{66/127}
\rfDef{abl.C2.rs.vsinput}{+1.92}
\rfDef{abl.C2.rs.vsinput.hw}{0.17}
\rfDef{abl.C2.rs.allworse}{no}
\rfDef{abl.C2.rs.nworse}{37/64}
\rfDef{abl.C2.yo.vsinput}{+1.80}
\rfDef{abl.C2.yo.vsinput.hw}{0.63}
\rfDef{abl.C2.yo.allworse}{no}
\rfDef{abl.C2.yo.nworse}{56/64}
\rfDef{abl.C3.b16ref.vsinput}{+3.25}
\rfDef{abl.C3.b16ref.vsinput.hw}{0.19}
\rfDef{abl.C3.b16ref.allworse}{no}
\rfDef{abl.C3.b16ref.nworse}{5/127}
\rfDef{abl.C3.b64.vsinput}{+4.97}
\rfDef{abl.C3.b64.vsinput.hw}{0.21}
\rfDef{abl.C3.b64.allworse}{no}
\rfDef{abl.C3.b64.nworse}{10/127}
\rfDef{abl.C3.rs.vsinput}{+2.00}
\rfDef{abl.C3.rs.vsinput.hw}{0.16}
\rfDef{abl.C3.rs.allworse}{no}
\rfDef{abl.C3.rs.nworse}{23/64}
\rfDef{abl.C3.yo.vsinput}{+1.88}
\rfDef{abl.C3.yo.vsinput.hw}{0.71}
\rfDef{abl.C3.yo.allworse}{no}
\rfDef{abl.C3.yo.nworse}{44/64}
\rfDef{abl.C4.b16ref.vsinput}{+3.16}
\rfDef{abl.C4.b16ref.vsinput.hw}{0.20}
\rfDef{abl.C4.b16ref.allworse}{no}
\rfDef{abl.C4.b16ref.nworse}{61/127}
\rfDef{abl.C4.b64.vsinput}{+4.82}
\rfDef{abl.C4.b64.vsinput.hw}{0.21}
\rfDef{abl.C4.b64.allworse}{no}
\rfDef{abl.C4.b64.nworse}{58/127}
\rfDef{abl.C4.rs.vsinput}{+2.07}
\rfDef{abl.C4.rs.vsinput.hw}{0.15}
\rfDef{abl.C4.rs.allworse}{no}
\rfDef{abl.C4.rs.nworse}{22/64}
\rfDef{abl.C4.yo.vsinput}{+2.17}
\rfDef{abl.C4.yo.vsinput.hw}{0.51}
\rfDef{abl.C4.yo.allworse}{no}
\rfDef{abl.C4.yo.nworse}{50/64}
\rfDef{abl.C5.b16ref.vsinput}{+3.05}
\rfDef{abl.C5.b16ref.vsinput.hw}{0.19}
\rfDef{abl.C5.b16ref.allworse}{no}
\rfDef{abl.C5.b16ref.nworse}{108/127}
\rfDef{abl.C5.b64.vsinput}{+4.67}
\rfDef{abl.C5.b64.vsinput.hw}{0.20}
\rfDef{abl.C5.b64.allworse}{no}
\rfDef{abl.C5.b64.nworse}{93/127}
\rfDef{abl.C5.rs.vsinput}{+2.03}
\rfDef{abl.C5.rs.vsinput.hw}{0.16}
\rfDef{abl.C5.rs.allworse}{no}
\rfDef{abl.C5.rs.nworse}{22/64}
\rfDef{abl.C5.yo.vsinput}{+2.18}
\rfDef{abl.C5.yo.vsinput.hw}{0.44}
\rfDef{abl.C5.yo.allworse}{no}
\rfDef{abl.C5.yo.nworse}{56/64}
\rfDef{abl.C6.b16ref.vsinput}{+2.92}
\rfDef{abl.C6.b16ref.vsinput.hw}{0.19}
\rfDef{abl.C6.b16ref.allworse}{no}
\rfDef{abl.C6.b16ref.nworse}{121/127}
\rfDef{abl.C6.b64.vsinput}{+4.57}
\rfDef{abl.C6.b64.vsinput.hw}{0.20}
\rfDef{abl.C6.b64.allworse}{no}
\rfDef{abl.C6.b64.nworse}{116/127}
\rfDef{abl.C6.rs.vsinput}{+2.14}
\rfDef{abl.C6.rs.vsinput.hw}{0.15}
\rfDef{abl.C6.rs.allworse}{no}
\rfDef{abl.C6.rs.nworse}{12/64}
\rfDef{abl.C6.yo.vsinput}{+2.59}
\rfDef{abl.C6.yo.vsinput.hw}{0.29}
\rfDef{abl.C6.yo.allworse}{no}
\rfDef{abl.C6.yo.nworse}{44/64}
\rfDef{crn.b16.sd}{0.037}
\rfDef{crn.b16.df}{5}
\rfDef{seed.b16.sd}{0.049}
\rfDef{seed.b16.m}{3}
\rfDef{crn.b16ref.sd}{0.038}
\rfDef{crn.b16ref.df}{5}
\rfDef{seed.b16ref.sd}{0.060}
\rfDef{seed.b16ref.m}{3}
\rfDef{crn.b64.sd}{0.055}
\rfDef{crn.b64.df}{5}
\rfDef{seed.b64.sd}{0.086}
\rfDef{seed.b64.m}{3}
\rfDef{crn.rs.sd}{0.135}
\rfDef{crn.rs.df}{5}
\rfDef{seed.rs.sd}{0.196}
\rfDef{seed.rs.m}{3}
\rfDef{crn.yo.sd}{0.074}
\rfDef{crn.yo.df}{5}
\rfDef{seed.yo.sd}{0.080}
\rfDef{seed.yo.m}{3}
\rfDef{obsres.ang.delta}{\ensuremath{-}0.005}
\rfDef{obsres.ang.delta2}{+0.00}
\rfDef{obsres.ang.hw}{0.003}
\rfDef{obsres.ang.n}{127}
\rfDef{obsres.ang.worse}{75/127}
\rfDef{obsres.ang.lpips}{+0.000}
\rfDef{obsres.px.delta}{\ensuremath{-}0.181}
\rfDef{obsres.px.delta2}{\ensuremath{-}0.18}
\rfDef{obsres.px.hw}{0.024}
\rfDef{obsres.px.n}{127}
\rfDef{obsres.px.worse}{127/127}
\rfDef{obsres.px.lpips}{+0.008}
\rfDef{obsres.full.pxminusang}{\ensuremath{-}0.001}
\rfDef{obsres.full.pxminusang.hw}{0.004}
\rfDef{fresh.lo.r1}{1.5}
\rfDef{fresh.hi.r1}{3.3}
\rfDef{abl.rs.own64}{28.63}
\rfDef{p1share.b16}{35.7}
\rfDef{p1share.b16.n}{127}
\rfDef{p1share.b16.m}{3}
\rfDef{p1share.b64}{32.0}
\rfDef{p1share.b64.n}{127}
\rfDef{p1share.b64.m}{3}
\rfDef{p1share.rs}{3.8}
\rfDef{p1share.rs.n}{64}
\rfDef{p1share.rs.m}{3}
\rfDef{p1share.rs.s0all}{12.0}
\rfDef{p1share.rs.s0all.n}{140}
\rfDef{p1share.yo}{3.3}
\rfDef{p1share.yo.n}{64}
\rfDef{p1share.yo.m}{3}
\rfDef{p1share.yo.s0all}{8.1}
\rfDef{p1share.yo.s0all.n}{140}
\rfDef{p1.dev.input}{19.35}
\rfDef{p1.dev.pass1}{20.39}
\rfDef{p1.dev.pass4}{9.25}
\rfDef{p1.dev.pass12}{5.90}
\rfDef{p1.dev.step}{6000}
\rfDef{m16.gain.u103}{+3.04}
\rfDef{m16.gain.u103.n}{103}
\rfDef{tto.best48.u103}{+0.38}
\rfDef{m64.gain.u103}{+4.90}
\rfDef{m64.gain.u103.n}{103}
\rfDef{rs.u104.input}{+2.52}
\rfDef{rs.u104.n}{104}
\rfDef{rs.u104.own}{+0.47}
\rfDef{yo.u104.input}{+3.20}
\rfDef{yo.u104.n}{104}
\rfDef{sg.rs.final.delta}{+2.50}
\rfDef{sg.rs.final.below}{0}
\rfDef{sg.rs.final.worst}{+0.85}
\rfDef{sg.rs.s1.delta}{+2.44}
\rfDef{sg.rs.s1.below}{0}
\rfDef{sg.rs.s1.worst}{+0.83}
\rfDef{sg.rs.s2.delta}{+2.50}
\rfDef{sg.rs.s2.below}{0}
\rfDef{sg.rs.s2.worst}{+0.85}
\rfDef{sg.rs.n}{140}
\rfDef{sg.rs.s2.rej}{0}
\rfDef{sg.yo.final.delta}{+3.24}
\rfDef{sg.yo.final.below}{4}
\rfDef{sg.yo.final.worst}{\ensuremath{-}3.06}
\rfDef{sg.yo.s1.delta}{+3.28}
\rfDef{sg.yo.s1.below}{0}
\rfDef{sg.yo.s1.worst}{+0.26}
\rfDef{sg.yo.s2.delta}{+3.24}
\rfDef{sg.yo.s2.below}{4}
\rfDef{sg.yo.s2.worst}{\ensuremath{-}3.06}
\rfDef{sg.yo.n}{140}
\rfDef{sg.yo.s2.rej}{0}
\rfDef{sg.ds.final.delta}{+3.52}
\rfDef{sg.ds.final.below}{0}
\rfDef{sg.ds.final.worst}{+1.57}
\rfDef{sg.ds.s1.delta}{+3.46}
\rfDef{sg.ds.s1.below}{0}
\rfDef{sg.ds.s1.worst}{+1.49}
\rfDef{sg.ds.s2.delta}{+3.52}
\rfDef{sg.ds.s2.below}{0}
\rfDef{sg.ds.s2.worst}{+1.57}
\rfDef{sg.ds.n}{140}
\rfDef{sg.ds.s2.rej}{0}
\rfDef{sg.rers.final.delta}{\pending{\ensuremath{-}0.74}}
\rfDef{sg.rers.final.below}{\pending{2460}}
\rfDef{sg.rers.final.worst}{\pending{\ensuremath{-}9.30}}
\rfDef{sg.rers.s1.delta}{\pending{\ensuremath{-}0.60}}
\rfDef{sg.rers.s1.below}{\pending{2078}}
\rfDef{sg.rers.s1.worst}{\pending{\ensuremath{-}9.25}}
\rfDef{sg.rers.s2.delta}{\pending{\ensuremath{-}0.60}}
\rfDef{sg.rers.s2.below}{\pending{2076}}
\rfDef{sg.rers.s2.worst}{\pending{\ensuremath{-}9.30}}
\rfDef{sg.rers.n}{\pending{2872}}
\rfDef{sg.rers.s2.rej}{\pending{386}}
\rfDef{sg.reds.final.delta}{\pending{\ensuremath{-}0.49}}
\rfDef{sg.reds.final.below}{\pending{423}}
\rfDef{sg.reds.final.worst}{\pending{\ensuremath{-}11.51}}
\rfDef{sg.reds.s1.delta}{\pending{\ensuremath{-}0.15}}
\rfDef{sg.reds.s1.below}{\pending{372}}
\rfDef{sg.reds.s1.worst}{\pending{\ensuremath{-}6.51}}
\rfDef{sg.reds.s2.delta}{\pending{\ensuremath{-}0.12}}
\rfDef{sg.reds.s2.below}{\pending{367}}
\rfDef{sg.reds.s2.worst}{\pending{\ensuremath{-}6.56}}
\rfDef{sg.reds.n}{\pending{648}}
\rfDef{sg.reds.s2.rej}{\pending{56}}
\rfDef{rs.gainall.psnr.hwtrain}{0.39}
\rfDef{rs.gainall.psnr.hwtrain.t}{0.85}
\rfDef{rs.seedsd}{0.196}
\rfDef{rs.seedsd.df}{2}
\rfDef{l2s.b16.12.psnr}{21.62}
\rfDef{l2s.b16.12.d}{+1.10}
\rfDef{l2s.b16.12.d.r1}{1.1}
\rfDef{l2s.b16.12.dabs}{1.10}
\rfDef{l2s.b16.12.ci}{[+1.04, +1.17]}
\rfDef{l2s.b16.12.wins}{127/127}
\rfDef{l2s.b16.12.n}{127}
\rfDef{l2s.b16.12.dlpips}{\ensuremath{-}0.096}
\rfDef{l2s.b16.24.psnr}{21.92}
\rfDef{l2s.b16.24.d}{+0.80}
\rfDef{l2s.b16.24.d.r1}{0.8}
\rfDef{l2s.b16.24.dabs}{0.80}
\rfDef{l2s.b16.24.ci}{[+0.76, +0.85]}
\rfDef{l2s.b16.24.wins}{126/127}
\rfDef{l2s.b16.24.n}{127}
\rfDef{l2s.b16.24.dlpips}{\ensuremath{-}0.067}
\rfDef{l2s.b16.50.psnr}{22.00}
\rfDef{l2s.b16.50.d}{+0.72}
\rfDef{l2s.b16.50.d.r1}{0.7}
\rfDef{l2s.b16.50.dabs}{0.72}
\rfDef{l2s.b16.50.ci}{[+0.66, +0.79]}
\rfDef{l2s.b16.50.wins}{121/127}
\rfDef{l2s.b16.50.n}{127}
\rfDef{l2s.b16.50.dlpips}{\ensuremath{-}0.049}
\rfDef{l2s.b16.100.psnr}{21.95}
\rfDef{l2s.b16.100.d}{+0.77}
\rfDef{l2s.b16.100.d.r1}{0.8}
\rfDef{l2s.b16.100.dabs}{0.77}
\rfDef{l2s.b16.100.ci}{[+0.69, +0.85]}
\rfDef{l2s.b16.100.wins}{116/127}
\rfDef{l2s.b16.100.n}{127}
\rfDef{l2s.b16.100.dlpips}{\ensuremath{-}0.042}
\rfDef{l2s.b16.200.psnr}{21.86}
\rfDef{l2s.b16.200.d}{+0.86}
\rfDef{l2s.b16.200.d.r1}{0.9}
\rfDef{l2s.b16.200.dabs}{0.86}
\rfDef{l2s.b16.200.ci}{[+0.78, +0.95]}
\rfDef{l2s.b16.200.wins}{117/127}
\rfDef{l2s.b16.200.n}{127}
\rfDef{l2s.b16.200.dlpips}{\ensuremath{-}0.041}
\rfDef{l2s.b16.1000.psnr}{21.62}
\rfDef{l2s.b16.1000.d}{+1.16}
\rfDef{l2s.b16.1000.d.r1}{1.2}
\rfDef{l2s.b16.1000.dabs}{1.16}
\rfDef{l2s.b16.1000.ci}{[+1.02, +1.31]}
\rfDef{l2s.b16.1000.wins}{43/44}
\rfDef{l2s.b16.1000.n}{44}
\rfDef{l2s.b16.1000.dlpips}{\ensuremath{-}0.051}
\rfDef{l2s.rs.12.psnr}{29.09}
\rfDef{l2s.rs.12.d}{+0.36}
\rfDef{l2s.rs.12.d.r1}{0.4}
\rfDef{l2s.rs.12.dabs}{0.36}
\rfDef{l2s.rs.12.ci}{[+0.31, +0.41]}
\rfDef{l2s.rs.12.wins}{125/140}
\rfDef{l2s.rs.12.n}{140}
\rfDef{l2s.rs.12.dlpips}{\ensuremath{-}0.024}
\rfDef{l2s.rs.24.psnr}{29.80}
\rfDef{l2s.rs.24.d}{\ensuremath{-}0.35}
\rfDef{l2s.rs.24.d.r1}{0.3}
\rfDef{l2s.rs.24.dabs}{0.35}
\rfDef{l2s.rs.24.ci}{[\ensuremath{-}0.41, \ensuremath{-}0.29]}
\rfDef{l2s.rs.24.wins}{21/140}
\rfDef{l2s.rs.24.n}{140}
\rfDef{l2s.rs.24.dlpips}{\ensuremath{-}0.011}
\rfDef{l2s.rs.50.psnr}{30.18}
\rfDef{l2s.rs.50.d}{\ensuremath{-}0.72}
\rfDef{l2s.rs.50.d.r1}{0.7}
\rfDef{l2s.rs.50.dabs}{0.72}
\rfDef{l2s.rs.50.ci}{[\ensuremath{-}0.81, \ensuremath{-}0.64]}
\rfDef{l2s.rs.50.wins}{10/140}
\rfDef{l2s.rs.50.n}{140}
\rfDef{l2s.rs.50.dlpips}{\ensuremath{-}0.003}
\rfDef{l2s.rs.100.psnr}{30.35}
\rfDef{l2s.rs.100.d}{\ensuremath{-}0.90}
\rfDef{l2s.rs.100.d.r1}{0.9}
\rfDef{l2s.rs.100.dabs}{0.90}
\rfDef{l2s.rs.100.ci}{[\ensuremath{-}1.00, \ensuremath{-}0.79]}
\rfDef{l2s.rs.100.wins}{9/140}
\rfDef{l2s.rs.100.n}{140}
\rfDef{l2s.rs.100.dlpips}{+0.001}
\rfDef{l2s.rs.200.psnr}{30.41}
\rfDef{l2s.rs.200.d}{\ensuremath{-}0.96}
\rfDef{l2s.rs.200.d.r1}{1.0}
\rfDef{l2s.rs.200.dabs}{0.96}
\rfDef{l2s.rs.200.ci}{[\ensuremath{-}1.08, \ensuremath{-}0.84]}
\rfDef{l2s.rs.200.wins}{12/140}
\rfDef{l2s.rs.200.n}{140}
\rfDef{l2s.rs.200.dlpips}{+0.002}
\rfDef{l2s.b16.best.T}{50}
\rfDef{l2s.rs.overtake.T}{24}
\rfDef{p1.vsA0K1}{+0.12}
\rfDef{p1.vsA0K1.r1}{0.1}
\rfDef{p1.vsA0K1.abs}{0.12}
\rfDef{p1.vsA0K1.hw}{0.10}
\rfDef{p1.vsA0K1.wins}{127/127}
\rfDef{p1.vsA0K12}{\ensuremath{-}1.44}
\rfDef{p1.vsA0K12.r1}{1.4}
\rfDef{p1.vsA0K12.abs}{1.44}
\rfDef{p1.vsA0K12.hw}{0.13}
\rfDef{p1.vsA0K12.wins}{0/127}
\rfDef{p1.vsG0}{+0.99}
\rfDef{p1.vsG0.r1}{1.0}
\rfDef{p1.vsG0.abs}{0.99}
\rfDef{p1.vsG0.hw}{0.05}
\rfDef{p1.vsG0.wins}{127/127}
\rfDef{p1.k1.psnr}{20.45}
\rfDef{p1.a0k1.psnr}{20.33}
\rfDef{p1.a0k12.psnr}{21.89}
\rfDef{p1.g0.psnr}{19.46}
\rfDef{p1.a0k12.vsG0}{+2.43}
\rfDef{p1.a0k12.vsG0.r1}{2.4}
\rfDef{time.16.k1}{0.26}
\rfDef{time.16.k12}{1.74}
\rfDef{time.16.k24}{3.31}
\rfDef{time.16.pass}{0.135}
\rfDef{time.16.peak}{12.1}
\rfDef{time.64.k1}{0.81}
\rfDef{time.64.k12}{3.91}
\rfDef{time.64.peak}{20.4}
\rfDef{tto.const200.best}{22.41}
\rfDef{ds2.n}{140}
\rfDef{ds2.delta}{+0.93}
\rfDef{ds2.hw}{0.09}
\rfDef{ds2.wins}{139/140}
\rfDef{ds2.init}{19.64}
\rfDef{ds2.ours}{20.57}
\rfDef{ds2.delta6}{+3.52}
\rfDef{noise.rs.n}{70}
\rfDef{noise.rs.mean}{\ensuremath{-}0.002}
\rfDef{noise.rs.min}{\ensuremath{-}0.11}
\rfDef{noise.rs.max}{+0.05}
\rfDef{noise.rs.sd}{0.019}
\rfDef{noise.rs.gt01}{1}
\rfDef{noise.yo.n}{70}
\rfDef{noise.yo.mean}{\ensuremath{-}0.006}
\rfDef{noise.yo.min}{\ensuremath{-}0.31}
\rfDef{noise.yo.max}{+0.27}
\rfDef{noise.yo.sd}{0.078}
\rfDef{noise.yo.gt01}{11}
\rfDef{os.rs.ep79.n}{140}
\rfDef{os.rs.ep79.p1below}{130}
\rfDef{os.rs.ep79.p1below.pct}{93}
\rfDef{os.rs.ep79.p1delta}{\ensuremath{-}0.78}
\rfDef{os.rs.ep79.ctxup}{129}
\rfDef{os.rs.ep79.ctxn}{140}
\rfDef{os.rs.ctx0}{0.0327}
\rfDef{os.rs.ep79.ctx1}{0.0366}
\rfDef{os.rs.ep79.ctxlast}{0.0192}
\rfDef{os.rs.ctxlastpass}{11}
\rfDef{os.rs.A0.n}{140}
\rfDef{os.rs.A0.p1below}{20}
\rfDef{os.rs.A0.p1below.pct}{14}
\rfDef{os.rs.A0.p1delta}{+0.21}
\rfDef{os.rs.A0.ctxup}{7}
\rfDef{os.rs.A0.ctxn}{140}
\rfDef{os.rs.A0.ctx1}{0.0304}
\rfDef{os.rs.A0.ctxlast}{0.0221}
\rfDef{os.yo.ep79.n}{140}
\rfDef{os.yo.ep79.p1below}{78}
\rfDef{os.yo.ep79.p1below.pct}{56}
\rfDef{os.yo.ep79.p1delta}{\ensuremath{-}0.25}
\rfDef{os.yo.ep79.ctxup}{79}
\rfDef{os.yo.ep79.ctxn}{140}
\rfDef{os.yo.ctx0}{0.0402}
\rfDef{os.yo.ep79.ctx1}{0.0410}
\rfDef{os.yo.ep79.ctxlast}{0.0161}
\rfDef{os.yo.ctxlastpass}{11}
\rfDef{os.yo.A0.n}{140}
\rfDef{os.yo.A0.p1below}{36}
\rfDef{os.yo.A0.p1below.pct}{26}
\rfDef{os.yo.A0.p1delta}{+0.21}
\rfDef{os.yo.A0.ctxup}{37}
\rfDef{os.yo.A0.ctxn}{140}
\rfDef{os.yo.A0.ctx1}{0.0372}
\rfDef{os.yo.A0.ctxlast}{0.0189}
\rfDef{ftrs.psnr}{29.82}
\rfDef{ftrs.n}{140}
\rfDef{ftrs.vsep79}{+0.37}
\rfDef{ftrs.vsep79.hw}{0.03}
\rfDef{ftrs.vsep79.wins}{136/140}
\rfDef{ftrs.share}{87}
\rfDef{ftrs.vsown}{+0.81}
\rfDef{ftrs.vsctrl}{+0.82}
\rfDef{ftrs.vsctrl.hw}{0.06}
\rfDef{ftrs.b16.vsctrl}{\ensuremath{-}0.04}
\rfDef{ftrs.b16.vsctrl.hw}{0.05}
\rfDef{align.flips}{2}
\rfDef{align.total}{39}
\rfDef{align.agree}{37}
\rfDef{align.fliplist}{bounds $\times 2$, w/o observation cloud}
\rfDef{budget.b16.fullminusS}{+0.69}
\rfDef{budget.b16.fullminusSL}{+0.47}
\rfDef{budget.b64.fullminusS}{+1.37}
\rfDef{budget.b64.fullminusSL}{+0.97}
\rfDef{seed.b16.s1vs0.delta}{+0.09}
\rfDef{seed.b16.s1vs0.wins}{117/127}
\rfDef{seed.b16.s1vs0.p}{3\times10^{\ensuremath{-}18}}
\rfDef{dev.g0}{19.35}
\rfDef{dev.A0-L18k.final}{22.03}
\rfDef{dev.A0-L18k.hours}{8.4}
\rfDef{dev.A0-lr1.4e-4.final}{21.75}
\rfDef{dev.A0-lr1.4e-4.hours}{2.0}
\rfDef{dev.A0-lr7e-5.final}{21.67}
\rfDef{dev.A0-lr7e-5.hours}{2.4}
\rfDef{dev.A0-s1.final}{21.82}
\rfDef{dev.A0-s1.hours}{2.5}
\rfDef{dev.A0-s2.final}{21.83}
\rfDef{dev.A0-s2.hours}{3.9}
\rfDef{dev.A10-no-cloud-no-gauss.final}{21.73}
\rfDef{dev.A10-no-cloud-no-gauss.hours}{1.4}
\rfDef{dev.A11-pointwise.final}{21.68}
\rfDef{dev.A11-pointwise.hours}{1.4}
\rfDef{dev.A11-pointwise-s1.final}{21.71}
\rfDef{dev.A11-pointwise-s1.hours}{1.4}
\rfDef{dev.A1-no-feedback.final}{19.68}
\rfDef{dev.A1-no-feedback.hours}{2.1}
\rfDef{dev.A2-no-cloud.final}{21.74}
\rfDef{dev.A2-no-cloud.hours}{2.5}
\rfDef{dev.A2-no-cloud-L18k.final}{22.03}
\rfDef{dev.A2-no-cloud-L18k.hours}{4.4}
\rfDef{dev.A2-no-cloud-s1.final}{21.75}
\rfDef{dev.A2-no-cloud-s1.hours}{1.4}
\rfDef{dev.A2-no-cloud-s2.final}{21.79}
\rfDef{dev.A2-no-cloud-s2.hours}{1.4}
\rfDef{dev.A2b-grad-only.final}{21.71}
\rfDef{dev.A2b-grad-only.hours}{2.9}
\rfDef{dev.A2b-grad-only-L18k.final}{21.89}
\rfDef{dev.A2b-grad-only-L18k.hours}{4.4}
\rfDef{dev.A3-no-fb-no-cloud.final}{19.57}
\rfDef{dev.A3-no-fb-no-cloud.hours}{1.3}
\rfDef{dev.A4-no-gauss-attn.final}{21.80}
\rfDef{dev.A4-no-gauss-attn.hours}{1.7}
\rfDef{dev.A4-no-gauss-attn-s1.final}{21.69}
\rfDef{dev.A5-no-flux.final}{21.73}
\rfDef{dev.A5-no-flux.hours}{6.4}
\rfDef{dev.A6-cloud-3d.final}{21.77}
\rfDef{dev.A6-cloud-3d.hours}{4.2}
\rfDef{dev.A8-world-pe.final}{21.75}
\rfDef{dev.A8-world-pe.hours}{2.2}
\rfDef{dev.A9-no-obs.final}{21.71}
\rfDef{dev.A9-no-obs.hours}{2.2}
\rfDef{dev.F1-fb-l1.final}{21.76}
\rfDef{dev.F1-fb-l1.hours}{6.1}
\rfDef{dev.F2-fb-dir-only.final}{21.75}
\rfDef{dev.F2-fb-dir-only.hours}{1.8}
\rfDef{dev.F3-fb-raw.final}{21.71}
\rfDef{dev.F3-fb-raw.hours}{3.9}
\rfDef{dev.F4-fb-all-rms.final}{21.77}
\rfDef{dev.F4-fb-all-rms.hours}{1.8}
\rfDef{dev.F5-fb-world.final}{21.36}
\rfDef{dev.F5-fb-world.hours}{3.4}
\rfDef{dev.F5-fb-world-s1.final}{21.40}
\rfDef{dev.F5-fb-world-s1.hours}{1.8}
\rfDef{dev.F5-fb-world-s2.final}{21.46}
\rfDef{dev.F5-fb-world-s2.hours}{1.8}
\rfDef{dev.F6-stale-feedback.final}{20.27}
\rfDef{dev.F6-stale-feedback.hours}{1.2}
\rfDef{dev.FT-bound-x0.5.final}{22.35}
\rfDef{dev.FT-bound-x0.5.hours}{1.2}
\rfDef{dev.FT-bound-x2.final}{22.32}
\rfDef{dev.FT-bound-x2.hours}{1.2}
\rfDef{dev.FT-control.final}{22.34}
\rfDef{dev.FT-control.hours}{6.0}
\rfDef{dev.FT-grad-only.final}{22.17}
\rfDef{dev.FT-grad-only.hours}{1.0}
\rfDef{dev.FT-no-cloud.final}{22.35}
\rfDef{dev.FT-no-cloud.hours}{3.5}
\rfDef{dev.FT-no-gauss-attn.final}{22.26}
\rfDef{dev.FT-no-gauss-attn.hours}{5.2}
\rfDef{dev.FT-resplat.final}{22.18}
\rfDef{dev.FT-resplat.hours}{9.1}
\rfDef{dev.FT-unbounded.final}{22.47}
\rfDef{dev.FT-unbounded.hours}{1.2}
\rfDef{dev.L1-lock-geometry.final}{21.08}
\rfDef{dev.L1-lock-geometry.hours}{1.8}
\rfDef{dev.L23-lock-appearance.final}{21.54}
\rfDef{dev.L23-lock-appearance.hours}{5.6}
\rfDef{dev.M1-memory-reset.final}{21.65}
\rfDef{dev.M1-memory-reset.hours}{4.3}
\rfDef{dev.M2-const-gates.final}{21.74}
\rfDef{dev.M2-const-gates.hours}{2.4}
\rfDef{dev.P1-one-pass.final}{5.90}
\rfDef{dev.P1-one-pass.hours}{2.3}
\rfDef{dev.T0-short-unnorm.final}{21.46}
\rfDef{dev.T0-short-unnorm.hours}{2.1}
\rfDef{dev.T1-short-norm.final}{21.25}
\rfDef{dev.T1-short-norm.hours}{0.9}
\rfDef{dev.T2-mixed-unnorm.final}{21.75}
\rfDef{dev.T2-mixed-unnorm.hours}{4.8}
\rfDef{dev.T4-no-deep-sup.final}{21.74}
\rfDef{dev.T4-no-deep-sup.hours}{1.8}
\rfDef{dev.U1-upd-linear.final}{21.75}
\rfDef{dev.U1-upd-linear.hours}{1.8}
\rfDef{dev.U4-upd-world.final}{21.70}
\rfDef{dev.U4-upd-world.hours}{4.3}
\rfDef{dev.U5-no-scale-rank.final}{21.75}
\rfDef{dev.U5-no-scale-rank.hours}{2.0}
\rfDef{dev.hours.min}{0.9}
\rfDef{dev.hours.max}{6.4}
\rfDef{train.nparams}{13.8}
\rfDef{train.pool}{3069}
\rfDef{train.secperstep}{1.23}
\rfDef{train.peakgb}{23}
\rfDef{pp.b16.ep79minusA0.p1}{+0.52}
\rfDef{pp.b16.ep79minusA0.p12}{+0.77}
\rfDef{pp.b16.n}{127}
\rfDef{pp.b64.ep79minusA0.p1}{+0.69}
\rfDef{pp.b64.ep79minusA0.p12}{+1.37}
\rfDef{pp.b64.n}{127}
\rfDef{pp.rs.ep79minusA0.p1}{\ensuremath{-}0.87}
\rfDef{pp.rs.ep79minusA0.p12}{+0.58}
\rfDef{pp.rs.n}{64}
\rfDef{pp.yo.ep79minusA0.p1}{\ensuremath{-}0.31}
\rfDef{pp.yo.ep79minusA0.p12}{+0.42}
\rfDef{pp.yo.n}{64}
\rfDef{m16.ep79.lastpass}{+0.033}
\rfDef{m16.ep79.lastpass2}{+0.03}
\rfDef{m64.ep79.lastpass}{+0.060}
\rfDef{m64.ep79.lastpass2}{+0.06}
\rfDef{sat.b16.ep79.position.p1}{11.8}
\rfDef{sat.b16.ep79.scale.p1}{12.0}
\rfDef{sat.b16.ep79.rotation.p1}{1.6}
\rfDef{sat.b16.ep79.opacity.p1}{32.1}
\rfDef{sat.b16.ep79.color.p1}{10.3}
\rfDef{sat.b16.A0.position.p1}{0.6}
\rfDef{sat.b16.A0.scale.p1}{0.0}
\rfDef{sat.b16.A0.rotation.p1}{0.0}
\rfDef{sat.b16.A0.opacity.p1}{3.5}
\rfDef{sat.b16.A0.color.p1}{0.0}
\rfDef{sat.b64.ep79.position.p1}{11.6}
\rfDef{sat.b64.ep79.scale.p1}{11.9}
\rfDef{sat.b64.ep79.rotation.p1}{1.5}
\rfDef{sat.b64.ep79.opacity.p1}{33.4}
\rfDef{sat.b64.ep79.color.p1}{11.5}
\rfDef{sat.b64.A0.position.p1}{0.6}
\rfDef{sat.b64.A0.scale.p1}{0.0}
\rfDef{sat.b64.A0.rotation.p1}{0.0}
\rfDef{sat.b64.A0.opacity.p1}{3.7}
\rfDef{sat.b64.A0.color.p1}{0.0}
\rfDef{sat.rs.ep79.position.p1}{0.7}
\rfDef{sat.rs.ep79.scale.p1}{2.1}
\rfDef{sat.rs.ep79.rotation.p1}{0.0}
\rfDef{sat.rs.ep79.opacity.p1}{18.0}
\rfDef{sat.rs.ep79.color.p1}{0.7}
\rfDef{sat.rs.A0.position.p1}{0.0}
\rfDef{sat.rs.A0.scale.p1}{0.0}
\rfDef{sat.rs.A0.rotation.p1}{0.0}
\rfDef{sat.rs.A0.opacity.p1}{0.1}
\rfDef{sat.rs.A0.color.p1}{0.0}
\rfDef{sat.yo.ep79.position.p1}{2.4}
\rfDef{sat.yo.ep79.scale.p1}{3.2}
\rfDef{sat.yo.ep79.rotation.p1}{0.1}
\rfDef{sat.yo.ep79.opacity.p1}{22.8}
\rfDef{sat.yo.ep79.color.p1}{7.1}
\rfDef{sat.yo.A0.position.p1}{0.0}
\rfDef{sat.yo.A0.scale.p1}{0.0}
\rfDef{sat.yo.A0.rotation.p1}{0.0}
\rfDef{sat.yo.A0.opacity.p1}{0.5}
\rfDef{sat.yo.A0.color.p1}{0.0}
\rfDef{inter.b16.hw}{0.13}
\rfDef{inter.b16.I}{\ensuremath{-}0.08}
\rfDef{inter.b16.fbcloud}{+1.96}
\rfDef{inter.b16.fbnocloud}{+2.04}
\rfDef{inter.b64.hw}{0.20}
\rfDef{inter.b64.I}{\ensuremath{-}0.14}
\rfDef{inter.b64.fbcloud}{+3.27}
\rfDef{inter.b64.fbnocloud}{+3.41}
\rfDef{inter.rs.hw}{0.49}
\rfDef{inter.rs.I}{\ensuremath{-}0.05}
\rfDef{inter.rs.fbcloud}{+2.42}
\rfDef{inter.rs.fbnocloud}{+2.48}
\rfDef{inter.yo.hw}{0.27}
\rfDef{inter.yo.I}{+0.02}
\rfDef{inter.yo.fbcloud}{+2.75}
\rfDef{inter.yo.fbnocloud}{+2.73}
\rfDef{rms.b16.position.gt1}{127}
\rfDef{rms.b16.position.gt10}{127}
\rfDef{rms.b16.position.max}{693}
\rfDef{rms.b16.scale.gt1}{127}
\rfDef{rms.b16.scale.gt10}{127}
\rfDef{rms.b16.scale.max}{132}
\rfDef{rms.b16.rotation.gt1}{55}
\rfDef{rms.b16.rotation.gt10}{35}
\rfDef{rms.b16.rotation.max}{65}
\rfDef{rms.b16.opacity.gt1}{0}
\rfDef{rms.b16.opacity.gt10}{0}
\rfDef{rms.b16.opacity.max}{1}
\rfDef{rms.b16.scenes}{127}
\rfDef{rms.b64.position.gt1}{4}
\rfDef{rms.b64.position.gt10}{0}
\rfDef{rms.b64.position.max}{1}
\rfDef{rms.b64.scale.gt1}{0}
\rfDef{rms.b64.scale.gt10}{0}
\rfDef{rms.b64.scale.max}{1}
\rfDef{rms.b64.rotation.gt1}{57}
\rfDef{rms.b64.rotation.gt10}{32}
\rfDef{rms.b64.rotation.max}{23}
\rfDef{rms.b64.opacity.gt1}{0}
\rfDef{rms.b64.opacity.gt10}{0}
\rfDef{rms.b64.opacity.max}{1}
\rfDef{rms.b64.scenes}{127}
\rfDef{rms.b64.sdunstable}{0.07}
\rfDef{rms.b64.sdstable}{0.09}
\rfDef{rms.b64.nunstable}{32}
\rfDef{rms.b64.nseedscenes}{127}
\rfDef{rms.rs.position.gt1}{70}
\rfDef{rms.rs.position.gt10}{70}
\rfDef{rms.rs.position.max}{517}
\rfDef{rms.rs.scale.gt1}{70}
\rfDef{rms.rs.scale.gt10}{70}
\rfDef{rms.rs.scale.max}{1635745}
\rfDef{rms.rs.rotation.gt1}{3}
\rfDef{rms.rs.rotation.gt10}{0}
\rfDef{rms.rs.rotation.max}{1}
\rfDef{rms.rs.opacity.gt1}{0}
\rfDef{rms.rs.opacity.gt10}{0}
\rfDef{rms.rs.opacity.max}{1}
\rfDef{rms.rs.scenes}{140}
\rfDef{rms.yo.position.gt1}{86}
\rfDef{rms.yo.position.gt10}{82}
\rfDef{rms.yo.position.max}{6231}
\rfDef{rms.yo.scale.gt1}{91}
\rfDef{rms.yo.scale.gt10}{87}
\rfDef{rms.yo.scale.max}{108597}
\rfDef{rms.yo.rotation.gt1}{46}
\rfDef{rms.yo.rotation.gt10}{36}
\rfDef{rms.yo.rotation.max}{109}
\rfDef{rms.yo.opacity.gt1}{0}
\rfDef{rms.yo.opacity.gt10}{0}
\rfDef{rms.yo.opacity.max}{1}
\rfDef{rms.yo.scenes}{140}
\rfDef{arms.total}{41}
\rfDef{arms.done}{39}
\rfDef{fixed.b16.input.sd}{1.18}
\rfDef{fixed.b64.input.sd}{1.25}
\rfDef{fixed.b16.adamcanonica.sd}{0.23}
\rfDef{fixed.b16.adam3dgsraw1.sd}{0.41}
\rfDef{fixed.b16.adam3dgsraw4.sd}{0.23}
\rfDef{fixed.b16.adam3dgsraw2.sd}{0.21}
\rfDef{fixed.b16.boundedstepn.sd}{0.17}
\rfDef{fixed.rs.ownrefinemen.sd}{0.44}
\rfDef{fixed.rs.input140.sd}{0.76}
\rfDef{fixed.yo.input140.sd}{1.60}
\rfDef{fixed.yo.input128wode.sd}{1.63}
\rfDef{fixed.re.input.sd}{\pending{1.91}}
\rfDef{fixed.re.ownrefinemen.sd}{\pending{0.97}}
\rfDef{audit.bench}{127}
\rfDef{audit.transfer}{140}
\rfDef{audit.transfer.same}{yes}
\rfDef{audit.transfer.extra}{1}
\rfDef{audit.bench.dev}{0}
\rfDef{audit.pool.index}{6000}
\rfDef{audit.pool.overlap}{0}
\rfDef{audit.full.exclude}{140}
\rfDef{audit.full.covers}{140}
\rfDef{mech.pass1share.b16}{35.7}
\rfDef{mech.gain12.b16}{+2.50}
\rfDef{mech.pass1share.b64}{32.0}
\rfDef{mech.gain12.b64}{+3.81}
\rfDef{mech.pass1share.rs}{3.7}
\rfDef{mech.gain12.rs}{+1.88}
\rfDef{mech.pass1share.yo}{3.6}
\rfDef{mech.gain12.yo}{+2.54}
\rfDef{mech.ep79.b16.p1}{+0.52}
\rfDef{mech.ep79.b16.p12}{+0.77}
\rfDef{mech.ep79.b16.peakearly}{0}
\rfDef{mech.ep79.b16.afterp1}{32}
\rfDef{mech.ep79.b64.p1}{+0.69}
\rfDef{mech.ep79.b64.p12}{+1.37}
\rfDef{mech.ep79.b64.peakearly}{0}
\rfDef{mech.ep79.b64.afterp1}{50}
\rfDef{mech.ep79.rs.p1}{\ensuremath{-}0.88}
\rfDef{mech.ep79.rs.p12}{+0.57}
\rfDef{mech.ep79.rs.peakearly}{0}
\rfDef{mech.ep79.rs.afterp1}{254}
\rfDef{mech.ep79.yo.p1}{\ensuremath{-}0.30}
\rfDef{mech.ep79.yo.p12}{+0.46}
\rfDef{mech.ep79.yo.peakearly}{16}
\rfDef{mech.ep79.yo.afterp1}{165}
\rfDef{mech.A1.b16.p1}{\ensuremath{-}0.51}
\rfDef{mech.A1.b16.p12}{\ensuremath{-}2.09}
\rfDef{mech.A1.b16.peakearly}{23}
\rfDef{mech.A1.b16.afterp1}{75}
\rfDef{mech.A1.b64.p1}{\ensuremath{-}0.75}
\rfDef{mech.A1.b64.p12}{\ensuremath{-}3.27}
\rfDef{mech.A1.b64.peakearly}{20}
\rfDef{mech.A1.b64.afterp1}{77}
\rfDef{mech.A1.rs.p1}{\ensuremath{-}0.42}
\rfDef{mech.A1.rs.p12}{\ensuremath{-}2.43}
\rfDef{mech.A1.rs.peakearly}{100}
\rfDef{mech.A1.rs.afterp1}{83}
\rfDef{mech.A1.yo.p1}{\ensuremath{-}0.31}
\rfDef{mech.A1.yo.p12}{\ensuremath{-}2.78}
\rfDef{mech.A1.yo.peakearly}{97}
\rfDef{mech.A1.yo.afterp1}{89}
\rfDef{mech.F6.b16.p1}{+0.00}
\rfDef{mech.F6.b16.p12}{\ensuremath{-}1.56}
\rfDef{mech.F6.b16.peakearly}{18}
\rfDef{mech.F6.b16.afterp1}{100}
\rfDef{mech.F6.b64.p1}{+0.00}
\rfDef{mech.F6.b64.p12}{\ensuremath{-}2.49}
\rfDef{mech.F6.b64.peakearly}{11}
\rfDef{mech.F6.b64.afterp1}{100}
\rfDef{mech.F6.rs.p1}{+0.08}
\rfDef{mech.F6.rs.p12}{\ensuremath{-}1.89}
\rfDef{mech.F6.rs.peakearly}{100}
\rfDef{mech.F6.rs.afterp1}{104}
\rfDef{mech.F6.yo.p1}{+0.11}
\rfDef{mech.F6.yo.p12}{\ensuremath{-}2.44}
\rfDef{mech.F6.yo.peakearly}{91}
\rfDef{mech.F6.yo.afterp1}{104}
\rfDef{mech.F5.b16.p1}{\ensuremath{-}0.07}
\rfDef{mech.F5.b16.p12}{\ensuremath{-}0.39}
\rfDef{mech.F5.b16.peakearly}{0}
\rfDef{mech.F5.b16.afterp1}{83}
\rfDef{mech.A2.b16.p1}{\ensuremath{-}0.03}
\rfDef{mech.A2.b16.p12}{\ensuremath{-}0.04}
\rfDef{mech.A2.b16.peakearly}{0}
\rfDef{mech.A2.b16.afterp1}{17}
\rfDef{mech.A2.b64.p1}{\ensuremath{-}0.05}
\rfDef{mech.A2.b64.p12}{\ensuremath{-}0.05}
\rfDef{mech.A2.b64.peakearly}{0}
\rfDef{mech.A2.b64.afterp1}{12}
\rfDef{mech.A2.rs.p1}{+0.07}
\rfDef{mech.A2.rs.p12}{+0.08}
\rfDef{mech.A2.rs.peakearly}{0}
\rfDef{mech.A2.rs.afterp1}{12}
\rfDef{mech.A2.yo.p1}{+0.14}
\rfDef{mech.A2.yo.p12}{+0.06}
\rfDef{mech.A2.yo.peakearly}{1}
\rfDef{mech.A2.yo.afterp1}{\ensuremath{-}123}
\rfDef{mech.A11.b16.p1}{\ensuremath{-}0.13}
\rfDef{mech.A11.b16.p12}{\ensuremath{-}0.06}
\rfDef{mech.A11.b16.peakearly}{0}
\rfDef{mech.A11.b16.afterp1}{\ensuremath{-}109}
\rfDef{mech.A4.b16.p1}{\ensuremath{-}0.02}
\rfDef{mech.A4.b16.p12}{+0.07}
\rfDef{mech.A4.b16.peakearly}{0}
\rfDef{mech.A4.b16.afterp1}{124}
\rfDef{mech.A4.b64.p1}{\ensuremath{-}0.02}
\rfDef{mech.A4.b64.p12}{+0.15}
\rfDef{mech.A4.b64.peakearly}{0}
\rfDef{mech.A4.b64.afterp1}{110}
\rfDef{mech.A4.rs.p1}{\ensuremath{-}0.49}
\rfDef{mech.A4.rs.p12}{+0.18}
\rfDef{mech.A4.rs.peakearly}{3}
\rfDef{mech.A4.rs.afterp1}{369}
\rfDef{mech.A4.yo.p1}{\ensuremath{-}0.32}
\rfDef{mech.A4.yo.p12}{\ensuremath{-}0.08}
\rfDef{mech.A4.yo.peakearly}{10}
\rfDef{mech.A4.yo.afterp1}{\ensuremath{-}309}
\rfDef{mech.A2b.b16.p1}{\ensuremath{-}0.09}
\rfDef{mech.A2b.b16.p12}{\ensuremath{-}0.03}
\rfDef{mech.A2b.b16.peakearly}{0}
\rfDef{mech.A2b.b16.afterp1}{\ensuremath{-}242}
\rfDef{mech.A2b.b64.p1}{\ensuremath{-}0.11}
\rfDef{mech.A2b.b64.p12}{\ensuremath{-}0.02}
\rfDef{mech.A2b.b64.peakearly}{0}
\rfDef{mech.A2b.b64.afterp1}{\ensuremath{-}547}
\rfDef{mech.A2b.rs.p1}{+0.10}
\rfDef{mech.A2b.rs.p12}{+0.31}
\rfDef{mech.A2b.rs.peakearly}{0}
\rfDef{mech.A2b.rs.afterp1}{68}
\rfDef{mech.A2b.yo.p1}{+0.23}
\rfDef{mech.A2b.yo.p12}{+0.13}
\rfDef{mech.A2b.yo.peakearly}{3}
\rfDef{mech.A2b.yo.afterp1}{\ensuremath{-}74}
\rfDef{mech.A7.b16.p1}{+0.00}
\rfDef{mech.A7.b16.p12}{+0.00}
\rfDef{mech.A7.b16.peakearly}{0}
\rfDef{mech.A7.b16.afterp1}{100}
\rfDef{mech.A7.rs.p1}{\ensuremath{-}0.19}
\rfDef{mech.A7.rs.p12}{\ensuremath{-}0.60}
\rfDef{mech.A7.rs.peakearly}{13}
\rfDef{mech.A7.rs.afterp1}{68}
\rfDef{mech.A7.yo.p1}{\ensuremath{-}0.36}
\rfDef{mech.A7.yo.p12}{\ensuremath{-}0.49}
\rfDef{mech.A7.yo.peakearly}{14}
\rfDef{mech.A7.yo.afterp1}{27}
\rfDef{mech.A0L.b16.p1}{+0.16}
\rfDef{mech.A0L.b16.p12}{+0.32}
\rfDef{mech.A0L.b16.peakearly}{0}
\rfDef{mech.A0L.b16.afterp1}{49}
\rfDef{mech.A0L.b64.p1}{+0.21}
\rfDef{mech.A0L.b64.p12}{+0.50}
\rfDef{mech.A0L.b64.peakearly}{0}
\rfDef{mech.A0L.b64.afterp1}{58}
\rfDef{mech.A0L.rs.p1}{\ensuremath{-}0.27}
\rfDef{mech.A0L.rs.p12}{+0.27}
\rfDef{mech.A0L.rs.peakearly}{0}
\rfDef{mech.A0L.rs.afterp1}{198}
\rfDef{mech.A0L.yo.p1}{+0.05}
\rfDef{mech.A0L.yo.p12}{\ensuremath{-}0.11}
\rfDef{mech.A0L.yo.peakearly}{24}
\rfDef{mech.A0L.yo.afterp1}{152}
\rfDef{mech.k24.delta}{+0.044}
\rfDef{mech.k24.ci}{[+0.025, +0.064]}
\rfDef{mech.k24.better}{62}
\rfDef{mech.k24.finite}{yes}
\rfDef{mech.k24.rholast}{+0.68}
\rfDef{mech.xrate.b16}{0.40}
\rfDef{mech.xrate.b64}{0.76}
\rfDef{mech.xrate.rs}{0.52}
\rfDef{mech.xrate.yo}{0.34}
\rfDef{mech.xrate.min}{0.32}
\rfDef{mech.xrate.armspread}{0.05}
\rfDef{mech.xrate.b16.first}{0.56}
\rfDef{mech.xrate.b16.last}{0.25}
\rfDef{mech.ctx.ep79.b16}{+0.13}
\rfDef{mech.ctx.ep79.b16.ci}{[+0.12, +0.15]}
\rfDef{mech.ctx.A2.b16}{\ensuremath{-}0.03}
\rfDef{mech.ctx.A2.b16.ci}{[\ensuremath{-}0.03, \ensuremath{-}0.03]}
\rfDef{mech.ctx.A11.b16}{\ensuremath{-}0.09}
\rfDef{mech.ctx.A11.b16.ci}{[\ensuremath{-}0.09, \ensuremath{-}0.08]}
\rfDef{mech.ctx.F5.b16}{\ensuremath{-}0.14}
\rfDef{mech.ctx.F5.b16.ci}{[\ensuremath{-}0.15, \ensuremath{-}0.13]}
\rfDef{mech.ctx.A2b.b16}{\ensuremath{-}0.07}
\rfDef{mech.ctx.A2b.b16.ci}{[\ensuremath{-}0.08, \ensuremath{-}0.07]}
\rfDef{mech.ctx.A4.b16}{\ensuremath{-}0.01}
\rfDef{mech.ctx.A4.b16.ci}{[\ensuremath{-}0.01, +0.00]}
\rfDef{mech.ctx.A0L.b16}{+0.08}
\rfDef{mech.ctx.A0L.b16.ci}{[+0.08, +0.09]}
\rfDef{mech.ctx.ep79.b64}{+0.16}
\rfDef{mech.ctx.ep79.b64.ci}{[+0.14, +0.17]}
\rfDef{mech.ctx.A2.b64}{\ensuremath{-}0.03}
\rfDef{mech.ctx.A2.b64.ci}{[\ensuremath{-}0.03, \ensuremath{-}0.02]}
\rfDef{mech.ctx.A4.b64}{+0.01}
\rfDef{mech.ctx.A4.b64.ci}{[+0.00, +0.01]}
\rfDef{mech.ctx.A0L.b64}{+0.07}
\rfDef{mech.ctx.A0L.b64.ci}{[+0.06, +0.07]}
\rfDef{mech.ctx.ep79.rs}{+0.15}
\rfDef{mech.ctx.ep79.rs.ci}{[+0.13, +0.17]}
\rfDef{mech.ctx.A2.rs}{+0.02}
\rfDef{mech.ctx.A2.rs.ci}{[+0.01, +0.02]}
\rfDef{mech.ctx.A2b.rs}{+0.01}
\rfDef{mech.ctx.A2b.rs.ci}{[+0.00, +0.02]}
\rfDef{mech.ctx.A4.rs}{+0.02}
\rfDef{mech.ctx.A4.rs.ci}{[+0.01, +0.03]}
\rfDef{mech.ctx.A0L.rs}{\ensuremath{-}0.02}
\rfDef{mech.ctx.A0L.rs.ci}{[\ensuremath{-}0.05, +0.00]}
\rfDef{mech.ctx.ep79.yo}{+0.15}
\rfDef{mech.ctx.ep79.yo.ci}{[+0.04, +0.23]}
\rfDef{mech.ctx.A2.yo}{\ensuremath{-}0.04}
\rfDef{mech.ctx.A2.yo.ci}{[\ensuremath{-}0.05, \ensuremath{-}0.02]}
\rfDef{mech.ctx.A2b.yo}{\ensuremath{-}0.06}
\rfDef{mech.ctx.A2b.yo.ci}{[\ensuremath{-}0.08, \ensuremath{-}0.04]}
\rfDef{mech.ctx.A4.yo}{\ensuremath{-}0.02}
\rfDef{mech.ctx.A4.yo.ci}{[\ensuremath{-}0.05, +0.00]}
\rfDef{mech.ctx.A0L.yo}{+0.00}
\rfDef{mech.ctx.A0L.yo.ci}{[\ensuremath{-}0.05, +0.03]}
\rfDef{mech.ctx.ep79}{+0.13}
\rfDef{mech.fit.A11.ctx}{+0.06}
\rfDef{mech.fit.A11.tgt}{\ensuremath{-}0.06}
\rfDef{mech.fit.A11.overfit}{64}
\rfDef{mech.fit.A2b.ctx}{+0.10}
\rfDef{mech.fit.A2b.tgt}{\ensuremath{-}0.03}
\rfDef{mech.fit.A2b.overfit}{61}
\rfDef{mech.fit.A2.ctx}{+0.00}
\rfDef{mech.fit.A2.tgt}{\ensuremath{-}0.04}
\rfDef{mech.fit.A2.overfit}{39}
\rfDef{mech.fit.F5.ctx}{\ensuremath{-}0.95}
\rfDef{mech.fit.F5.tgt}{\ensuremath{-}0.39}
\rfDef{mech.fit.F5.overfit}{0}
\rfDef{mech.grad.maxgap}{0.71}
\rfDef{mech.grad.maxfixedoff}{0.78}
\rfDef{mech.grad.spanlo}{2.42}
\rfDef{mech.grad.spanhi}{3.45}
\rfDef{mech.unit.b16.ratio}{1.01}
\rfDef{mech.unit.b16.rho}{\ensuremath{-}0.35}
\rfDef{mech.unit.b16.pass1}{+0.00}
\rfDef{mech.unit.rs.ratio}{1.99}
\rfDef{mech.unit.rs.rho}{\ensuremath{-}0.55}
\rfDef{mech.unit.rs.pass1}{\ensuremath{-}0.19}
\rfDef{mech.unit.yo.ratio}{2.27}
\rfDef{mech.unit.yo.rho}{\ensuremath{-}0.27}
\rfDef{mech.unit.yo.pass1}{\ensuremath{-}0.36}
\rfDef{mech.grad.rszero}{134}
\rfDef{mech.ladder.S.pos}{0.6}
\rfDef{mech.ladder.S.rspass1}{+0.20}
\rfDef{mech.ladder.SL.pos}{2.0}
\rfDef{mech.ladder.SL.rspass1}{\ensuremath{-}0.07}
\rfDef{mech.ladder.full.pos}{11.8}
\rfDef{mech.ladder.full.rspass1}{\ensuremath{-}0.81}
\rfDef{mech.cloudrho.b16}{+0.60}
\rfDef{mech.cloudrho.b16.ci}{[+0.46, +0.71]}
\rfDef{mech.cloudrho.b16.null}{\ensuremath{-}0.19}
\rfDef{mech.cloudrho.b64}{+0.35}
\rfDef{mech.cloudrho.b64.ci}{[+0.18, +0.50]}
\rfDef{mech.cloudrho.b64.null}{\ensuremath{-}0.13}
\rfDef{mech.cloudrho.rs}{+0.46}
\rfDef{mech.cloudrho.rs.ci}{[+0.23, +0.64]}
\rfDef{mech.cloudrho.rs.null}{+0.34}
\rfDef{mech.cloudrho.yo}{+0.43}
\rfDef{mech.cloudrho.yo.ci}{[+0.21, +0.62]}
\rfDef{mech.cloudrho.yo.null}{\ensuremath{-}0.17}
\rfDef{mech.cloudrho.pairs}{12/12}
\rfDef{mech.cloud.transferflip}{6/6}
\rfDef{mech.stale.b16.p1}{+0.00}
\rfDef{mech.stale.b16.drift}{+0.00}
\rfDef{mech.stale.b64.p1}{+0.00}
\rfDef{mech.stale.b64.drift}{+0.03}
\rfDef{mech.stale.rs.p1}{+0.08}
\rfDef{mech.stale.rs.drift}{\ensuremath{-}0.51}
\rfDef{mech.stale.yo.p1}{+0.11}
\rfDef{mech.stale.yo.drift}{\ensuremath{-}0.32}
\rfDef{mech.stab.yo.S}{3}
\rfDef{mech.stab.yo.S.max}{0.20}
\rfDef{mech.stab.yo.SL}{24}
\rfDef{mech.stab.yo.SL.max}{1.46}
\rfDef{mech.stab.yo.full}{16}
\rfDef{mech.stab.yo.full.max}{3.78}
\rfDef{gen.date}{2026-10-19 21:11}
\rfDef{abl.A9.b16.psnr.r1abs}{0.0}
\rfDef{abl.A9.b16.psnr.hw}{0.09}
\rfDef{abl.A9.b16.psnr.ci}{[\ensuremath{-}0.12, +0.07]}
\rfDef{abl.A9.b16.psnr.lo}{\ensuremath{-}0.12}
\rfDef{abl.A9.b16.psnr.hi}{+0.07}
\rfDef{abl.A9.b16.psnr.neglo}{0.12}
\rfDef{abl.A9.b16.psnr.verdict}{inconclusive}
\rfDef{abl.A9.b16.psnr.n}{127}
\rfDef{abl.A9.b16.psnr.m}{1}
\rfDef{abl.A9.b16.psnr.abs}{21.95}
\rfDef{abl.A9.b16.ssim.r1abs}{0.0}
\rfDef{abl.A9.b16.ssim.hw}{0.006}
\rfDef{abl.A9.b16.ssim.ci}{[\ensuremath{-}0.007, +0.005]}
\rfDef{abl.A9.b16.ssim.lo}{\ensuremath{-}0.007}
\rfDef{abl.A9.b16.ssim.hi}{+0.005}
\rfDef{abl.A9.b16.ssim.neglo}{0.007}
\rfDef{abl.A9.b16.ssim.verdict}{inconclusive}
\rfDef{abl.A9.b16.ssim.n}{127}
\rfDef{abl.A9.b16.ssim.m}{1}
\rfDef{abl.A9.b16.ssim.abs}{0.687}
\rfDef{abl.A9.b16.lpips.r1abs}{0.0}
\rfDef{abl.A9.b16.lpips.hw}{0.004}
\rfDef{abl.A9.b16.lpips.ci}{[\ensuremath{-}0.003, +0.005]}
\rfDef{abl.A9.b16.lpips.lo}{\ensuremath{-}0.003}
\rfDef{abl.A9.b16.lpips.hi}{+0.005}
\rfDef{abl.A9.b16.lpips.neglo}{0.003}
\rfDef{abl.A9.b16.lpips.verdict}{inconclusive}
\rfDef{abl.A9.b16.lpips.n}{127}
\rfDef{abl.A9.b16.lpips.m}{1}
\rfDef{abl.A9.b16.lpips.abs}{0.267}
\rfDef{abl.A5.b16.psnr.r1abs}{0.0}
\rfDef{abl.A5.b16.psnr.hw}{0.09}
\rfDef{abl.A5.b16.psnr.ci}{[\ensuremath{-}0.11, +0.08]}
\rfDef{abl.A5.b16.psnr.lo}{\ensuremath{-}0.11}
\rfDef{abl.A5.b16.psnr.hi}{+0.08}
\rfDef{abl.A5.b16.psnr.neglo}{0.11}
\rfDef{abl.A5.b16.psnr.verdict}{inconclusive}
\rfDef{abl.A5.b16.psnr.n}{127}
\rfDef{abl.A5.b16.psnr.m}{1}
\rfDef{abl.A5.b16.psnr.abs}{21.95}
\rfDef{abl.A5.b16.ssim.r1abs}{0.0}
\rfDef{abl.A5.b16.ssim.hw}{0.006}
\rfDef{abl.A5.b16.ssim.ci}{[\ensuremath{-}0.007, +0.005]}
\rfDef{abl.A5.b16.ssim.lo}{\ensuremath{-}0.007}
\rfDef{abl.A5.b16.ssim.hi}{+0.005}
\rfDef{abl.A5.b16.ssim.neglo}{0.007}
\rfDef{abl.A5.b16.ssim.verdict}{inconclusive}
\rfDef{abl.A5.b16.ssim.n}{127}
\rfDef{abl.A5.b16.ssim.m}{1}
\rfDef{abl.A5.b16.ssim.abs}{0.688}
\rfDef{abl.A5.b16.lpips.r1abs}{0.0}
\rfDef{abl.A5.b16.lpips.hw}{0.004}
\rfDef{abl.A5.b16.lpips.ci}{[\ensuremath{-}0.002, +0.005]}
\rfDef{abl.A5.b16.lpips.lo}{\ensuremath{-}0.002}
\rfDef{abl.A5.b16.lpips.hi}{+0.005}
\rfDef{abl.A5.b16.lpips.neglo}{0.002}
\rfDef{abl.A5.b16.lpips.verdict}{inconclusive}
\rfDef{abl.A5.b16.lpips.n}{127}
\rfDef{abl.A5.b16.lpips.m}{1}
\rfDef{abl.A5.b16.lpips.abs}{0.267}
\rfDef{abl.A5.b16ref.psnr.r1abs}{0.0}
\rfDef{abl.A5.b16ref.psnr.hw}{0.10}
\rfDef{abl.A5.b16ref.psnr.ci}{[\ensuremath{-}0.11, +0.08]}
\rfDef{abl.A5.b16ref.psnr.lo}{\ensuremath{-}0.11}
\rfDef{abl.A5.b16ref.psnr.hi}{+0.08}
\rfDef{abl.A5.b16ref.psnr.neglo}{0.11}
\rfDef{abl.A5.b16ref.psnr.verdict}{inconclusive}
\rfDef{abl.A5.b16ref.psnr.n}{127}
\rfDef{abl.A5.b16ref.psnr.m}{1}
\rfDef{abl.A5.b16ref.psnr.abs}{21.87}
\rfDef{abl.A5.b16ref.ssim.r1abs}{0.0}
\rfDef{abl.A5.b16ref.ssim.hw}{0.006}
\rfDef{abl.A5.b16ref.ssim.ci}{[\ensuremath{-}0.006, +0.005]}
\rfDef{abl.A5.b16ref.ssim.lo}{\ensuremath{-}0.006}
\rfDef{abl.A5.b16ref.ssim.hi}{+0.005}
\rfDef{abl.A5.b16ref.ssim.neglo}{0.006}
\rfDef{abl.A5.b16ref.ssim.verdict}{inconclusive}
\rfDef{abl.A5.b16ref.ssim.n}{127}
\rfDef{abl.A5.b16ref.ssim.m}{1}
\rfDef{abl.A5.b16ref.ssim.abs}{0.685}
\rfDef{abl.A5.b16ref.lpips.r1abs}{0.0}
\rfDef{abl.A5.b16ref.lpips.hw}{0.004}
\rfDef{abl.A5.b16ref.lpips.ci}{[\ensuremath{-}0.002, +0.005]}
\rfDef{abl.A5.b16ref.lpips.lo}{\ensuremath{-}0.002}
\rfDef{abl.A5.b16ref.lpips.hi}{+0.005}
\rfDef{abl.A5.b16ref.lpips.neglo}{0.002}
\rfDef{abl.A5.b16ref.lpips.verdict}{inconclusive}
\rfDef{abl.A5.b16ref.lpips.n}{127}
\rfDef{abl.A5.b16ref.lpips.m}{1}
\rfDef{abl.A5.b16ref.lpips.abs}{0.269}
\rfDef{abl.A5.rs.psnr.r1abs}{0.2}
\rfDef{abl.A5.rs.psnr.hw}{0.35}
\rfDef{abl.A5.rs.psnr.ci}{[\ensuremath{-}0.15, +0.54]}
\rfDef{abl.A5.rs.psnr.lo}{\ensuremath{-}0.15}
\rfDef{abl.A5.rs.psnr.hi}{+0.54}
\rfDef{abl.A5.rs.psnr.neglo}{0.15}
\rfDef{abl.A5.rs.psnr.verdict}{inconclusive}
\rfDef{abl.A5.rs.psnr.n}{64}
\rfDef{abl.A5.rs.psnr.m}{1}
\rfDef{abl.A5.rs.psnr.abs}{28.48}
\rfDef{abl.A5.rs.ssim.r1abs}{0.0}
\rfDef{abl.A5.rs.ssim.hw}{0.008}
\rfDef{abl.A5.rs.ssim.ci}{[\ensuremath{-}0.004, +0.012]}
\rfDef{abl.A5.rs.ssim.lo}{\ensuremath{-}0.004}
\rfDef{abl.A5.rs.ssim.hi}{+0.012}
\rfDef{abl.A5.rs.ssim.neglo}{0.004}
\rfDef{abl.A5.rs.ssim.verdict}{inconclusive}
\rfDef{abl.A5.rs.ssim.n}{64}
\rfDef{abl.A5.rs.ssim.m}{1}
\rfDef{abl.A5.rs.ssim.abs}{0.890}
\rfDef{abl.A5.rs.lpips.r1abs}{0.0}
\rfDef{abl.A5.rs.lpips.hw}{0.004}
\rfDef{abl.A5.rs.lpips.ci}{[\ensuremath{-}0.006, +0.003]}
\rfDef{abl.A5.rs.lpips.lo}{\ensuremath{-}0.006}
\rfDef{abl.A5.rs.lpips.hi}{+0.003}
\rfDef{abl.A5.rs.lpips.neglo}{0.006}
\rfDef{abl.A5.rs.lpips.verdict}{inconclusive}
\rfDef{abl.A5.rs.lpips.n}{64}
\rfDef{abl.A5.rs.lpips.m}{1}
\rfDef{abl.A5.rs.lpips.abs}{0.098}
\rfDef{abl.A5.yo.psnr.r1abs}{0.1}
\rfDef{abl.A5.yo.psnr.hw}{0.19}
\rfDef{abl.A5.yo.psnr.ci}{[\ensuremath{-}0.28, +0.10]}
\rfDef{abl.A5.yo.psnr.lo}{\ensuremath{-}0.28}
\rfDef{abl.A5.yo.psnr.hi}{+0.10}
\rfDef{abl.A5.yo.psnr.neglo}{0.28}
\rfDef{abl.A5.yo.psnr.verdict}{inconclusive}
\rfDef{abl.A5.yo.psnr.n}{64}
\rfDef{abl.A5.yo.psnr.m}{1}
\rfDef{abl.A5.yo.psnr.abs}{26.78}
\rfDef{abl.A5.yo.ssim.r1abs}{0.0}
\rfDef{abl.A5.yo.ssim.hw}{0.005}
\rfDef{abl.A5.yo.ssim.ci}{[\ensuremath{-}0.006, +0.005]}
\rfDef{abl.A5.yo.ssim.lo}{\ensuremath{-}0.006}
\rfDef{abl.A5.yo.ssim.hi}{+0.005}
\rfDef{abl.A5.yo.ssim.neglo}{0.006}
\rfDef{abl.A5.yo.ssim.verdict}{inconclusive}
\rfDef{abl.A5.yo.ssim.n}{64}
\rfDef{abl.A5.yo.ssim.m}{1}
\rfDef{abl.A5.yo.ssim.abs}{0.863}
\rfDef{abl.A5.yo.lpips.r1abs}{0.0}
\rfDef{abl.A5.yo.lpips.hw}{0.003}
\rfDef{abl.A5.yo.lpips.ci}{[\ensuremath{-}0.002, +0.004]}
\rfDef{abl.A5.yo.lpips.lo}{\ensuremath{-}0.002}
\rfDef{abl.A5.yo.lpips.hi}{+0.004}
\rfDef{abl.A5.yo.lpips.neglo}{0.002}
\rfDef{abl.A5.yo.lpips.verdict}{inconclusive}
\rfDef{abl.A5.yo.lpips.n}{64}
\rfDef{abl.A5.yo.lpips.m}{1}
\rfDef{abl.A5.yo.lpips.abs}{0.110}
\rfDef{abl.F4.b16.psnr.r1abs}{0.0}
\rfDef{abl.F4.b16.psnr.hw}{0.09}
\rfDef{abl.F4.b16.psnr.ci}{[\ensuremath{-}0.08, +0.11]}
\rfDef{abl.F4.b16.psnr.lo}{\ensuremath{-}0.08}
\rfDef{abl.F4.b16.psnr.hi}{+0.11}
\rfDef{abl.F4.b16.psnr.neglo}{0.08}
\rfDef{abl.F4.b16.psnr.verdict}{inconclusive}
\rfDef{abl.F4.b16.psnr.n}{127}
\rfDef{abl.F4.b16.psnr.m}{1}
\rfDef{abl.F4.b16.psnr.abs}{21.98}
\rfDef{abl.F4.b16.ssim.r1abs}{0.0}
\rfDef{abl.F4.b16.ssim.hw}{0.006}
\rfDef{abl.F4.b16.ssim.ci}{[\ensuremath{-}0.005, +0.007]}
\rfDef{abl.F4.b16.ssim.lo}{\ensuremath{-}0.005}
\rfDef{abl.F4.b16.ssim.hi}{+0.007}
\rfDef{abl.F4.b16.ssim.neglo}{0.005}
\rfDef{abl.F4.b16.ssim.verdict}{inconclusive}
\rfDef{abl.F4.b16.ssim.n}{127}
\rfDef{abl.F4.b16.ssim.m}{1}
\rfDef{abl.F4.b16.ssim.abs}{0.689}
\rfDef{abl.F4.b16.lpips.r1abs}{0.0}
\rfDef{abl.F4.b16.lpips.hw}{0.004}
\rfDef{abl.F4.b16.lpips.ci}{[\ensuremath{-}0.004, +0.004]}
\rfDef{abl.F4.b16.lpips.lo}{\ensuremath{-}0.004}
\rfDef{abl.F4.b16.lpips.hi}{+0.004}
\rfDef{abl.F4.b16.lpips.neglo}{0.004}
\rfDef{abl.F4.b16.lpips.verdict}{inconclusive}
\rfDef{abl.F4.b16.lpips.n}{127}
\rfDef{abl.F4.b16.lpips.m}{1}
\rfDef{abl.F4.b16.lpips.abs}{0.266}
\rfDef{abl.U4.b16.psnr.r1abs}{0.0}
\rfDef{abl.U4.b16.psnr.hw}{0.09}
\rfDef{abl.U4.b16.psnr.ci}{[\ensuremath{-}0.13, +0.06]}
\rfDef{abl.U4.b16.psnr.lo}{\ensuremath{-}0.13}
\rfDef{abl.U4.b16.psnr.hi}{+0.06}
\rfDef{abl.U4.b16.psnr.neglo}{0.13}
\rfDef{abl.U4.b16.psnr.verdict}{inconclusive}
\rfDef{abl.U4.b16.psnr.n}{127}
\rfDef{abl.U4.b16.psnr.m}{1}
\rfDef{abl.U4.b16.psnr.abs}{21.93}
\rfDef{abl.U4.b16.ssim.r1abs}{0.0}
\rfDef{abl.U4.b16.ssim.hw}{0.006}
\rfDef{abl.U4.b16.ssim.ci}{[\ensuremath{-}0.007, +0.005]}
\rfDef{abl.U4.b16.ssim.lo}{\ensuremath{-}0.007}
\rfDef{abl.U4.b16.ssim.hi}{+0.005}
\rfDef{abl.U4.b16.ssim.neglo}{0.007}
\rfDef{abl.U4.b16.ssim.verdict}{inconclusive}
\rfDef{abl.U4.b16.ssim.n}{127}
\rfDef{abl.U4.b16.ssim.m}{1}
\rfDef{abl.U4.b16.ssim.abs}{0.687}
\rfDef{abl.U4.b16.lpips.r1abs}{0.0}
\rfDef{abl.U4.b16.lpips.hw}{0.004}
\rfDef{abl.U4.b16.lpips.ci}{[\ensuremath{-}0.002, +0.005]}
\rfDef{abl.U4.b16.lpips.lo}{\ensuremath{-}0.002}
\rfDef{abl.U4.b16.lpips.hi}{+0.005}
\rfDef{abl.U4.b16.lpips.neglo}{0.002}
\rfDef{abl.U4.b16.lpips.verdict}{inconclusive}
\rfDef{abl.U4.b16.lpips.n}{127}
\rfDef{abl.U4.b16.lpips.m}{1}
\rfDef{abl.U4.b16.lpips.abs}{0.267}
\rfDef{abl.U5.b16.psnr.r1abs}{0.0}
\rfDef{abl.U5.b16.psnr.hw}{0.09}
\rfDef{abl.U5.b16.psnr.ci}{[\ensuremath{-}0.08, +0.10]}
\rfDef{abl.U5.b16.psnr.lo}{\ensuremath{-}0.08}
\rfDef{abl.U5.b16.psnr.hi}{+0.10}
\rfDef{abl.U5.b16.psnr.neglo}{0.08}
\rfDef{abl.U5.b16.psnr.verdict}{inconclusive}
\rfDef{abl.U5.b16.psnr.n}{127}
\rfDef{abl.U5.b16.psnr.m}{1}
\rfDef{abl.U5.b16.psnr.abs}{21.98}
\rfDef{abl.U5.b16.ssim.r1abs}{0.0}
\rfDef{abl.U5.b16.ssim.hw}{0.006}
\rfDef{abl.U5.b16.ssim.ci}{[\ensuremath{-}0.005, +0.007]}
\rfDef{abl.U5.b16.ssim.lo}{\ensuremath{-}0.005}
\rfDef{abl.U5.b16.ssim.hi}{+0.007}
\rfDef{abl.U5.b16.ssim.neglo}{0.005}
\rfDef{abl.U5.b16.ssim.verdict}{inconclusive}
\rfDef{abl.U5.b16.ssim.n}{127}
\rfDef{abl.U5.b16.ssim.m}{1}
\rfDef{abl.U5.b16.ssim.abs}{0.689}
\rfDef{abl.U5.b16.lpips.r1abs}{0.0}
\rfDef{abl.U5.b16.lpips.hw}{0.004}
\rfDef{abl.U5.b16.lpips.ci}{[+0.000, +0.007]}
\rfDef{abl.U5.b16.lpips.lo}{+0.000}
\rfDef{abl.U5.b16.lpips.hi}{+0.007}
\rfDef{abl.U5.b16.lpips.neglo}{0.000}
\rfDef{abl.U5.b16.lpips.verdict}{inconclusive}
\rfDef{abl.U5.b16.lpips.n}{127}
\rfDef{abl.U5.b16.lpips.m}{1}
\rfDef{abl.U5.b16.lpips.abs}{0.270}
\rfDef{abl.L1.b16.psnr.r1abs}{0.6}
\rfDef{abl.L1.b16.psnr.hw}{0.10}
\rfDef{abl.L1.b16.psnr.ci}{[\ensuremath{-}0.74, \ensuremath{-}0.54]}
\rfDef{abl.L1.b16.psnr.lo}{\ensuremath{-}0.74}
\rfDef{abl.L1.b16.psnr.hi}{\ensuremath{-}0.54}
\rfDef{abl.L1.b16.psnr.neglo}{0.74}
\rfDef{abl.L1.b16.psnr.verdict}{worse}
\rfDef{abl.L1.b16.psnr.n}{127}
\rfDef{abl.L1.b16.psnr.m}{1}
\rfDef{abl.L1.b16.psnr.abs}{21.33}
\rfDef{abl.L1.b16.ssim.r1abs}{0.0}
\rfDef{abl.L1.b16.ssim.hw}{0.006}
\rfDef{abl.L1.b16.ssim.ci}{[\ensuremath{-}0.042, \ensuremath{-}0.030]}
\rfDef{abl.L1.b16.ssim.lo}{\ensuremath{-}0.042}
\rfDef{abl.L1.b16.ssim.hi}{\ensuremath{-}0.030}
\rfDef{abl.L1.b16.ssim.neglo}{0.042}
\rfDef{abl.L1.b16.ssim.verdict}{worse}
\rfDef{abl.L1.b16.ssim.n}{127}
\rfDef{abl.L1.b16.ssim.m}{1}
\rfDef{abl.L1.b16.ssim.abs}{0.652}
\rfDef{abl.L1.b16.lpips.r1abs}{0.0}
\rfDef{abl.L1.b16.lpips.hw}{0.004}
\rfDef{abl.L1.b16.lpips.ci}{[+0.034, +0.041]}
\rfDef{abl.L1.b16.lpips.lo}{+0.034}
\rfDef{abl.L1.b16.lpips.hi}{+0.041}
\rfDef{abl.L1.b16.lpips.neglo}{\ensuremath{-}0.034}
\rfDef{abl.L1.b16.lpips.verdict}{worse}
\rfDef{abl.L1.b16.lpips.n}{127}
\rfDef{abl.L1.b16.lpips.m}{1}
\rfDef{abl.L1.b16.lpips.abs}{0.303}
\rfDef{abl.L23.b16.psnr.r1abs}{0.2}
\rfDef{abl.L23.b16.psnr.hw}{0.09}
\rfDef{abl.L23.b16.psnr.ci}{[\ensuremath{-}0.34, \ensuremath{-}0.15]}
\rfDef{abl.L23.b16.psnr.lo}{\ensuremath{-}0.34}
\rfDef{abl.L23.b16.psnr.hi}{\ensuremath{-}0.15}
\rfDef{abl.L23.b16.psnr.neglo}{0.34}
\rfDef{abl.L23.b16.psnr.verdict}{worse}
\rfDef{abl.L23.b16.psnr.n}{127}
\rfDef{abl.L23.b16.psnr.m}{1}
\rfDef{abl.L23.b16.psnr.abs}{21.73}
\rfDef{abl.L23.b16.ssim.r1abs}{0.0}
\rfDef{abl.L23.b16.ssim.hw}{0.006}
\rfDef{abl.L23.b16.ssim.ci}{[\ensuremath{-}0.020, \ensuremath{-}0.008]}
\rfDef{abl.L23.b16.ssim.lo}{\ensuremath{-}0.020}
\rfDef{abl.L23.b16.ssim.hi}{\ensuremath{-}0.008}
\rfDef{abl.L23.b16.ssim.neglo}{0.020}
\rfDef{abl.L23.b16.ssim.verdict}{worse}
\rfDef{abl.L23.b16.ssim.n}{127}
\rfDef{abl.L23.b16.ssim.m}{1}
\rfDef{abl.L23.b16.ssim.abs}{0.674}
\rfDef{abl.L23.b16.lpips.r1abs}{0.0}
\rfDef{abl.L23.b16.lpips.hw}{0.004}
\rfDef{abl.L23.b16.lpips.ci}{[+0.016, +0.023]}
\rfDef{abl.L23.b16.lpips.lo}{+0.016}
\rfDef{abl.L23.b16.lpips.hi}{+0.023}
\rfDef{abl.L23.b16.lpips.neglo}{\ensuremath{-}0.016}
\rfDef{abl.L23.b16.lpips.verdict}{worse}
\rfDef{abl.L23.b16.lpips.n}{127}
\rfDef{abl.L23.b16.lpips.m}{1}
\rfDef{abl.L23.b16.lpips.abs}{0.285}
\rfDef{abl.A6.b16.psnr.r1abs}{0.0}
\rfDef{abl.A6.b16.psnr.hw}{0.09}
\rfDef{abl.A6.b16.psnr.ci}{[\ensuremath{-}0.05, +0.14]}
\rfDef{abl.A6.b16.psnr.lo}{\ensuremath{-}0.05}
\rfDef{abl.A6.b16.psnr.hi}{+0.14}
\rfDef{abl.A6.b16.psnr.neglo}{0.05}
\rfDef{abl.A6.b16.psnr.verdict}{inconclusive}
\rfDef{abl.A6.b16.psnr.n}{127}
\rfDef{abl.A6.b16.psnr.m}{1}
\rfDef{abl.A6.b16.psnr.abs}{22.01}
\rfDef{abl.A6.b16.ssim.r1abs}{0.0}
\rfDef{abl.A6.b16.ssim.hw}{0.006}
\rfDef{abl.A6.b16.ssim.ci}{[\ensuremath{-}0.003, +0.009]}
\rfDef{abl.A6.b16.ssim.lo}{\ensuremath{-}0.003}
\rfDef{abl.A6.b16.ssim.hi}{+0.009}
\rfDef{abl.A6.b16.ssim.neglo}{0.003}
\rfDef{abl.A6.b16.ssim.verdict}{inconclusive}
\rfDef{abl.A6.b16.ssim.n}{127}
\rfDef{abl.A6.b16.ssim.m}{1}
\rfDef{abl.A6.b16.ssim.abs}{0.691}
\rfDef{abl.A6.b16.lpips.r1abs}{0.0}
\rfDef{abl.A6.b16.lpips.hw}{0.004}
\rfDef{abl.A6.b16.lpips.ci}{[\ensuremath{-}0.005, +0.002]}
\rfDef{abl.A6.b16.lpips.lo}{\ensuremath{-}0.005}
\rfDef{abl.A6.b16.lpips.hi}{+0.002}
\rfDef{abl.A6.b16.lpips.neglo}{0.005}
\rfDef{abl.A6.b16.lpips.verdict}{inconclusive}
\rfDef{abl.A6.b16.lpips.n}{127}
\rfDef{abl.A6.b16.lpips.m}{1}
\rfDef{abl.A6.b16.lpips.abs}{0.264}
\rfDef{abl.M1.b16.psnr.r1abs}{0.1}
\rfDef{abl.M1.b16.psnr.hw}{0.09}
\rfDef{abl.M1.b16.psnr.ci}{[\ensuremath{-}0.19, +0.00]}
\rfDef{abl.M1.b16.psnr.lo}{\ensuremath{-}0.19}
\rfDef{abl.M1.b16.psnr.hi}{+0.00}
\rfDef{abl.M1.b16.psnr.neglo}{0.19}
\rfDef{abl.M1.b16.psnr.verdict}{worse}
\rfDef{abl.M1.b16.psnr.n}{127}
\rfDef{abl.M1.b16.psnr.m}{1}
\rfDef{abl.M1.b16.psnr.abs}{21.87}
\rfDef{abl.M1.b16.ssim.r1abs}{0.0}
\rfDef{abl.M1.b16.ssim.hw}{0.006}
\rfDef{abl.M1.b16.ssim.ci}{[\ensuremath{-}0.008, +0.004]}
\rfDef{abl.M1.b16.ssim.lo}{\ensuremath{-}0.008}
\rfDef{abl.M1.b16.ssim.hi}{+0.004}
\rfDef{abl.M1.b16.ssim.neglo}{0.008}
\rfDef{abl.M1.b16.ssim.verdict}{inconclusive}
\rfDef{abl.M1.b16.ssim.n}{127}
\rfDef{abl.M1.b16.ssim.m}{1}
\rfDef{abl.M1.b16.ssim.abs}{0.686}
\rfDef{abl.M1.b16.lpips.r1abs}{0.0}
\rfDef{abl.M1.b16.lpips.hw}{0.004}
\rfDef{abl.M1.b16.lpips.ci}{[+0.004, +0.012]}
\rfDef{abl.M1.b16.lpips.lo}{+0.004}
\rfDef{abl.M1.b16.lpips.hi}{+0.012}
\rfDef{abl.M1.b16.lpips.neglo}{\ensuremath{-}0.004}
\rfDef{abl.M1.b16.lpips.verdict}{worse}
\rfDef{abl.M1.b16.lpips.n}{127}
\rfDef{abl.M1.b16.lpips.m}{1}
\rfDef{abl.M1.b16.lpips.abs}{0.274}
\rfDef{abl.M2.b16.psnr.r1abs}{0.0}
\rfDef{abl.M2.b16.psnr.hw}{0.09}
\rfDef{abl.M2.b16.psnr.ci}{[\ensuremath{-}0.10, +0.09]}
\rfDef{abl.M2.b16.psnr.lo}{\ensuremath{-}0.10}
\rfDef{abl.M2.b16.psnr.hi}{+0.09}
\rfDef{abl.M2.b16.psnr.neglo}{0.10}
\rfDef{abl.M2.b16.psnr.verdict}{inconclusive}
\rfDef{abl.M2.b16.psnr.n}{127}
\rfDef{abl.M2.b16.psnr.m}{1}
\rfDef{abl.M2.b16.psnr.abs}{21.96}
\rfDef{abl.M2.b16.ssim.r1abs}{0.0}
\rfDef{abl.M2.b16.ssim.hw}{0.006}
\rfDef{abl.M2.b16.ssim.ci}{[\ensuremath{-}0.007, +0.005]}
\rfDef{abl.M2.b16.ssim.lo}{\ensuremath{-}0.007}
\rfDef{abl.M2.b16.ssim.hi}{+0.005}
\rfDef{abl.M2.b16.ssim.neglo}{0.007}
\rfDef{abl.M2.b16.ssim.verdict}{inconclusive}
\rfDef{abl.M2.b16.ssim.n}{127}
\rfDef{abl.M2.b16.ssim.m}{1}
\rfDef{abl.M2.b16.ssim.abs}{0.688}
\rfDef{abl.M2.b16.lpips.r1abs}{0.0}
\rfDef{abl.M2.b16.lpips.hw}{0.004}
\rfDef{abl.M2.b16.lpips.ci}{[\ensuremath{-}0.003, +0.005]}
\rfDef{abl.M2.b16.lpips.lo}{\ensuremath{-}0.003}
\rfDef{abl.M2.b16.lpips.hi}{+0.005}
\rfDef{abl.M2.b16.lpips.neglo}{0.003}
\rfDef{abl.M2.b16.lpips.verdict}{inconclusive}
\rfDef{abl.M2.b16.lpips.n}{127}
\rfDef{abl.M2.b16.lpips.m}{1}
\rfDef{abl.M2.b16.lpips.abs}{0.267}
\rfDef{abl.A8.b16.psnr.r1abs}{0.0}
\rfDef{abl.A8.b16.psnr.hw}{0.09}
\rfDef{abl.A8.b16.psnr.ci}{[\ensuremath{-}0.07, +0.12]}
\rfDef{abl.A8.b16.psnr.lo}{\ensuremath{-}0.07}
\rfDef{abl.A8.b16.psnr.hi}{+0.12}
\rfDef{abl.A8.b16.psnr.neglo}{0.07}
\rfDef{abl.A8.b16.psnr.verdict}{inconclusive}
\rfDef{abl.A8.b16.psnr.n}{127}
\rfDef{abl.A8.b16.psnr.m}{1}
\rfDef{abl.A8.b16.psnr.abs}{21.99}
\rfDef{abl.A8.b16.ssim.r1abs}{0.0}
\rfDef{abl.A8.b16.ssim.hw}{0.006}
\rfDef{abl.A8.b16.ssim.ci}{[\ensuremath{-}0.004, +0.008]}
\rfDef{abl.A8.b16.ssim.lo}{\ensuremath{-}0.004}
\rfDef{abl.A8.b16.ssim.hi}{+0.008}
\rfDef{abl.A8.b16.ssim.neglo}{0.004}
\rfDef{abl.A8.b16.ssim.verdict}{inconclusive}
\rfDef{abl.A8.b16.ssim.n}{127}
\rfDef{abl.A8.b16.ssim.m}{1}
\rfDef{abl.A8.b16.ssim.abs}{0.690}
\rfDef{abl.A8.b16.lpips.r1abs}{0.0}
\rfDef{abl.A8.b16.lpips.hw}{0.004}
\rfDef{abl.A8.b16.lpips.ci}{[\ensuremath{-}0.005, +0.003]}
\rfDef{abl.A8.b16.lpips.lo}{\ensuremath{-}0.005}
\rfDef{abl.A8.b16.lpips.hi}{+0.003}
\rfDef{abl.A8.b16.lpips.neglo}{0.005}
\rfDef{abl.A8.b16.lpips.verdict}{inconclusive}
\rfDef{abl.A8.b16.lpips.n}{127}
\rfDef{abl.A8.b16.lpips.m}{1}
\rfDef{abl.A8.b16.lpips.abs}{0.265}
\rfDef{abl.T1.b16.psnr.r1abs}{0.5}
\rfDef{abl.T1.b16.psnr.hw}{0.10}
\rfDef{abl.T1.b16.psnr.ci}{[\ensuremath{-}0.62, \ensuremath{-}0.41]}
\rfDef{abl.T1.b16.psnr.lo}{\ensuremath{-}0.62}
\rfDef{abl.T1.b16.psnr.hi}{\ensuremath{-}0.41}
\rfDef{abl.T1.b16.psnr.neglo}{0.62}
\rfDef{abl.T1.b16.psnr.verdict}{worse}
\rfDef{abl.T1.b16.psnr.n}{127}
\rfDef{abl.T1.b16.psnr.m}{1}
\rfDef{abl.T1.b16.psnr.abs}{21.45}
\rfDef{abl.T1.b16.ssim.r1abs}{0.0}
\rfDef{abl.T1.b16.ssim.hw}{0.006}
\rfDef{abl.T1.b16.ssim.ci}{[\ensuremath{-}0.034, \ensuremath{-}0.022]}
\rfDef{abl.T1.b16.ssim.lo}{\ensuremath{-}0.034}
\rfDef{abl.T1.b16.ssim.hi}{\ensuremath{-}0.022}
\rfDef{abl.T1.b16.ssim.neglo}{0.034}
\rfDef{abl.T1.b16.ssim.verdict}{worse}
\rfDef{abl.T1.b16.ssim.n}{127}
\rfDef{abl.T1.b16.ssim.m}{1}
\rfDef{abl.T1.b16.ssim.abs}{0.660}
\rfDef{abl.T1.b16.lpips.r1abs}{0.0}
\rfDef{abl.T1.b16.lpips.hw}{0.004}
\rfDef{abl.T1.b16.lpips.ci}{[+0.030, +0.038]}
\rfDef{abl.T1.b16.lpips.lo}{+0.030}
\rfDef{abl.T1.b16.lpips.hi}{+0.038}
\rfDef{abl.T1.b16.lpips.neglo}{\ensuremath{-}0.030}
\rfDef{abl.T1.b16.lpips.verdict}{worse}
\rfDef{abl.T1.b16.lpips.n}{127}
\rfDef{abl.T1.b16.lpips.m}{1}
\rfDef{abl.T1.b16.lpips.abs}{0.300}
\rfDef{abl.T4.b16.psnr.r1abs}{0.0}
\rfDef{abl.T4.b16.psnr.hw}{0.09}
\rfDef{abl.T4.b16.psnr.ci}{[\ensuremath{-}0.09, +0.10]}
\rfDef{abl.T4.b16.psnr.lo}{\ensuremath{-}0.09}
\rfDef{abl.T4.b16.psnr.hi}{+0.10}
\rfDef{abl.T4.b16.psnr.neglo}{0.09}
\rfDef{abl.T4.b16.psnr.verdict}{inconclusive}
\rfDef{abl.T4.b16.psnr.n}{127}
\rfDef{abl.T4.b16.psnr.m}{1}
\rfDef{abl.T4.b16.psnr.abs}{21.98}
\rfDef{abl.T4.b16.ssim.r1abs}{0.0}
\rfDef{abl.T4.b16.ssim.hw}{0.006}
\rfDef{abl.T4.b16.ssim.ci}{[\ensuremath{-}0.005, +0.007]}
\rfDef{abl.T4.b16.ssim.lo}{\ensuremath{-}0.005}
\rfDef{abl.T4.b16.ssim.hi}{+0.007}
\rfDef{abl.T4.b16.ssim.neglo}{0.005}
\rfDef{abl.T4.b16.ssim.verdict}{inconclusive}
\rfDef{abl.T4.b16.ssim.n}{127}
\rfDef{abl.T4.b16.ssim.m}{1}
\rfDef{abl.T4.b16.ssim.abs}{0.689}
\rfDef{abl.T4.b16.lpips.r1abs}{0.0}
\rfDef{abl.T4.b16.lpips.hw}{0.004}
\rfDef{abl.T4.b16.lpips.ci}{[\ensuremath{-}0.004, +0.003]}
\rfDef{abl.T4.b16.lpips.lo}{\ensuremath{-}0.004}
\rfDef{abl.T4.b16.lpips.hi}{+0.003}
\rfDef{abl.T4.b16.lpips.neglo}{0.004}
\rfDef{abl.T4.b16.lpips.verdict}{inconclusive}
\rfDef{abl.T4.b16.lpips.n}{127}
\rfDef{abl.T4.b16.lpips.m}{1}
\rfDef{abl.T4.b16.lpips.abs}{0.265}
\rfDef{abl.C3.b16.psnr.r1abs}{0.2}
\rfDef{abl.C3.b16.psnr.hw}{0.10}
\rfDef{abl.C3.b16.psnr.ci}{[+0.10, +0.29]}
\rfDef{abl.C3.b16.psnr.lo}{+0.10}
\rfDef{abl.C3.b16.psnr.hi}{+0.29}
\rfDef{abl.C3.b16.psnr.neglo}{\ensuremath{-}0.10}
\rfDef{abl.C3.b16.psnr.verdict}{better}
\rfDef{abl.C3.b16.psnr.n}{127}
\rfDef{abl.C3.b16.psnr.m}{1}
\rfDef{abl.C3.b16.psnr.abs}{22.73}
\rfDef{abl.C3.b16.ssim.r1abs}{0.0}
\rfDef{abl.C3.b16.ssim.hw}{0.006}
\rfDef{abl.C3.b16.ssim.ci}{[+0.004, +0.016]}
\rfDef{abl.C3.b16.ssim.lo}{+0.004}
\rfDef{abl.C3.b16.ssim.hi}{+0.016}
\rfDef{abl.C3.b16.ssim.neglo}{\ensuremath{-}0.004}
\rfDef{abl.C3.b16.ssim.verdict}{better}
\rfDef{abl.C3.b16.ssim.n}{127}
\rfDef{abl.C3.b16.ssim.m}{1}
\rfDef{abl.C3.b16.ssim.abs}{0.730}
\rfDef{abl.C3.b16.lpips.r1abs}{0.0}
\rfDef{abl.C3.b16.lpips.hw}{0.004}
\rfDef{abl.C3.b16.lpips.ci}{[\ensuremath{-}0.014, \ensuremath{-}0.007]}
\rfDef{abl.C3.b16.lpips.lo}{\ensuremath{-}0.014}
\rfDef{abl.C3.b16.lpips.hi}{\ensuremath{-}0.007}
\rfDef{abl.C3.b16.lpips.neglo}{0.014}
\rfDef{abl.C3.b16.lpips.verdict}{better}
\rfDef{abl.C3.b16.lpips.n}{127}
\rfDef{abl.C3.b16.lpips.m}{1}
\rfDef{abl.C3.b16.lpips.abs}{0.221}
\rfDef{abl.C4.b16.psnr.r1abs}{0.1}
\rfDef{abl.C4.b16.psnr.hw}{0.10}
\rfDef{abl.C4.b16.psnr.ci}{[+0.00, +0.20]}
\rfDef{abl.C4.b16.psnr.lo}{+0.00}
\rfDef{abl.C4.b16.psnr.hi}{+0.20}
\rfDef{abl.C4.b16.psnr.neglo}{0.00}
\rfDef{abl.C4.b16.psnr.verdict}{better}
\rfDef{abl.C4.b16.psnr.n}{127}
\rfDef{abl.C4.b16.psnr.m}{1}
\rfDef{abl.C4.b16.psnr.abs}{22.64}
\rfDef{abl.C4.b16.ssim.r1abs}{0.0}
\rfDef{abl.C4.b16.ssim.hw}{0.006}
\rfDef{abl.C4.b16.ssim.ci}{[\ensuremath{-}0.002, +0.010]}
\rfDef{abl.C4.b16.ssim.lo}{\ensuremath{-}0.002}
\rfDef{abl.C4.b16.ssim.hi}{+0.010}
\rfDef{abl.C4.b16.ssim.neglo}{0.002}
\rfDef{abl.C4.b16.ssim.verdict}{inconclusive}
\rfDef{abl.C4.b16.ssim.n}{127}
\rfDef{abl.C4.b16.ssim.m}{1}
\rfDef{abl.C4.b16.ssim.abs}{0.724}
\rfDef{abl.C4.b16.lpips.r1abs}{0.0}
\rfDef{abl.C4.b16.lpips.hw}{0.004}
\rfDef{abl.C4.b16.lpips.ci}{[\ensuremath{-}0.006, +0.002]}
\rfDef{abl.C4.b16.lpips.lo}{\ensuremath{-}0.006}
\rfDef{abl.C4.b16.lpips.hi}{+0.002}
\rfDef{abl.C4.b16.lpips.neglo}{0.006}
\rfDef{abl.C4.b16.lpips.verdict}{inconclusive}
\rfDef{abl.C4.b16.lpips.n}{127}
\rfDef{abl.C4.b16.lpips.m}{1}
\rfDef{abl.C4.b16.lpips.abs}{0.229}
\rfDef{abl.C5.b16.psnr.r1abs}{0.0}
\rfDef{abl.C5.b16.psnr.hw}{0.10}
\rfDef{abl.C5.b16.psnr.ci}{[\ensuremath{-}0.09, +0.11]}
\rfDef{abl.C5.b16.psnr.lo}{\ensuremath{-}0.09}
\rfDef{abl.C5.b16.psnr.hi}{+0.11}
\rfDef{abl.C5.b16.psnr.neglo}{0.09}
\rfDef{abl.C5.b16.psnr.verdict}{inconclusive}
\rfDef{abl.C5.b16.psnr.n}{127}
\rfDef{abl.C5.b16.psnr.m}{1}
\rfDef{abl.C5.b16.psnr.abs}{22.55}
\rfDef{abl.C5.b16.ssim.r1abs}{0.0}
\rfDef{abl.C5.b16.ssim.hw}{0.006}
\rfDef{abl.C5.b16.ssim.ci}{[\ensuremath{-}0.006, +0.006]}
\rfDef{abl.C5.b16.ssim.lo}{\ensuremath{-}0.006}
\rfDef{abl.C5.b16.ssim.hi}{+0.006}
\rfDef{abl.C5.b16.ssim.neglo}{0.006}
\rfDef{abl.C5.b16.ssim.verdict}{inconclusive}
\rfDef{abl.C5.b16.ssim.n}{127}
\rfDef{abl.C5.b16.ssim.m}{1}
\rfDef{abl.C5.b16.ssim.abs}{0.720}
\rfDef{abl.C5.b16.lpips.r1abs}{0.0}
\rfDef{abl.C5.b16.lpips.hw}{0.004}
\rfDef{abl.C5.b16.lpips.ci}{[\ensuremath{-}0.001, +0.007]}
\rfDef{abl.C5.b16.lpips.lo}{\ensuremath{-}0.001}
\rfDef{abl.C5.b16.lpips.hi}{+0.007}
\rfDef{abl.C5.b16.lpips.neglo}{0.001}
\rfDef{abl.C5.b16.lpips.verdict}{inconclusive}
\rfDef{abl.C5.b16.lpips.n}{127}
\rfDef{abl.C5.b16.lpips.m}{1}
\rfDef{abl.C5.b16.lpips.abs}{0.234}
\rfDef{abl.C6.b16.psnr.r1abs}{0.1}
\rfDef{abl.C6.b16.psnr.hw}{0.10}
\rfDef{abl.C6.b16.psnr.ci}{[\ensuremath{-}0.22, \ensuremath{-}0.02]}
\rfDef{abl.C6.b16.psnr.lo}{\ensuremath{-}0.22}
\rfDef{abl.C6.b16.psnr.hi}{\ensuremath{-}0.02}
\rfDef{abl.C6.b16.psnr.neglo}{0.22}
\rfDef{abl.C6.b16.psnr.verdict}{worse}
\rfDef{abl.C6.b16.psnr.n}{127}
\rfDef{abl.C6.b16.psnr.m}{1}
\rfDef{abl.C6.b16.psnr.abs}{22.41}
\rfDef{abl.C6.b16.ssim.r1abs}{0.0}
\rfDef{abl.C6.b16.ssim.hw}{0.006}
\rfDef{abl.C6.b16.ssim.ci}{[\ensuremath{-}0.015, \ensuremath{-}0.003]}
\rfDef{abl.C6.b16.ssim.lo}{\ensuremath{-}0.015}
\rfDef{abl.C6.b16.ssim.hi}{\ensuremath{-}0.003}
\rfDef{abl.C6.b16.ssim.neglo}{0.015}
\rfDef{abl.C6.b16.ssim.verdict}{worse}
\rfDef{abl.C6.b16.ssim.n}{127}
\rfDef{abl.C6.b16.ssim.m}{1}
\rfDef{abl.C6.b16.ssim.abs}{0.710}
\rfDef{abl.C6.b16.lpips.r1abs}{0.0}
\rfDef{abl.C6.b16.lpips.hw}{0.004}
\rfDef{abl.C6.b16.lpips.ci}{[+0.008, +0.015]}
\rfDef{abl.C6.b16.lpips.lo}{+0.008}
\rfDef{abl.C6.b16.lpips.hi}{+0.015}
\rfDef{abl.C6.b16.lpips.neglo}{\ensuremath{-}0.008}
\rfDef{abl.C6.b16.lpips.verdict}{worse}
\rfDef{abl.C6.b16.lpips.n}{127}
\rfDef{abl.C6.b16.lpips.m}{1}
\rfDef{abl.C6.b16.lpips.abs}{0.242}
\rfDef{abl.A9.b16.vsinput}{+2.25}
\rfDef{abl.A9.b16.vsinput.hw}{0.14}
\rfDef{abl.A9.b16.allworse}{no}
\rfDef{abl.A9.b16.nworse}{95/127}
\rfDef{abl.A5.b16.vsinput}{+2.26}
\rfDef{abl.A5.b16.vsinput.hw}{0.15}
\rfDef{abl.A5.b16.allworse}{no}
\rfDef{abl.A5.b16.nworse}{95/127}
\rfDef{abl.A5.b16ref.vsinput}{+2.41}
\rfDef{abl.A5.b16ref.vsinput.hw}{0.15}
\rfDef{abl.A5.b16ref.allworse}{no}
\rfDef{abl.A5.b16ref.nworse}{95/127}
\rfDef{abl.A5.rs.vsinput}{+1.84}
\rfDef{abl.A5.rs.vsinput.hw}{0.13}
\rfDef{abl.A5.rs.allworse}{no}
\rfDef{abl.A5.rs.nworse}{3/64}
\rfDef{abl.A5.yo.vsinput}{+2.32}
\rfDef{abl.A5.yo.vsinput.hw}{0.24}
\rfDef{abl.A5.yo.allworse}{no}
\rfDef{abl.A5.yo.nworse}{47/64}
\rfDef{abl.F4.b16.vsinput}{+2.29}
\rfDef{abl.F4.b16.vsinput.hw}{0.15}
\rfDef{abl.F4.b16.allworse}{no}
\rfDef{abl.F4.b16.nworse}{49/127}
\rfDef{abl.U4.b16.vsinput}{+2.24}
\rfDef{abl.U4.b16.vsinput.hw}{0.14}
\rfDef{abl.U4.b16.allworse}{no}
\rfDef{abl.U4.b16.nworse}{98/127}
\rfDef{abl.U5.b16.vsinput}{+2.29}
\rfDef{abl.U5.b16.vsinput.hw}{0.15}
\rfDef{abl.U5.b16.allworse}{no}
\rfDef{abl.U5.b16.nworse}{53/127}
\rfDef{abl.L1.b16.vsinput}{+1.64}
\rfDef{abl.L1.b16.vsinput.hw}{0.10}
\rfDef{abl.L1.b16.allworse}{no}
\rfDef{abl.L1.b16.nworse}{126/127}
\rfDef{abl.L23.b16.vsinput}{+2.03}
\rfDef{abl.L23.b16.vsinput.hw}{0.13}
\rfDef{abl.L23.b16.allworse}{no}
\rfDef{abl.L23.b16.nworse}{124/127}
\rfDef{abl.A6.b16.vsinput}{+2.32}
\rfDef{abl.A6.b16.vsinput.hw}{0.15}
\rfDef{abl.A6.b16.allworse}{no}
\rfDef{abl.A6.b16.nworse}{23/127}
\rfDef{abl.M1.b16.vsinput}{+2.18}
\rfDef{abl.M1.b16.vsinput.hw}{0.13}
\rfDef{abl.M1.b16.allworse}{no}
\rfDef{abl.M1.b16.nworse}{103/127}
\rfDef{abl.M2.b16.vsinput}{+2.27}
\rfDef{abl.M2.b16.vsinput.hw}{0.15}
\rfDef{abl.M2.b16.allworse}{no}
\rfDef{abl.M2.b16.nworse}{81/127}
\rfDef{abl.A8.b16.vsinput}{+2.30}
\rfDef{abl.A8.b16.vsinput.hw}{0.15}
\rfDef{abl.A8.b16.allworse}{no}
\rfDef{abl.A8.b16.nworse}{29/127}
\rfDef{abl.T1.b16.vsinput}{+1.76}
\rfDef{abl.T1.b16.vsinput.hw}{0.11}
\rfDef{abl.T1.b16.allworse}{yes}
\rfDef{abl.T1.b16.nworse}{127/127}
\rfDef{abl.T4.b16.vsinput}{+2.29}
\rfDef{abl.T4.b16.vsinput.hw}{0.15}
\rfDef{abl.T4.b16.allworse}{no}
\rfDef{abl.T4.b16.nworse}{48/127}
\rfDef{abl.C3.b16.vsinput}{+3.04}
\rfDef{abl.C3.b16.vsinput.hw}{0.20}
\rfDef{abl.C3.b16.allworse}{no}
\rfDef{abl.C3.b16.nworse}{14/127}
\rfDef{abl.C4.b16.vsinput}{+2.94}
\rfDef{abl.C4.b16.vsinput.hw}{0.20}
\rfDef{abl.C4.b16.allworse}{no}
\rfDef{abl.C4.b16.nworse}{53/127}
\rfDef{abl.C5.b16.vsinput}{+2.85}
\rfDef{abl.C5.b16.vsinput.hw}{0.19}
\rfDef{abl.C5.b16.allworse}{no}
\rfDef{abl.C5.b16.nworse}{81/127}
\rfDef{abl.C6.b16.vsinput}{+2.72}
\rfDef{abl.C6.b16.vsinput.hw}{0.19}
\rfDef{abl.C6.b16.allworse}{no}
\rfDef{abl.C6.b16.nworse}{106/127}
\rfDef{abl.gen.date}{2026-10-20 01:17}
\rfDef{ablmain.A1.b16.psnr.gap}{1.96}
\rfDef{ablmain.A1.b16.lpips.gap}{0.112}
\rfDef{ablmain.F6.b16.psnr.gap}{1.46}
\rfDef{ablmain.F6.b16.lpips.gap}{0.084}
\rfDef{ablmain.F1.b16.psnr.gap}{0.01}
\rfDef{ablmain.F1.b16.lpips.gap}{0.043}
\rfDef{ablmain.F5.b16.psnr.gap}{0.37}
\rfDef{ablmain.F5.b16.lpips.gap}{0.020}
\rfDef{ablmain.A7.b16.psnr.gap}{0.00}
\rfDef{ablmain.A7.b16.lpips.gap}{0.000}
\rfDef{ablmain.P1.b16.psnr.gap}{1.37}
\rfDef{ablmain.P1.b16.lpips.gap}{0.079}
\rfDef{ablmain.M1.b16.psnr.gap}{0.10}
\rfDef{ablmain.M1.b16.lpips.gap}{0.008}
\rfDef{ablmain.T1.b16.psnr.gap}{0.52}
\rfDef{ablmain.T1.b16.lpips.gap}{0.034}
\rfDef{ablmain.T2.b16.psnr.gap}{0.01}
\rfDef{ablmain.T2.b16.lpips.gap}{0.001}
\rfDef{ablmain.A2.b16.psnr.gap}{0.00}
\rfDef{ablmain.A2.b16.lpips.gap}{0.001}
\rfDef{ablmain.A5.b16.psnr.gap}{0.02}
\rfDef{ablmain.A5.b16.lpips.gap}{0.001}
\rfDef{ablmain.A4.b16.psnr.gap}{0.06}
\rfDef{ablmain.A4.b16.lpips.gap}{0.002}
\rfDef{ablmain.A1.rs.psnr.gap}{2.42}
\rfDef{ablmain.A1.rs.lpips.gap}{0.050}
\rfDef{ablmain.F6.rs.psnr.gap}{1.88}
\rfDef{ablmain.F6.rs.lpips.gap}{0.032}
\rfDef{ablmain.F1.rs.psnr.gap}{0.07}
\rfDef{ablmain.F1.rs.lpips.gap}{0.033}
\rfDef{ablmain.F5.rs.psnr.gap}{0.34}
\rfDef{ablmain.F5.rs.lpips.gap}{0.005}
\rfDef{ablmain.A7.rs.psnr.gap}{0.60}
\rfDef{ablmain.A7.rs.lpips.gap}{0.010}
\rfDef{ablmain.P1.rs.psnr.gap}{1.67}
\rfDef{ablmain.P1.rs.lpips.gap}{0.027}
\rfDef{ablmain.M1.rs.psnr.gap}{0.54}
\rfDef{ablmain.M1.rs.lpips.gap}{0.015}
\rfDef{ablmain.T1.rs.psnr.gap}{2.14}
\rfDef{ablmain.T1.rs.lpips.gap}{0.058}
\rfDef{ablmain.T2.rs.psnr.gap}{0.07}
\rfDef{ablmain.T2.rs.lpips.gap}{0.001}
\rfDef{ablmain.A2.rs.psnr.gap}{0.18}
\rfDef{ablmain.A2.rs.lpips.gap}{0.002}
\rfDef{ablmain.A5.rs.psnr.gap}{0.19}
\rfDef{ablmain.A5.rs.lpips.gap}{0.002}
\rfDef{ablmain.A4.rs.psnr.gap}{0.19}
\rfDef{ablmain.A4.rs.lpips.gap}{0.001}
\rfDef{ablmain.A1.yo.psnr.gap}{2.75}
\rfDef{ablmain.A1.yo.lpips.gap}{0.044}
\rfDef{ablmain.F6.yo.psnr.gap}{2.41}
\rfDef{ablmain.F6.yo.lpips.gap}{0.041}
\rfDef{ablmain.F1.yo.psnr.gap}{0.10}
\rfDef{ablmain.F1.yo.lpips.gap}{0.019}
\rfDef{ablmain.F5.yo.psnr.gap}{0.27}
\rfDef{ablmain.F5.yo.lpips.gap}{0.002}
\rfDef{ablmain.A7.yo.psnr.gap}{0.50}
\rfDef{ablmain.A7.yo.lpips.gap}{0.010}
\rfDef{ablmain.P1.yo.psnr.gap}{2.40}
\rfDef{ablmain.P1.yo.lpips.gap}{0.042}
\rfDef{ablmain.M1.yo.psnr.gap}{0.60}
\rfDef{ablmain.M1.yo.lpips.gap}{0.016}
\rfDef{ablmain.T1.yo.psnr.gap}{1.23}
\rfDef{ablmain.T1.yo.lpips.gap}{0.036}
\rfDef{ablmain.T2.yo.psnr.gap}{0.05}
\rfDef{ablmain.T2.yo.lpips.gap}{0.002}
\rfDef{ablmain.A2.yo.psnr.gap}{0.07}
\rfDef{ablmain.A2.yo.lpips.gap}{0.001}
\rfDef{ablmain.A5.yo.psnr.gap}{0.09}
\rfDef{ablmain.A5.yo.lpips.gap}{0.001}
\rfDef{ablmain.A4.yo.psnr.gap}{0.08}
\rfDef{ablmain.A4.yo.lpips.gap}{0.002}
\rfDef{tg4.n}{140}
\rfDef{tg4.gain}{+1.82}
\rfDef{tg4.vs.post1000}{+0.44}
\rfDef{tg4.init.psnr}{22.79}
\rfDef{tg4.init.ssim}{0.732}
\rfDef{tg4.init.lpips}{0.331}
\rfDef{tg4.ours.psnr}{24.60}
\rfDef{tg4.ours.ssim}{0.791}
\rfDef{tg4.ours.lpips}{0.196}
\rfDef{tg4.post1000.psnr}{24.16}
\rfDef{tg4.post1000.ssim}{0.770}
\rfDef{tg4.post1000.lpips}{0.208}

%% file: tables/review_numbers.tex
\rfDef{review.any.aligned.gain}{1.66}
\rfDef{review.any.aligned.n}{64}
\rfDef{review.any.gain}{0.63}
\rfDef{review.any.init}{18.32}
\rfDef{review.any.n}{128}
\rfDef{review.any.ours}{18.95}
\rfDef{review.fast.lpips}{0.00015}
\rfDef{review.fast.n}{127}
\rfDef{review.fast.psnr}{0.0011}
\rfDef{review.fast.psnr.hw}{0.0046}
\rfDef{review.fast16.s}{0.422}
\rfDef{review.fast64.s}{0.745}
\rfDef{review.fastrs.s}{0.397}
\rfDef{review.re8.gain}{2.45}
\rfDef{review.re8.init}{26.08}
\rfDef{review.re8.n}{412}
\rfDef{review.re8.ours}{28.54}
\rfDef{review.re8.own}{27.93}
\rfDef{review.re8.vsown}{0.61}
\rfDef{review.y12.ctxup}{15}
\rfDef{review.y12.k12.delta}{-0.29}
\rfDef{review.y12.k12.hi}{0.14}
\rfDef{review.y12.k12.lo}{-0.72}
\rfDef{review.y12.k16.delta}{-0.76}
\rfDef{review.y12.k16.hi}{-0.33}
\rfDef{review.y12.k16.lo}{-1.18}

%% file: tables/final_numbers.tex
\rfDef{final.pipe16.lager.lpips}{0.137}
\rfDef{final.pipe16.lager.psnr}{26.34}
\rfDef{final.pipe16.lager.ssim}{0.824}
\rfDef{final.pipe16.native.lpips}{0.156}
\rfDef{final.pipe16.native.psnr}{26.48}
\rfDef{final.pipe16.native.ssim}{0.846}
\rfDef{final.pipe16.ours.lpips}{0.118}
\rfDef{final.pipe16.ours.psnr}{27.99}
\rfDef{final.pipe16.ours.ssim}{0.873}
\rfDef{final.pipe16.vslager.lpips}{-0.0188}
\rfDef{final.pipe16.vslager.lpips.ci}{[-0.022, -0.015]}
\rfDef{final.pipe16.vslager.lpips.wins}{118}
\rfDef{final.pipe16.vslager.psnr}{+1.644}
\rfDef{final.pipe16.vslager.psnr.ci}{[+1.392, +1.896]}
\rfDef{final.pipe16.vslager.psnr.wins}{125}
\rfDef{final.pipe16.vslager.ssim}{+0.0492}
\rfDef{final.pipe16.vslager.ssim.ci}{[+0.043, +0.056]}
\rfDef{final.pipe16.vslager.ssim.wins}{135}
\rfDef{final.pipe16.vsnative.lpips}{-0.0379}
\rfDef{final.pipe16.vsnative.lpips.ci}{[-0.041, -0.035]}
\rfDef{final.pipe16.vsnative.lpips.wins}{140}
\rfDef{final.pipe16.vsnative.psnr}{+1.510}
\rfDef{final.pipe16.vsnative.psnr.ci}{[+1.366, +1.654]}
\rfDef{final.pipe16.vsnative.psnr.wins}{140}
\rfDef{final.pipe16.vsnative.ssim}{+0.0268}
\rfDef{final.pipe16.vsnative.ssim.ci}{[+0.024, +0.030]}
\rfDef{final.pipe16.vsnative.ssim.wins}{139}
\rfDef{final.pipe8.lager.lpips}{0.162}
\rfDef{final.pipe8.lager.psnr}{25.31}
\rfDef{final.pipe8.lager.ssim}{0.795}
\rfDef{final.pipe8.native.lpips}{0.204}
\rfDef{final.pipe8.native.psnr}{24.35}
\rfDef{final.pipe8.native.ssim}{0.787}
\rfDef{final.pipe8.ours.lpips}{0.175}
\rfDef{final.pipe8.ours.psnr}{25.12}
\rfDef{final.pipe8.ours.ssim}{0.806}
\rfDef{final.pipe8.vslager.lpips}{+0.0129}
\rfDef{final.pipe8.vslager.lpips.ci}{[+0.008, +0.017]}
\rfDef{final.pipe8.vslager.lpips.wins}{45}
\rfDef{final.pipe8.vslager.psnr}{-0.183}
\rfDef{final.pipe8.vslager.psnr.ci}{[-0.412, +0.047]}
\rfDef{final.pipe8.vslager.psnr.wins}{60}
\rfDef{final.pipe8.vslager.ssim}{+0.0113}
\rfDef{final.pipe8.vslager.ssim.ci}{[+0.006, +0.017]}
\rfDef{final.pipe8.vslager.ssim.wins}{88}
\rfDef{final.pipe8.vsnative.lpips}{-0.0288}
\rfDef{final.pipe8.vsnative.lpips.ci}{[-0.031, -0.026]}
\rfDef{final.pipe8.vsnative.lpips.wins}{140}
\rfDef{final.pipe8.vsnative.psnr}{+0.772}
\rfDef{final.pipe8.vsnative.psnr.ci}{[+0.658, +0.887]}
\rfDef{final.pipe8.vsnative.psnr.wins}{129}
\rfDef{final.pipe8.vsnative.ssim}{+0.0197}
\rfDef{final.pipe8.vsnative.ssim.ci}{[+0.017, +0.022]}
\rfDef{final.pipe8.vsnative.ssim.wins}{134}
\rfDef{final.qs4.gain.lpips}{-0.0538}
\rfDef{final.qs4.gain.lpips.ci}{[-0.057, -0.051]}
\rfDef{final.qs4.gain.lpips.wins}{140}
\rfDef{final.qs4.gain.psnr}{+1.796}
\rfDef{final.qs4.gain.psnr.ci}{[+1.598, +1.995]}
\rfDef{final.qs4.gain.psnr.wins}{138}
\rfDef{final.qs4.gain.ssim}{+0.0436}
\rfDef{final.qs4.gain.ssim.ci}{[+0.040, +0.047]}
\rfDef{final.qs4.gain.ssim.wins}{138}
\rfDef{final.qs4.init.lpips}{0.184}
\rfDef{final.qs4.init.psnr}{24.22}
\rfDef{final.qs4.init.ssim}{0.792}
\rfDef{final.qs4.ours.lpips}{0.130}
\rfDef{final.qs4.ours.psnr}{26.02}
\rfDef{final.qs4.ours.ssim}{0.836}
\rfDef{final.qs4.post1000.lpips}{0.147}
\rfDef{final.qs4.post1000.psnr}{25.58}
\rfDef{final.qs4.post1000.ssim}{0.818}
\rfDef{final.qs4.post50.lpips}{0.136}
\rfDef{final.qs4.post50.psnr}{25.85}
\rfDef{final.qs4.post50.ssim}{0.830}
\rfDef{final.qs4.vs.post1000.lpips}{-0.0172}
\rfDef{final.qs4.vs.post1000.lpips.ci}{[-0.019, -0.015]}
\rfDef{final.qs4.vs.post1000.lpips.wins}{138}
\rfDef{final.qs4.vs.post1000.psnr}{+0.436}
\rfDef{final.qs4.vs.post1000.psnr.ci}{[+0.391, +0.481]}
\rfDef{final.qs4.vs.post1000.psnr.wins}{135}
\rfDef{final.qs4.vs.post1000.ssim}{+0.0178}
\rfDef{final.qs4.vs.post1000.ssim.ci}{[+0.016, +0.020]}
\rfDef{final.qs4.vs.post1000.ssim.wins}{138}
\rfDef{final.qs4.vs.post50.lpips}{-0.0054}
\rfDef{final.qs4.vs.post50.lpips.ci}{[-0.006, -0.004]}
\rfDef{final.qs4.vs.post50.lpips.wins}{120}
\rfDef{final.qs4.vs.post50.psnr}{+0.168}
\rfDef{final.qs4.vs.post50.psnr.ci}{[+0.140, +0.195]}
\rfDef{final.qs4.vs.post50.psnr.wins}{120}
\rfDef{final.qs4.vs.post50.ssim}{+0.0063}
\rfDef{final.qs4.vs.post50.ssim.ci}{[+0.005, +0.007]}
\rfDef{final.qs4.vs.post50.ssim.wins}{128}
\rfDef{final.rs.gain.lpips}{-0.0403}
\rfDef{final.rs.gain.lpips.ci}{[-0.042, -0.038]}
\rfDef{final.rs.gain.lpips.wins}{140}
\rfDef{final.rs.gain.psnr}{+2.398}
\rfDef{final.rs.gain.psnr.ci}{[+2.277, +2.519]}
\rfDef{final.rs.gain.psnr.wins}{140}
\rfDef{final.rs.gain.ssim}{+0.0352}
\rfDef{final.rs.gain.ssim.ci}{[+0.032, +0.038]}
\rfDef{final.rs.gain.ssim.wins}{140}
\rfDef{final.rs.init.lpips}{0.134}
\rfDef{final.rs.init.psnr}{26.96}
\rfDef{final.rs.init.ssim}{0.869}
\rfDef{final.rs.l2s.lpips}{0.116}
\rfDef{final.rs.l2s.psnr}{29.09}
\rfDef{final.rs.l2s.ssim}{0.908}
\rfDef{final.rs.ours.lpips}{0.094}
\rfDef{final.rs.ours.psnr}{29.35}
\rfDef{final.rs.ours.ssim}{0.904}
\rfDef{final.rs.own.lpips}{0.105}
\rfDef{final.rs.own.psnr}{29.02}
\rfDef{final.rs.own.ssim}{0.901}
\rfDef{final.rs.vsl2s.lpips}{-0.0221}
\rfDef{final.rs.vsl2s.lpips.ci}{[-0.024, -0.021]}
\rfDef{final.rs.vsl2s.lpips.wins}{140}
\rfDef{final.rs.vsl2s.psnr}{+0.263}
\rfDef{final.rs.vsl2s.psnr.ci}{[+0.216, +0.310]}
\rfDef{final.rs.vsl2s.psnr.wins}{115}
\rfDef{final.rs.vsl2s.ssim}{-0.0040}
\rfDef{final.rs.vsl2s.ssim.ci}{[-0.005, -0.003]}
\rfDef{final.rs.vsl2s.ssim.wins}{29}
\rfDef{final.rs.vsown.lpips}{-0.0110}
\rfDef{final.rs.vsown.lpips.ci}{[-0.012, -0.010]}
\rfDef{final.rs.vsown.lpips.wins}{137}
\rfDef{final.rs.vsown.psnr}{+0.339}
\rfDef{final.rs.vsown.psnr.ci}{[+0.269, +0.409]}
\rfDef{final.rs.vsown.psnr.wins}{113}
\rfDef{final.rs.vsown.ssim}{+0.0030}
\rfDef{final.rs.vsown.ssim.ci}{[+0.002, +0.004]}
\rfDef{final.rs.vsown.ssim.wins}{87}
\rfDef{final.spf.gain.lpips}{-0.0328}
\rfDef{final.spf.gain.lpips.ci}{[-0.036, -0.030]}
\rfDef{final.spf.gain.lpips.wins}{193}
\rfDef{final.spf.gain.psnr}{+2.301}
\rfDef{final.spf.gain.psnr.ci}{[+2.146, +2.456]}
\rfDef{final.spf.gain.psnr.wins}{198}
\rfDef{final.spf.gain.ssim}{+0.0481}
\rfDef{final.spf.gain.ssim.ci}{[+0.042, +0.054]}
\rfDef{final.spf.gain.ssim.wins}{189}
\rfDef{final.spf.init.lpips}{0.183}
\rfDef{final.spf.init.psnr}{23.07}
\rfDef{final.spf.init.ssim}{0.778}
\rfDef{final.spf.l2s.lpips}{0.181}
\rfDef{final.spf.l2s.psnr}{24.73}
\rfDef{final.spf.l2s.ssim}{0.819}
\rfDef{final.spf.ours.lpips}{0.150}
\rfDef{final.spf.ours.psnr}{25.37}
\rfDef{final.spf.ours.ssim}{0.826}
\rfDef{final.spf.vsl2s.lpips}{-0.0305}
\rfDef{final.spf.vsl2s.lpips.ci}{[-0.033, -0.028]}
\rfDef{final.spf.vsl2s.lpips.wins}{199}
\rfDef{final.spf.vsl2s.psnr}{+0.642}
\rfDef{final.spf.vsl2s.psnr.ci}{[+0.550, +0.735]}
\rfDef{final.spf.vsl2s.psnr.wins}{182}
\rfDef{final.spf.vsl2s.ssim}{+0.0074}
\rfDef{final.spf.vsl2s.ssim.ci}{[+0.005, +0.010]}
\rfDef{final.spf.vsl2s.ssim.wins}{146}
\rfDef{final.tg4.competitor.lpips}{0.251}
\rfDef{final.tg4.competitor.psnr}{24.02}
\rfDef{final.tg4.competitor.ssim}{0.776}
\rfDef{final.tg4.gain.lpips}{-0.1319}
\rfDef{final.tg4.gain.lpips.ci}{[-0.137, -0.127]}
\rfDef{final.tg4.gain.lpips.wins}{140}
\rfDef{final.tg4.gain.psnr}{+1.797}
\rfDef{final.tg4.gain.psnr.ci}{[+1.593, +2.001]}
\rfDef{final.tg4.gain.psnr.wins}{137}
\rfDef{final.tg4.gain.ssim}{+0.0586}
\rfDef{final.tg4.gain.ssim.ci}{[+0.053, +0.064]}
\rfDef{final.tg4.gain.ssim.wins}{138}
\rfDef{final.tg4.init.lpips}{0.331}
\rfDef{final.tg4.init.psnr}{22.79}
\rfDef{final.tg4.init.ssim}{0.732}
\rfDef{final.tg4.l2s.lpips}{0.251}
\rfDef{final.tg4.l2s.psnr}{24.02}
\rfDef{final.tg4.l2s.ssim}{0.776}
\rfDef{final.tg4.ours.lpips}{0.199}
\rfDef{final.tg4.ours.psnr}{24.58}
\rfDef{final.tg4.ours.ssim}{0.791}
\rfDef{final.tg4.post1000.lpips}{0.208}
\rfDef{final.tg4.post1000.psnr}{24.16}
\rfDef{final.tg4.post1000.ssim}{0.770}
\rfDef{final.tg4.vs.post1000.lpips}{-0.0095}
\rfDef{final.tg4.vs.post1000.lpips.ci}{[-0.012, -0.007]}
\rfDef{final.tg4.vs.post1000.lpips.wins}{99}
\rfDef{final.tg4.vs.post1000.psnr}{+0.426}
\rfDef{final.tg4.vs.post1000.psnr.ci}{[+0.331, +0.522]}
\rfDef{final.tg4.vs.post1000.psnr.wins}{112}
\rfDef{final.tg4.vs.post1000.ssim}{+0.0208}
\rfDef{final.tg4.vs.post1000.ssim.ci}{[+0.017, +0.024]}
\rfDef{final.tg4.vs.post1000.ssim.wins}{116}
\rfDef{final.tg4.vscompetitor.lpips}{-0.0523}
\rfDef{final.tg4.vscompetitor.lpips.ci}{[-0.055, -0.049]}
\rfDef{final.tg4.vscompetitor.lpips.wins}{140}
\rfDef{final.tg4.vscompetitor.psnr}{+0.565}
\rfDef{final.tg4.vscompetitor.psnr.ci}{[+0.495, +0.634]}
\rfDef{final.tg4.vscompetitor.psnr.wins}{136}
\rfDef{final.tg4.vscompetitor.ssim}{+0.0140}
\rfDef{final.tg4.vscompetitor.ssim.ci}{[+0.012, +0.016]}
\rfDef{final.tg4.vscompetitor.ssim.wins}{135}
\rfDef{final.tg4.vsl2s.lpips}{-0.0523}
\rfDef{final.tg4.vsl2s.lpips.ci}{[-0.055, -0.049]}
\rfDef{final.tg4.vsl2s.lpips.wins}{140}
\rfDef{final.tg4.vsl2s.psnr}{+0.565}
\rfDef{final.tg4.vsl2s.psnr.ci}{[+0.495, +0.634]}
\rfDef{final.tg4.vsl2s.psnr.wins}{136}
\rfDef{final.tg4.vsl2s.ssim}{+0.0140}
\rfDef{final.tg4.vsl2s.ssim.ci}{[+0.012, +0.016]}
\rfDef{final.tg4.vsl2s.ssim.wins}{135}
\rfDef{final.yo.competitor.lpips}{0.105}
\rfDef{final.yo.competitor.psnr}{28.04}
\rfDef{final.yo.competitor.ssim}{0.874}
\rfDef{final.yo.gain.lpips}{-0.0344}
\rfDef{final.yo.gain.lpips.ci}{[-0.038, -0.031]}
\rfDef{final.yo.gain.lpips.wins}{134}
\rfDef{final.yo.gain.psnr}{+3.164}
\rfDef{final.yo.gain.psnr.ci}{[+2.909, +3.420]}
\rfDef{final.yo.gain.psnr.wins}{138}
\rfDef{final.yo.gain.ssim}{+0.0608}
\rfDef{final.yo.gain.ssim.ci}{[+0.055, +0.066]}
\rfDef{final.yo.gain.ssim.wins}{137}
\rfDef{final.yo.init.lpips}{0.139}
\rfDef{final.yo.init.psnr}{24.74}
\rfDef{final.yo.init.ssim}{0.818}
\rfDef{final.yo.l2s.lpips}{0.122}
\rfDef{final.yo.l2s.psnr}{27.06}
\rfDef{final.yo.l2s.ssim}{0.871}
\rfDef{final.yo.ours.lpips}{0.104}
\rfDef{final.yo.ours.psnr}{27.90}
\rfDef{final.yo.ours.ssim}{0.879}
\rfDef{final.yo.vscompetitor.lpips}{-0.0007}
\rfDef{final.yo.vscompetitor.lpips.ci}{[-0.004, +0.003]}
\rfDef{final.yo.vscompetitor.lpips.wins}{69}
\rfDef{final.yo.vscompetitor.psnr}{-0.138}
\rfDef{final.yo.vscompetitor.psnr.ci}{[-0.270, -0.007]}
\rfDef{final.yo.vscompetitor.psnr.wins}{71}
\rfDef{final.yo.vscompetitor.ssim}{+0.0045}
\rfDef{final.yo.vscompetitor.ssim.ci}{[+0.000, +0.009]}
\rfDef{final.yo.vscompetitor.ssim.wins}{90}
\rfDef{final.yo.vsl2s.lpips}{-0.0178}
\rfDef{final.yo.vsl2s.lpips.ci}{[-0.021, -0.015]}
\rfDef{final.yo.vsl2s.lpips.wins}{134}
\rfDef{final.yo.vsl2s.psnr}{+0.846}
\rfDef{final.yo.vsl2s.psnr.ci}{[+0.699, +0.993]}
\rfDef{final.yo.vsl2s.psnr.wins}{132}
\rfDef{final.yo.vsl2s.ssim}{+0.0076}
\rfDef{final.yo.vsl2s.ssim.ci}{[+0.003, +0.012]}
\rfDef{final.yo.vsl2s.ssim.wins}{126}

%% file: submission.tex
\def\confName{CVPR}
\def\confYear{2027}

%% file: fig/teaser.tex
% Figure 1: teaser.
\begin{strip}
\centering
\includegraphics[width=\textwidth]{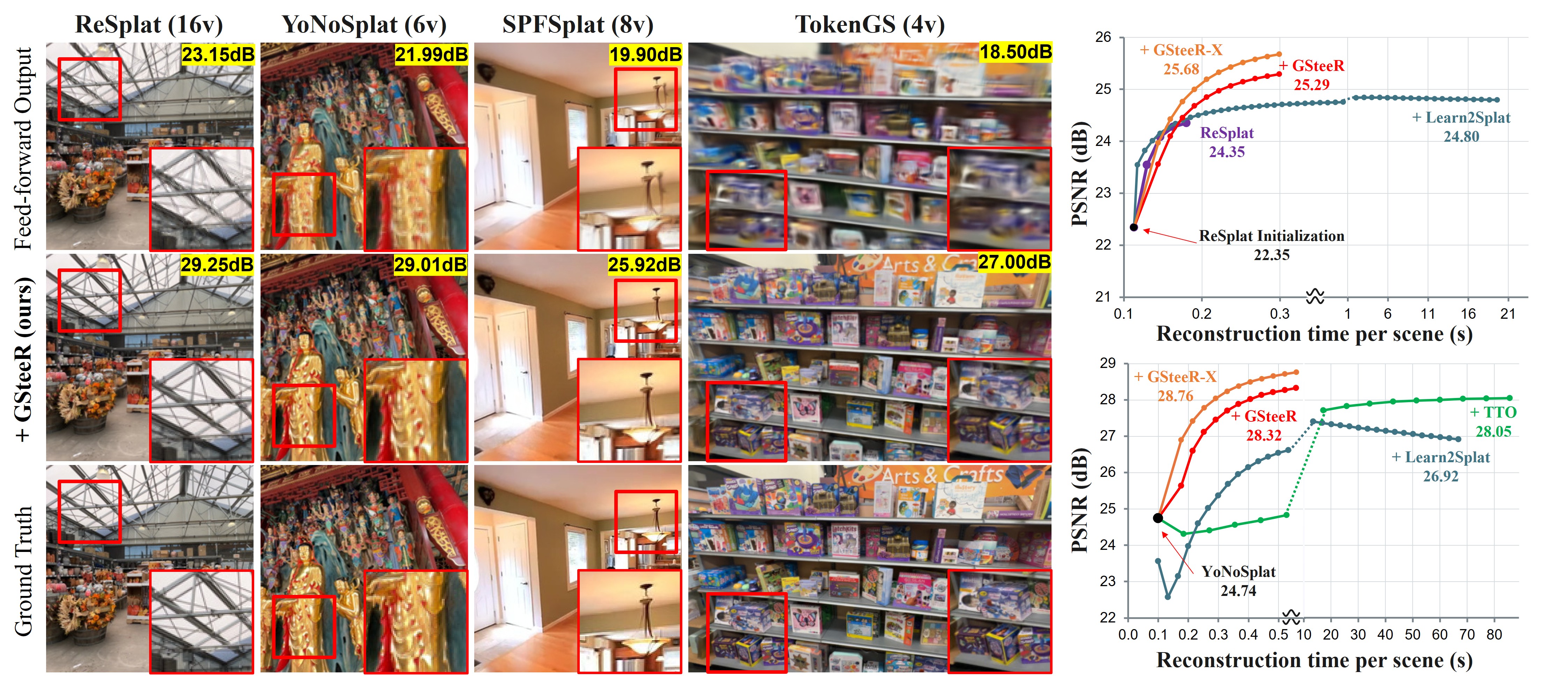}
\captionsetup{hypcap=false}
\captionof{figure}{\textbf{\ours improves feed-forward Gaussian reconstructions through zero-shot refinement with fast reconstruction.} Left: qualitative comparisons of initial feed-forward reconstructions and their refined results after applying \ours to unseen ReSplat~\cite{xu2026resplat}, YoNoSplat~\cite{ye2026yonosplat}, SPFSplat~\cite{spfsplat}, and TokenGS~\cite{ren2026tokengs} backbones. Right: reconstruction quality (PSNR) versus reconstruction time on DL3DV~\cite{ling2024dl3dv} using ReSplat with $8$ context views (top) and YoNoSplat with $6$ context views (bottom). Both \ours and its broader-training variant \oursx improve reconstruction quality with sub-second reconstruction.}
\label{fig:teaser}
\captionsetup{hypcap=true}
\end{strip}

%% file: sec/0_abstract.tex
\begin{abstract}
Feed-forward 3D Gaussian Splatting enables fast reconstruction but often produces inaccurate geometry and blurred details. 
Learned refinement improves these predictions, yet backbone-specific features and world-coordinate representations hinder transfer across reconstruction models. 
We propose \ours, a recurrent Gaussian refiner that transfers to unseen feed-forward backbones without retraining. 
We introduce an anchor-view ray-space representation that expresses Gaussian states, rendering-gradient feedback, and predicted corrections in a geometrically consistent manner, reducing sensitivity to coordinate conventions and scene scales.
A shared recurrent network combines this feedback with Gaussian states and recurrent memory to predict corrections without backbone-specific latent features. 
Gradient-disagreement-guided splitting further separates Gaussians with opposing pixel-wise gradients into independently refined children, enabling finer-grained corrections and improving reconstruction fidelity.
Experiments on DL3DV and RealEstate10K demonstrate that \ours outperforms the evaluated Gaussian refinement baselines with effective zero-shot transfer across backbones. 
Building on this backbone-independent design, \oursx further improves reconstruction quality through joint training across diverse backbones and datasets.
\end{abstract}

%% file: sec/1_intro.tex
\section{Introduction}
\label{sec:intro}

Accurate and efficient 3D scene reconstruction enables immersive virtual environments and supports applications ranging from augmented and virtual reality to robotics.
3D Gaussian Splatting (3DGS)~\cite{kerbl20233dgs} enables high-fidelity reconstruction by optimizing Gaussian primitives for each scene~\cite{mipsplatting,scaffoldgs}, but requires substantial optimization time.
To avoid this cost, feed-forward 3DGS models predict Gaussian parameters directly from input images in a single network pass~\cite{charatan2024pixelsplat,chen2024mvsplat,xu2025depthsplat,zhang2024gslrm,ziwen2025longlrm,ye2025noposplat,ye2026yonosplat,jiang2025anysplat,li2026querysplat}.
Despite their efficiency, feed-forward predictions often suffer from inaccurate geometry, multi-view inconsistencies, and blurred details, resulting in lower reconstruction fidelity.

A straightforward way to improve feed-forward reconstruction is test-time optimization, which uses predicted Gaussians as initialization and updates Gaussian parameters by iteratively minimizing rendering errors against the input images~\cite{fan2024instantsplat}.
However, conventional gradient-based optimization requires numerous iterations to achieve high reconstruction fidelity, substantially increasing inference-time computational costs.
To overcome this limitation, recent methods learn Gaussian update rules from rendering feedback to accelerate reconstruction refinement.
ReSplat~\cite{xu2026resplat} recurrently refines Gaussian predictions using rendering errors and backbone features, while Learn2Splat~\cite{pearl2026learn2splat} learns gradient-conditioned updates and initializes its latent states from ReSplat features when refining its predictions.
Both methods predict Gaussian updates in world coordinates, which can make their learned corrections sensitive to differences in scene scales and coordinate conventions across feed-forward backbones.
This motivates a backbone-independent refinement framework that expresses rendering feedback and predicted corrections in a geometrically consistent representation.

To this end, we propose \ours, a backbone-agnostic framework that iteratively improves feed-forward Gaussian reconstructions without backbone-specific latent features.
Our key idea is \emph{ray-space gradient feedback}, which expresses rendering-loss gradients in the same ray-space coordinates used to predict Gaussian corrections.
Specifically, we select an anchor view among context views for each Gaussian and represent its position using normalized image-plane coordinates and log-depths, reducing dependence on the world-coordinate conventions and scene scales of different feed-forward backbones.
A shared recurrent network uses this geometrically consistent feedback, together with the current Gaussian states and recurrent memory, to progressively correct the reconstruction.
To further improve reconstruction fidelity beyond the initial Gaussian allocation, we introduce \emph{gradient-disagreement-guided splitting}.
By identifying Gaussians with opposing pixel-wise positional gradients, our method splits them into two children and provides each with separate feedback, allowing the recurrent network to correct different regions independently.
This expands the Gaussian representation while enabling finer-grained corrections that cannot be achieved by updating the original primitives alone.

Extensive experiments on DL3DV~\cite{ling2024dl3dv} demonstrate that \ours outperforms state-of-the-art novel view synthesis and learned Gaussian refinement methods in reconstruction quality.
Furthermore, the same refiner substantially improves reconstructions from diverse unseen feed-forward 3DGS backbones on DL3DV~\cite{ling2024dl3dv} and RE10K~\cite{zhou2018stereo} without retraining.
\ours improves reconstruction quality while maintaining
sub-second reconstruction time on a single NVIDIA B200 GPU, comparable to the
evaluated feed-forward methods.
We further extend \ours to \oursx through training on multiple backbones and datasets, achieving additional reconstruction improvements while retaining the same backbone-independent refinement framework.
Our contributions are summarized as follows:
\begin{itemize}
    \item We propose \textbf{\ours}, a backbone-agnostic recurrent Gaussian refinement framework that transfers from a single training backbone to unseen feed-forward 3DGS models without retraining or access to backbone-specific latent features.
    \item We introduce \emph{ray-space gradient feedback}, which represents Gaussian states, rendering-loss gradients, and predicted corrections in a shared anchor-view coordinate system, reducing their dependence on backbone-specific coordinate conventions and scene scales.
    \item We propose \emph{gradient-disagreement-guided splitting}, which expands the Gaussian representation and enables finer-grained recurrent refinement through child-specific gradient feedback.
\end{itemize}

%% file: sec/2_related.tex
\section{Related Work}
\label{sec:related}

\paragraph{Per-scene 3DGS optimization.}
3DGS~\cite{kerbl20233dgs} represents scenes using explicit Gaussian primitives and optimizes their parameters through differentiable rendering.
This representation supports high-quality static scene reconstruction~\cite{mipsplatting,scaffoldgs, guedon2024sugar, huang20242d} and has been extended to dynamic scenes~\cite{luiten2024dynamic,wu20244dgs,yang2024deformable,li2024spacetime,huang2024sc}.
The original 3DGS adaptive density control densifies Gaussians based on view-space positional gradient magnitudes and prunes primitives according to opacity and size thresholds.
Subsequent methods improve Gaussian placement and population control~\cite{kheradmand2024mcmc}, or accelerate training through improved density control and implementation optimizations~\cite{mallick2024taming,ren2026fastgs}.
Other approaches accelerate convergence through second-order optimization~\cite{hollein2025dgslm,lan2025dgs2,pehlivan2026lmrs}.
Unlike these per-scene optimization methods, our GSteeR learns Gaussian updates across scenes and applies the same trained refiner to unseen feed-forward backbones without retraining.

\paragraph{Feed-forward 3DGS.}
Feed-forward 3DGS models predict Gaussian representations directly from input images without scene-specific optimization.
These include pixel-aligned predictors~\cite{charatan2024pixelsplat,chen2024mvsplat,xu2025depthsplat, bui2026airsplat}, Transformer-based models~\cite{zhang2024gslrm,ziwen2025longlrm,kang2025ilrm}, pose-free methods~\cite{ye2025noposplat,ye2026yonosplat,jiang2025anysplat, spfsplat}, and query-based decoders~\cite{li2026querysplat}.
To improve their initial reconstructions, Generative Densification~\cite{nam2025generative} selects Gaussians with large view-space positional gradients and upsamples their associated backbone features to generate fine Gaussians in a single forward pass. SplatVoxel~\cite{wang2025fuserefine} merges and refines primitives through a voxel-based representation.
Other approaches apply test-time optimization to feed-forward predictions~\cite{fan2024instantsplat}, or learn initializations suited to subsequent optimization~\cite{liu2026diff3r,li2026foresplat}.
While these methods improve reconstructions through backbone-specific prediction pipelines or subsequent optimization, our GSteeR applies the same pretrained recurrent refiner to unseen feed-forward backbones without retraining.

\paragraph{Learned Gaussian refinement.}
Learned refiners range from single-pass correction of optimized Gaussians in SplatFormer~\cite{chen2025splatformer} to gradient-guided updates in G3R~\cite{chen2024g3r} and learned updates with densification in QuickSplat~\cite{liu2025quicksplat}.
DeltaSplat~\cite{park2026deltasplat} is jointly trained with YoNoSplat~\cite{ye2026yonosplat}, while PhGS~\cite{yagawa2026phgs} trains a refiner per frozen backbone.
GaussianLens~\cite{weng2025gaussianlens} demonstrates transfer across feed-forward backbones through one-pass regional densification using residuals and gradients.
ReSplat~\cite{xu2026resplat} recurrently refines Gaussians using pixel- and feature-space rendering errors, with hidden states initialized from backbone features.
Learn2Splat~\cite{pearl2026learn2splat} instead uses Adam-normalized rendering-loss gradients and initializes latent states from ReSplat~\cite{xu2026resplat} features when refining that backbone's predictions.
Its gradients and updates operate on stored parameters, including world-coordinate positions, with training aimed at long-horizon stability.
In contrast, \ours enables zero-shot recurrent refinement across unseen backbones through backbone-independent ray-space gradient feedback, complemented by gradient-disagreement-guided splitting for finer-grained corrections.

%% file: sec/3_method.tex
\section{Method}
\label{sec:method}
\input{fig/overview}

\subsection{Overview of \ours}
\label{sec:overview}

\paragraph{Recurrent 3DGS refinement.}
Given $V$ context images $\{\mathbf{I}_j\}_{j=1}^{V}$, a feed-forward 3DGS backbone predicts initial Gaussians $\mathcal{G}^0=\{\mathbf{g}_i^0\}_{i=1}^{N}$.
Recurrent refinement progressively improves the reconstruction using rendering feedback from these context views~\cite{xu2026resplat,pearl2026learn2splat}.
Each Gaussian $\mathbf{g}_i=(\boldsymbol{\mu}_i,\mathbf{s}_i,\mathbf{q}_i,o_i,\mathbf{c}_i)$ comprises its position, scale, rotation, opacity, and spherical-harmonic (SH) color coefficients.

At each refinement pass $t$, the current Gaussians $\mathcal{G}^t$ are rendered into the context views and compared with the input images to compute a rendering loss $\mathcal{L}^t$.
While ReSplat~\cite{xu2026resplat} uses rendering errors as feedback, Learn2Splat~\cite{pearl2026learn2splat} uses rendering-loss gradients $\boldsymbol{\nabla}_i^t$ with respect to the Gaussian parameters.
Rather than directly updating Gaussian parameters through gradient descent, a 3D Gaussian refiner learns to predict corrections using the current Gaussian attributes, rendering gradients, and latent features retained across passes.
These latent features allow the 3D Gaussian refiner to accumulate information from previous updates, while k-NN attention enables interactions among neighboring Gaussians.
The recurrent update can be written as
\begin{equation}
\begin{aligned}
\bigl\{(\mathbf{F}_i^{t+1},\hat{\boldsymbol{\nabla}}_i^t)\bigr\}_{i=1}^{N}
&=\Phi\Bigl(
\bigl\{(\mathbf{F}_i^t,\mathbf{g}_i^t,\boldsymbol{\nabla}_i^t)\bigr\}_{i=1}^{N}
\Bigr),\\
\mathbf{g}_i^{t+1}
&=\mathbf{g}_i^t+\hat{\boldsymbol{\nabla}}_i^t,
\end{aligned}
\label{eq:recurrence}
\end{equation}
where $\Phi$ denotes the 3D Gaussian refiner shared across refinement passes, $\mathbf{F}_i^t$ is the latent feature of Gaussian $i$, and $\hat{\boldsymbol{\nabla}}_i^t$ is the learned correction.
After $T$ passes, the refined Gaussians $\mathcal{G}^T$ are used for novel-view rendering.

\paragraph{Recurrent refinement of \ours.}
\cref{fig:overview} illustrates the overview of \ours. 
As shown, \ours performs recurrent Gaussian refinement without relying on backbone-specific latent features.
For each Gaussian $\mathbf{g}_i$, we select an \emph{anchor view} $\mathbf{I}_{j_i^{\mathrm{anc}}}$ that best observes it according to the depth-based selection rule in \cref{sec:anchor}.
The initial latent feature $\mathbf{F}_i^0$ is constructed from the Gaussian attributes expressed in its anchor view and the image color sampled at its projected location.
This enables backbone-independent initialization of the recurrent latent features.

To enable transferable refinement, we express each Gaussian's state and rendering-loss gradients in the ray space of its anchor view, denoted by $\mathbf{g}_i^{\mathrm{anc},t}$ and $\boldsymbol{\nabla}_i^{\mathrm{anc},t}$, respectively (\cref{sec:anchor}).
The 3D Gaussian refiner $\Phi$ combines these ray-space representations with the retained latent feature $\mathbf{F}_i^t$ to predict a correction $\hat{\boldsymbol{\nabla}}_i^{\mathrm{anc},t}$ in the same space:
\begin{equation}
\begin{gathered}
\bigl\{(\mathbf{F}_i^{t+1},\hat{\boldsymbol{\nabla}}_i^{\mathrm{anc},t})\bigr\}_{i=1}^{N}
=\Phi\Bigl(
\bigl\{(\mathbf{F}_i^t,\mathbf{g}_i^{\mathrm{anc},t},
\boldsymbol{\nabla}_i^{\mathrm{anc},t})\bigr\}_{i=1}^{N}
\Bigr),\\
\mathbf{g}_i^{\mathrm{anc},t+1}
=\mathbf{g}_i^{\mathrm{anc},t}
+\hat{\boldsymbol{\nabla}}_i^{\mathrm{anc},t}.
\end{gathered}
\label{eq:recurrence-anchor}
\end{equation}
The 3D Gaussian refiner $\Phi$ uses k-NN attention to exchange information among neighboring Gaussians, incorporating Projective Positional Encoding (PRoPE)~\cite{li2026cameras} to encode their relative geometric relationships across anchor views.
The predicted corrections on Gaussian primitives are applied in ray space, and the updated primitives are transformed back to world coordinates for subsequent rendering.

Expressing Gaussian states, rendering gradients, and predicted corrections in anchor-view ray-space offers two key advantages.
First, the anchor camera frame reduces dependence on backbone-specific world-coordinate origins and orientations, while depth-based normalization reduces sensitivity to scene scales.
Second, ray-space corrections have a consistent geometric meaning: lateral updates produce the same normalized image-plane shift regardless of Gaussian depths, while the depth updates move Gaussians along their viewing rays without changing their anchor-view projections.
Computing rendering-loss gradients in this space further reduces the inverse-depth scaling and lateral-depth coupling of world-coordinate positional gradients.
Together, these properties provide a common geometric basis for interpreting feedback and predicting Gaussian corrections across different feed-forward backbones.
Beyond refining existing Gaussians, \ours employs gradient-disagreement-guided splitting (\cref{sec:split}) to expand the representation.
The children receive separate gradient feedback, enabling independent, finer-grained corrections in subsequent passes.

\subsection{Anchor-View Gaussian Representation}
\label{sec:anchor}

To establish ray-space representation, we express each Gaussian relative to a selected context view, referred to as its \emph{anchor view}.
This provides a camera-relative reference frame for Gaussian states, rendering gradients, and predicted corrections.

\paragraph{Anchor-view selection.}
For each Gaussian $\mathbf{g}_i$, we select an anchor view $\mathbf{I}_{j_i^{\mathrm{anc}}}$ from the context views based on the relative depth difference between its center and the rendered scene surface.
Specifically, we render the current Gaussian reconstruction $\mathcal{G}$ into the context views to obtain depth maps $\{\mathbf{D}_j\}_{j=1}^{V}$.
Let $\mathbf{p}_{ij}=(x_{ij},y_{ij},z_{ij})^\top$ denote the Gaussian center $\boldsymbol{\mu}_i$ transformed into the coordinate frame of view $j$.
We select the anchor view by minimizing the relative depth difference at the Gaussian's projected location as:
\begin{equation}
j_i^{\mathrm{anc}} = \operatorname*{arg\,min}_{j\in\mathbf{\mathcal{V}}_i}
\frac{|z_{ij}-\mathbf{D}_j(u_{ij},v_{ij})|}
{\mathbf{D}_j(u_{ij},v_{ij})},
\label{eq:anchor-view}
\end{equation}
where $(u_{ij},v_{ij})=(x_{ij}/z_{ij},y_{ij}/z_{ij})$ are normalized image coordinates, and $\mathbf{\mathcal{V}}_i$ contains views with valid projections and rendered depths.
This criterion favors views where the Gaussian center lies close in depth to the rendered surface, providing a suitable reference for camera-relative corrections and local image observations.
Since the selection relies only on the rendered geometry, it requires neither backbone-specific depth predictions nor pixel-to-Gaussian correspondences, allowing the same procedure to be applied to different feed-forward backbones.
The anchor view is reselected after each refinement pass to account for changes in the reconstruction.

\paragraph{Ray-space representation.}
Given the selected anchor view according to ~\cref{eq:anchor-view}, we express each Gaussian's position and orientation in its anchor camera frame.
Let $\mathbf{p}_i^{\mathrm{anc}}=(x_i^{\mathrm{anc}},y_i^{\mathrm{anc}},z_i^{\mathrm{anc}})^\top$ denote its camera-frame position.
We parameterize the position using normalized image-plane coordinates and log-depth as:
\begin{equation}
\scalebox{0.95}{$(u_i^{\mathrm{anc}},v_i^{\mathrm{anc}},d_i^{\mathrm{anc}})
=
\left(
{x_i^{\mathrm{anc}}}/{z_i^{\mathrm{anc}}},
{y_i^{\mathrm{anc}}}/{z_i^{\mathrm{anc}}},
\log z_i^{\mathrm{anc}}
\right)$}.
\label{eq:ray-space}
\end{equation}
This representation separates image-plane motion from relative depth changes.
Specifically, additive updates to $(u_i^{\mathrm{anc}},v_i^{\mathrm{anc}})$ produce consistent normalized image-plane displacements, while updates to $d_i^{\mathrm{anc}}$ correspond to multiplicative depth changes along the viewing ray.
We further normalize Gaussian scales by their depths, using $\log(\mathbf{s}_i/z_i^{\mathrm{anc}})$, to reduce their dependence on scene scales.
Together with the anchor-camera orientation, opacity, and SH color coefficients, these attributes form the ray-space Gaussian state $\mathbf{g}_i^{\mathrm{anc}}$.

\paragraph{Ray-space gradient feedback and updates.}
To obtain rendering feedback in the same representation, we differentiate the rendering loss $\mathcal{L}$ with respect to the ray-space Gaussian state as:
\begin{equation}
\boldsymbol{\nabla}_i^{\mathrm{anc}}
=
{\partial\mathcal{L}}/{\partial\mathbf{g}_i^{\mathrm{anc}}}.
\label{eq:grad}
\end{equation}
Unlike world-coordinate positional gradients, the ray-space positional gradients measure loss sensitivity to normalized image-plane shifts and relative depth changes, providing a common geometric interpretation across different feed-forward backbones.
We apply component-wise RMS normalization and signed-log encoding to the gradients before passing them to the 3D Gaussian refiner $\Phi$.
$\Phi$ predicts ray-space corrections $\hat{\boldsymbol{\nabla}}_i^{\mathrm{anc}}$ following \cref{eq:recurrence-anchor}.
These corrections update the Gaussian attributes in ray space, after which the refined Gaussians are transformed back to world coordinates for subsequent rendering.

% Queue Table 1 and Figure 3 for page 6.
\input{tables/pipeline}

\subsection{Gradient-Disagreement-Guided Splitting}
\label{sec:split}

A single Gaussian may cover image regions requiring opposing positional corrections, whose gradients can cancel when aggregated.
AbsGS~\cite{ye2024absgs} addresses this issue by accumulating pixel-wise gradient magnitudes for Gaussian densification.
Building on the gradient-based densification, we introduce gradient-disagreement-guided splitting, which identifies Gaussians with conflicting gradients and provides their children with separate feedback for independent recurrent refinement.

\paragraph{Gradient-disagreement-based selection.}
We identify Gaussians whose pixel-wise positional gradients exhibit strong disagreement, indicating that a single positional update may be insufficient.
Let $\mathbf{m}_{ij}$ denote the projected center of Gaussian $i$ in context view $j$, and $\boldsymbol{\gamma}_{ij}(\boldsymbol{\xi})$ denote the contribution of pixel $\boldsymbol{\xi}$ to its rendering-loss gradient.
The sum of raw positional gradient is $\boldsymbol{\Gamma}_{ij}=\sum_{\boldsymbol{\xi}\in\Omega_{ij}}\boldsymbol{\gamma}_{ij}(\boldsymbol{\xi})$, where $\Omega_{ij}$ contains pixels influenced by the Gaussian $i$.
Since opposing contributions may cancel in $\boldsymbol{\Gamma}_{ij}$, we also compute the gradient energy $E_i=\sum_j\sum_{\boldsymbol{\xi}\in\Omega_{ij}}\|\boldsymbol{\gamma}_{ij}(\boldsymbol{\xi})\|_2^2$, which retains their individual magnitudes.
However, high gradient energy alone does not indicate the need for splitting, as consistently aligned gradients can be addressed by moving the Gaussian $i$ as a whole.
We therefore define a disagreement score by comparing the gradient energy with the squared magnitude of the aggregated gradients as:
\begin{equation}
s_i^{\mathrm{split}}
=
\max\left(0,\,
E_i-\sum\nolimits_j\|\boldsymbol{\Gamma}_{ij}\|_2^2
\right).
\label{eq:conflict}
\end{equation}
This score favors Gaussians with strong opposing gradient contributions that cancel during aggregation, while suppressing those whose gradients consistently indicate the same displacement.
We select the highest-scoring eligible Gaussians under a fixed splitting budget at the second refinement pass ($t=1$).
The required statistics are collected during the existing rendering backward pass without additional rasterization.

\paragraph{Gaussian splitting and child-specific feedback.}
As in Fig.~\ref{fig:overview}, we split each selected Gaussian into two symmetric children along its longest principal axis, adjusting their positions and scales to preserve the mean and covariance of the equal-weight mixture.
Their opacities are also adjusted to account for the split, while the remaining appearance attributes are inherited from the parent. 
To enable distinct corrections for the two children, we construct child-specific feedback rather than assigning both the same parent gradient.
Specifically, we approximate each child's rendering-loss gradients by adapting the parent's backward-pass information to the child's own geometry and appearance, without an additional rendering.
Both children inherit the parent's latent feature $\mathbf{F}_i^t$ but receive separate gradient feedback, allowing the 3D Gaussian refiner $\Phi$ to predict separate corrections for two children.
Subsequent refinement passes recompute their feedback from the updated Gaussian reconstruction.
More details are provided in \textit{Suppl}.

%% file: fig/overview.tex
% Figure 2: GSteeR overview.
\begin{figure*}[t]
\centering
\includegraphics[width=\textwidth]{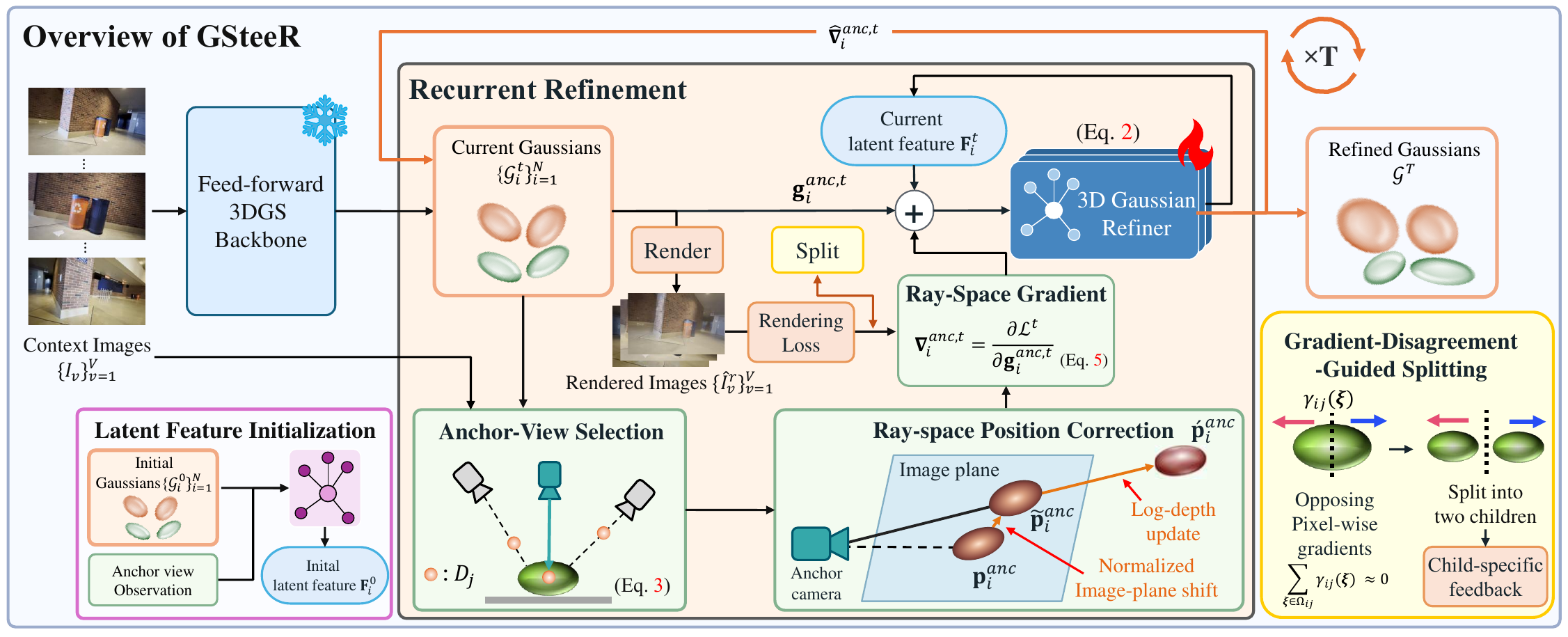}
\caption{\textbf{Overview of \ours.} A frozen feed-forward 3DGS backbone predicts the initial Gaussians, whose attributes and anchor-view observations initialize the latent features. 
At each pass, the shared 3D Gaussian refiner combines ray-space Gaussian states, rendering-gradient feedback, and retained latent features to predict corrections. 
\textit{Ray-space positional corrections} independently control
normalized image-plane position and log-depth.
\textit{Gradient-disagreement-guided splitting} identifies opposing pixel-wise position gradients and splits selected Gaussians into two children. 
Each child inherits the parent's latent feature and receives
child-specific rendering-gradient feedback.}
\label{fig:overview}
\end{figure*}

%% file: tables/pipeline.tex
\begin{table*}[t]
\centering\small\setlength{\tabcolsep}{2pt}
\caption{\textbf{Quantitative comparisons of novel-view synthesis on
DL3DV~\cite{ling2024dl3dv} at $256\times256$ resolution
with 8 and 16 context views.}
ReSplat$^{\dagger}$ uses ReSplat's initial Gaussian predictions, while ReSplat~\cite{xu2026resplat} includes native recurrent refinement.
Reconstruction time ($T_{\rm recon}$) and rendering speed (FPS) are measured on a single NVIDIA B200 GPU.
RayZer~\cite{jiang2025rayzer} and ZipSplat~\cite{veicht2026zipsplat} use target images for camera estimation.
While \ours is evaluated zero-shot, \oursx is evaluated in-domain, as ReSplat is included in its training.}
\label{tab:pipeline}
\begin{tabular*}{\textwidth}{@{\extracolsep{\fill}}l*{10}{c}@{}}
\toprule
\multirow{2}{*}{Method} & \multicolumn{5}{c}{8 context views} & \multicolumn{5}{c}{16 context views} \\
\cmidrule(lr){2-6}\cmidrule(l){7-11}
 & PSNR\up & SSIM\up & LPIPS\down & \makecell{$T_{\rm recon}$\down\\(s)} & FPS\up & PSNR\up & SSIM\up & LPIPS\down & \makecell{$T_{\rm recon}$\down\\(s)} & FPS\up \\
\midrule
ZipSplat~\cite{veicht2026zipsplat} & 24.78 & 0.785 & 0.173 & 0.400 & 541.0 & 26.02 & 0.823 & 0.143 & 0.631 & 468.5 \\
ReSplat~\cite{xu2026resplat} & 24.35 & 0.787 & 0.204 & 0.180 & \best{736.5} & 26.48 & 0.846 & 0.156 & 0.326 & \best{677.0} \\
LagerNVS~\cite{szymanowicz2026lagernvs} & 25.31 & 0.795 & 0.162 & 0.213 & 12.7 & 26.34 & 0.824 & 0.137 & 0.480 & 10.9 \\
RayZer~\cite{jiang2025rayzer} & 24.37 & 0.754 & 0.210 & \best{0.163} & 95.8 & 26.25 & 0.811 & 0.171 & \best{0.162} & 95.9 \\
ReSplat$^\dagger$~\cite{xu2026resplat} + Learn2Splat~\cite{pearl2026learn2splat} & 24.80 & 0.792 & 0.192 & 19.604 & \best{736.5} & 27.82 & 0.867 & 0.132 & 30.347 & \best{677.0} \\
ReSplat$^\dagger$~\cite{xu2026resplat} + \ours & 25.29 & 0.810 & 0.171 & 0.299 & 592.1 & 28.16 & 0.876 & 0.115 & 0.501 & 527.6 \\
ReSplat$^\dagger$~\cite{xu2026resplat} + \oursx & \best{25.68} & \best{0.821} & \best{0.160} & 0.299 & 592.1 & \best{28.63} & \best{0.886} & \best{0.105} & 0.501 & 527.6 \\
\bottomrule
\end{tabular*}

\end{table*}

\begin{figure*}[t]
\centering
\includegraphics[width=\textwidth]{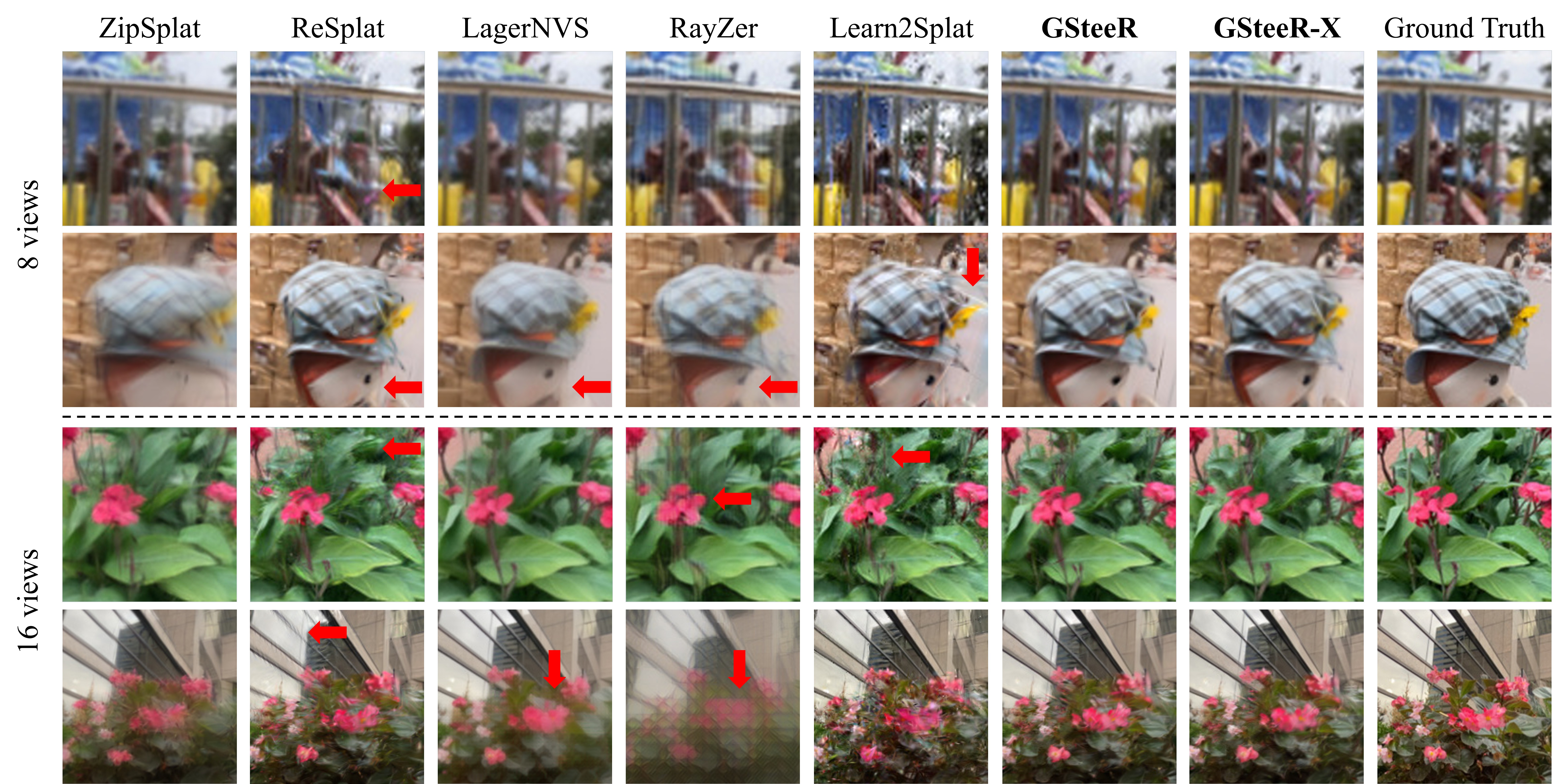}
\caption{Visual comparisons for novel view synthesis on DL3DV~\cite{ling2024dl3dv} with 8 and 16 input views. Zoom in for better visualization.}
\label{fig:qualitative}
\end{figure*}

%% file: sec/4_experiments.tex
\section{Experiments}
\label{sec:exp}

\subsection{Implementation Details}

\paragraph{Single-source training (\ours).}
We train \ours on reconstructions from a frozen QuerySplat~\cite{li2026querysplat} model using DL3DV-10K~\cite{ling2024dl3dv} training scenes.
The feedback $\boldsymbol{\nabla}_i$ is computed only from context views $\mathbf{I}_j$.
To train \ours, we render the refined Gaussians from held-out target viewpoints at each supervised pass and compare them with ground-truth target images using an $\ell_1 + 0.05\,\mathrm{LPIPS}$ loss~\cite{zhang2018lpips}.
These target views provide training supervision only and are not used to compute refinement feedback.
The trained \ours is applied to unseen feed-forward backbones without retraining.

\paragraph{Broader training coverage (\oursx).}
We train \oursx by continuing from \ours on reconstructions from seven feed-forward models, including QuerySplat~\cite{li2026querysplat}, ReSplat~\cite{xu2026resplat}, YoNoSplat~\cite{ye2026yonosplat}, TokenGS~\cite{ren2026tokengs}, IDESplat~\cite{long2026idesplat}, SPFSplat~\cite{spfsplat}, and MVSplat~\cite{chen2024mvsplat}, using DL3DV-10K~\cite{ling2024dl3dv} and RealEstate10K (RE10K)~\cite{zhou2018stereo} datasets, with varying view counts, resolutions, and SH degrees.
This broader training exposes the same refinement framework to more diverse reconstruction errors, while retaining its backbone-independent interface and correction rules.
We distinguish performance on training backbones from the zero-shot transfer to unseen backbones.

\subsection{Experimental Setup}
\label{sec:exp-setup}

We evaluate zero-shot transfer of \ours across feed-forward backbones and datasets, alongside in-domain performance of \oursx.
Both models run $T{=}12$ refinement passes with fixed network weights.

\paragraph{Datasets and metrics.}
We evaluate novel-view synthesis on 140 DL3DV~\cite{ling2024dl3dv} and 200 RE10K~\cite{zhou2018stereo} scenes using PSNR, SSIM, and LPIPS.
We also report reconstruction time $T_{\rm recon}$, including initialization, preprocessing, and refinement, and rendering FPS on a single NVIDIA B200 GPU.
Further details are provided in \textit{Suppl.}

\subsection{Comparison with state-of-the-art methods}
\label{sec:exp-pipeline}
\label{sec:exp-indomain}
\label{sec:exp-transfer}
\input{tables/transfer}

\paragraph{Reconstruction quality and efficiency.} 
\Cref{tab:pipeline} compares reconstruction quality and efficiency with feed-forward NVS methods, including Gaussian-based ZipSplat~\cite{veicht2026zipsplat} and decoder-based RayZer~\cite{jiang2025rayzer} and LagerNVS~\cite{szymanowicz2026lagernvs}, alongside learned Gaussian refinement methods~\cite{xu2026resplat,pearl2026learn2splat} on DL3DV~\cite{ling2024dl3dv}.
Without retraining or accessing backbone latent features, \ours refines the initial Gaussians predicted by ReSplat's
stage-1 encoder~\cite{xu2026resplat} and outperforms both its native recurrent refinement and Learn2Splat~\cite{pearl2026learn2splat} across all three quality metrics under both 8 and 16 view settings.
While native ReSplat~\cite{xu2026resplat} refinement and Learn2Splat~\cite{pearl2026learn2splat} use backbone features, \ours obtains refinement signals from the current Gaussians and context observations, demonstrating that ray-space-based correction can be learned and effectively reused across backbones.
With broader training, \oursx achieves the best PSNR, SSIM, and LPIPS among all compared methods.
Both \ours and \oursx retain sub-second reconstruction time comparable to the evaluated feed-forward methods~\cite{veicht2026zipsplat, szymanowicz2026lagernvs, jiang2025rayzer} and achieve rendering speeds above $500$ FPS.
% Compared to Learn2Splat~\cite{pearl2026learn2splat}, \ours achieves over $60\times$ faster reconstruction with a much shorter refinement sequence , reducing repeated rendering and network evaluation.
\Cref{fig:qualitative} shows visual comparisons on DL3DV~\cite{ling2024dl3dv} with $8$ and $16$ context views.
\ours and \oursx produce novel-view renderings with clearer boundaries and sharper details than the compared methods.

\begin{figure}[t]
\centering
\makebox[\columnwidth][c]{\includegraphics[width=1.04\columnwidth,trim=8bp 0bp 7bp 5bp,clip]{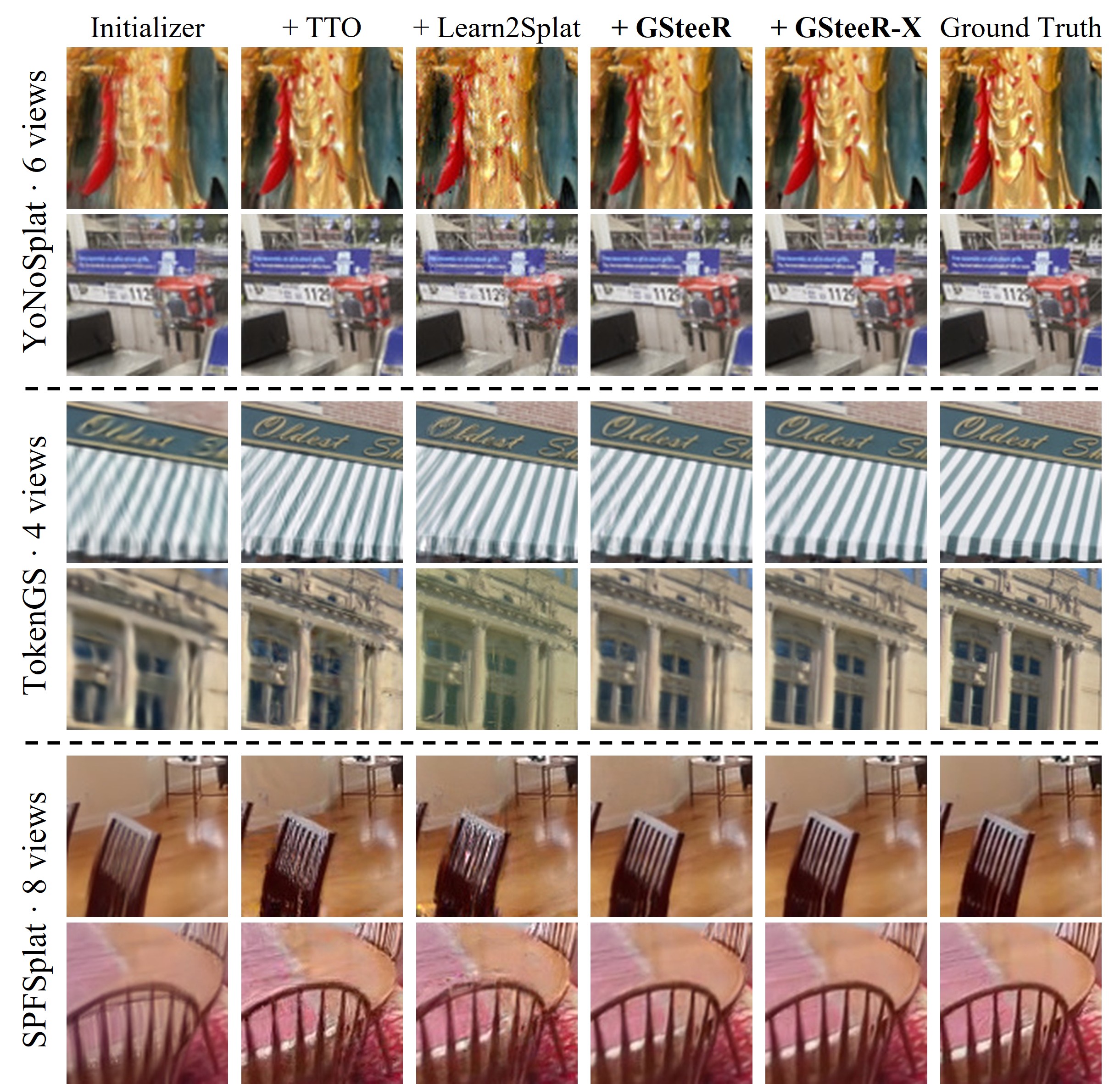}}
\caption{\textbf{Qualitative comparisons of novel-view synthesis across feed-forward backbones.} We compare initial reconstructions from YoNoSplat~\cite{ye2026yonosplat}, TokenGS~\cite{ren2026tokengs}, and SPFSplat~\cite{spfsplat} with results refined by test-time optimization (TTO)~\cite{fan2024instantsplat}, Learn2Splat~\cite{pearl2026learn2splat}, \ours, and \oursx on DL3DV~\cite{ling2024dl3dv} and RE10K~\cite{zhou2018stereo}.}

\label{fig:qualitative-transfer}
\end{figure}

\paragraph{Zero-shot transfer across backbones and datasets.} 
\Cref{tab:transfer} evaluates 3D Gaussian refinement quality across diverse backbones on DL3DV~\cite{ling2024dl3dv} and RE10K~\cite{zhou2018stereo}.
The same \ours improves YoNoSplat~\cite{ye2026yonosplat}, TokenGS~\cite{ren2026tokengs}, and SPFSplat~\cite{spfsplat} reconstructions without retraining.
Despite differences in backbone architectures and Gaussian representations, refinement requires neither their latent features nor a shared pixel-to-Gaussian organization.
Instead, ray-space gradient feedback relates rendering errors to the same corrections predicted by the 3D Gaussian refiner. Learn2Splat~\cite{pearl2026learn2splat} uses randomly
initialized latent features instead of ReSplat backbone features.
\ours outperforms both test-time optimization (TTO)~\cite{fan2024instantsplat} and Learn2Splat~\cite{pearl2026learn2splat}, demonstrating effective transfer across backbones.
% \ours outperforms both test-time optimization (TTO)~\cite{fan2024instantsplat} and Learn2Splat~\cite{pearl2026learn2splat} for YoNoSplat~\cite{ye2026yonosplat} and TokenGS~\cite{ren2026tokengs} backbones.
% On SPFSplat~\cite{spfsplat}, it achieves higher SSIM and lower LPIPS than both baselines, while its PSNR remains slightly lower.
% These results demonstrate effective transfer while showing that the gains vary across reconstruction settings and metrics
With broader training, \oursx achieves the best quality across all three metrics in every group under in-domain evaluation.
Both \ours and \oursx maintain sub-second reconstruction times.
\Cref{fig:qualitative-transfer} presents qualitative results across backbones on DL3DV and RE10K.
\ours reduces blur and structural artifacts across unseen backbones, with broader training in \oursx further improving quality.

%% file: tables/transfer.tex
\providecommand{\sigdn}{\ensuremath{^{\scriptscriptstyle\blacktriangledown}}}
\providecommand{\sigup}{\ensuremath{^{\scriptscriptstyle\blacktriangle}}}
\providecommand{\sigeq}{\ensuremath{^{\scriptscriptstyle\approx}}}
\providecommand{\signa}{\ensuremath{^{\scriptscriptstyle ?}}}
\providecommand{\partialmark}{\ensuremath{^{\scriptscriptstyle\dagger}}}
\providecommand{\refmark}{\ensuremath{^{\scriptscriptstyle\mathrm{r}}}}
\ifdefined\rfbox\else\newsavebox{\rfbox}\fi
\providecommand{\rffit}[1]{\sbox{\rfbox}{#1}\ifdim\wd\rfbox>\linewidth\resizebox{\linewidth}{!}{\usebox{\rfbox}}\else\usebox{\rfbox}\fi}

\begin{table}[t]
\centering\small\setlength{\tabcolsep}{3pt}
\caption{\textbf{Novel-view synthesis comparison across feed-forward backbones on DL3DV~\cite{ling2024dl3dv} and RE10K~\cite{zhou2018stereo}.} Reconstruction time ($T_{\rm recon}$) is measured on a single NVIDIA B200 GPU. \ours is evaluated zero-shot, while \oursx is evaluated in-domain.}
\label{tab:transfer}\label{tab:main}
\begin{tabular*}{\columnwidth}{@{}l@{\extracolsep{\fill}}rrrr@{}}
\toprule
Method & PSNR\up & SSIM\up & LPIPS\down & $T_{\rm recon}$\down\,(s) \\
\midrule
\multicolumn{5}{@{}l}{\textit{YoNoSplat~\cite{ye2026yonosplat}: DL3DV~\cite{ling2024dl3dv}, 6 views, $224^2$, GT cameras}} \\
\midrule
Backbone prediction & 24.74 & 0.818 & 0.139 & \best{0.099} \\
+ TTO~\cite{fan2024instantsplat} & 28.05 & 0.874 & 0.105 & 85.617 \\
+ Learn2Splat~\cite{pearl2026learn2splat} & 26.92 & 0.849 & 0.145 & 66.775 \\
+ \ours & 28.32 & 0.889 & 0.095 & 0.559 \\
+ \oursx & \best{28.76} & \best{0.897} & \best{0.089} & 0.559 \\
\midrule
\multicolumn{5}{@{}l}{\textit{TokenGS~\cite{ren2026tokengs}: DL3DV~\cite{ling2024dl3dv}, 4 views, $256{\times}448$}} \\
\midrule
Backbone prediction & 22.79 & 0.732 & 0.331 & \best{0.035} \\
+ TTO~\cite{fan2024instantsplat} & 24.16 & 0.770 & 0.208 & 20.448 \\
+ Learn2Splat~\cite{pearl2026learn2splat} & 23.60 & 0.756 & 0.233 & 70.745 \\
+ \ours & 24.64 & 0.794 & 0.197 & 0.318 \\
+ \oursx & \best{24.97} & \best{0.805} & \best{0.185} & 0.318 \\
\midrule
\multicolumn{5}{@{}l}{\textit{SPFSplat~\cite{spfsplat}: RE10K~\cite{zhou2018stereo}, 8 views, $256^2$}} \\
\midrule
Backbone prediction & 23.07 & 0.778 & 0.183 & \best{0.169}  \\
+ TTO~\cite{fan2024instantsplat} & 25.56 & 0.812 & 0.176 & 66.643  \\
+ Learn2Splat~\cite{pearl2026learn2splat} & 25.76 & 0.817 & 0.178 & 146.919  \\
+ \ours & 25.36 & 0.825 & 0.154 & 0.936  \\
+ \oursx & \best{25.98} & \best{0.844} & \best{0.135} & 0.936  \\
\bottomrule
\end{tabular*}
\end{table}

%% file: sec/5_analysis_arxiv.tex
\input{tables/ablation}

\subsection{Ablation Study}
\label{sec:analysis}

\Cref{tab:ablation} ablates the effects of rendering-gradient feedback, ray-space representation, gradient-disagreement-guided splitting, and broader training on DL3DV~\cite{ling2024dl3dv} scenes with ReSplat~\cite{xu2026resplat} and YoNoSplat~\cite{ye2026yonosplat} backbones.

\paragraph{Feedback and ray-space representation.}
\textit{Rendering-error feedback} replaces rendering-loss gradients with image residuals inspired by ReSplat~\cite{xu2026resplat}.
The performance drop on both backbones highlights the value of gradient feedback, which describes how Gaussian corrections affect the rendering loss rather than only indicating discrepancies between rendered and observed images.

\textit{World XYZ} uses raw Gaussian states and absolute world-coordinate positional encoding.
Compared with this variant, \textit{\ours w/o split} achieves better PSNR, SSIM, and LPIPS on both ReSplat and YoNoSplat, indicating more effective transfer to unseen backbones.
Broader training in \textit{World XYZ-X} improves results on ReSplat but yields mixed gains on YoNoSplat and still falls short of our ray-space formulation.
This suggests that exposure to multiple backbones alone does not consistently overcome the limitations of world-coordinate refinement.

In world coordinates, the same scene can have different numerical positions and scales, and a fixed positional step produces different projection shifts depending on viewpoint and depth.
Our anchor-relative, depth-normalized states reduce dependence on world-coordinate conventions, while ray-space corrections separate normalized image-plane shifts from relative-depth changes.
Computing feedback in these same correction coordinates gives the refiner a consistent geometric basis for interpreting rendering errors and predicting updates across backbones.
Since \textit{World XYZ} also changes the feedback, update formulation, and observations, the comparison supports this combined design rather than isolating the coordinate frame alone.

\paragraph{Gaussian splitting.}
\textit{\ours w/ random split} increases the Gaussian count
using random selection and copied parent feedback, without
split-specific training.
It improves over \textit{\ours w/o split} on ReSplat but
degrades quality on YoNoSplat, showing that additional
primitives alone do not ensure better refinement.
Copying the parent's feedback does not account for how
the two children contribute differently to the rendered images.
Our method instead reuses information from the existing
rendering backward pass to approximate child-specific gradient
feedback, accounting for each child's position and attributes
without an additional rendering pass.
The children inherit the parent's latent feature but receive
distinct feedback, allowing the shared refiner to predict
separate corrections.
Subsequent passes render the expanded Gaussian set and
refresh this feedback.
The full \ours improves all three quality metrics on both
backbones, supporting the combined use of splitting,
child-specific feedback, and split-aware training.

% A matched supplementary comparison yields similar performance
% for random and disagreement-guided selection at the 80\%
% splitting budget, indicating that these gains should not be
% attributed to the selection criterion alone.

\paragraph{Broader training coverage.}
\textit{World XYZ-X} improves over \textit{World XYZ} on
ReSplat but yields mixed results on YoNoSplat, showing that
training on multiple backbones does not guarantee consistent gains.
In contrast, \oursx improves all three quality metrics over
\ours on both backbones.
These results suggest that our backbone-independent representation
and feedback design help the shared refiner benefit from
diverse reconstruction errors across training backbones.
The broader-training variants are evaluated in-domain,
whereas \ours tests zero-shot transfer.

%% file: tables/ablation.tex
\begin{table}[t]
\centering\small\setlength{\tabcolsep}{2pt}
\caption{\textbf{Ablation study.} We evaluate the effects of rendering-gradient feedback, ray-space representation, Gaussian splitting, and broader training using initial Gaussian predictions from ReSplat~\cite{xu2026resplat} and YoNoSplat~\cite{ye2026yonosplat} on DL3DV~\cite{ling2024dl3dv}.}
\label{tab:ablation}
\begin{tabular*}{\columnwidth}{@{}l@{\extracolsep{\fill}}rrrr@{}}
\toprule
Variant & PSNR$\uparrow$ & SSIM$\uparrow$ & LPIPS$\downarrow$ & $T_{\rm recon}\downarrow$ (s) \\
\midrule
\multicolumn{5}{@{}l}{\textit{ReSplat~\cite{xu2026resplat}: 16 views, $256{\times}448$}} \\
\midrule
Backbone prediction & 26.96 & 0.869 & 0.134 & \best{0.251} \\
% Learn2Splat~\cite{pearl2026learn2splat} & 29.41 & 0.904 & 0.105 & 52.705 \\
Rendering-error feedback & 26.60 & 0.861 & 0.143 & 0.483 \\
World XYZ & 28.33 & 0.892 & 0.136 & 0.436 \\
World XYZ-X & 29.33 & 0.905 & 0.118 & 0.436 \\
\ours w/o split & 29.28 & 0.903 & 0.096 & 0.467 \\
\ours w/ random split & 29.48 & 0.907 & 0.090 & 0.547 \\
\ours & 29.69 & 0.910 & 0.089 & 0.574 \\
\oursx & \best{30.15} & \best{0.918} & \best{0.080} & 0.574 \\
\specialrule{1.1pt}{4pt}{3pt}
\multicolumn{5}{@{}l}{\textit{YoNoSplat~\cite{ye2026yonosplat}: 6 views, $224^2$}} \\
\midrule
Backbone prediction & 24.74 & 0.818 & 0.139 & \best{0.099} \\
% Learn2Splat~\cite{pearl2026learn2splat} & 26.92 & 0.849 & 0.145 & 66.775 \\
Rendering-error feedback & 25.25 & 0.831 & 0.140 & 0.362 \\
World XYZ & 27.88 & 0.882 & 0.111 & 0.353 \\
World XYZ-X & 27.83 & 0.882 & 0.107 & 0.353 \\
\ours w/o split & 28.05 & 0.885 & 0.099 & 0.355 \\
\ours w/ random split & 27.44 & 0.878 & 0.107 & 0.492 \\
\ours & 28.32 & 0.889 & 0.095 & 0.559 \\
\oursx & \best{28.76} & \best{0.897} & \best{0.089} & 0.559 \\
\bottomrule
\end{tabular*}
\vspace{-0.3cm}
\end{table}

%% file: sec/6_conclusion.tex
\section{Conclusion}
\label{sec:conclusion}

We present \ours, a recurrent 3D Gaussian refiner that transfers from a single training backbone to unseen feed-forward backbones without retraining or backbone-specific latent features.
At its core, an anchor-view ray-space representation gives Gaussian states, gradient feedback, and predicted corrections a consistent geometric interpretation across reconstructions. Gradient-disagreement-guided splitting identifies Gaussians with opposing pixel-wise position gradients and splits them into two children, each receiving child-specific feedback for separate corrections.
Experiments on DL3DV and RealEstate10K demonstrate improved novel-view synthesis across diverse backbones, with broader training in \oursx yielding further quality gains.
Both variants maintain sub-second reconstruction times comparable to the evaluated feed-forward methods.
% Limitations are discussed in the \textit{Suppl}.

%% file: sec/X_suppl.tex
\clearpage
\appendix
\setcounter{page}{1}
\setcounter{section}{0}
\maketitlesupplementary

This supplementary document provides method details, additional experiments, and qualitative results that further support \ours.
Specifically, \cref{sec:supp-method-details} describes the method in detail: the ray-space Gaussian states, attribute updates, and gradient feedback processing (\cref{sec:supp-ray-feedback}); the recurrent network with its initialization and relative anchor-camera attention (\cref{sec:supp-network}); splitting and child-specific feedback (\cref{sec:supp-splitting}); and the training coverage, schedule, and losses (\cref{sec:supp-training-evaluation}).
In \cref{sec:supp-coordinate-robustness}, we apply scalings and translations of the world frame to the same reconstruction and its cameras, and show that \ours without splitting maintains its quality, whereas a variant operating in world coordinates degrades.
\Cref{sec:supp-additional-backbones} evaluates \oursx on two additional backbones, IDESplat~\cite{long2026idesplat} and ZipSplat~\cite{veicht2026zipsplat}, in comparison with Learn2Splat~\cite{pearl2026learn2splat}.
\Cref{sec:supp-resolution-agnostic} evaluates novel view synthesis at 2K resolution on DL3DV~\cite{ling2024dl3dv}, where \oursx refines low-resolution DepthSplat~\cite{xu2025depthsplat} Gaussians against the 2K resolution context images and is compared with LGTM~\cite{lao2026lgtm} and ReSplat~\cite{xu2026resplat}.
\Cref{sec:supp-rayspace-ablation} ablates the per-Gaussian anchor view and the ray-space projection, and \cref{sec:supp-split-ablation} ablates the timing and schedule of splitting.
Finally, \cref{sec:supp-qualitative} provides additional qualitative comparisons, and \cref{sec:supp-limitations} discusses limitations.
The supplementary archive also includes an offline project page, \texttt{project\_page/index.html}, which opens directly in a web browser without an internet connection. It contains interactive comparisons at 2K resolution (\cref{sec:supp-resolution-agnostic}) and under world-coordinate transformations (\cref{sec:supp-coordinate-robustness}).

\section{Method Details}
\label{sec:supp-method-details}

% CODE-CHECK A1: confirm depth aggregation (expected/normalized/median), alpha validity threshold,
% interpolation, no-valid-view fallback, and whether depth maps are refreshed every pass or cached.

\subsection{Ray-Space States, Feedback, and Updates}
\label{sec:supp-ray-feedback}
\paragraph{Gaussian attribute updates.}
The learned correction $\hat{\boldsymbol{\nabla}}_i^{\mathrm{anc}}$ in \cref{eq:recurrence-anchor} comprises three positional, three log-scale, three rotational, one opacity-logit, and three DC-color components.
We apply a component-wise $\tanh$ and scaling to the network output to obtain the learned corrections.
% We apply a component-wise $\tanh$ function to the network output.

The anchor-camera position is recovered from ray-space coordinates as
$\mathbf p_i^{\mathrm{anc}}
=e^{d_i^{\mathrm{anc}}}
(u_i^{\mathrm{anc}},v_i^{\mathrm{anc}},1)^\top$.
% With $\alpha=1/407$, t
The positional components update the ray-space coordinates, which are then mapped back to the world frame:
\begin{equation}
\begin{gathered}
\resizebox{\columnwidth}{!}{$
u_i^{\mathrm{anc}\prime}
=u_i^{\mathrm{anc}}+\hat{\nabla}_{i,x}^{\mathrm{anc}},
\quad
v_i^{\mathrm{anc}\prime}
=v_i^{\mathrm{anc}}+\hat{\nabla}_{i,y}^{\mathrm{anc}},
\quad
d_i^{\mathrm{anc}\prime}
=d_i^{\mathrm{anc}}+\hat{\nabla}_{i,d}^{\mathrm{anc}}
$},\\
\boldsymbol\mu_i'
=R_{j_i^{\mathrm{anc}}}^{\top}
\left[
e^{d_i^{\mathrm{anc}\prime}}
(u_i^{\mathrm{anc}\prime},v_i^{\mathrm{anc}\prime},1)^\top
-\mathbf t_{j_i^{\mathrm{anc}}}
\right].
\end{gathered}
\end{equation}

For orientation, let $Q_i$ be the rotation matrix corresponding to the world-frame quaternion $\mathbf q_i$, and let $Q_i^{\mathrm{anc}}=R_{j_i^{\mathrm{anc}}}Q_i$.
We compose the anchor-frame rotation with the predicted rotation correction $\hat{\boldsymbol{\nabla}}_{i,\mathrm{rot}}^{\mathrm{anc}} \in\mathbb R^3$ and transform it back to the world frame:
\begin{equation}
Q_i'=R_{j_i^{\mathrm{anc}}}^{\top}
\exp([\hat{\boldsymbol{\nabla}}_{i,\mathrm{rot}}^{\mathrm{anc}}]_\times)
Q_i^{\mathrm{anc}},
\end{equation}
where $[\cdot]_\times$ is the skew-symmetric cross-product matrix.

Scale corrections are applied in log space, while opacity is updated through logit-space corrections.
DC color coefficients receive additive corrections, whereas higher-order SH coefficients remain fixed.
The depth-normalized Gaussian attributes are recomputed after each update.

% We add scale corrections to the log-scales in descending size order and map them back to the stored axes, averaging corrections for tied axes.
% DC coefficients receive additive corrections, while higher-order SH coefficients remain unchanged.
% For opacity, we add the predicted correction to its logit and apply the resulting sigmoid difference to the stored opacity, clamping the result to $[0,1]$.
% Depth-normalized input attributes are recomputed after each update.

\paragraph{Gradient feedback processing.}
We apply channel-wise RMS normalization and a signed-log transform to the descent direction derived from $\boldsymbol{\nabla}_i^{\mathrm{anc}}$ in \cref{eq:grad}.
Together with the direct-opacity gradient, gradient-magnitude statistics, and rendering-loss value, the processed gradients form a 29-dimensional feedback vector $\mathbf f_i^t$.
Feedback is recomputed at each pass and detached during training.

\subsection{Recurrent Network and Initialization}
\label{sec:supp-network}
\paragraph{Initialization and recurrent inputs.}
To initialize the recurrent latent feature for each Gaussian, we construct a 512-dimensional feature $\mathbf F_i^0$ from its anchor-view Gaussian state and local image observations.
Let $\mathbf s_i^{\mathrm{enc}}\in\mathbb R^{17}$ denote its encoded anchor-view Gaussian state and $\mathbf o_i^{\mathrm{obs}}\in\mathbb R^{86}$ its local observation vector.
The Gaussian state encodes geometry, opacity, appearance, and visibility in the anchor view, while the observation vector combines sampled RGB, a local image patch, and geometric cues including surface normals, relative depth, and cross-view agreement.
We concatenate these vectors, apply LayerNorm, and use a linear projection to initialize the latent feature:
\begin{equation}
\mathbf F_i^0=W_{\mathrm{in}}\operatorname{LN}\bigl([\mathbf s_i^{\mathrm{enc},0};\mathbf o_i^{\mathrm{obs}}]\bigr).
\end{equation}
Here, $W_{\mathrm{in}}$ maps 103 input channels to a 512-dimensional latent feature.
The observation vector is sampled once at the initial anchor-view projection and is not refreshed in later passes.
At each pass, separate linear projections of the current 17-dimensional anchor-view Gaussian state and the 29-dimensional feedback vector $\mathbf f_i^t$ are added to the retained latent:
\begin{equation}
\widetilde{\mathbf F}_i^t=\mathbf F_i^t+W_{\mathrm{st}}\mathbf s_i^{\mathrm{enc},t}+W_{\mathrm{fb}}\mathbf f_i^t.
\end{equation}
The Gaussian-state projection is applied at pass zero as well as later passes, in addition to the Gaussian state used for initialization.

\paragraph{Relative anchor-camera attention.}
Since each Gaussian selects its own anchor view, neighboring Gaussians may represent their geometric states in different camera frames.
To account for these differences during k-NN attention, we employ PRoPE~\cite{li2026cameras} to encode relative anchor-camera transformations.
For each Gaussian, we construct a normalized world-to-camera matrix:
\begin{equation}
D_i=\begin{bmatrix}
R_{j_i^{\mathrm{anc}}} & \mathbf t_{j_i^{\mathrm{anc}}}/m\\
\mathbf0^\top & 1
\end{bmatrix},
\end{equation}
where $m$ is the scene median camera-space depth.
Each $4\times4$ matrix is tiled over four-channel groups in a 64-channel attention head.
For a query Gaussian $i$ and neighboring Gaussian $k$, queries are transformed by $D_i^\top$, keys and values by $D_k^{-1}$, and the attention output by $D_i$.
The resulting query--key interaction for each four-channel group is
\begin{equation}
\mathbf q_i^\top D_iD_k^{-1}\mathbf k_k,
\end{equation}
where $\mathbf q_i$ and $\mathbf k_k$ denote attention queries and keys, not Gaussian orientations.
The geometric factor depends only on the relative anchor-camera transform and becomes the identity when the two Gaussians share an anchor view.
Since ray-space coordinates use normalized image-plane positions, camera intrinsics are set to the identity in this encoding.
Normalizing camera translations by $m$ makes the relative transform invariant to consistent scene rescaling.
PRoPE adds no learnable parameters to the network.

% \paragraph{Relative anchor-camera attention.}
% For PRoPE~\cite{li2026cameras}, we construct the normalized world-to-camera matrix for each Gaussian
% \begin{equation}
% D_i=\begin{bmatrix}
% R_{j_i^{\mathrm{anc}}} & \mathbf t_{j_i^{\mathrm{anc}}}/m\\
% \mathbf0^\top & 1
% \end{bmatrix},
% \end{equation}
% where $m$ is the scene median camera-space depth.
% Each $4\times4$ matrix is tiled over four-channel groups in a 64-channel attention head.
% For a query Gaussian $i$ and neighboring Gaussian $k$, queries are transformed by $D_i^\top$, keys and values by $D_k^{-1}$, and the attention output by $D_i$.
% For each four-channel group, the query--key interaction becomes
% \begin{equation}
% \mathbf q_i^\top D_iD_k^{-1}\mathbf k_k,
% \end{equation}
% where $\mathbf q_i$ and $\mathbf k_k$ here denote attention queries and keys, not Gaussian orientations.
% The geometric factor depends only on the relative anchor-camera transform and is the identity for a shared anchor.
% Camera intrinsics are set to the identity in this encoding because the representation uses normalized image coordinates, reducing the geometric transform to relative rigid-camera motion.
% Dividing translations by $m$ also makes this relative transform invariant to consistent scene rescaling.
% This PRoPE~\cite{li2026cameras} operation adds no learned parameters and preserves compatibility with the existing network weights.

\subsection{Splitting and Child-Specific Processing}
\label{sec:supp-splitting}
During evaluation, we select Gaussians with the highest
splitting scores $s_i^{\mathrm{split}}$, up to 80\% of the
input population.
During training, \ours and \oursx use splitting budgets of
20\% and 80\% of the input Gaussian population, respectively.
After splitting, we reuse pixel-level loss sensitivities
from the parent rendering to compute child-specific gradient
feedback, accounting for each child's geometry and appearance
and the siblings' depth ordering and mutual attenuation.
This provides separate correction signals without rendering
the expanded Gaussian set again.
The feedback is approximate because the rendering loss
and visibility are not fully recomputed after splitting.
For backbones using a different renderer, an auxiliary
gsplat render supplies these signals.

\subsection{Training Details}
\label{sec:supp-training-evaluation}
\label{sec:supp-training-buckets}
\label{sec:supp-objectives}

\paragraph{Training coverage.}
We train \ours on frozen QuerySplat~\cite{li2026querysplat} reconstructions from DL3DV~\cite{ling2024dl3dv}, using 16 context views at $512\times512$ and rendering at $256\times256$.
Broader training for \oursx uses seven backbones on DL3DV~\cite{ling2024dl3dv} and RealEstate10K~\cite{zhou2018stereo}, spanning 2--16 context views, different image resolutions, and SH degrees 0, 2, and 3.
Each training trajectory uses six target views, randomly sampled from 16 stored views for \oursx.
% Each training trajectory uses $6$ target views; broader training randomly samples these from 16 stored target views.

\paragraph{Training schedule.}
\oursx is trained for 80K steps starting from the \ours checkpoint trained on QuerySplat~\cite{li2026querysplat}.
Both variants are trained with short (1--3 passes) and long (6, 9, or 12 passes) refinement sequences.
We backpropagate through all passes in short sequences and only the final three passes in long sequences.
We use AdamW with weight decay $0.05$.
The initial learning rate warms up to $10^{-4}$ over 500 steps and follows cosine decay.
Broader-training continuation warms up to $3\times10^{-5}$ over 1K steps and decreases thereafter.

\paragraph{Loss and weights.}
We use the rendering loss with weights $1$ for $\ell_1$ and $0.05$ for LPIPS~\cite{zhang2018lpips}.
We combine losses across supervised passes, assigning greater weight to later passes.
We add an opacity sparsity term~\cite{kheradmand2024mcmc} with weight $0.01$, applied to the mean opacity of the final Gaussian set.
Both training variants use the same loss weights.

\section{Additional Experiments}

\input{tables/supp_wctrans}

\begin{figure*}[t]
\centering
\setlength{\tabcolsep}{1pt}
\renewcommand{\arraystretch}{0.8}
\begin{tabular}{@{}c@{\hspace{3pt}}c@{\hspace{4pt}}cccc@{}}
 & & \footnotesize Original & \footnotesize Scale $\times8$ & \footnotesize Translation $+5d$ & \footnotesize Translation $-5d$ \\
\rotatebox{90}{\parbox{0.105\textwidth}{\centering\footnotesize World XYZ}} & \includegraphics[width=0.185\textwidth]{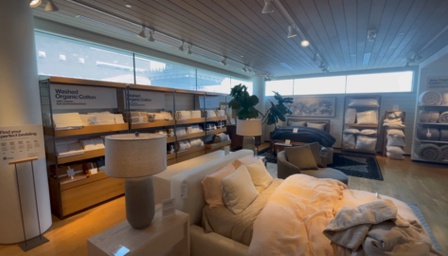} & \includegraphics[width=0.185\textwidth]{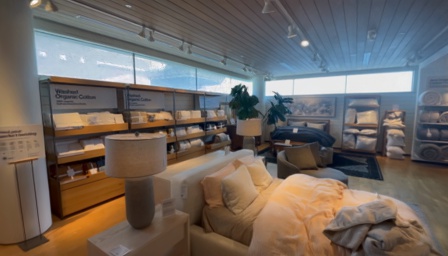} & \includegraphics[width=0.185\textwidth]{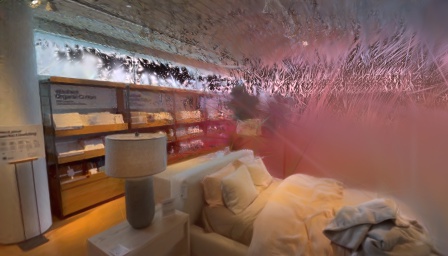} & \includegraphics[width=0.185\textwidth]{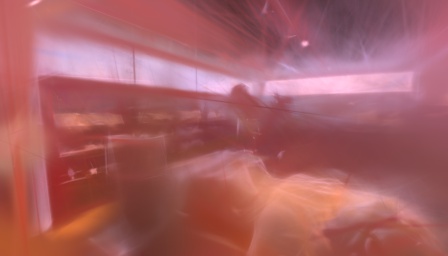} & \includegraphics[width=0.185\textwidth]{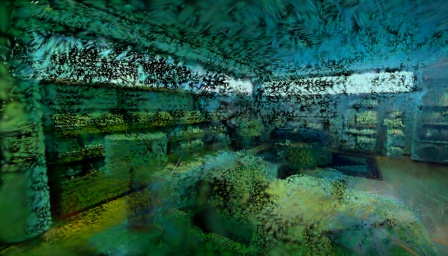} \\
 & \scriptsize Ground truth & \scriptsize 36.15\,dB & \scriptsize 17.35\,dB & \scriptsize 15.49\,dB & \scriptsize 12.34\,dB \\[2pt]
\rotatebox{90}{\parbox{0.105\textwidth}{\centering\footnotesize \ours w/o split}} & \includegraphics[width=0.185\textwidth]{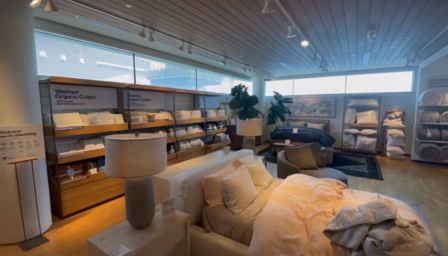} & \includegraphics[width=0.185\textwidth]{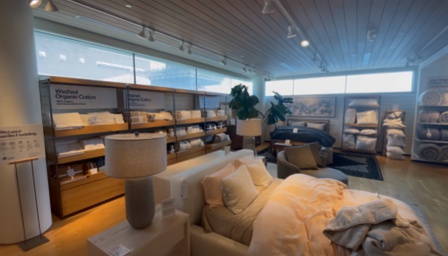} & \includegraphics[width=0.185\textwidth]{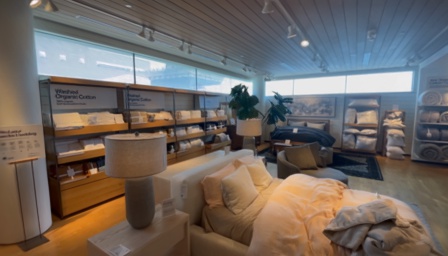} & \includegraphics[width=0.185\textwidth]{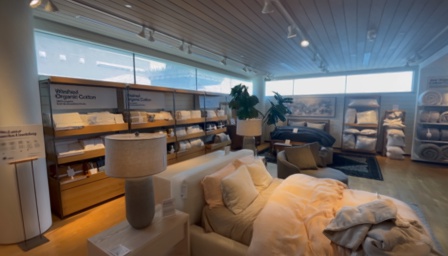} & \includegraphics[width=0.185\textwidth]{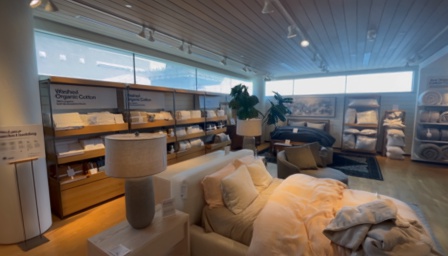} \\
 & \scriptsize ReSplat (input), 33.62\,dB & \scriptsize 36.00\,dB & \scriptsize 36.03\,dB & \scriptsize 36.00\,dB & \scriptsize 36.01\,dB \\
\end{tabular}
\caption{\textbf{Qualitative comparison of robustness to world-coordinate transformations.} Both refiners start from the same ReSplat~\cite{xu2026resplat} reconstruction (bottom left) on DL3DV~\cite{ling2024dl3dv} and are evaluated under the coordinate transformations in \cref{tab:supp-coordinate-robustness}. While World XYZ produces severe reconstruction artifacts under scaling and translation, \ours maintains consistent reconstruction quality across transformations.}
\label{fig:supp-coordinate-robustness}
\end{figure*}

\subsection{Robustness to World-Coordinate Transformations}
\label{sec:supp-coordinate-robustness}

A refiner that transfers across feed-forward backbones should not depend on an arbitrary choice of world-coordinate origin or scene scale.
Changing these conventions alters the numerical Gaussian states and correction magnitudes, even when the underlying reconstruction and its projections remain unchanged.
Our anchor-relative, depth-normalized representation is designed to reduce this dependence by expressing rendering feedback and predicted corrections in consistent geometric coordinates.
Cross-backbone comparisons alone cannot directly test this property, since the initial reconstruction quality and Gaussian distributions also change.
We therefore transform the same reconstruction and its cameras together, testing whether refinement quality remains consistent when only the coordinate representation changes.

We compare \textit{\ours w/o split} and \textit{World XYZ} under the same evaluation settings as \cref{tab:ablation}, using a fixed Gaussian population.
Each refiner's pretrained checkpoint and refinement settings remain fixed across transformations, without retraining.

\paragraph{Transformation protocol.}
For each scene, we transform Gaussian centers as
\begin{equation}
\boldsymbol{\mu}_i'=s\boldsymbol{\mu}_i+\mathbf b.
\end{equation}
For scaling, we use $s\in\{4,8\}$ and $\mathbf b=\mathbf0$, and multiply Gaussian scales by $s$.
For translation, we use $s=1$ and $\mathbf b=kd(1,1,1)^\top$, with $k\in\{-10,-5,5,10\}$.
Here, $d$ is computed once from the original reconstruction as the median camera-space $Z$ coordinate of valid backbone-predicted observation points pooled across all context views.
Thus, $k$ specifies the displacement along each world axis in units of the scene's typical viewing depth; the translation magnitude is $\sqrt{3}|k|d$.
For world-to-camera extrinsics $(R_j,\mathbf t_j)$, the corresponding transformation is
\begin{equation}
R_j'=R_j,\qquad
\mathbf t_j'=s\mathbf t_j-R_j\mathbf b.
\end{equation}
Camera intrinsics and input images remain unchanged.
These transformations preserve the scene's projections while changing its world-coordinate representation.
After refinement, we map the Gaussian centers and scales back to the original coordinates and evaluate using the original target cameras.
The Original condition denotes refinement without a coordinate transformation, and $\Delta$PSNR is measured relative to this condition for each method.

\paragraph{Results.}
\cref{tab:supp-coordinate-robustness} shows that World XYZ loses reconstruction quality under scaling and translation on both backbones, despite unchanged scenes and camera projections.
Its absolute world-coordinate inputs and correction magnitudes depend on the chosen origin and scene scale.
The degradation suggests that World XYZ learns dependencies on the coordinate conventions encountered during training, limiting its robustness to such changes.
As shown in \cref{fig:supp-coordinate-robustness}, World XYZ produces strong color casts and corrupted geometry under scaling and translation.

In contrast, \textit{\ours w/o split} maintains nearly unchanged quality on both backbones.
Global translation cancels in the anchor camera frame, while global rescaling preserves normalized image-plane coordinates, depth-normalized scales, and the relative depth discrepancy used for anchor selection.
Although log-depth shifts by a constant under rescaling, additive log-depth corrections retain the same relative depth meaning.
These properties allow the refiner to interpret gradient feedback and predict geometrically consistent corrections across coordinate conventions, yielding nearly identical reconstruction quality and visually consistent renderings in \cref{fig:supp-coordinate-robustness}.
Since World XYZ also differs in feedback, observations, and update parameterization, these results support the robustness of our overall refinement design rather than the coordinate frame alone.

\subsection{Additional Comparisons across Feed-Forward Backbones}
\label{sec:supp-additional-backbones}
\Cref{tab:supp-cached-backbones} compares refinement of IDESplat~\cite{long2026idesplat} and ZipSplat~\cite{veicht2026zipsplat} reconstructions on DL3DV~\cite{ling2024dl3dv} and RealEstate10K~\cite{zhou2018stereo}, respectively.
% Learn2Splat~\cite{pearl2026learn2splat} uses 2,000 updates, while \oursx uses 12 refinement passes.
Using the same settings as in \cref{tab:pipeline,tab:transfer},
we run Learn2Splat~\cite{pearl2026learn2splat} for 2,000 updates following its original evaluation protocol, 
and \oursx for 12 refinement passes
(TTO~\cite{fan2024instantsplat} in \cref{tab:transfer} uses 1,000 iterations).
\oursx achieves the best PSNR, SSIM, and LPIPS among the compared methods on both backbones.
IDESplat~\cite{long2026idesplat} is included in \oursx training, whereas ZipSplat~\cite{veicht2026zipsplat} is unseen during training.
These results demonstrate effective refinement on both a training backbone and an unseen backbone, supporting transfer beyond the training mixture.

% \paragraph{AnySplat refinement.} TBD

\begin{table}[t]
\centering
\caption{\textbf{Quantitative comparisons of novel-view synthesis across additional feed-forward backbones.} IDESplat~\cite{long2026idesplat} is evaluated on DL3DV~\cite{ling2024dl3dv} with 6 context and 16 target views at $256\times448$, and ZipSplat~\cite{veicht2026zipsplat} on RealEstate10K~\cite{zhou2018stereo} with 8 context and 8 target views at $256\times256$.}
\label{tab:supp-cached-backbones}
\small
\begin{tabular}{lrrr}
\toprule
Method & PSNR $\uparrow$ & SSIM $\uparrow$ & LPIPS $\downarrow$ \\
\midrule
\multicolumn{4}{l}{IDESplat~\cite{long2026idesplat} / DL3DV~\cite{ling2024dl3dv}} \\
\midrule
Backbone prediction & 23.95 & 0.806 & 0.176 \\
+ Learn2Splat~\cite{pearl2026learn2splat} & 25.63 & 0.826 & 0.178 \\
% \ours & 25.80 & .838 & .153 \\
+ \oursx & \textbf{26.63} & \textbf{0.856} & \textbf{0.138} \\
\midrule
\multicolumn{4}{l}{ZipSplat~\cite{veicht2026zipsplat} / RealEstate10K~\cite{zhou2018stereo}} \\
\midrule
Backbone prediction & 24.37 & 0.785 & 0.146 \\
+ Learn2Splat~\cite{pearl2026learn2splat} & 24.41 & 0.780 & 0.155 \\
% \ours & \textbf{24.80} & .792 & .135 \\
+ \oursx & \textbf{24.79} & \textbf{0.796} & \textbf{0.132} \\
\bottomrule
\end{tabular}
\end{table}

% \paragraph{Large Gaussian reconstructions.}
% A separate MVP setting with 64 input views at $256\times256$ improves from 16.342 to 19.757\,dB on eight scenes, with LPIPS decreasing from 0.418 to 0.327.
% This evaluation uses the MVP-dagger opacity adaptation; the converted input yields 16.310\,dB before refinement.
% Higher-resolution MVP runs remain limited by memory and numerical failures. On a three-scene $544\times544$ diagnostic, pruning to one million Gaussians reduces PSNR from 17.391 to 14.994\,dB; refinement recovers it to 16.996\,dB, still below the original reconstruction.
% These results distinguish recovery of pruning damage from improvement over the unpruned backbone.

\begin{table}[t]
\centering
\caption{\textbf{High-resolution novel view synthesis on DL3DV under two-view setting.} All methods use two context views and render target views at 2K resolution ($1024\times1920$). Backbone and refiner inputs are the context-image resolutions used by the feed-forward model and by its refinement (ReSplat's own recurrent updates or \oursx); -- denotes no refinement. $^\dagger$Reported results in the original LGTM paper~\cite{lao2026lgtm} as its 2K checkpoint is not released.}
\label{tab:supp-resolution-agnostic}
\footnotesize
\setlength{\tabcolsep}{3pt}
\resizebox{\columnwidth}{!}{%
\begin{tabular}{lccrrr}
\toprule
 & \multicolumn{2}{c}{Input} & & & \\
\cmidrule(lr){2-3}
Method & Backbone & Refiner & PSNR $\uparrow$ & SSIM $\uparrow$ & LPIPS $\downarrow$ \\
\midrule
DepthSplat-LGTM$^\dagger$ & $1024\times1920$ & -- & 26.22 & 0.832 & 0.159 \\
LGTM, released 4K & $1024\times1920$ & -- & 13.01 & 0.333 & 0.596 \\
ReSplat & $256\times480$ & $256\times480$ & 23.89 & 0.725 & 0.352 \\
ReSplat & $1024\times1920$ & $1024\times1920$ & 17.09 & 0.627 & 0.546 \\
DepthSplat & $1024\times1920$ & -- & 24.02 & 0.818 & 0.180 \\
DepthSplat & $448\times832$ & -- & 19.37 & 0.724 & 0.202 \\
\midrule
DepthSplat + \oursx & $448\times832$ & $1024\times1920$ & \textbf{27.36} & \textbf{0.862} & \textbf{0.138} \\
\bottomrule
\end{tabular}}
\end{table}

\subsection{High-Resolution Gaussian Refinement}
\label{sec:supp-resolution-agnostic}

Feed-forward 3DGS models are typically trained at specific input resolutions and may suffer from substantial performance degradation when evaluated at different resolutions.
In contrast, the backbone-independent design of \ours allows the backbone and refinement resolutions to be decoupled, enabling high-resolution refinement of Gaussian predictions obtained from low-resolution inputs.
To evaluate this capability, we follow the DL3DV evaluation protocol of LGTM~\cite{lao2026lgtm} at 2K resolution ($1024\times1920$).

\begin{figure*}[!t]
\centering
\setlength{\tabcolsep}{1pt}
\renewcommand{\arraystretch}{0.8}
\begin{tabular}{@{}cccccc@{}}
\includegraphics[width=0.163\textwidth]{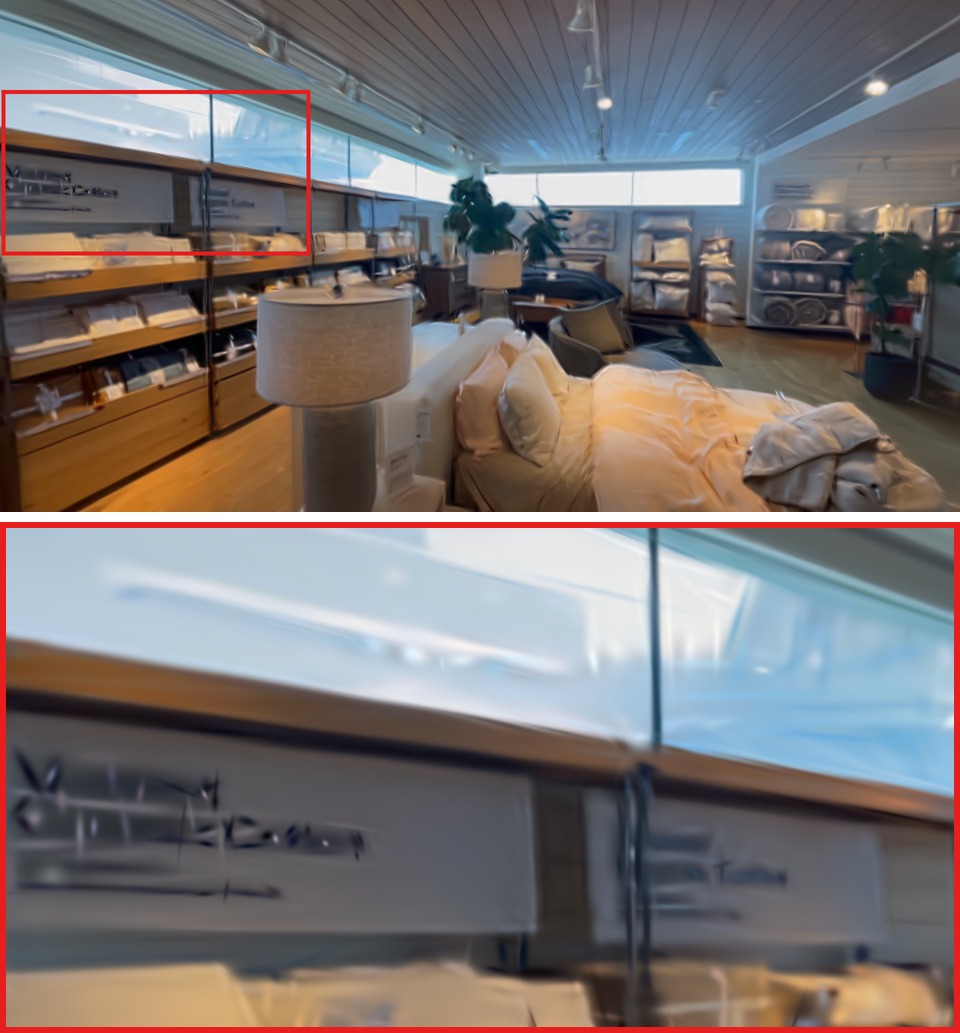} &
\includegraphics[width=0.163\textwidth]{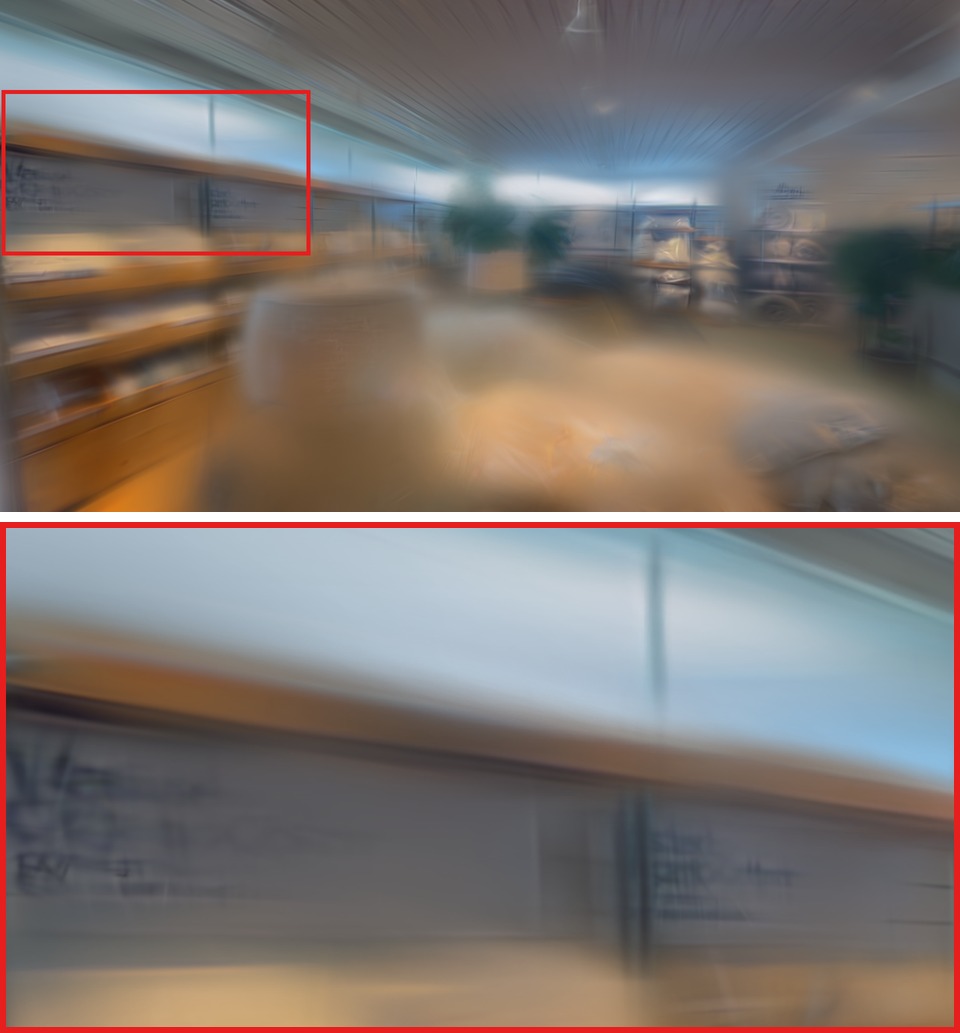} &
\includegraphics[width=0.163\textwidth]{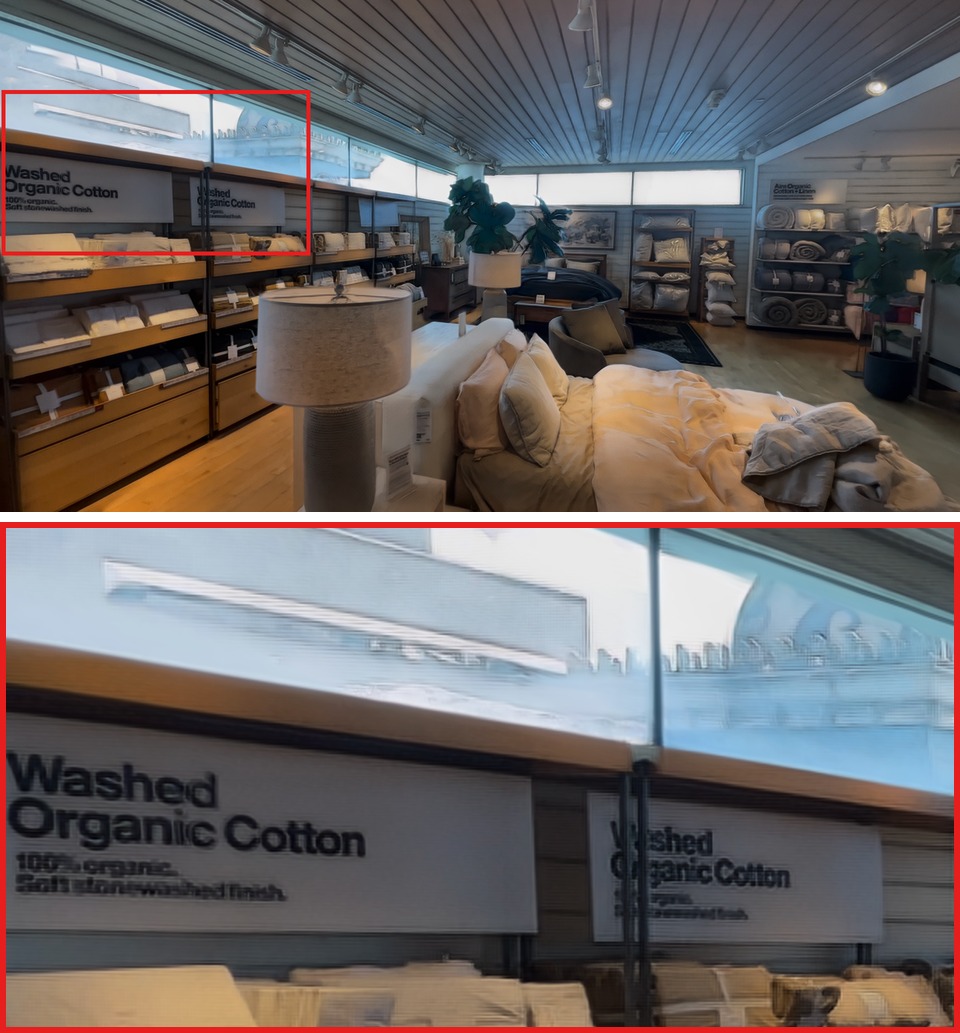} &
\includegraphics[width=0.163\textwidth]{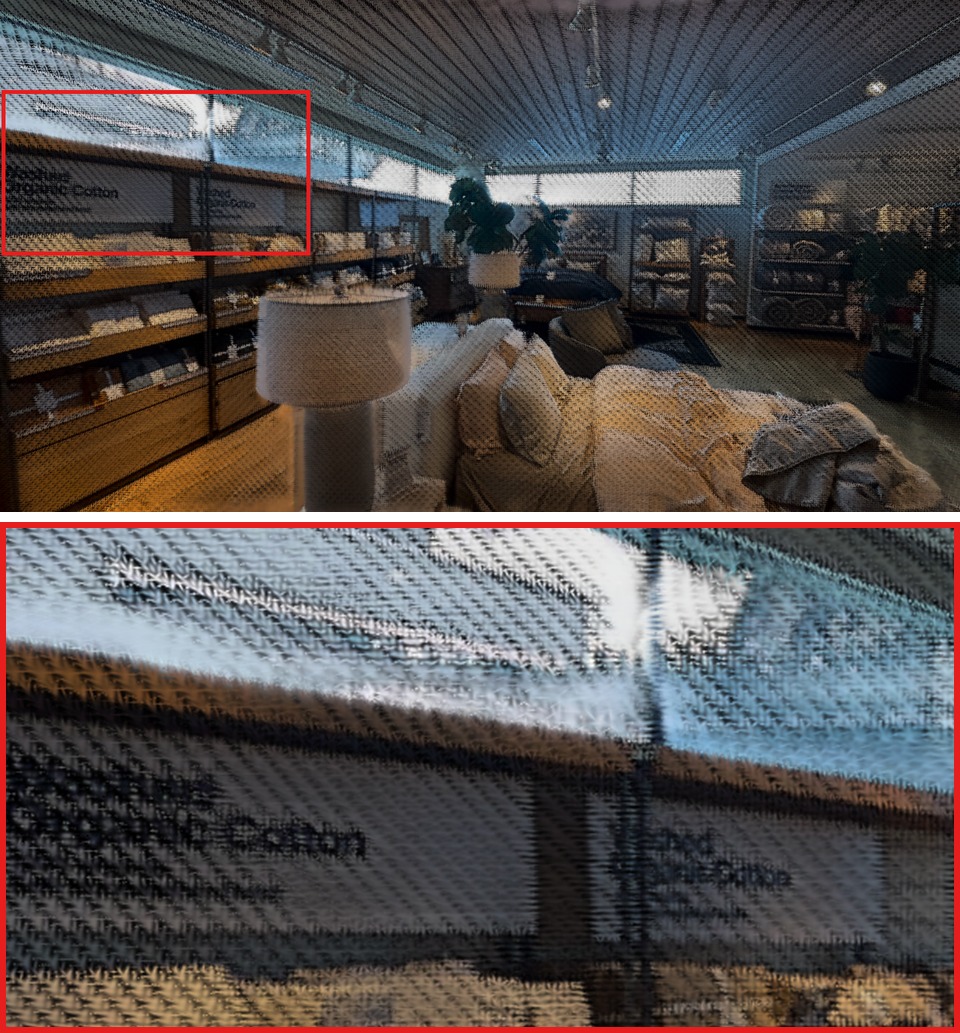} &
\includegraphics[width=0.163\textwidth]{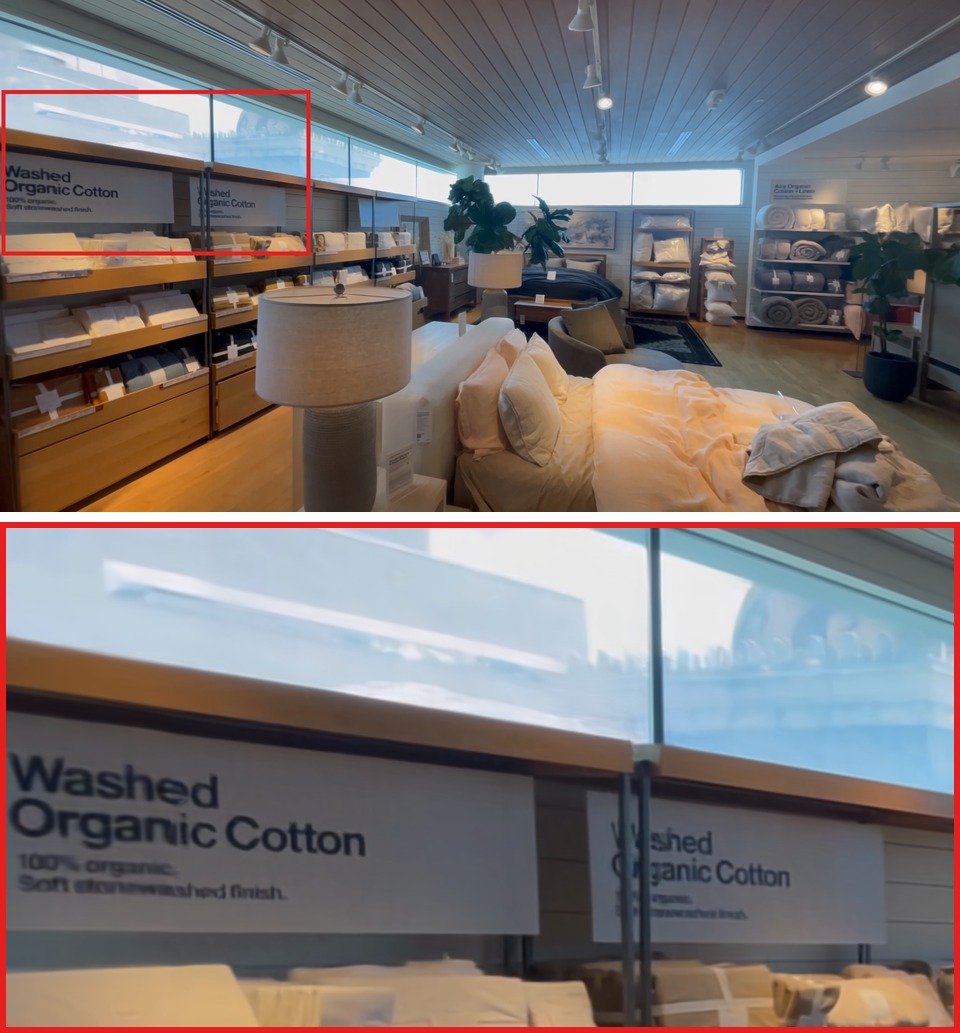} &
\includegraphics[width=0.163\textwidth]{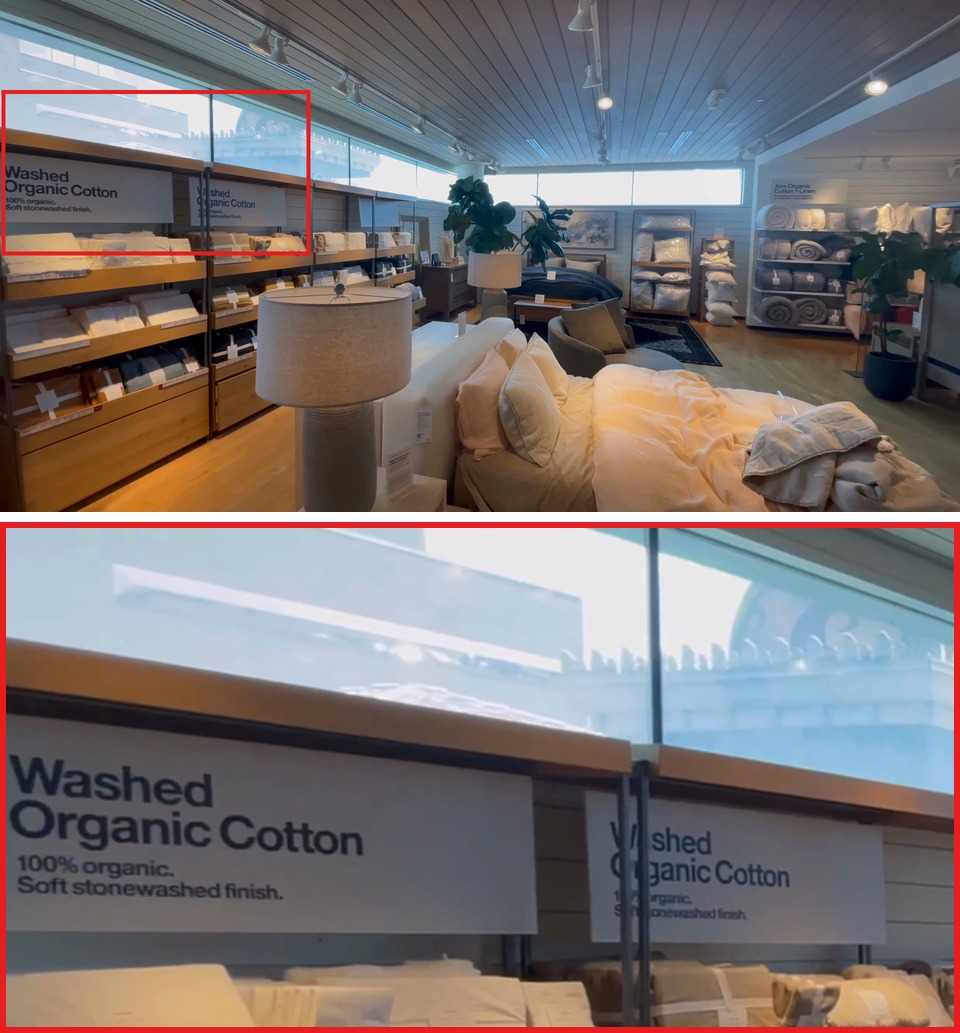} \\
\footnotesize ReSplat & \footnotesize ReSplat & \footnotesize DepthSplat & \footnotesize LGTM, released 4K & \footnotesize DepthSplat + \oursx & \footnotesize Ground truth \\
\scriptsize $256\times480$ / 28.55\,dB & \scriptsize $1024\times1920$ / 17.65\,dB & \scriptsize $448\times832$ / 21.60\,dB & \scriptsize $1024\times1920$ / 15.16\,dB & \scriptsize $448\times832$ / \textbf{32.35}\,dB & \\
\end{tabular}
\caption{\textbf{Qualitative comparison at 2K ($1024\times1920$) resolution on DL3DV~\cite{ling2024dl3dv}.} One target view of a scene from \cref{tab:supp-resolution-agnostic}, with the red box enlarged in the bottom row. Below each method are its backbone input resolution and the PSNR of this view. ReSplat includes its four recurrent refinement updates. Zoom in for details.}
\label{fig:supp-resolution-agnostic}
\end{figure*}

As shown in \cref{tab:supp-resolution-agnostic} and \cref{fig:supp-resolution-agnostic}, both ReSplat~\cite{xu2026resplat} and LGTM~\cite{lao2026lgtm} exhibit sensitivity to input resolution.
ReSplat performs substantially worse when directly processing images at 2K resolution than at its native resolution, while LGTM's released 4K checkpoint also exhibits severe performance degradation at 2K resolution.
In contrast, \oursx refines low-resolution Gaussian predictions from DepthSplat~\cite{xu2025depthsplat} using context images at 2K resolution, improving PSNR by 7.99\,dB and surpassing the reported results of LGTM at 2K resolution across all three quality metrics. Notably, \oursx outperforms direct prediction with DepthSplat on input images at 2K resolution by over $+3$\,dB while using $3{\times}$ fewer primitives ($1.34\text{M}$ vs.\ $3.93\text{M}$).
These results demonstrate that our framework enables high-resolution reconstruction without requiring feed-forward backbones to operate at the target resolution.

% Current feed-forward 3DGS methods are designed for distinct regimes, including standard pose-required reconstruction~\cite{xu2025depthsplat}, pose-free estimation~\cite{ye2026yonosplat, spfsplat}, pixel-unaligned compaction~\cite{xu2026resplat, ren2026tokengs}, and high-resolution synthesis~\cite{lao2026lgtm}. However, each model, and even individual checkpoints of the same method, is typically trained at a fixed resolution and degrades sharply when evaluated at different resolutions. In this experiment, we adopt the 2K DL3DV evaluation protocol from LGTM~\cite{lao2026lgtm} to evaluate the resolution robustness of our framework. As shown in \cref{tab:supp-resolution-agnostic} and \cref{fig:supp-resolution-agnostic}, prior methods~\cite{lao2026lgtm, xu2026resplat} perform poorly when tested away from their native training resolution. In particular, feeding 2K images directly into ReSplat yields worse results than feeding low-resolution inputs closer to its native $256{\times}480$ training resolution. LGTM is similarly sensitive to input scale. Evaluating with its released 4K checkpoint significantly degrades performance. In contrast, \oursx, initialized from low-resolution DepthSplat primitives, even surpasses the official 2K results reported in the LGTM manuscript. These findings demonstrate that \oursx can be used as a plugin, enabling flexible-resolution inference across diverse architectural families.

\subsection{Ablation of Ray-Space Representation}
\label{sec:supp-rayspace-ablation}
\input{tables/supp_rayspace}
We further examine the effectiveness of our ray-space representation by using a single shared anchor view for all Gaussians and removing ray-space projection.
Following the protocol in \cref{tab:ablation}, we train each variant on QuerySplat and evaluate it on the unseen ReSplat backbone.
As shown in \cref{tab:supp-rayspace}, shared anchor-view normalization alone provides limited improvements over World XYZ.
In contrast, combining per-Gaussian anchor-view normalization with ray-space projection improves PSNR by 0.86\,dB and achieves better results across all three metrics, supporting the effectiveness of our representation for cross-backbone transfer.

\subsection{Gaussian Splitting Analysis}
\label{sec:supp-split-ablation}
\input{tables/supp_splitting_timing}

\paragraph{Splitting pass.}
\Cref{tab:supp-final-split-timing} evaluates the effect of the splitting pass under a fixed splitting budget of $f=0.8$.
Splitting at $t=1$ achieves the highest PSNR on both backbones, whereas delaying splitting to $t=10$ reduces PSNR by 0.98\,dB and 0.88\,dB on ReSplat and YoNoSplat, respectively.
These results suggest that earlier splitting improves reconstruction quality by allowing more recurrent refinement passes for the child Gaussians.

\input{tables/supp_splitting_repeat}

\paragraph{Splitting schedule.}
\cref{tab:supp-final-split-schedule} compares single-pass and repeated splitting under the same total splitting budget.
Single-pass splitting consistently achieves better performance on both backbones.
Together with the splitting pass analysis, these results support our design choice of performing splitting once at an early refinement pass.

% \subsection{Computational Costs}

\subsection{Additional Qualitative Results}
\label{sec:supp-qualitative}
\begin{figure*}[p]
\centering
\includegraphics[width=0.95\textwidth]{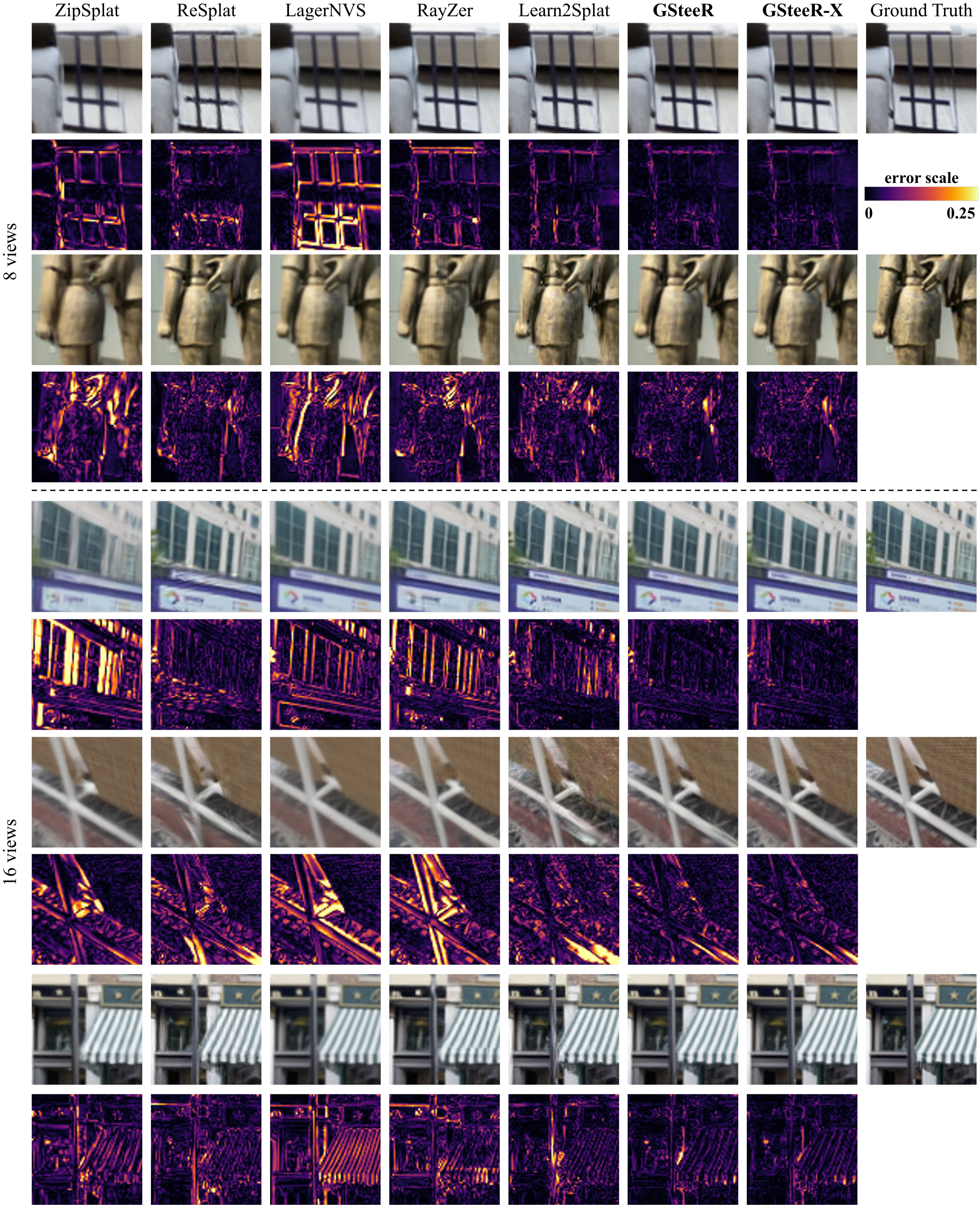}
\caption{\textbf{Qualitative comparisons on DL3DV with 8 and 16 context views.} Error maps visualize pixel-wise differences between the novel-view renderings and ground-truth images for ZipSplat~\cite{veicht2026zipsplat}, ReSplat~\cite{xu2026resplat}, LagerNVS~\cite{szymanowicz2026lagernvs}, RayZer~\cite{jiang2025rayzer}, Learn2Splat~\cite{pearl2026learn2splat}, \ours, and \oursx. Zoom in for details.}
\label{fig:supp-qualitative-pipeline}
\end{figure*}

\cref{fig:supp-qualitative-pipeline} provides additional qualitative comparisons for the 8- and 16-context-view settings in \cref{tab:pipeline}.
We also visualize pixel-wise error maps to better highlight reconstruction errors across competing methods.
Both \ours and \oursx reduce reconstruction errors, particularly around object boundaries and fine structures, while recovering sharper details and more consistent scene geometry.
% These visual comparisons further support the quantitative improvements reported in the main paper.

% \begin{figure*}[p]
% \centering
% \includegraphics[width=\textwidth]{fig/qualitative_supple_table2.jpg}
% \caption{\textbf{Qualitative comparisons across feed-forward backbones.} Novel-view renderings and error maps for YoNoSplat, TokenGS, and SPFSplat reconstructions, comparing the backbone predictions, test-time optimization, Learn2Splat, \ours, and \oursx. Ground-truth images are shown in the rightmost column. Zoom in for details.}
% \label{fig:supp-qualitative-transfer}
% \end{figure*}

\section{Limitations}
\label{sec:supp-limitations}
While \ours effectively refines Gaussian predictions from diverse feed-forward backbones, two limitations remain.
First, our framework targets relatively dense Gaussian representations, and its limited refinement and splitting budget may be insufficient to recover missing geometry and appearance from sparse SfM initializations.
Second, although \ours learns refinement rules supervised by novel views during training, its refinement feedback at inference is derived solely from context views.
Consequently, regions with limited visibility remain difficult to refine, potentially leading to artifacts at novel viewpoints.
Extending learned refinement to sparse initial representations and improving reconstruction in poorly observed regions remain important directions for future work.

% \section{Limitations}
% \label{sec:supp-limitations}
% Although \ours improves feed-forward Gaussian reconstructions with fast refinement, its limited refinement budget may be insufficient for sparse SfM initializations.
% Our framework targets rapid refinement of feed-forward predictions, preserving their reconstruction efficiency.
% Refinement based solely on context-view feedback may also overfit the observed views.
% Extending the framework to sparse initializations and improving generalization to unobserved viewpoints are directions for future work.

%% file: tables/supp_wctrans.tex
\begin{table*}[t]
\centering
\caption{\textbf{Robustness to world-coordinate transformations.}
We evaluate World XYZ and \ours w/o split under global scaling and translation of Gaussian reconstructions and camera poses on DL3DV~\cite{ling2024dl3dv}, using fixed pretrained refiners.
Translations are defined as $\mathbf b=kd(1,1,1)^\top$, where $d$ is the original median camera-space depth.
$\Delta$ denotes the PSNR change relative to each method's original condition.
Unlike World XYZ, our ray-space formulation maintains consistent refinement quality across coordinate transformations, supporting its transferability across backbones with different coordinate conventions and scene scales.}
\label{tab:supp-coordinate-robustness}
\small
\setlength{\tabcolsep}{2pt}
\renewcommand{\arraystretch}{1.08}
\begin{minipage}[t]{0.44\textwidth}
\centering
\begin{tabular*}{\linewidth}{@{}l@{\extracolsep{\fill}}rrrr@{}}
\toprule
\multicolumn{5}{c}{\textbf{ReSplat~\cite{xu2026resplat}: 16 views, $256\times448$}} \\
\midrule
Condition & PSNR$\uparrow$ & SSIM$\uparrow$ & LPIPS$\downarrow$ & $\Delta$ (dB) \\
\midrule
\multicolumn{5}{@{}l}{\textit{World XYZ}} \\
\quad Original & 28.33 & 0.892 & 0.136 & --- \\
\quad Scale $\times4$ & 23.68 & 0.809 & 0.230 & -4.65 \\
\quad Scale $\times8$ & 18.44 & 0.669 & 0.401 & -9.89 \\
\quad Translation $-10d$ & 8.69 & 0.158 & 0.709 & -19.64 \\
\quad Translation $-5d$ & 18.23 & 0.584 & 0.452 & -10.10 \\
\quad Translation $+5d$ & 19.60 & 0.668 & 0.499 & -8.73 \\
\quad Translation $+10d$ & 12.69 & 0.465 & 0.764 & -15.64 \\
\midrule
\multicolumn{5}{@{}l}{\textit{\ours w/o split}} \\
\quad Original & 29.28 & 0.903 & 0.096 & --- \\
\quad Scale $\times4$ & 29.28 & 0.903 & 0.096 & 0 \\
\quad Scale $\times8$ & 29.28 & 0.903 & 0.096 & 0 \\
\quad Translation $-10d$ & 29.28 & 0.903 & 0.096 & 0 \\
\quad Translation $-5d$ & 29.28 & 0.903 & 0.096 & 0 \\
\quad Translation $+5d$ & 29.29 & 0.903 & 0.096 & +0.01 \\
\quad Translation $+10d$ & 29.28 & 0.903 & 0.096 & 0 \\
\bottomrule
\end{tabular*}
\end{minipage}%
\hspace{0.02\textwidth}%
\begin{minipage}[t]{0.44\textwidth}
\centering
\begin{tabular*}{\linewidth}{@{}l@{\extracolsep{\fill}}rrrr@{}}
\toprule
\multicolumn{5}{c}{\textbf{YoNoSplat~\cite{ye2026yonosplat}: 6 views, $224\times224$}} \\
\midrule
Condition & PSNR$\uparrow$ & SSIM$\uparrow$ & LPIPS$\downarrow$ & $\Delta$ (dB) \\
\midrule
\multicolumn{5}{@{}l}{\textit{World XYZ}} \\
\quad Original & 27.88 & 0.882 & 0.111 & --- \\
\quad Scale $\times4$ & 27.16 & 0.869 & 0.127 & -0.72 \\
\quad Scale $\times8$ & 26.21 & 0.848 & 0.153 & -1.67 \\
\quad Translation $-10d$ & 25.83 & 0.834 & 0.174 & -2.05 \\
\quad Translation $-5d$ & 27.27 & 0.865 & 0.134 & -0.61 \\
\quad Translation $+5d$ & 27.21 & 0.870 & 0.134 & -0.67 \\
\quad Translation $+10d$ & 25.87 & 0.841 & 0.174 & -2.01 \\
\midrule
\multicolumn{5}{@{}l}{\textit{\ours w/o split}} \\
\quad Original & 28.05 & 0.885 & 0.099 & --- \\
\quad Scale $\times4$ & 28.06 & 0.885 & 0.099 & +0.01 \\
\quad Scale $\times8$ & 28.06 & 0.885 & 0.099 & +0.01 \\
\quad Translation $-10d$ & 28.05 & 0.885 & 0.099 & 0 \\
\quad Translation $-5d$ & 28.05 & 0.885 & 0.099 & 0 \\
\quad Translation $+5d$ & 28.06 & 0.885 & 0.099 & +0.01 \\
\quad Translation $+10d$ & 28.06 & 0.885 & 0.099 & +0.01 \\
\bottomrule
\end{tabular*}
\end{minipage}
\end{table*}

%% file: tables/supp_rayspace.tex
\begin{table}[t]
\centering
\footnotesize
\setlength{\tabcolsep}{3pt}
\caption{\textbf{Ablation of ray-space representation.} We compare world-coordinate refinement, shared anchor-view normalization, and our per-Gaussian anchor-view ray-space formulation to evaluate their effectiveness in cross-backbone transfer. All variants are evaluated on ReSplat~\cite{xu2026resplat} using the same protocol as \cref{tab:ablation}.}
\label{tab:supp-rayspace}
\begin{tabular*}{\columnwidth}{@{\extracolsep{\fill}}lrrr@{}}
\toprule
Method & PSNR $\uparrow$ & SSIM $\uparrow$ & LPIPS $\downarrow$ \\
\midrule
World XYZ & 28.33 & 0.892 & 0.136 \\
Single anchor + w/o ray-space & 28.42 & 0.886 & 0.108 \\
\midrule
\ours w/o split & \textbf{29.28} & \textbf{0.903} & \textbf{0.096} \\
\bottomrule
\end{tabular*}
\end{table}

%% file: tables/supp_splitting_timing.tex
\begin{table}[t]
\centering
\caption{\textbf{Effect of the splitting pass.} We evaluate how the splitting pass $t$ affects reconstruction quality under a splitting budget of $f=0.8$ and 12 refinement passes. The pass index starts at $t=0$.}
\label{tab:supp-final-split-timing}
\footnotesize
\setlength{\tabcolsep}{3pt}
\begin{tabular*}{0.9\columnwidth}{@{}l@{\extracolsep{\fill}}rrrrrr@{}}
\toprule
Backbone & $t=1$ & $t=2$ & $t=4$ & $t=6$ & $t=8$ & $t=10$ \\
\midrule
ReSplat & \textbf{29.69} & 29.68 & 29.63 & 29.53 & 29.33 & 28.71 \\
YoNoSplat & \textbf{28.32} & 28.30 & 28.27 & 28.21 & 28.05 & 27.44 \\
\bottomrule
\end{tabular*}
\end{table}

% \begin{table}[t]
% \centering
% \footnotesize
% \setlength{\tabcolsep}{3pt}
% \caption{\textbf{Gaussian Splitting timing.} PSNR at budget $f=0.8$ when splitting at pass $t$ within twelve refinement passes. $t=1$ denotes the second pass.}
% \label{tab:supp-final-split-timing}
% \begin{tabular}{crr}
% \toprule
% $t$  &  ReSplat  &  YoNoSplat \\
% \midrule
% 1  & 29.69 & 28.32\\
% 2  & 29.68 & 28.30\\
% 4  & 29.63 & 28.27\\
% 6  & 29.53 & 28.21\\
% 8  & 29.33 & 28.05\\
% 10 & 28.71 & 27.44\\
% \bottomrule
% \end{tabular}
% \end{table}

%% file: tables/supp_splitting_repeat.tex
\begin{table}[t]
\centering
\footnotesize
\setlength{\tabcolsep}{3pt}
\caption{\textbf{Effect of the splitting schedule.} We compare single-pass and repeated splitting under the same total budget of $f=0.8$ relative to the initial Gaussian population. Single-pass splitting uses the entire budget at $t=1$, while repeated splitting distributes it across $t=(1,4,7)$ with fractions of $(0.4,0.2,0.2)$, respectively.}
\label{tab:supp-final-split-schedule}
\begin{tabular}{llrrr}
\toprule
Backbone & Schedule & PSNR & SSIM & LPIPS\\
\midrule
ReSplat & Single &29.69&0.910&0.089\\
& Repeated &29.64&0.909&0.090\\
\midrule
YoNoSplat & Single &28.32&0.889&0.095\\
& Repeated &28.23&0.887&0.096\\
\bottomrule
\end{tabular}
\end{table}

%% file: main.bib
@String(CVPR= {IEEE Conf. Comput. Vis. Pattern Recog.})

@String(ICCV= {Int. Conf. Comput. Vis.})

@String(TOG= {ACM Trans. Graph.})

@String(ICLR = {Int. Conf. Learn. Represent.})

@String(CVPR  = {CVPR})

@String(ICCV  = {ICCV})

@String(TOG   = {ACM TOG})

@String(ICLR  = {ICLR})

@inproceedings{bui2026airsplat,
  title={Airsplat: Alignment and rating for robust feed-forward 3d gaussian splatting},
  author={Bui, Minh-Quan Viet and Moon, Jaeho and Kim, Munchurl},
  booktitle={European Conference on Computer Vision},
  pages={531--548},
  year={2026},
  organization={Springer}
}

@inproceedings{charatan2024pixelsplat,
  title={pixelsplat: 3d gaussian splats from image pairs for scalable generalizable 3d reconstruction},
  author={Charatan, David and Li, Sizhe Lester and Tagliasacchi, Andrea and Sitzmann, Vincent},
  booktitle={2024 IEEE/CVF Conference on Computer Vision and Pattern Recognition (CVPR)},
  pages={19457--19467},
  year={2024},
  organization={IEEE}
}

@inproceedings{chen2024g3r,
  title={G3r: Gradient guided generalizable reconstruction},
  author={Chen, Yun and Wang, Jingkang and Yang, Ze and Manivasagam, Sivabalan and Urtasun, Raquel},
  booktitle={European Conference on Computer Vision},
  pages={305--323},
  year={2024},
  organization={Springer}
}

@inproceedings{chen2024mvsplat,
  title={Mvsplat: Efficient 3d gaussian splatting from sparse multi-view images},
  author={Chen, Yuedong and Xu, Haofei and Zheng, Chuanxia and Zhuang, Bohan and Pollefeys, Marc and Geiger, Andreas and Cham, Tat-Jen and Cai, Jianfei},
  booktitle={European conference on computer vision},
  pages={370--386},
  year={2024},
  organization={Springer}
}

@inproceedings{chen2025splatformer,
  title={Splatformer: Point transformer for robust 3d gaussian splatting},
  author={Chen, Yutong and Mihajlovic, Marko and Chen, Xiyi and Wang, Yiming and Prokudin, Sergey and Tang, Siyu},
  booktitle={International Conference on Learning Representations},
  volume={2025},
  pages={56049--56075},
  year={2025}
}

@article{fan2024instantsplat,
  title={Instantsplat: Sparse-view gaussian splatting in seconds},
  author={Fan, Zhiwen and Cong, Wenyan and Wen, Kairun and Wang, Kevin and Zhang, Jian and Ding, Xinghao and Xu, Danfei and Ivanovic, Boris and Pavone, Marco and Pavlakos, Georgios and others},
  journal={arXiv preprint arXiv:2403.20309},
  year={2024}
}

@inproceedings{hollein2025dgslm,
  title={3dgs-lm: Faster gaussian-splatting optimization with levenberg-marquardt},
  author={H{\"o}llein, Lukas and Bo{\v{z}}i{\v{c}}, Alja{\v{z}} and Zollh{\"o}fer, Michael and Nie{\ss}ner, Matthias},
  booktitle={2025 IEEE/CVF International Conference on Computer Vision (ICCV)},
  pages={26740--26750},
  year={2025},
  organization={IEEE}
}

@inproceedings{spfsplat,
  title={No pose at all: Self-supervised pose-free 3d gaussian splatting from sparse views},
  author={Huang, Ranran and Mikolajczyk, Krystian},
  booktitle={2025 IEEE/CVF International Conference on Computer Vision (ICCV)},
  pages={27947--27957},
  year={2025},
  organization={IEEE}
}

@inproceedings{jiang2025rayzer,
  title={Rayzer: A self-supervised large view synthesis model},
  author={Jiang, Hanwen and Tan, Hao and Wang, Peng and Jin, Haian and Zhao, Yue and Bi, Sai and Zhang, Kai and Luan, Fujun and Sunkavalli, Kalyan and Huang, Qixing and others},
  booktitle={2025 IEEE/CVF International Conference on Computer Vision (ICCV)},
  pages={4918--4929},
  year={2025},
  organization={IEEE}
}

@article{jiang2025anysplat,
  title={Anysplat: Feed-forward 3d gaussian splatting from unconstrained views},
  author={Jiang, Lihan and Mao, Yucheng and Xu, Linning and Lu, Tao and Ren, Kerui and Jin, Yichen and Xu, Xudong and Yu, Mulin and Pang, Jiangmiao and Zhao, Feng and others},
  journal={ACM Transactions on Graphics (TOG)},
  volume={44},
  number={6},
  pages={1--16},
  year={2025},
  publisher={ACM, New York, NY, USA}
}

@inproceedings{kang2025ilrm,
  title={ilrm: An iterative large 3d reconstruction model},
  author={Kang, Gyeongjin and Nam, Seungtae and Yang, Seungkwon and Sun, Xiangyu and Khamis, Sameh and Mohamed, Abdelrahman and Park, Eunbyung},
  booktitle={Proceedings of the IEEE/CVF Conference on Computer Vision and Pattern Recognition},
  pages={37332--37342},
  year={2026}
}

@article{kerbl20233dgs,
      author       = {Kerbl, Bernhard and Kopanas, Georgios and Leimk{\"u}hler, Thomas and Drettakis, George},
      title        = {{3D Gaussian Splatting for Real-Time Radiance Field Rendering}},
      journal      = {ACM Transactions on Graphics},
      number       = {4},
      volume       = {42},
      year         = {2023}
}

@article{kheradmand2024mcmc,
  title={3d gaussian splatting as markov chain monte carlo},
  author={Kheradmand, Shakiba and Rebain, Daniel and Sharma, Gopal and Sun, Weiwei and Tseng, Yang-Che and Isack, Hossam and Kar, Abhishek and Tagliasacchi, Andrea and Yi, Kwang Moo},
  journal={Advances in Neural Information Processing Systems},
  volume={37},
  pages={80965--80986},
  year={2024}
}

@inproceedings{lan2025dgs2,
  title={3dgs2: Near second-order converging 3d gaussian splatting},
  author={Lan, Lei and Shao, Tianjia and Lu, Zixuan and Zhang, Yu and Jiang, Chenfanfu and Yang, Yin},
  booktitle={Proceedings of the Special Interest Group on Computer Graphics and Interactive Techniques Conference Conference Papers},
  pages={1--10},
  year={2025}
}

@article{li2026cameras,
    title={Cameras as Relative Positional Encoding},
    author={Li, Ruilong and Yi, Brent and Liu, Junchen and Gao, Hang and Ma, Yi and Kanazawa, Angjoo},
    journal={Advances in Neural Information Processing Systems},
    year={2025}
}

@article{li2026foresplat,
  title={ForeSplat: Optimization-Aware Foresight for Feed-Forward 3D Gaussian Splatting},
  author={Li, Yuke and Liu, Weihang and Zhang, Cheng and Zhang, Yuefeng and Cui, Jiadi and Wang, Zixuan and Ding, Junran and Wu, Haoyu and Shi, Yujiao and Yu, Jingyi and others},
  journal={arXiv preprint arXiv:2605.22020},
  year={2026}
}

@article{li2026querysplat,
  title={Querysplat: Decoupling geometry and appearance representations in 3dgs prediction},
  author={Li, Yinglong and Shen, Donghui and Zhang, Xiaoyu and Ye, Zhichao and Wu, Hongyu and Hao, Aimin and Zhang, Guofeng and Liu, Haomin},
  journal={arXiv preprint arXiv:2608.01186},
  year={2026}
}

@inproceedings{ling2024dl3dv,
  title={Dl3dv-10k: A large-scale scene dataset for deep learning-based 3d vision},
  author={Ling, Lu and Sheng, Yichen and Tu, Zhi and Zhao, Wentian and Xin, Cheng and Wan, Kun and Yu, Lantao and Guo, Qianyu and Yu, Zixun and Lu, Yawen and others},
  booktitle={2024 IEEE/CVF Conference on Computer Vision and Pattern Recognition (CVPR)},
  pages={22160--22169},
  year={2024},
  organization={IEEE}
}

@inproceedings{liu2025quicksplat,
  title={Quicksplat: Fast 3d surface reconstruction via learned gaussian initialization},
  author={Liu, Yueh-Cheng and H{\"o}llein, Lukas and Nie{\ss}ner, Matthias and Dai, Angela},
  booktitle={2025 IEEE/CVF International Conference on Computer Vision (ICCV)},
  pages={27851--27861},
  year={2025},
  organization={IEEE}
}

@article{liu2026diff3r,
  title={Diff3R: Feed-forward 3D Gaussian Splatting with Uncertainty-aware Differentiable Optimization},
  author={Liu, Yueh-Cheng and Hladk{\`y}, Jozef and Nie{\ss}ner, Matthias and Dai, Angela},
  journal={arXiv preprint arXiv:2604.01030},
  year={2026}
}

@article{long2026idesplat,
  title={Idesplat: Iterative depth probability estimation for generalizable 3d gaussian splatting},
  author={Long, Wei and Wu, Haifeng and Jiang, Shiyin and Zhang, Jinhua and Ji, Xinchun and Gu, Shuhang},
  journal={arXiv preprint arXiv:2601.03824},
  year={2026}
}

@inproceedings{scaffoldgs,
  title={Scaffold-gs: Structured 3d gaussians for view-adaptive rendering},
  author={Lu, Tao and Yu, Mulin and Xu, Linning and Xiangli, Yuanbo and Wang, Limin and Lin, Dahua and Dai, Bo},
  booktitle={2024 IEEE/CVF Conference on Computer Vision and Pattern Recognition (CVPR)},
  pages={20654--20664},
  year={2024},
  organization={IEEE}
}

@inproceedings{luiten2024dynamic,
  title={Dynamic 3d gaussians: Tracking by persistent dynamic view synthesis},
  author={Luiten, Jonathon and Kopanas, Georgios and Leibe, Bastian and Ramanan, Deva},
  booktitle={2024 International Conference on 3D Vision (3DV)},
  pages={800--809},
  year={2024},
  organization={IEEE}
}

@inproceedings{mallick2024taming,
  title={Taming 3dgs: High-quality radiance fields with limited resources},
  author={Mallick, Saswat Subhajyoti and Goel, Rahul and Kerbl, Bernhard and Steinberger, Markus and Carrasco, Francisco Vicente and De La Torre, Fernando},
  booktitle={SIGGRAPH Asia 2024 Conference Papers},
  pages={1--11},
  year={2024}
}

@article{park2026deltasplat,
  title={DeltaSplat: Iterative Gaussian Refinement for Pose-Free Feed-Forward 3D Gaussian Splatting},
  author={Park, Chanung and Song, Seunghyeon and Lee, Joo Chan and Park, Eunbyung and Ko, Jong Hwan},
  journal={arXiv preprint arXiv:2610.09853},
  year={2026}
}

@article{pearl2026learn2splat,
  title={Learn2Splat: Extending the Horizon of Learned 3DGS Optimization},
  author={Pearl, Naama and Esposito, Stefano and Xu, Haofei and Peleg, Amit and Gschossmann, Patricia and Porzi, Lorenzo and Kontschieder, Peter and Pons-Moll, Gerard and Geiger, Andreas},
  journal={arXiv preprint arXiv:2605.15760},
  year={2026}
}

@inproceedings{pehlivan2026lmrs,
  title={Matrix-free Second-order Optimization of Gaussian Splats with Residual Sampling},
  author={Pehlivan, Hamza and Camiletto, Andrea Boscolo and Foo, Lin Geng and Habermann, Marc and Theobalt, Christian},
  booktitle={2026 International Conference on 3D Vision (3DV)},
  pages={18--28},
  year={2026},
  organization={IEEE}
}

@article{ren2026tokengs,
  title={Tokengs: Decoupling 3d gaussian prediction from pixels with learnable tokens},
  author={Ren, Jiawei and Tyszkiewicz, Michal Jan and Huang, Jiahui and Gojcic, Zan},
  journal={arXiv preprint arXiv:2604.15239},
  year={2026}
}

@inproceedings{ren2026fastgs,
  title={Fastgs: Training 3d gaussian splatting in 100 seconds},
  author={Ren, Shiwei and Wen, Tianci and Fang, Yongchun and Lu, Biao},
  booktitle={Proceedings of the IEEE/CVF Conference on Computer Vision and Pattern Recognition},
  pages={26094--26103},
  year={2026}
}

@inproceedings{szymanowicz2026lagernvs,
  title={LagerNVS: Latent geometry for fully neural real-time novel view synthesis},
  author={Szymanowicz, Stanislaw and Chen, Minghao and Wang, Jianyuan and Rupprecht, Christian and Vedaldi, Andrea},
  booktitle={Proceedings of the IEEE/CVF Conference on Computer Vision and Pattern Recognition},
  pages={15443--15453},
  year={2026}
}

@article{veicht2026zipsplat,
  title={ZipSplat: Fewer Gaussians, Better Splats},
  author={Veicht, Alexander and Hong, Sunghwan and Bar{\'a}th, D{\'a}niel and Pollefeys, Marc},
  journal={arXiv preprint arXiv:2606.05102},
  year={2026}
}

@article{wang2025fuserefine,
  title={Learning efficient fuse-and-refine for feed-forward 3d gaussian splatting},
  author={Wang, Yiming and Chai, Lucy and Luo, Xuan and Niemeyer, Michael and Lagunas, Manuel and Lombardi, Stephen and Tang, Siyu and Sun, Tiancheng},
  journal={Advances in Neural Information Processing Systems},
  volume={38},
  pages={76311--76341},
  year={2026}
}

@inproceedings{weng2025gaussianlens,
  title={Gaussianlens: Localized high-resolution reconstruction via on-demand gaussian densification},
  author={Weng, Yijia and Wang, Zhicheng and Peng, Songyou and Xie, Saining and Zhou, Howard and Guibas, Leonidas},
  booktitle={European Conference on Computer Vision},
  pages={39--56},
  year={2026},
  organization={Springer}
}

@inproceedings{wu20244dgs,
  title={4d gaussian splatting for real-time dynamic scene rendering},
  author={Wu, Guanjun and Yi, Taoran and Fang, Jiemin and Xie, Lingxi and Zhang, Xiaopeng and Wei, Wei and Liu, Wenyu and Tian, Qi and Wang, Xinggang},
  booktitle={2024 IEEE/CVF Conference on Computer Vision and Pattern Recognition (CVPR)},
  pages={20310--20320},
  year={2024},
  organization={IEEE}
}

@inproceedings{xu2025depthsplat,
  title={Depthsplat: Connecting gaussian splatting and depth},
  author={Xu, Haofei and Peng, Songyou and Wang, Fangjinhua and Blum, Hermann and Barath, Daniel and Geiger, Andreas and Pollefeys, Marc},
  booktitle={2025 IEEE/CVF Conference on Computer Vision and Pattern Recognition (CVPR)},
  pages={16453--16463},
  year={2025},
  organization={IEEE}
}

@inproceedings{xu2026resplat,
  title={Resplat: Learning recurrent gaussian splatting},
  author={Xu, Haofei and Barath, Daniel and Geiger, Andreas and Pollefeys, Marc},
  booktitle={European Conference on Computer Vision},
  pages={364--382},
  year={2026},
  organization={Springer}
}

@article{yagawa2026phgs,
  title={PhGS: Post-Hoc Pruning and Refinement of Single-View Feed-Forward 3D Gaussian Reconstructions},
  author={Yagawa, Rinto and Cheng, Han and Schmalstieg, Dieter and Saito, Hideo and Mori, Shohei},
  journal={arXiv preprint arXiv:2609.20623},
  year={2026}
}

@inproceedings{ye2025noposplat,
  title={No pose, no problem: Surprisingly simple 3d gaussian splats from sparse unposed images},
  author={Ye, Botao and Liu, Sifei and Xu, Haofei and Li, Xueting and Pollefeys, Marc and Yang, Ming-Hsuan and Peng, Songyou},
  booktitle={International Conference on Learning Representations},
  volume={2025},
  pages={54009--54033},
  year={2025}
}

@inproceedings{ye2026yonosplat,
  title={Yonosplat: You only need one model for feedforward 3d gaussian splatting},
  author={Ye, Botao and Chen, Boqi and Xu, Haofei and Barath, Daniel and Pollefeys, Marc},
  booktitle={International Conference on Learning Representations},
  volume={2026},
  pages={39852--39871},
  year={2026}
}

@inproceedings{ye2024absgs,
  title={Absgs: Recovering fine details in 3d gaussian splatting},
  author={Ye, Zongxin and Li, Wenyu and Liu, Sidun and Qiao, Peng and Dou, Yong},
  booktitle={Proceedings of the 32nd ACM international conference on multimedia},
  pages={1053--1061},
  year={2024}
}

@inproceedings{mipsplatting,
  title={Mip-splatting: Alias-free 3d gaussian splatting},
  author={Yu, Zehao and Chen, Anpei and Huang, Binbin and Sattler, Torsten and Geiger, Andreas},
  booktitle={2024 IEEE/CVF Conference on Computer Vision and Pattern Recognition (CVPR)},
  pages={19447--19456},
  year={2024},
  organization={IEEE}
}

@inproceedings{zhang2024gslrm,
  title={Gs-lrm: Large reconstruction model for 3d gaussian splatting},
  author={Zhang, Kai and Bi, Sai and Tan, Hao and Xiangli, Yuanbo and Zhao, Nanxuan and Sunkavalli, Kalyan and Xu, Zexiang},
  booktitle={European Conference on Computer Vision},
  pages={1--19},
  year={2024},
  organization={Springer}
}

@inproceedings{zhang2018lpips,
  title={The unreasonable effectiveness of deep features as a perceptual metric},
  author={Zhang, Richard and Isola, Phillip and Efros, Alexei A and Shechtman, Eli and Wang, Oliver},
  booktitle={2018 IEEE/CVF conference on computer vision and pattern recognition},
  pages={586--595},
  year={2018},
  organization={IEEE}
}

@article{zhou2018stereo,
  title={Stereo magnification: Learning view synthesis using multiplane images},
  author={Zhou, Tinghui and Tucker, Richard and Flynn, John and Fyffe, Graham and Snavely, Noah},
  journal={arXiv preprint arXiv:1805.09817},
  year={2018}
}

@inproceedings{ziwen2025longlrm,
  title={Long-lrm: Long-sequence large reconstruction model for wide-coverage gaussian splats},
  author={Ziwen, Chen and Tan, Hao and Zhang, Kai and Bi, Sai and Luan, Fujun and Hong, Yicong and Fuxin, Li and Xu, Zexiang},
  booktitle={2025 IEEE/CVF International Conference on Computer Vision (ICCV)},
  pages={4349--4359},
  year={2025},
  organization={IEEE}
}

@inproceedings{nam2025generative,
  title={Generative densification: Learning to densify gaussians for high-fidelity generalizable 3d reconstruction},
  author={Nam, Seungtae and Sun, Xiangyu and Kang, Gyeongjin and Lee, Younggeun and Oh, Seungjun and Park, Eunbyung},
  booktitle={2025 IEEE/CVF Conference on Computer Vision and Pattern Recognition (CVPR)},
  pages={26683--26693},
  year={2025},
  organization={IEEE}
}

@inproceedings{guedon2024sugar,
  title={Sugar: Surface-aligned gaussian splatting for efficient 3d mesh reconstruction and high-quality mesh rendering},
  author={Gu{\'e}don, Antoine and Lepetit, Vincent},
  booktitle={2024 IEEE/CVF Conference on Computer Vision and Pattern Recognition (CVPR)},
  pages={5354--5363},
  year={2024},
  organization={IEEE}
}

@inproceedings{huang20242d,
  title={2d gaussian splatting for geometrically accurate radiance fields},
  author={Huang, Binbin and Yu, Zehao and Chen, Anpei and Geiger, Andreas and Gao, Shenghua},
  booktitle={ACM SIGGRAPH 2024 conference papers},
  pages={1--11},
  year={2024}
}

@inproceedings{yang2024deformable,
  title={Deformable 3d gaussians for high-fidelity monocular dynamic scene reconstruction},
  author={Yang, Ziyi and Gao, Xinyu and Zhou, Wen and Jiao, Shaohui and Zhang, Yuqing and Jin, Xiaogang},
  booktitle={2024 IEEE/CVF Conference on Computer Vision and Pattern Recognition (CVPR)},
  pages={20331--20341},
  year={2024},
  organization={IEEE}
}

@inproceedings{li2024spacetime,
  title={Spacetime gaussian feature splatting for real-time dynamic view synthesis},
  author={Li, Zhan and Chen, Zhang and Li, Zhong and Xu, Yi},
  booktitle={2024 IEEE/CVF Conference on Computer Vision and Pattern Recognition (CVPR)},
  pages={8508--8520},
  year={2024},
  organization={IEEE}
}

@inproceedings{huang2024sc,
  title={Sc-gs: Sparse-controlled gaussian splatting for editable dynamic scenes},
  author={Huang, Yi-Hua and Sun, Yang-Tian and Yang, Ziyi and Lyu, Xiaoyang and Cao, Yan-Pei and Qi, Xiaojuan},
  booktitle={2024 IEEE/CVF Conference on Computer Vision and Pattern Recognition (CVPR)},
  pages={4220--4230},
  year={2024},
  organization={IEEE}
}

@inproceedings{lao2026lgtm,
  title     = {Less Gaussians, Texture More: 4K Feed-Forward Textured Splatting},
  author    = {Lao, Yixing and Bai, Xuyang and Wu, Xiaoyang and Yan, Nuoyuan and Luo, Zixin and Fang, Tian and Nahmias, Jean-Daniel and Tsin, Yanghai and Li, Shiwei and Zhao, Hengshuang},
  booktitle = {ICLR},
  year      = {2026},
}
